\pdfoutput=1
\documentclass[10pt,letterpaper]{article}

\usepackage[margin=1.0in, headheight=20pt]{geometry}
\usepackage[utf8]{inputenc}
\usepackage[T1]{fontenc}
\usepackage{lmodern}
\usepackage{iftex}
\usepackage{microtype}
\ifPDFTeX
  \DisableLigatures{encoding = *, family = tt*}
\fi
\usepackage{setspace}
\usepackage{amsmath,amssymb,amsfonts}
\usepackage{pifont}

\usepackage{booktabs}
\usepackage{multirow}
\usepackage{array}
\usepackage{colortbl}
\usepackage{enumitem}
\usepackage{graphicx}
\usepackage{subcaption}
\usepackage{placeins}

\usepackage{fancyhdr}
\usepackage{url}

\usepackage{algorithm}
\usepackage{algpseudocode}

\usepackage[dvipsnames,table]{xcolor}
\usepackage{tikz}
\usetikzlibrary{arrows.meta,positioning,shapes.geometric,fit,calc,backgrounds,patterns,patterns.meta}

\usepackage[numbers,sort&compress]{natbib}
\usepackage{hyperref}

\definecolor{Navy}{HTML}{0E3A5D}      % Prussian Blue
\definecolor{Teal}{HTML}{184E3B}      % Deep Pine Green
\definecolor{CyanAcc}{HTML}{1E6B9B}   % Prussian Ice Blue (secondary accent)
\definecolor{Coral}{HTML}{7A1C2E}     % Burgundy Wine Red
\definecolor{Amber}{HTML}{7B4B1A}     % Bronze Amber
\definecolor{SlateInk}{HTML}{26303C}  % Deep Slate Ink (crisp borders & axes)
\definecolor{Slate}{HTML}{4C5968}     % Muted Slate Ink (ticks & secondary text)
\definecolor{AbstractBg}{HTML}{F7F8FA} % Neutral paper gray for Abstract (distinct from Fig. 1 ice-blue)
\definecolor{LightBg}{HTML}{F2F8FD}   % Ultra-pale Ice Blue
\definecolor{TealBg}{HTML}{EFF7F4}    % Ultra-pale Pine Frost
\definecolor{CoralBg}{HTML}{FBF4F6}   % Ultra-pale Burgundy Blush
\definecolor{AmberBg}{HTML}{FAF8F5}   % Ultra-pale Alabaster (zero warm yellow)
\definecolor{RuleGray}{HTML}{CBD5E1}
\definecolor{MidGray}{HTML}{94A3B8}

\hypersetup{
    colorlinks=true,
    linkcolor=Navy,
    citecolor=Teal,
    urlcolor=Navy,
    pdftitle={NullSlot: Open-World Modular LLMs with Hot-Swappable Parametric Extensions},
    pdfauthor={Erenkai Zhu, Yang Li, Xiaoxing Wang, Zehao Lin, Yuexian Li, Kai Chen, Junchi Yan}
}

\renewcommand{\headrulewidth}{0.4pt}
\renewcommand{\headrule}{\hbox to\headwidth{\color{RuleGray}\leaders\hrule height \headrulewidth\hfill}}
\makeatletter
\renewcommand\section{\@startsection{section}{1}{\z@}%
  {-2.6ex \@plus -0.6ex \@minus -.2ex}%
  {1.2ex \@plus .2ex}%
  {\normalfont\large\sffamily\bfseries\color{Navy}}}
\renewcommand\subsection{\@startsection{subsection}{2}{\z@}%
  {-2.0ex \@plus -0.5ex \@minus -.2ex}%
  {0.8ex \@plus .2ex}%
  {\normalfont\normalsize\sffamily\bfseries\color{Navy!88!black}}}
\renewcommand\subsubsection{\@startsection{subsubsection}{3}{\z@}%
  {-1.4ex \@plus -0.3ex \@minus -.2ex}%
  {0.5ex \@plus .2ex}%
  {\normalfont\small\sffamily\bfseries\color{Slate}}}
\makeatother

\AtBeginDocument{\thickmuskip=5mu plus 0.5mu minus 1mu\medmuskip=4mu plus 0.5mu minus 1mu}
\newcommand{\nullslot}{\texorpdfstring{\mbox{\textsc{NullSlot}}}{NullSlot}}
\newcommand{\evnull}{\texorpdfstring{\mbox{\textsc{EV-NullLeaf}}}{EV-NullLeaf}}
\newcommand{\pp}{\,\text{pp}}

\newcommand{\sig}[1]{\textbf{#1}}
\newcommand{\pos}[1]{\textcolor{Teal}{\textbf{#1}}}
\newcommand{\negv}[1]{\textcolor{Coral}{\textbf{#1}}}
\newcommand{\code}[1]{\texttt{#1}}

\newenvironment{abstractbox}{%
  \par\vspace{2pt}\noindent
  \begin{tikzpicture}
    \node[fill=AbstractBg, draw=Slate!22, line width=0.55pt, rounded corners=4pt,
          inner sep=8pt, text width=\dimexpr\textwidth-18pt\relax] (box) \bgroup
      \begin{minipage}{\linewidth}
        \spaceskip=0pt\xspaceskip=0pt
        {\centering{\sffamily\bfseries\color{Navy} Abstract}\par}\vspace{2.5pt}
        \setstretch{1.01}\small\color{black}
}{%
      \end{minipage}
    \egroup;
  \end{tikzpicture}\par\vspace{1pt}
}

\begin{document}

% --- Title Block ---
\thispagestyle{plain}
\vspace*{-18pt}
\begin{center}
  {\fontsize{16.2}{20.0}\selectfont\sffamily\bfseries\color{Navy}
    NullSlot: Open-World Modular LLMs\\[3pt]
    with Hot-Swappable Parametric Extensions\par}
  \vspace{6pt}
  {\normalsize\sffamily
    \textbf{Erenkai Zhu}$^{1}$,\;
    \textbf{Yang Li}$^{1}$,\;
    \textbf{Xiaoxing Wang}$^{1}$,\;
    \textbf{Zehao Lin}$^{2}$,\;
    \textbf{Yuexian Li}$^{1}$,\;
    \textbf{Kai Chen}$^{2}$,\;
    \textbf{Junchi Yan}$^{1,\dagger}$\par}
  \vspace{2.5pt}
  {\small\sffamily\color{Slate}
    $^{1}$Shanghai Jiao Tong University \qquad $^{2}$MemTensor (Shanghai) Technology Co., Ltd.\par}
  \vspace{1.5pt}
  {\footnotesize\ttfamily\color{Slate}
    \{erz21, yanjunchi\}@sjtu.edu.cn\par}
\end{center}
\begin{NoHyper}
\begingroup
\renewcommand\thefootnote{$\dagger$}%
\footnotetext{Corresponding author (\texttt{yanjunchi@sjtu.edu.cn}).}%
\endgroup
\end{NoHyper}
\vspace{-4pt}

% --- Abstract (strictly <= 1,920 plain-text chars for arXiv metadata compatibility) ---
\begin{abstractbox}
Deployed LLMs must serve evolving skills and policies that can be addressed, replaced, and removed independently without harming base behavior. Prepending retrieved manuals inflates prompts and latency. Fine-tuning or merging harms base tasks and needs retraining to remove skills, while existing routers either need retraining on edits or struggle to revert to the base model on unrelated or removed queries cheaply. Doing this without external retrievers or retraining requires keeping the layers that pick a skill untouched by skill updates, and checking whether the best-matching skill actually applies before turning it on. We therefore introduce \textbf{\nullslot{}}, a prefix-frozen dense and sparse MoE architecture that routes from one adapter-free early layer and isolates each skill in a default-off posterior adapter (\emph{cartridge}). Its closed-form gate (\textbf{Pure-1C}) filters unrelated prompts, checks that the top match leads its runner-up via constant-time Fisher-LDA projection, and falls back otherwise, calibrated offline by masking one skill at a time. On \textbf{Qwen3.5-27B} and \textbf{Qwen3-30B-A3B}, \nullslot{} runs installed skills without manuals, leaves general tasks untouched, refuses wrong substitutions for missing skills, and supports reversible updates without editing base weights. It doubles verified skill-check pass rate over the base model with zero general-task activations, rejects $93.8\%$ of uninstalled related-skill queries ($4.25\times$ fewer wrong triggers than a calibrated $4\text{B}$ retriever), and cuts time-to-first-token up to $5.5\times$ vs.\ prompt retrieval. At $1{,}000$ skills, it beats that retriever by over $20\pp$ in exact routing while abstaining cleanly after removal, transfers to external benchmarks, and enables in-place policy swaps and exact restoration across $300$ real cartridges.
\end{abstractbox}

\begingroup
\setlength{\intextsep}{6pt}
\begin{figure}[!h]
\centering
\includegraphics[width=0.97\textwidth]{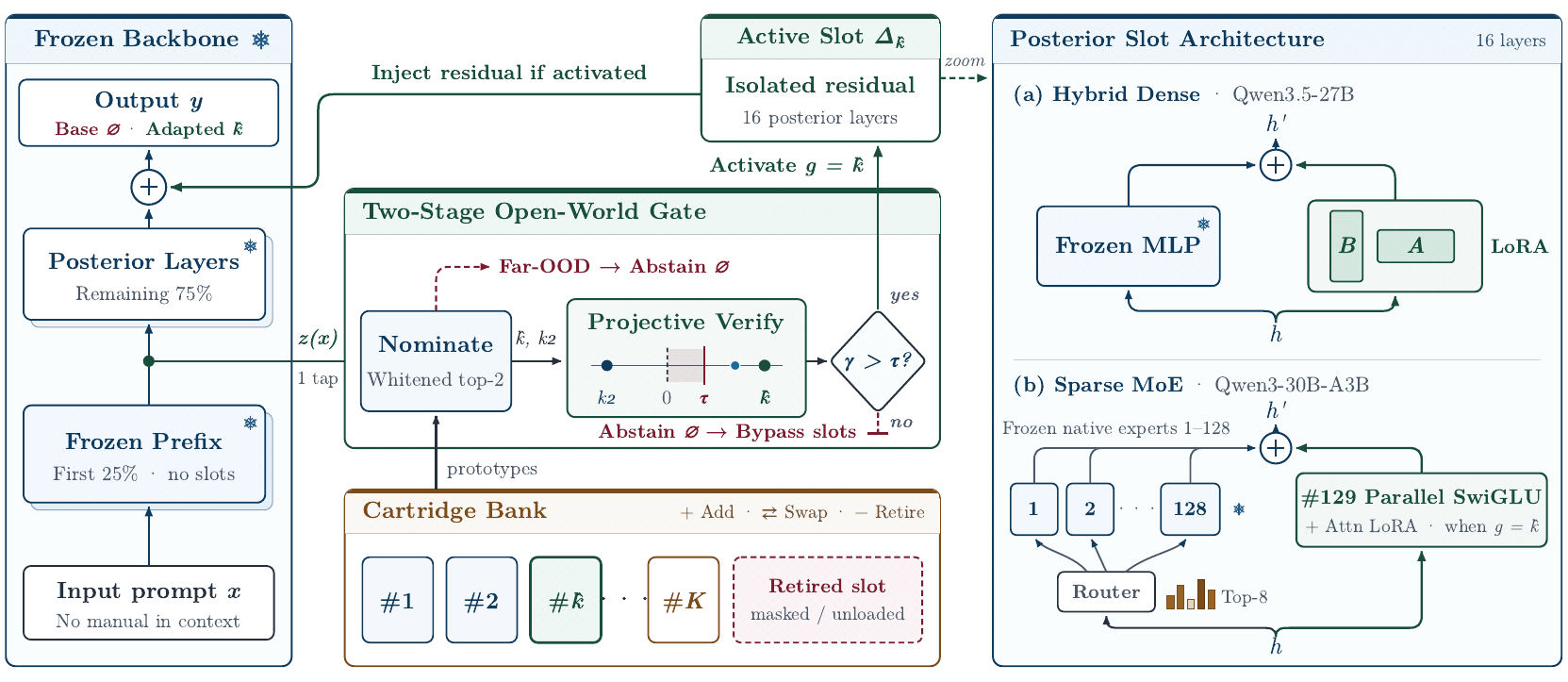}
\vspace{-6pt}
\caption{\textbf{\nullslot{} framework overview.} \textbf{Left \& Center (\S\ref{sec:prefix_isolation}--\S\ref{sec:ev_nullleaf}).} Prompt $x$ passes through the adapter-free first quarter of layers (Frozen Prefix), pooling a single representation $z(x)$. Stage~1 matches $z(x)$ against whitened skill prototypes to filter clearly unrelated prompts and nominate the top two candidates $(\hat{k}, k_2)$. Stage~2 checks whether $\hat{k}$ stands clearly ahead of $k_2$ via a normalized Fisher-LDA projection score ($\gamma > \tau$) in constant time, falling back to the untouched base model ($g{=}\varnothing$) upon rejection with no reselection. When activated ($g{=}\hat{k}$), isolated cartridge $\Delta_{\hat{k}}$ runs across $16$ posterior layers behind an independent bank supporting hot-swaps, removals, refits, and compression (\S\ref{sec:method_compress}). \textbf{Right (\S\ref{sec:slots}).} Architecture-native slots attach MLP LoRA on dense backbones and attention LoRA plus a parallel $129\text{th}$ SwiGLU expert on sparse MoE, keeping all native parameters frozen.}
\label{fig:architecture}
\vspace{-4pt}
\end{figure}

\endgroup
\clearpage

% --- Main Sections ---
\section{Introduction}
\label{sec:intro}

Deployed foundation models remain largely static after release, whereas the engineering tools, agent workflows, compliance rules, and domain policies they serve evolve continuously~\citep{li2026skillsbench}. A standard remedy is prompt-level retrieval-augmented generation (\textsc{Prompt-RAG}), which keeps base weights intact and allows capabilities to change by editing external text. However, repeatedly retrieving and prepending procedural manuals adds recurring context-token and prefill latency overhead, and mismatched instructions can degrade execution~\citep{han2026sweskills}. Compiling specialized knowledge into compact runtime parameters~\citep{hu2022lora,su2025prag,tan2025dyprag,charakorn2026doctolora,zhang2026skilltolora}, hosted concurrently by multi-adapter serving engines~\citep{chen2024punica,sheng2024slora}, avoids prompt inflation, yet introduces a distinct post-deployment management problem. \emph{The challenge is not simply adding capabilities to a frozen LLM, but making them independently addressable, replaceable, and removable after deployment.}

Existing strategies for serving many adapters leave this open-world lifecycle unresolved. First, joint fine-tuning and static multi-adapter merging, including \textsc{Task Arithmetic}~\citep{ilharco2023taskarithmetic}, \textsc{TIES-Merging}~\citep{yadav2023ties}, \textsc{DARE}~\citep{yu2024dare}, and \textsc{TSV-M}~\citep{gargiulo2025tsvm}, mix distinct capabilities into a single checkpoint, blocking clean policy replacement or removal and degrading accuracy once dozens of manuals coexist. Second, dynamic multi-adapter routers preserve module boundaries yet remain incomplete in open-world settings. Learned routers~\citep{wu2024mole,dou2024loramoe,xu2024meteora} require gate retraining whenever the catalog changes, and external retrievers~\citep{zhao2024loraretriever,dhasade2026lorauter} add billion-parameter retrieval overhead whose recall drops under strict abstention at scale. Closed-world internal routers~\citep{ostapenko2024arrow,muqeeth2024phatgoose,azghan2026latentlora,dixit2026tilact} lack an abstention branch and activate adapters on unrelated prompts, while full-depth activation routers such as \textsc{PMDRouter}~\citep{ji2026pmdrouter} require a second forward pass on activated requests. Consider a deployed model whose catalog contains several closely related tools. Once one tool is retired, requests that previously activated it are easily redirected to a surviving alternative, even when that alternative cannot fulfill the request. \emph{A router can identify the most plausible available capability and still make the wrong decision by activating it.}

Beneath these distinct failure modes lie two structural couplings that prevent modular LLMs from operating cleanly in an open world. First, adapting the full depth of a transformer \emph{couples capability execution with capability routing}. Whenever adapters modify early layers, installing, updating, or retiring one module alters the very hidden states used to route future queries. Prior systems must therefore retrain gates on every catalog change, run a second forward pass, or offload routing to a separate billion-parameter retriever. Second, existing routers \emph{merge picking the closest candidate with deciding whether to activate it}. Finding the nearest mounted adapter cannot distinguish a genuine match from a retired related skill or an unrelated prompt. Thresholding raw similarity or distance gaps also breaks down as catalogs grow, because the raw gap between a top candidate and its runner-up depends on how far apart those two skills sit in representation space rather than how confidently the query lies on one side of their boundary. Resolving open-world capability management without external retrievers or online retraining therefore calls for two clean separations. First, we isolate a read-only early prefix for routing from default-off later layers for execution within a single forward pass. Second, we separate candidate nomination from a scale-invariant verification step calibrated directly on offline simulations of skill retirement.

Guided by these two principles, we introduce \textbf{\nullslot{}}, a prefix-frozen modular architecture that keeps all backbone parameters strictly read-only and separates \emph{stable capability addressing} from \emph{specialized parameter execution} (Figure~\ref{fig:architecture}). Rather than adapting the full model depth or serving an external retrieval model, \nullslot{} leaves the first quarter of layers completely adapter-free and isolates each capability inside a default-off posterior adapter, called a parametric \emph{cartridge}, across the remaining layers. These cartridges are implemented directly on both hybrid dense transformers and sparse Mixture-of-Experts (MoE) backbones while leaving all native experts and native router parameters untouched. Because cartridges never modify the frozen prefix, early semantic states remain invariant as modules are installed, replaced, or removed. Whenever the gate abstains, all posterior slots are bypassed so decoding executes the exact unmodified base model. When a catalog entry is verified, its single isolated cartridge executes within the same forward pass. In this work, cartridges are compiled offline and managed online, focusing on how a frozen foundation model addresses, replaces, and retires evolving capabilities rather than on continual learning of new skills.

To make this architecture reliable in an open world, \nullslot{} pairs the frozen prefix with \textbf{Pure-1C}, a closed-form two-stage gate that separates \emph{finding the most plausible cartridge} from \emph{deciding whether that cartridge should be activated}. Reading a single pooled vector from the frozen prefix, Stage~1 whitens the representation and matches it against one prototype per skill to filter clearly unrelated prompts and pick the top two candidates. Stage~2 then checks whether the top candidate sits decisively closer to the query than the runner-up along the line connecting their two prototypes, using a normalized Fisher-LDA projection score (Figure~\ref{fig:psv_geometry}). We set the activation threshold offline by masking one skill at a time on compile-time data to simulate capability retirement directly, requiring no gradient training, clustering, or external retrieval model. We develop the geometric formulation, scale invariance, and constant-time verification analysis in Section~\ref{sec:method}.

\paragraph{Contributions.}
\begin{enumerate}[leftmargin=18pt, itemsep=2.5pt, topsep=3pt]
    \item \textbf{Open-world skill lifecycles via prefix-frozen adapters (\S\ref{sec:prefix_isolation}, \S\ref{sec:slots}, \S\ref{sec:method_compress}).} We formulate post-deployment skill management as an open-world lifecycle and break the coupling between routing states and skill weights in one forward pass. Freezing the early prefix while isolating each skill in a default-off posterior adapter (dense MLP LoRA or a parallel MoE SwiGLU expert) guarantees exact base fallback and independent addition, replacement, and removal without editing base weights.
    \item \textbf{Scale-invariant Fisher-LDA activation gate (Pure-1C, \S\ref{sec:ev_nullleaf}).} Because raw log-likelihood gaps inflate with squared inter-skill distance and trigger wrong neighbors when skills are missing, \textbf{Pure-1C} normalizes the gap between the top two whitened skill prototypes by their squared distance into a unified $O(1)$ projection score. Calibrated offline by masking one skill at a time, it stabilizes open-world abstention across scales without gradient training, clustering, or external retrievers.
    \item \textbf{Empirical comparison and hot-swap lifecycle (\S\ref{sec:main_eval}).} On \textbf{Qwen3.5-27B} (dense) and \textbf{Qwen3-30B-A3B} (sparse MoE) across $52$ real GitHub skill manuals without loading manuals into the prompt, \nullslot{} doubles the fraction of manual-derived verification checks passed over each unmodified base backbone ($48.9\%$/$47.0\%$ vs.\ $24.7\%$/$21.8\%$) and outperforms the strongest static merge (\textsc{TSV-M}) by $+12$--$18\pp$ on the same checks, while triggering zero adapter activations on general benchmarks (\textsc{IFEval}, \textsc{HumanEval}, \textsc{GSM8K}) and cutting wrong activations on uninstalled related skills $4.25\times$ versus calibrated $4\text{B}$ \textsc{RAG-LoRA} ($93.8\%$ rejected at comparable recall). Beyond static merging and closed-world routers, it scales via sub-millisecond single-pass routing to $1{,}000$ skills (selecting the exact target skill over $20\pp$ more often than that $4\text{B}$ retriever while cleanly falling back to the base model once a skill is removed) and enables in-place replacement of conflicting policies and exact restoration across $300$ real skill adapters.
\end{enumerate}

\section{Related Work}
\label{sec:related}

We organize prior work around the central distinction between \emph{compiling capabilities into parameters} and \emph{managing those capabilities after deployment}, spanning parametric skill compilation, open-world multi-adapter routing, and non-interfering updates on dense and sparse MoE backbones.

\paragraph{Compiling Capabilities into Parameters.}
Recent work encodes external documents or procedural manuals into compact runtime weights rather than re-injecting text on every query. \textsc{Parametric RAG} (\textsc{PRAG})~\citep{su2025prag} compiles retrieved passages into LoRA weights, \textsc{DyPRAG}~\citep{tan2025dyprag} replaces per-document fine-tuning with a parameter generator, \textsc{Poly-PRAG}~\citep{su2025polyprag} maps passages onto a shared pool of jointly trained latent LoRA experts, and \textsc{MergePRAG}~\citep{liu2026mergeprag} explores orthogonal merging across passage adapters. Parallel lines study KV-cache compression (\textsc{Cartridges}~\citep{eyuboglu2025cartridges}), hypernetwork compilers (\textsc{Text-to-LoRA}~\citep{charakorn2025texttolora}, \textsc{Doc-to-LoRA}~\citep{charakorn2026doctolora}, \textsc{Parametric Skills}~\citep{zhao2026parametricskills}), continual self-distillation (\textsc{Skill-to-LoRA}~\citep{zhang2026skilltolora}), and context-withdrawal RL (\textsc{SKILL0}~\citep{lu2026skill0}), evaluated on agent benchmarks such as \textsc{SkillsBench}~\citep{li2026skillsbench} and \textsc{SWE-Skills-Bench}~\citep{han2026sweskills}. These methods primarily study how to compile knowledge into parameters. \nullslot{} is orthogonal and focuses on what happens \emph{after compilation}, examining how a frozen foundation model addresses, verifies against near-domain lookalikes, replaces, and retires an evolving catalog of compiled cartridges at runtime.

\paragraph{Multi-Adapter Composition and Open-World Routing.}
Once many adapters exist, static merging methods combine task vectors~\citep{ilharco2023taskarithmetic} into a single checkpoint via trimming and sign election (\textsc{TIES-Merging}~\citep{yadav2023ties}), drop-and-rescale (\textsc{DARE}~\citep{yu2024dare}), or spectral orthogonalization (\textsc{KnOTS}~\citep{stoica2025knots}, \textsc{TSV-M}~\citep{gargiulo2025tsvm}). Offline merging couples all capabilities in one weight set, blocking independent policy replacement and removal while degrading once dozens of heterogeneous skills coexist (Section~\ref{sec:main_results}). Multi-adapter serving engines such as \textsc{Punica}~\citep{chen2024punica}, \textsc{S-LoRA}~\citep{sheng2024slora}, and \textsc{aLoRA}~\citep{greenewald2025alora} host many concurrent adapters efficiently, yet assume an external caller supplies the active adapter ID. Learned-gate routers including \textsc{MoLE}~\citep{wu2024mole}, \textsc{LoRAMoE}~\citep{dou2024loramoe}, \textsc{LoRA-Flow}~\citep{wang2024loraflow}, and \textsc{MeteoRA}~\citep{xu2024meteora} require gate retraining when the catalog changes. \textsc{PHATGOOSE}~\citep{muqeeth2024phatgoose} trains per-adapter token-level gates independently, and \textsc{TILA-CT}~\citep{dixit2026tilact} trains task-private latent memories that gather prefix states as routing keys for upper-layer adapters on short continual-learning streams. Both rely on learned routing parameters and operate in a closed world without an abstention branch or capability-retirement handling.

Among training-free selectors, \textsc{LoraHub}~\citep{huang2024lorahub} performs few-shot blending, while \textsc{LoraRetriever}~\citep{zhao2024loraretriever} and \textsc{LoRAuter}~\citep{dhasade2026lorauter} rely on external text or task embeddings (mirroring external agent-skill retrieval benchmarked by \textsc{SkillRet}~\citep{kang2026skillret}) without an open-world base-fallback gate. \textsc{Arrow}~\citep{ostapenko2024arrow}, \textsc{SpectR}~\citep{fleshman2025spectr}, and \textsc{LAG}~\citep{fleshman2025lag} route token- or layer-wise via adapter singular subspaces in a closed world. Two recent training-free routers sit at opposite extremes of activation depth. \textsc{Latent-LoRA}~\citep{azghan2026latentlora} scores tasks \emph{before} Layer~$0$ using a $5$-component pooled-covariance Gaussian mixture model (GMM) over frozen token embeddings and softly blends SVD-projected adapters, whereas \textsc{PMDRouter}~\citep{ji2026pmdrouter} runs a full-depth adapter-free prefill to score each LoRA's scale-normalized linear response energy $\|B_k A_k u\|_2^2 / (\|u\|_2^2 \|B_k A_k\|_F^2)$ before executing a second routed pass. Both target closed-world routing without a base fallback branch. Drawing on Mahalanobis hidden-state density estimation~\citep{lee2018mahalanobis} and open-set recognition protocols~\citep{bendale2016openmax,dhamija2018oscr}, \nullslot{} reads one frozen $25\%$-depth prefix state and separates whitened prototype matching from a constant-time projective Fisher-LDA check calibrated strictly on masked compile-time splits.

\paragraph{Non-Interfering Updates and Sparse MoE Adaptation.}
Lifelong factual-editing methods aim to limit interference on unrelated prompts by projecting updates into null spaces (\textsc{AlphaEdit}~\citep{fang2025alphaedit}, which still modifies backbone weights), routing activations to latent key-value codebooks (\textsc{GRACE}~\citep{hartvigsen2023grace}) or neuron-indexed LoRA blocks (\textsc{MELO}~\citep{yu2024melo}), or isolating edits in side memory (\textsc{WISE}~\citep{wang2024wise}). These methods target single-fact triples rather than multi-step procedural manuals and focus primarily on dense architectures. On sparse MoE backbones~\citep{shazeer2017moe,fedus2022switch,qwen3tech2025}, modifying native experts or router parameters can disturb token-level expert balance. \nullslot{} leaves all $128$ native experts and native router parameters strictly frozen and adds a request-gated parallel SwiGLU branch in posterior layers that is bypassed identically upon abstention.

\section{Methodology}
\label{sec:method}

\subsection{Problem Formulation and Framework Overview}
\label{sec:prefix_isolation}

Consider a frozen pre-trained language model $f_{\Theta}$ with $L_{\text{tot}}$ transformer blocks and hidden dimension $d$, paired with an evolving catalog of $K$ specialized capabilities $\mathcal{D} = \{d_1, \dots, d_K\}$ (instantiated as \code{SKILL.md} procedural manuals and operational policies), of which a dynamic subset $\mathcal{M} \subseteq \{1,\dots,K\}$ is currently mounted. \nullslot{} keeps all base parameters $\Theta$ strictly read-only and targets four operational requirements simultaneously. First, \textbf{conditional base fallback} bypasses all posterior adapter branches whenever the gate abstains ($g_{\mathcal{M}}(x) = \varnothing$) so decoding executes the exact unmodified base model $f_{\Theta}(x)$. Second, \textbf{single-pass open-world routing} decides whether to abstain or activate a single cartridge from one early hidden-state hook without an external retriever. Third, \textbf{hot-swappable capability management} adds, replaces, or retires cartridges without mutating backbone weights or perturbing prefix representations. Fourth, \textbf{architecture generality} attaches native posterior branches on both hybrid dense and sparse Mixture-of-Experts (MoE) backbones.

\paragraph{Prefix-Frozen Causal Isolation.}
When adapters attach across all layers~\citep{ostapenko2024arrow,muqeeth2024phatgoose}, deeper layers observe adapter-modified states, preventing a single early routing decision over unmodified activations. \nullslot{} enforces \emph{prefix-frozen causal isolation} between an invariant read-only prefix and an adaptive posterior stack at a single split depth $L_{\text{sem}} < L_{\text{tot}}$:
\begin{equation}
    \underbrace{\text{Layers } 0 \dots L_{\text{sem}}}_{\text{Invariant Frozen Prefix } \Phi_{\text{pre}}}
    \;\longrightarrow\;
    \underbrace{g_{\mathcal{M}}\!\big(z(x)\big) \in \{\varnothing\} \cup \mathcal{M}}_{\text{Open-World Gate (Default } \varnothing \text{)}}
    \;\longrightarrow\;
    \underbrace{\text{Layers } L_{\text{sem}}{+}1 \dots L_{\text{tot}}{-}1}_{\text{Frozen Posterior Backbone } + \text{ Slot } \Delta_g}.
    \label{eq:prefix_split}
\end{equation}
Because no cartridge ever modifies $\Phi_{\text{pre}}$, under a fixed backbone, chat template, and numerical runtime the pooled prefix representation $z(x)$ remains strictly invariant as cartridges are installed, updated, or retired (though refitting catalog-dependent router statistics after membership changes can alter final assignments). Splitting near $25\%$ depth bridges two routing extremes. Layer-$0$ routing before attention~\citep{azghan2026latentlora} avoids pre-routing compute but lacks contextual disambiguation, whereas full-depth adapter-free prefill~\citep{ji2026pmdrouter} requires a second forward pass on every activated request. We tap $L_{\text{sem}} = 14$ on $64$-layer \textbf{Qwen3.5-27B} ($15/64 = 23.4\%$ depth) and $L_{\text{sem}} = 11$ on $48$-layer \textbf{Qwen3-30B-A3B} ($12/48 = 25.0\%$ depth), leaving three quarters of the backbone ($16$ strided posterior layers $\mathcal{L}_{\text{slot}}$) for single-pass cartridge execution (we do not perform an exhaustive depth sweep to claim optimality).

Within this single forward pass, \nullslot{} splits open-world routing into \textbf{two geometric stages} over $\mathcal{M}$ (Figure~\ref{fig:architecture}). Stage~1 scores every mounted skill in $\mathcal{M}$ using whitened Gaussian log-densities $\ell_k(z(x))$ (one prototype per skill) to filter out clearly unrelated far-out-of-distribution (far-OOD) prompts and pick the top two candidates $(\hat{k}_{\mathcal{M}}, k_{2,\mathcal{M}})$. Stage~2 then runs a projective Fisher-LDA check $\gamma_{\mathrm{LDA}}$ strictly between the top candidate and its runner-up to decide whether to activate or abstain:
\begin{equation}
    \hat{k}_{\mathcal{M}}(x) = \arg\max_{k \in \mathcal{M}} \ell_k\!\big(z(x)\big),
    \qquad
    k_{2,\mathcal{M}}(x) = \arg\max_{k \in \mathcal{M} \setminus \{\hat{k}_{\mathcal{M}}(x)\}} \ell_k\!\big(z(x)\big),
    \label{eq:stage1_nom}
\end{equation}
\begin{equation}
    g_{\mathcal{M}}(x) =
    \begin{cases}
        \hat{k}_{\mathcal{M}}(x), & \text{if } |\mathcal{M}| \ge 2 \;\land\; \ell_{\hat{k}_{\mathcal{M}}(x)}\!\big(z(x)\big) \ge \tau_{\hat{k}_{\mathcal{M}}(x)}^{\text{gen}} \;\land\; \gamma_{\mathrm{LDA}}\!\big(x;\, \hat{k}_{\mathcal{M}}(x), k_{2,\mathcal{M}}(x)\big) > \tau_{\alpha}, \\[2pt]
        \hat{k}_{\mathcal{M}}(x), & \text{if } |\mathcal{M}| = 1 \;\land\; \ell_{\hat{k}_{\mathcal{M}}(x)}\!\big(z(x)\big) \ge \tau_{\hat{k}_{\mathcal{M}}(x)}^{\text{gen}}, \\[2pt]
        \varnothing, & \text{otherwise (including } \mathcal{M} = \varnothing\text{)}.
    \end{cases}
    \label{eq:cascade_gate}
\end{equation}
When $\mathcal{M}=\{1,\dots,K\}$ is clear from context, we write $\hat{k}(x)$, $k_2(x)$, and $g(x)$ (with $\hat{k}_{\mathcal{M}}$ defined for $|\mathcal{M}| \ge 1$ and $k_{2,\mathcal{M}}$ for $|\mathcal{M}| \ge 2$). Figure~\ref{fig:architecture} illustrates this single-pass execution flow, where the gate decides whether to act (\S\ref{sec:ev_nullleaf}), posterior slots determine what runs (\S\ref{sec:slots}), and lifecycle operations determine what can change (\S\ref{sec:method_compress}).

\subsection{Core Components of \nullslot{}}
\label{sec:components}

\subsubsection{Open-World Capability Routing (Pure-1C)}
\label{sec:ev_nullleaf}

\paragraph{Nomination and Post-Selection Verification.}

Why separate picking a candidate from deciding whether to activate it, instead of raising every skill's threshold with a catalog-size penalty? Consider an unknown or retired-skill query $x \sim P_{\text{OOD}}$. Let $J = \hat{k}_{\mathcal{M}}(x)$ be Stage~1's top candidate and $A = \{g_{\mathcal{M}}(x) \neq \varnothing\}$ be the event that the gate activates. By the law of total probability, the overall false-activation rate decomposes over whichever skill was nominated:
\begin{equation}
    \mathbb{P}(A \mid \mathrm{OOD})
    \;=\; \sum_{j \in \mathcal{M}} \mathbb{P}(J = j \mid \mathrm{OOD})\, \mathbb{P}(A \mid J = j, \mathrm{OOD})
    \;\le\; \max_{j \in \mathcal{M}} \mathbb{P}(A \mid J = j, \mathrm{OOD}).
    \label{eq:post_sel_decomp}
\end{equation}
Standard union-bound heuristics tighten every skill's threshold by $\sqrt{2\ln K}$ as the catalog grows, which often rejects valid requests under rephrasing (Section~\ref{sec:scaling}). In contrast, Eq.~\eqref{eq:post_sel_decomp} shows that keeping the conditional false-activation rate small \emph{after} a skill has been nominated is enough to bound the overall false-activation rate without an explicit $K$-way penalty. Because adding skills still changes which top-two pairs $(J, k_2)$ appear for out-of-distribution inputs, Stage~2 needs a verification score whose scale stays consistent across skill pairs and catalog sizes, paired with offline calibration that simulates nominating a wrong neighbor when the true skill is missing.

Each input prompt $x$ traverses $\Phi_{\text{pre}}$ in the backbone's standard chat template with zero token modifications. Boundary template tokens (leading $3$ header tokens and trailing $4$ assistant cue tokens) are masked strictly during pooling at $L_{\text{sem}}$ to produce a single normalized global semantic representation:
\begin{equation}
    z(x) = \frac{1}{\sqrt{2}}\big[\bar{h}^{(L_{\text{sem}})} \,\big\|\, h_{\text{last}}^{(L_{\text{sem}})}\big] \in \mathbb{R}^{2d},
    \label{eq:prefix_vec}
\end{equation}
where $\bar{h}^{(L_{\text{sem}})}$ and $h_{\text{last}}^{(L_{\text{sem}})}$ are the $\ell_2$-normalized mean-pooled and final content-token hidden states at layer $L_{\text{sem}}$. Our canonical router (\textbf{Pure-1C}, or \textbf{\nullslot{}-PSV} for post-selection verification) reads strictly this single vector $z(x)$ and fits all parameters offline in closed form with zero gradient descent and zero expectation--maximization (EM) clustering. Stage~1 uses $180$ compile-time general calibration negatives $\mathcal{D}_{\text{gen}}$ (including $80$ synthetic general prompts; Appendix~\ref{app:repro}), whereas Stage~2 requires zero additional near-OOD or counterfactual negatives (an earlier two-hook ridge/extreme-value ablation is documented in Appendix~\ref{app:math}).

\paragraph{Single-Centroid Whitened Nomination.}
\label{sec:stage1_nom}

Transformer hidden states tend to cluster tightly along shared background directions (anisotropy), which can hide fine differences between related skills. To equalize directions across skills, Stage~1 computes one mean prototype $\mu_k = \frac{1}{n_k}\sum_{i=1}^{n_k} z_{k,i} \in \mathbb{R}^{2d}$ per skill and one shared within-skill covariance matrix $\Sigma_{\text{pool}} = \frac{1}{N}\sum_{k=1}^K \sum_{i=1}^{n_k} (z_{k,i} - \mu_k)(z_{k,i} - \mu_k)^\top + \epsilon I_{2d}$ ($N = \sum_{k=1}^K n_k$, $\epsilon = 10^{-6}$). At compile time, we compute the Cholesky factor $\Sigma_{\text{pool}} = L L^\top$ in \code{float64}, pre-invert $L^{-\top}$ into \code{float32}, and whiten every prototype via $\tilde{\mu}_k = L^{-1} \mu_k \in \mathbb{R}^{2d}$ (so within-skill variance becomes uniform across directions) alongside its squared norm $\|\tilde{\mu}_k\|_2^2$. At inference, Stage~1 whitens the query via one parallel \code{float32} matrix--vector product ($x_w^\top = z(x)^\top L^{-\top}$, avoiding sequential triangular solves and \code{fp16} overflow) and evaluates the exact equal-prior shared-covariance Gaussian log-density (up to a query- and class-independent constant) for every mounted skill $k \in \mathcal{M}$:
\begin{equation}
    \ell_k\!\big(z(x)\big)
    = -\tfrac{1}{2}\big\|x_w - \tilde{\mu}_k\big\|_2^2
    = x_w^\top \tilde{\mu}_k - \tfrac{1}{2}\|\tilde{\mu}_k\|_2^2 - \tfrac{1}{2}\|x_w\|_2^2.
    \label{eq:1c_score}
\end{equation}
Online cost decomposes cleanly into $O(d^2)$ query whitening, $O(|\mathcal{M}|d)$ catalog nomination via one matrix--vector product over $\tilde{M}_{\mathcal{M}} \in \mathbb{R}^{|\mathcal{M}| \times 2d}$, and $O(d)$ ($O(1)$ in $K$) Stage-2 verification, storing $O(d^2 + Kd)$ \code{fp32} parameters dominated by the fixed $2d{\times}2d$ matrix $L^{-\top}$. To reject far-OOD general traffic on the fast path, we record each skill's compile-time maximum log-density over disjoint general calibration negatives $\mathcal{D}_{\text{gen}}$, $\tau_k^{\text{gen}} = \max_{x \in \mathcal{D}_{\text{gen}}} \ell_k(z(x))$. Any query with $\ell_{\hat{k}}(z(x)) < \tau_{\hat{k}}^{\text{gen}}$ abstains immediately ($g_{\mathcal{M}}(x) = \varnothing$).

\paragraph{Projective Fisher-LDA Verification.}
\label{sec:stage2_verify}

Although Eq.~\eqref{eq:1c_score} accurately ranks the true skill first when mounted and filters far-OOD prompts, near-OOD queries, such as an unmounted related skill from the same repository or a query whose target skill was just retired, still look close to real skills and pass the coarse far-OOD filter $\tau_{\hat{k}}^{\text{gen}}$. A natural post-selection score is the raw log-likelihood gap between the top two whitened prototypes, $\Delta\ell(x) = \ell_{\hat{k}}(z(x)) - \ell_{k_2}(z(x))$. Expanding Eq.~\eqref{eq:1c_score} cancels the quadratic self-norm $-\frac{1}{2}\|x_w\|_2^2$ identically:
\begin{equation}
    \Delta\ell(x)
    = \ell_{\hat{k}}\!\big(z(x)\big) - \ell_{k_2}\!\big(z(x)\big)
    = \big(\tilde{\mu}_{\hat{k}} - \tilde{\mu}_{k_2}\big)^\top \!\left(x_w - m_{\hat{k},k_2}\right),
    \qquad m_{\hat{k},k_2} = \frac{\tilde{\mu}_{\hat{k}} + \tilde{\mu}_{k_2}}{2}.
    \label{eq:raw_lda}
\end{equation}
Let $D = \|\tilde{\mu}_{\hat{k}} - \tilde{\mu}_{k_2}\|_2$ be the whitened distance between the two prototypes, and let $t = (\tilde{\mu}_{\hat{k}} - \tilde{\mu}_{k_2})^\top(x_w - m_{\hat{k},k_2}) / D$ be the signed distance from the query to the midpoint plane separating them. Because $t$ projects onto the axis $\tilde{\mu}_{\hat{k}} - \tilde{\mu}_{k_2}$, any component $x_w^{\perp}$ orthogonal to that axis cancels out in Eq.~\eqref{eq:raw_lda}, leaving $\Delta\ell(x) = D t$. However, even when a query sits at the same relative position $t/D$ between two prototypes, raw $\Delta\ell(x) = D^2 (t/D)$ grows quadratically with the pair separation $D$. Consequently, distant pairs inflate $\Delta\ell$, closely related siblings compress it, and finite-sample covariance shrinkage shifts $D^2$ unevenly across catalog sizes $K$ and calibration splits (empirically, raw $\Delta\ell$ thresholds shift $3.29\times$ on Dense and $1.76\times$ on MoE across splits in Section~\ref{sec:psv_understanding}).

\begin{figure}[t]
\centering
\resizebox{\textwidth}{!}{%
\begin{tikzpicture}[
    font=\rmfamily,
    arr/.style={-{Stealth[length=1.6mm,width=1.1mm]}, line width=0.7pt, draw=Navy!80},
    tarr/.style={-{Stealth[length=1.6mm,width=1.1mm]}, line width=0.8pt, draw=Teal!92!black},
    carr/.style={-{Stealth[length=1.6mm,width=1.1mm]}, line width=0.8pt, draw=Coral!88!black}
]

% =========================================================================
% PANEL (a): 2D Whitened Space & Isotropic Gaussian Contours (x: 0.00 .. 6.00)
% Open PRML / NeurIPS aesthetic: NO outer rounded PPT card, NO solid pill buttons!
% =========================================================================
\begin{scope}[xshift=0cm, yshift=0cm]
\node[anchor=west, font=\rmfamily\footnotesize\bfseries, text=Navy] at (0.00, 5.62)
    {(a) Projection Geometry in Whitened Space};

% Clean sharp-cornered 2D coordinate plane: x in [0.10, 5.90], y in [1.15, 5.28]
% Midpoint x_m = 2.55; mu_{k2} at (1.20, 2.75); mu_{khat} at (3.90, 2.75)
% Half-separation D/2 = 1.35 cm; tau_alpha = 0.42 -> x_tau = 2.55 + 0.42*1.35 = 3.12
\begin{scope}
\clip (0.10, 1.15) rectangle (5.90, 5.28);
% Whisper-subtle Vox newsprint halftone screen + semantic stipple decision zones
\fill[pattern={Dots[angle=45, distance=4.2pt, radius=0.28pt]}, pattern color=Navy!6] (0.10, 1.15) rectangle (5.90, 5.28);
\fill[Coral!9] (2.55, 1.15) rectangle (3.12, 5.28);
\fill[pattern={Dots[angle=45, distance=2.8pt, radius=0.32pt]}, pattern color=Coral!18] (2.55, 1.15) rectangle (3.12, 5.28);
\fill[Teal!6]  (3.12, 1.15) rectangle (5.90, 5.28);
\fill[pattern={Dots[angle=45, distance=3.2pt, radius=0.30pt]}, pattern color=Teal!12] (3.12, 1.15) rectangle (5.90, 5.28);

% Concentric isotropic Gaussian equal-density circles in whitened space (exact Euclidean!)
\foreach \rad in {0.42, 0.84, 1.26, 1.68}{
    \draw[Navy!22, densely dotted, line width=0.55pt] (1.20, 2.75) circle (\rad);
    \draw[Teal!28, densely dotted, line width=0.55pt] (3.90, 2.75) circle (\rad);
}
\end{scope}

% Crisp hairline plot frame (high-acuity deep ink)
\draw[SlateInk!75, line width=0.6pt] (0.10, 1.15) rectangle (5.90, 5.28);

% Subtle top annotations (plain text, zero boxes)
\node[anchor=north, font=\rmfamily\tiny, text=Slate] at (1.32, 5.21) {$k_2$ closer};
\node[anchor=north, font=\rmfamily\tiny\bfseries, text=Coral!90!black, align=center] at (2.835, 5.21) {Abstain\\[-1pt]{($\varnothing$)}};
\node[anchor=north, font=\rmfamily\tiny\bfseries, text=Teal!95!black] at (4.68, 5.21) {Activate $\hat{k}$ ($\gamma_{\mathrm{LDA}} > \tau_\alpha$)};

% Vertical Voronoi bisector (gamma = 0) and calibrated boundary (gamma = tau_alpha)
\draw[Navy!80, dashed, line width=0.75pt] (2.55, 1.15) -- (2.55, 5.28);
\draw[Coral!90!black, line width=0.95pt]  (3.12, 1.15) -- (3.12, 4.66);

% Discriminant axis through centroids (y = 2.75)
\draw[Slate!55, line width=0.55pt, -{Stealth[length=1.5mm,width=1.0mm]}] (0.28, 2.75) -- (5.76, 2.75);
\draw[Navy!90, line width=1.15pt] (1.20, 2.75) -- (3.90, 2.75);

% Centroids & midpoint
\fill[Navy, draw=white, line width=0.5pt] (1.20, 2.75) circle (2.7pt);
\node[anchor=north, font=\rmfamily\scriptsize\bfseries, text=Navy] at (1.20, 2.61) {$\tilde{\mu}_{k_2}$};
\fill[Teal!95!black, draw=white, line width=0.5pt] (3.90, 2.75) circle (2.7pt);
\node[anchor=north, font=\rmfamily\scriptsize\bfseries, text=Teal!95!black] at (3.90, 2.61) {$\tilde{\mu}_{\hat{k}}$};
\fill[Navy!80] (2.55, 2.75) circle (1.4pt);
\node[anchor=north east, font=\rmfamily\tiny, text=Navy] at (2.52, 2.68) {$m$};

% Separation D dimension line cleanly below centroids
\draw[Navy!65, line width=0.45pt] (1.20, 1.82) -- (1.20, 1.62);
\draw[Navy!65, line width=0.45pt] (3.90, 1.82) -- (3.90, 1.62);
\draw[<->, draw=Navy!75, line width=0.6pt] (1.20, 1.72) -- (3.90, 1.72);
\node[fill=white, fill opacity=0.92, text opacity=1, inner xsep=2pt, inner ysep=0.5pt, font=\rmfamily\tiny, text=Navy] at (2.55, 1.72) {$D = \|\tilde{\mu}_{\hat{k}} - \tilde{\mu}_{k_2}\|_2$};

% Mounted query x_w projecting past +1 (gamma ~ 1.44 > 1, proving unboundedness!)
\coordinate (qw) at (4.50, 4.35);
\coordinate (qf) at (4.50, 2.75);
\draw[Slate!80, densely dashed, line width=0.7pt] (qw) -- (qf);
\draw[Slate!75, line width=0.45pt] (4.50, 2.88) -- (4.37, 2.88) -- (4.37, 2.75);
\node[anchor=west, font=\rmfamily\tiny, text=Slate, align=left, inner sep=1pt] at (4.58, 3.60)
    {{\color{Navy}$x_w^{\perp}$}\\[-1pt]canceled\\[-1pt]in Eq.~(7)};
% Signed distance t dimension line
\draw[<->, draw=Teal!95!black, line width=0.75pt] (2.55, 3.08) -- (4.50, 3.08);
\node[anchor=south, font=\rmfamily\tiny\bfseries, text=Teal!95!black, inner sep=1pt] at (3.70, 3.10) {$t$};
\fill[Teal!95!black, draw=white, line width=0.55pt] (qw) circle (2.7pt);
\node[anchor=east, font=\rmfamily\scriptsize\bfseries, text=Teal!95!black] at (4.39, 4.40) {$x_w$};

% Near-OOD query x_w' inside abstention strip
\coordinate (qo) at (2.86, 3.84);
\draw[Coral!80!black, densely dashed, line width=0.65pt] (qo) -- (2.86, 2.75);
\fill[Coral!92!black, draw=white, line width=0.5pt] (qo) ++(0,0.085) -- ++(0.085,-0.085) -- ++(-0.085,-0.085) -- ++(-0.085,0.085) -- cycle;
\node[anchor=east, font=\rmfamily\tiny\bfseries, text=Coral!90!black] at (2.48, 3.84) {near-OOD $x_w'$};

% Minimalist 1D Voronoi coordinate axis directly below the 2D plane (y = 0.72)
\draw[Slate!80, line width=0.65pt, -{Stealth[length=1.6mm,width=1.05mm]}] (0.30, 0.72) -- (5.84, 0.72);
\foreach \x/\lbl/\col in {1.20/{$-1$}/Navy, 2.55/{$0$}/Navy, 3.12/{$\tau_\alpha$}/Coral!90!black, 3.90/{$+1$}/Teal!95!black}{
    \draw[\col, line width=0.75pt] (\x, 0.64) -- (\x, 0.80);
    \node[anchor=north, font=\rmfamily\tiny\bfseries, text=\col] at (\x, 0.62) {\lbl};
}
\draw[Teal!90!black, line width=0.65pt] (4.50, 0.66) -- (4.50, 0.78);
\node[anchor=north, font=\rmfamily\tiny, text=Teal!95!black] at (5.20, 0.62) {$\gamma > 1$ (exceeds $+1$)};
\node[anchor=west, font=\rmfamily\tiny, text=Navy] at (0.10, 0.14)
    {$\gamma_{\mathrm{LDA}} = 2t/D = 2\Delta\ell/D^2$ \;{\color{Slate}(isotropic contours)}};
\end{scope}

% =========================================================================
% PANEL (b): Scale Invariance vs. Pair Separation D (x: 6.65 .. 13.00)
% Top: Frameless to-scale pairs (D=2 vs D=8)
% Bottom: Real continuous scientific scaling plot over D in [2, 8] (NO PPT table!)
% =========================================================================
\begin{scope}[xshift=7.25cm, yshift=0cm]
\node[anchor=west, font=\rmfamily\footnotesize\bfseries, text=Navy] at (0.00, 5.62)
    {(b) Score Drift vs.\ Separation ($t/D = 0.25$)};

% --- Top half: To-scale geometric comparison (y: 3.35 .. 5.25) ---
% Shared midpoint x_m = 3.15; scale = 0.52 cm / unit
\draw[Navy!50, dashed, line width=0.65pt] (3.15, 3.42) -- (3.15, 5.14);
\node[anchor=south, font=\rmfamily\tiny, text=Slate] at (3.15, 5.14) {bisector ($t{=}0,\;\gamma{=}0$)};

% Tight pair: D = 2 -> 1.04 cm (2.63 .. 3.67); t = 0.5 -> 3.41
\node[anchor=west, font=\rmfamily\tiny\bfseries, text=Navy] at (0.08, 4.92) {Tight ($D{=}2,\;t{=}0.5$)};
\draw[Navy!20, densely dotted, line width=0.5pt] (2.63, 4.62) circle (0.28);
\draw[Teal!28, densely dotted, line width=0.5pt] (3.67, 4.62) circle (0.28);
\draw[Navy!85, line width=1.05pt] (2.63, 4.62) -- (3.67, 4.62);
\fill[Navy, draw=white, line width=0.45pt] (2.63, 4.62) circle (2.3pt);
\fill[Teal!95!black, draw=white, line width=0.45pt] (3.67, 4.62) circle (2.3pt);
\fill[Coral!92!black, draw=white, line width=0.45pt] (3.41, 4.62) ++(0,0.08) -- ++(0.08,-0.08) -- ++(-0.08,-0.08) -- ++(-0.08,0.08) -- cycle;
\node[anchor=west, font=\rmfamily\tiny, text=Teal!95!black] at (4.06, 4.62) {$\gamma_{\mathrm{LDA}} = 0.5$};

% Distant pair: D = 8 -> 4.16 cm (1.07 .. 5.23); t = 2.0 -> 4.19
\node[anchor=west, font=\rmfamily\tiny\bfseries, text=Navy] at (0.08, 4.12) {Distant ($D{=}8,\;t{=}2.0$)};
\draw[Navy!20, densely dotted, line width=0.5pt] (1.07, 3.74) circle (0.34);
\draw[Teal!28, densely dotted, line width=0.5pt] (5.23, 3.74) circle (0.34);
\draw[Navy!85, line width=1.05pt] (1.07, 3.74) -- (5.23, 3.74);
\fill[Navy, draw=white, line width=0.45pt] (1.07, 3.74) circle (2.3pt);
\fill[Teal!95!black, draw=white, line width=0.45pt] (5.23, 3.74) circle (2.3pt);
\fill[Coral!92!black, draw=white, line width=0.45pt] (4.19, 3.74) ++(0,0.08) -- ++(0.08,-0.08) -- ++(-0.08,-0.08) -- ++(-0.08,0.08) -- cycle;
\node[anchor=north, font=\rmfamily\tiny, text=Navy] at (1.07, 3.63) {$\tilde{\mu}_{k_2}$};
\node[anchor=north, font=\rmfamily\tiny\bfseries, text=Teal!95!black] at (5.23, 3.63) {$\tilde{\mu}_{\hat{k}}$};
\node[anchor=south, font=\rmfamily\tiny\bfseries, text=Coral!90!black] at (4.19, 3.84) {$x_w$};
\node[anchor=west, font=\rmfamily\tiny, text=Teal!95!black] at (5.42, 3.74) {$\gamma{=}0.5$};

% --- Bottom half: Continuous Scientific Scaling Curve (x: D in [2,8], y: s(D)/s(2) in [0, 17]) ---
% Plot area: x in [0.78, 5.60] -> D=2 at 0.98, D=8 at 5.30 (0.72 cm per unit D)
% y in [0.58, 2.98] -> value v in [0, 17] at 0.58 + v*0.14 (so 1 -> 0.72, 4 -> 1.14, 16 -> 2.82)
\fill[pattern={Dots[angle=45, distance=4.2pt, radius=0.28pt]}, pattern color=Navy!6] (0.78, 0.58) rectangle (5.65, 2.98);
\draw[SlateInk!85, line width=0.65pt] (0.78, 0.58) -- (5.68, 0.58);
\draw[SlateInk!85, line width=0.65pt] (0.78, 0.58) -- (0.78, 3.04);
\foreach \yv/\ylbl in {1/{1$\times$}, 4/{4$\times$}, 8/{8$\times$}, 12/{12$\times$}, 16/{16$\times$}}{
    \pgfmathsetmacro{\yc}{0.58 + \yv*0.14}
    \draw[RuleGray!55, line width=0.35pt] (0.78, \yc) -- (5.65, \yc);
    \node[anchor=east, font=\rmfamily\tiny, text=Slate] at (0.72, \yc) {\ylbl};
}
\foreach \dv in {2,4,6,8}{
    \pgfmathsetmacro{\xc}{0.98 + (\dv-2)*0.72}
    \draw[RuleGray!45, dashed, line width=0.3pt] (\xc, 0.58) -- (\xc, 2.98);
    \node[anchor=north, font=\rmfamily\tiny, text=Slate] at (\xc, 0.53) {$D{=}\dv$};
}
\node[anchor=north, font=\rmfamily\tiny\bfseries, text=Navy] at (3.18, 0.24) {Inter-Centroid Separation $D$ (fixed $t/D{=}0.25$)};
\node[rotate=90, anchor=south, font=\rmfamily\tiny\bfseries, text=Navy] at (0.24, 1.80) {Score Ratio $s(D)/s(2)$};

% Curve 1: Raw Delta-ell = D*t = (D^2)/4 -> ratio = (D/2)^2: (2,1), (4,4), (6,9), (8,16)
\draw[Coral!90!black, dash dot, line width=1.2pt, smooth]
    plot coordinates {(0.98, 0.72) (1.70, 0.895) (2.42, 1.14) (3.14, 1.455) (3.86, 1.84) (4.58, 2.295) (5.30, 2.82)};
\fill[Coral!90!black, draw=white, line width=0.45pt] (0.98, 0.72) circle (2.2pt);
\fill[Coral!90!black, draw=white, line width=0.45pt] (5.30, 2.82) circle (2.4pt);
\node[anchor=east, font=\rmfamily\tiny\bfseries, text=Coral!90!black, fill=white, fill opacity=0.88, text opacity=1, inner sep=1pt] at (5.14, 2.82) {Raw $\Delta\ell = Dt$: $1.0{\to}16.0$ ($16\times$)};

% Curve 2: Linear Delta-ell/D = t = D/4 -> ratio = D/2: (2,1) -> (8,4)
\draw[Amber!95!black, dashed, line width=1.15pt] (0.98, 0.72) -- (5.30, 1.14);
\fill[Amber!95!black, draw=white, line width=0.45pt] (5.30, 1.14) circle (2.3pt);
\node[anchor=south east, font=\rmfamily\tiny\bfseries, text=Amber!95!black, fill=white, fill opacity=0.92, text opacity=1, inner sep=1pt] at (5.72, 1.24) {Linear $\Delta\ell/D$: $0.5{\to}2.0$ ($4\times$)};

% Curve 3: Ours gamma_LDA = 2t/D = 0.5 -> ratio = 1 identically!
\draw[Teal!95!black, line width=1.55pt] (0.98, 0.72) -- (5.30, 0.72);
\fill[Teal!95!black, draw=white, line width=0.5pt] (0.98, 0.72) circle (2.4pt);
\fill[Teal!95!black, draw=white, line width=0.5pt] (5.30, 0.72) circle (2.6pt);
\node[anchor=south, font=\rmfamily\tiny\bfseries, text=Teal!95!black, fill=white, fill opacity=0.92, text opacity=1, inner sep=1pt] at (3.44, 0.76)
    {Ours $\gamma_{\mathrm{LDA}}{=}2\Delta\ell/D^2$: $0.5{\to}0.5$ ($1\times$)};
\end{scope}

% =========================================================================
% PANEL (c): Mounted vs. Unmounted Voronoi Tessellation (x: 13.65 .. 19.60)
% Clean frameless sharp-cornered 2D Voronoi plots, ZERO solid pill banners!
% =========================================================================
\begin{scope}[xshift=14.35cm, yshift=0cm]
\node[anchor=west, font=\rmfamily\footnotesize\bfseries, text=Navy] at (0.00, 5.62)
    {(c) Mounted vs.\ Unmounted (Same Query $x_w$)};

% --- Top Voronoi Plot: Mounted (k* in M) y in [3.12, 5.28] ---
\begin{scope}
\clip (0.10, 3.12) rectangle (5.85, 5.28);
\fill[pattern={Dots[angle=45, distance=4.2pt, radius=0.28pt]}, pattern color=Navy!6] (0.10, 3.12) rectangle (5.85, 5.28);
\fill[Teal!7] (3.0536875, 5.28) -- (2.9119375, 4.20) -- (3.1076875, 3.12) -- (5.85, 3.12) -- (5.85, 5.28) -- cycle;
\fill[pattern={Dots[angle=45, distance=3.0pt, radius=0.30pt]}, pattern color=Teal!13] (3.0536875, 5.28) -- (2.9119375, 4.20) -- (3.1076875, 3.12) -- (5.85, 3.12) -- (5.85, 5.28) -- cycle;
% Delicate isotropic contours around target k* at (4.55, 4.28)
\foreach \rad in {0.42, 0.84, 1.26}{
    \draw[Teal!28, densely dotted, line width=0.5pt] (4.55, 4.28) circle (\rad);
}
% True Voronoi edges (exact perpendicular bisectors for s1=(1.35,4.70), s2=(1.35,3.70), k*=(4.55,4.28))
\draw[Slate!55, dashed, line width=0.65pt] (0.10, 4.20) -- (2.9119375, 4.20);
\draw[Navy!80, dashed, line width=0.8pt]   (3.0536875, 5.28) -- (2.9119375, 4.20) -- (3.1076875, 3.12);
\end{scope}
\draw[SlateInk!75, line width=0.6pt] (0.10, 3.12) rectangle (5.85, 5.28);

\node[anchor=north west, font=\rmfamily\tiny\bfseries, text=Navy] at (0.18, 5.22)
    {Mounted ($k^* \in \mathcal{M}$)};

\fill[Navy, draw=white, line width=0.5pt] (1.35, 4.70) circle (2.5pt);
\node[anchor=east, font=\rmfamily\tiny\bfseries, text=Navy] at (1.24, 4.70) {$\tilde{\mu}_{s_1}$};
\fill[Navy, draw=white, line width=0.5pt] (1.35, 3.70) circle (2.5pt);
\node[anchor=east, font=\rmfamily\tiny\bfseries, text=Navy] at (1.24, 3.70) {$\tilde{\mu}_{s_2}$};
\fill[Teal!95!black, draw=white, line width=0.55pt] (4.55, 4.28) circle (2.9pt);
\node[anchor=south, font=\rmfamily\tiny\bfseries, text=Teal!95!black] at (4.55, 4.40) {$\tilde{\mu}_{k^*}$ (target)};

% Query x_w
\fill[Coral!92!black, draw=white, line width=0.5pt] (3.88, 4.30) ++(0,0.088) -- ++(0.088,-0.088) -- ++(-0.088,-0.088) -- ++(-0.088,0.088) -- cycle;
\node[anchor=north east, font=\rmfamily\tiny\bfseries, text=Coral!90!black] at (3.82, 4.26) {$x_w$};

% Minimalist academic math callout cleanly inside k*'s Voronoi cell (zero edge contact!)
\node[anchor=south east, font=\rmfamily\tiny\bfseries, text=Teal!95!black] at (5.78, 3.20)
    {$\gamma > \tau_\alpha \;\Rightarrow\; g(x){=}k^*$};

% --- Crisp downward transition arrow (y: 3.06 -> 2.66) ---
\draw[carr, line width=0.85pt] (2.98, 3.06) -- (2.98, 2.62);
\node[anchor=west, font=\rmfamily\tiny\bfseries, text=Coral!90!black] at (3.10, 2.84)
    {Retire $k^*$ \;($\mathcal{M}' = \mathcal{M}\setminus\{k^*\}$)};

% --- Bottom Voronoi Plot: Unmounted (k* not in M') y in [0.40, 2.56] ---
\begin{scope}
\clip (0.10, 0.40) rectangle (5.85, 2.56);
\fill[pattern={Dots[angle=45, distance=4.2pt, radius=0.28pt]}, pattern color=Navy!6] (0.10, 0.40) rectangle (5.85, 2.56);
% Surviving Voronoi bisector between s1(1.35, 1.98) and s2(1.35, 0.98) is horizontal y = 1.48
% Subtle concentric circles around surviving siblings s1, s2
\foreach \rad in {0.42, 0.84}{
    \draw[Navy!18, densely dotted, line width=0.5pt] (1.35, 1.98) circle (\rad);
    \draw[Navy!18, densely dotted, line width=0.5pt] (1.35, 0.98) circle (\rad);
}
% Soft translucent abstention margin strip flanking s1-s2 bisector (y in [1.20, 1.76]) + Vox halftone dots
\fill[Coral!10] (0.10, 1.20) rectangle (5.85, 1.76);
\fill[pattern={Dots[angle=45, distance=2.8pt, radius=0.32pt]}, pattern color=Coral!18] (0.10, 1.20) rectangle (5.85, 1.76);
\draw[Navy!80, dashed, line width=0.8pt]  (0.10, 1.48) -- (5.85, 1.48);
\draw[Coral!88!black, line width=0.75pt]  (0.10, 1.76) -- (5.85, 1.76);
\draw[Coral!55, densely dotted, line width=0.6pt] (0.10, 1.20) -- (5.85, 1.20);
\end{scope}
\draw[SlateInk!75, line width=0.6pt] (0.10, 0.40) rectangle (5.85, 2.56);

\node[anchor=north west, font=\rmfamily\tiny\bfseries, text=Coral!90!black] at (0.18, 2.50)
    {Unmounted ($k^* \notin \mathcal{M}'$, siblings survive)};

\fill[Navy, draw=white, line width=0.5pt] (1.35, 1.98) circle (2.5pt);
\node[anchor=east, font=\rmfamily\tiny\bfseries, text=Navy] at (1.24, 1.98) {$\tilde{\mu}_{s_1}$};
\fill[Navy, draw=white, line width=0.5pt] (1.35, 0.98) circle (2.5pt);
\node[anchor=east, font=\rmfamily\tiny\bfseries, text=Navy] at (1.24, 0.98) {$\tilde{\mu}_{s_2}$};

% Retired centroid k* as delicate dashed empty circle with subtle cross at (4.55, 1.56)
\draw[Slate!75, dashed, line width=0.75pt] (4.55, 1.56) circle (2.9pt);
\draw[Slate!70, line width=0.5pt] (4.48, 1.49) -- (4.62, 1.63) (4.48, 1.63) -- (4.62, 1.49);
\node[anchor=north, font=\rmfamily\tiny, text=Slate] at (4.76, 1.38) {retired $\tilde{\mu}_{k^*}$};

% Exact SAME query x_w at (3.88, 1.58) — now inside abstention strip!
\fill[Coral!92!black, draw=white, line width=0.5pt] (3.88, 1.58) ++(0,0.088) -- ++(0.088,-0.088) -- ++(-0.088,-0.088) -- ++(-0.088,0.088) -- cycle;
\node[anchor=south, font=\rmfamily\tiny\bfseries, text=Coral!90!black] at (3.88, 1.79) {$x_w$ (abstention band)};

% Minimalist academic math callout (NO solid button!)
\node[anchor=south east, font=\rmfamily\tiny\bfseries, text=Coral!90!black] at (5.76, 0.48)
    {$\hat{k}'{=}s_1,\;\gamma_{\mathrm{LDA}}(s_1, s_2) \le \tau_\alpha \;\Rightarrow\; g(x) = \varnothing$};
\end{scope}

\end{tikzpicture}%
}
\vspace{-4pt}
\caption{\textbf{Geometric principle of exact projective Fisher-LDA verification ($\gamma_{\mathrm{LDA}}$, Eqs.~\ref{eq:raw_lda}--\ref{eq:psv_gamma}).} \textbf{(a)}~In the whitened prefix space, equal-covariance Gaussian log-densities form concentric isotropic circles around each centroid. Stage~1 nominates the closest centroid $\tilde{\mu}_{\hat{k}}$ and its runner-up $\tilde{\mu}_{k_2}$; expanding $\Delta\ell = D t$ (Eq.~\ref{eq:raw_lda}) already cancels orthogonal query residuals $x_w^{\perp}$, while dividing by half the squared separation ($D^2/2$) maps the signed projection $t$ onto a dimensionless Voronoi coordinate anchored at $0$ on the bisector, $+1$ at $\tilde{\mu}_{\hat{k}}$, and $-1$ at $\tilde{\mu}_{k_2}$ along the fixed axis (for the nominated pair, $\gamma_{\mathrm{LDA}} = 2t/D \ge 0$ and can exceed $1$; unbounded above for unrestricted whitened inputs). \textbf{(b)}~Holding the relative Voronoi position fixed ($t/D{=}0.25$) while widening pair separation $4\times$ ($D{=}2 \to 8$) inflates raw $\Delta\ell$ quadratically by $16\times$ ($1.0{\to}16.0$) and linear hyperplane distance $\Delta\ell/D$ by $4\times$ ($0.5{\to}2.0$), whereas $\gamma_{\mathrm{LDA}}$ remains strictly flat at $0.5$ ($1\times$; unifying relative coordinates across pairs, without claiming identical score distributions across all pairs; $\tau_{\alpha}$ is empirically calibrated via $5$-fold masked LOO). \textbf{(c)}~When target $k^*$ is mounted, $x_w$ lies inside $k^*$'s Voronoi cell ($\gamma_{\mathrm{LDA}} > \tau_{\alpha} \Rightarrow g(x){=}k^*$, assuming Stage~1 passes); once $k^*$ is retired (dashed crossed circle), surviving sibling $s_1$ wins nomination over $s_2$, yet $x_w$ falls inside the abstention band flanking the $s_1$--$s_2$ bisector ($\gamma_{\mathrm{LDA}} \le \tau_{\alpha}$) and safely falls back to the untouched base model ($\varnothing$).}
\label{fig:psv_geometry}
\end{figure}
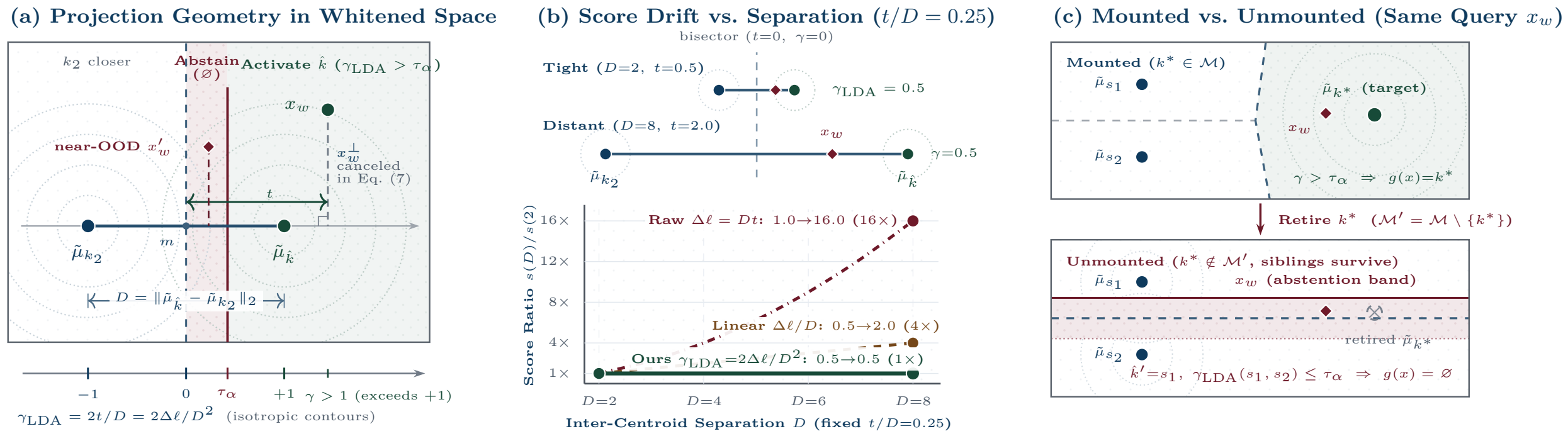

We remove this dependence on pair separation and global scale whenever $D > 0$ by dividing Eq.~\eqref{eq:raw_lda} by half the squared inter-prototype distance, defining the \textbf{exact projective Fisher-LDA coordinate} $\gamma_{\mathrm{LDA}}$ (illustrated geometrically in Figure~\ref{fig:psv_geometry}):
\begin{equation}
    \gamma_{\mathrm{LDA}}\!\big(x;\, \hat{k}, k_2\big)
    \;\triangleq\; \frac{2\,\big(\ell_{\hat{k}}(z(x)) - \ell_{k_2}(z(x))\big)}{\big\|\tilde{\mu}_{\hat{k}} - \tilde{\mu}_{k_2}\big\|_2^2}
    \;=\; \frac{2\,\big(\tilde{\mu}_{\hat{k}} - \tilde{\mu}_{k_2}\big)^\top \!\left(x_w - m_{\hat{k},k_2}\right)}{\big\|\tilde{\mu}_{\hat{k}} - \tilde{\mu}_{k_2}\big\|_2^2}.
    \label{eq:psv_gamma}
\end{equation}

Because Stage~1 uses a single equal-prior whitened centroid per skill, Eq.~\eqref{eq:psv_gamma} holds as an \emph{exact algebraic identity} with four key properties:
\begin{enumerate}[leftmargin=1.5em, itemsep=1.5pt, topsep=2pt]
    \item \textbf{Intuitive dimensionless projection geometry ($\gamma_{\mathrm{LDA}} \ge 0$).} $\gamma_{\mathrm{LDA}}(x; \hat{k}, k_2) = 2t/D$ measures where $x_w$ projects along the line from the midpoint $m_{\hat{k},k_2}$ to $\tilde{\mu}_{\hat{k}}$, measured in units of the half-separation $D/2$. Along that axis, the score is $0$ on the midpoint plane separating $\hat{k}$ and $k_2$, $+1$ at $\tilde{\mu}_{\hat{k}}$, and $-1$ at $\tilde{\mu}_{k_2}$. Because Stage~1 picks $\hat{k}$ as the argmax, $\gamma_{\mathrm{LDA}} \ge 0$ always holds and can exceed $+1$ whenever $x_w$ projects past $\tilde{\mu}_{\hat{k}}$. For unrestricted whitened inputs $\gamma_{\mathrm{LDA}}$ is unbounded above, whereas for unit-norm inputs $\|z\|_2{=}1$ with fixed invertible $L$ and distinct prototypes it stays bounded (Stage-1 ties break by lowest index, and identical centroids with $D{=}0$ abstain directly). An unavailable skill's query landing near the boundary between surviving neighbors concentrates near $0$, whereas a genuine mounted query projects toward or past $+1$.
    \item \textbf{Scale invariance across pairs and covariance rescaling.} While Eq.~\eqref{eq:raw_lda} already cancels the orthogonal component $x_w^{\perp}$, dividing by $D^2$ in Eq.~\eqref{eq:psv_gamma} makes the score strictly invariant to global rescaling of the precision matrix $\Sigma_{\text{pool}}^{-1} \mapsto c\,\Sigma_{\text{pool}}^{-1}$ ($c > 0$) and places every candidate pair on the same midpoint-to-centroid scale. Although this invariance does not guarantee identical score distributions across all pairs under finite-sample anisotropy, Sections~\ref{sec:psv_understanding}--\ref{sec:external} verify empirically that it stabilizes frozen threshold transfer and improves matched-risk ranking on heterogeneous near-OOD inputs.
    \item \textbf{Strict $O(1)$ cost in $K$ with zero denominator clipping.} Given $(\hat{k}, k_2)$ and $(\ell_{\hat{k}}, \ell_{k_2})$ from Stage~1, computing $\|\tilde{\mu}_{\hat{k}} - \tilde{\mu}_{k_2}\|_2^2 = \|\tilde{\mu}_{\hat{k}}\|_2^2 + \|\tilde{\mu}_{k_2}\|_2^2 - 2\tilde{\mu}_{\hat{k}}^\top \tilde{\mu}_{k_2}$ (falling back to the direct difference norm if rounding yields a non-positive value) takes one inner product in $O(1)$ time with respect to $K$ and zero extra hooks. Across all internal audited scales ($K \in \{52, 300, 1{,}000\}$, Appendix~\ref{app:pure1c_audit}), $\min_{j \neq k} \|\tilde{\mu}_j - \tilde{\mu}_k\|_2^2$ is $1{,}065.96$ on Dense and $224.86$ on MoE (and $\ge 178.6$ on external benchmarks, Table~\ref{tab:external_transfer}), so no numerical denominator floor is ever triggered.
    \item \textbf{Asymmetric rejection with no reselection.} If $\gamma_{\mathrm{LDA}}(x; \hat{k}, k_2) \le \tau_{\alpha}$, Eq.~\eqref{eq:cascade_gate} immediately abstains ($g_{\mathcal{M}}(x) = \varnothing$) and runs the frozen base model without searching for an alternate cartridge.
\end{enumerate}

\paragraph{Compile-Time Masked Calibration.}
\label{sec:calibration}

Because $\gamma_{\mathrm{LDA}}$ places every pair $(\hat{k}, k_2)$ on the same dimensionless midpoint-to-centroid scale, Stage~2 needs only one scalar threshold $\tau_{\alpha}$, fitted strictly on compile-time data with zero test exposure and no extra near-OOD validation set.

We adopt \textbf{query-level $5$-fold masked leave-one-out (LOO) calibration} (\code{Q5f}) at target false-activation level $\alpha = 0.05$ as our default operating point (requiring $K \ge 3$ skills so masking one skill leaves at least two competitors, with $\alpha = 0.10$ reported as a higher-recall option). Specifically, we split each skill's compile-time positive queries into $5$ disjoint folds. For each fold $f \in \{1,\dots,5\}$, we fit single-centroid whitened prototypes and pooled covariance $(\{\tilde{\mu}_k^{(f)}\}, L^{(f)})$ solely on the remaining $4$ folds. For every held-out query $x_i$ with true skill $y_i$ in fold $f$, we simulate target unavailability by masking column $y_i$ ($\mathcal{M}_{-y_i} = \{1,\dots,K\}\setminus\{y_i\}$), nominate $(\hat{k}_{-y_i}, k_{2,-y_i})$ among the remaining $K{-}1$ skills, and record its null verification score $\gamma_i^{\text{null}} = \gamma_{\mathrm{LDA}}^{(f)}(x_i; \hat{k}_{-y_i}, k_{2,-y_i})$. We set $\tau_{\alpha}$ to the empirical $(1-\alpha)$-quantile of the $N_{\text{cal}}$ collected null scores $\{\gamma_i^{\text{null}}\}_{i=1}^{N_{\text{cal}}}$ (order statistic $\lceil (1-\alpha)(N_{\text{cal}}+1) \rceil$ capped at $N_{\text{cal}}$), and refit the deployment router $(\{\tilde{\mu}_k\}, L^{-\top}, \{\tau_k^{\text{gen}}\})$ once on all $K$ skills' compile-time positives.

\noindent\emph{Calibration Scope and Skill-Holdout Audits.}
Query-level $5$-fold calibration (\code{Q5f}) keeps other training queries of skill $y_i$ inside $\Sigma_{\text{pool}}^{(f)}$, modeling in-catalog retirement under a shared covariance. Because cross-fitted scores do not satisfy the exact exchangeability needed for a finite-sample conformal guarantee against the full deployment router, and unseen OOD queries can differ from masked in-catalog skills, $\tau_{\alpha}$ serves as an empirical threshold rather than a worst-case distribution-shift guarantee. Section~\ref{sec:psv_understanding} directly audits strict skill-disjoint cross-fitting (\code{Skill5f}, holding out $20\%$ of entire skills per fold so they never enter $\Sigma_{\text{pool}}^{(f)}$) and a $500/500$ split-catalog protocol (\code{Split500}) at $K{=}1{,}000$. Algorithm~\ref{alg:nullslot} summarizes offline compilation and single-pass execution.

\begin{algorithm}[ht!]
\caption{\nullslot{} (Pure-1C) Offline Compilation and Single-Pass Open-World Execution}
\label{alg:nullslot}
\small
\begin{algorithmic}[1]
\Require Frozen backbone $f_{\Theta}$ split at $L_{\text{sem}}$; skill manuals $\{d_k\}_{k=1}^K$; mounted set $\mathcal{M} \subseteq \{1,\dots,K\}$; compile-time negatives $\mathcal{D}_{\text{gen}}$; target calibration level $\alpha$ (default $0.05$)
\Ensure Posterior cartridge bank $\{\Delta_k\}_{k=1}^K$; compiled single-hook gate $(L^{-\top}, \{\tilde{\mu}_k, \|\tilde{\mu}_k\|_2^2, \tau_k^{\text{gen}}\}, \tau_\alpha)$; response $y$
\Statex \vspace{2pt}\textbf{Phase 1: Offline Cartridge Training and Closed-Form Router Fitting} \Comment{Frozen backbone $f_{\Theta}$}
\For{$k = 1, \dots, K$ \textbf{independently}}
    \State Self-distill Q\&A pairs from $f_{\Theta}(\cdot \mid d_k)$; train posterior slot $\Delta_k$ (\S\ref{sec:slots}) and quantize.
    \State Extract frozen-prefix semantic vectors $\{z(x)\}$ at $L_{\text{sem}}$ (Eq.~\ref{eq:prefix_vec}).
\EndFor
\State \textbf{Empirical Quantile Calibration:} Partition compile-time positives into $5$ folds; on each fold $f$, fit single-centroid prototypes and pooled scatter Cholesky on the remaining $4$ folds, mask each held-out query's true skill $y_i$, collect null scores $\gamma_i^{\text{null}} = \gamma_{\mathrm{LDA}}^{(f)}(x_i; \hat{k}_{-y_i}, k_{2,-y_i})$ (setting $\gamma_i^{\text{null}} \leftarrow 0$ if identical centroids yield $D^2{=}0$), and set $\tau_\alpha \leftarrow \text{Quantile}_{1-\alpha}(\{\gamma_i^{\text{null}}\})$.
\State \textbf{Full-Catalog Closed-Form Fit:} Compute per-skill centroids $\mu_k$ and regularized within-skill covariance $\Sigma_{\text{pool}} = L L^\top$ (Section~\ref{sec:ev_nullleaf}) in \code{fp64}; store $L^{-\top}$, whitened centroids $\tilde{\mu}_k = L^{-1}\mu_k$, and $\|\tilde{\mu}_k\|_2^2$ in \code{fp32}; set $\tau_k^{\text{gen}} \leftarrow \max_{x \in \mathcal{D}_{\text{gen}}} \ell_k(z(x))$.
\Statex \vspace{3pt}\textbf{Phase 2: Single-Pass Online Routing and Execution} \Comment{Given query $x$ and mounted set $\mathcal{M}$}
\State Run frozen prefix layers $0 \dots L_{\text{sem}}$ on chat-templated $x$; pool template-masked $z(x) \in \mathbb{R}^{2d}$ (Eq.~\ref{eq:prefix_vec}).
\If{$\mathcal{M} = \varnothing$}
    \State $g \leftarrow \varnothing$ \Comment{Empty catalog: bypass posterior slots}
\Else
    \State $x_w^\top \leftarrow z(x)^\top L^{-\top}$ ($O(d^2)$); compute $\ell_k(z(x))$ for $k \in \mathcal{M}$ (Eq.~\ref{eq:1c_score}, $O(|\mathcal{M}|d)$); extract top-$1$ $\hat{k}$ (and runner-up $k_2$ if $|\mathcal{M}| \ge 2$).
    \If{$\ell_{\hat{k}}(z(x)) < \tau_{\hat{k}}^{\text{gen}}$}
        \State $g \leftarrow \varnothing$ \Comment{Fast-path far-OOD abstain}
    \ElsIf{$|\mathcal{M}| = 1$}
        \State $g \leftarrow \hat{k}$
    \Else
        \State $D^2 \leftarrow \|\tilde{\mu}_{\hat{k}}\|_2^2 + \|\tilde{\mu}_{k_2}\|_2^2 - 2\,\tilde{\mu}_{\hat{k}}^\top \tilde{\mu}_{k_2}$ (recompute $\|\tilde{\mu}_{\hat{k}} - \tilde{\mu}_{k_2}\|_2^2$ directly if $\le 0$) \Comment{Exact $O(1)$ in $K$}
        \State $g \leftarrow \hat{k}$ \textbf{if} $D^2 > 0 \;\land\; 2(\ell_{\hat{k}} - \ell_{k_2}) / D^2 > \tau_{\alpha}$ \textbf{else} $\varnothing$ \Comment{Eqs.~\eqref{eq:cascade_gate},\eqref{eq:psv_gamma}; no reselection}
    \EndIf
\EndIf
\State Run posterior layers $L_{\text{sem}}{+}1 \dots L_{\text{tot}}{-}1$ with cartridge $\Delta_g$ (bypassed if $g{=}\varnothing$) and decode $y$.
\end{algorithmic}
\end{algorithm}

\subsubsection{Architecture-Native Posterior Cartridges}
\label{sec:slots}

Once the open-world gate outputs $g(x) \in \{\varnothing\} \cup \mathcal{M}$, posterior execution activates at most one isolated cartridge $\Delta_g$ across $16$ strided layers $\mathcal{L}_{\text{slot}} \subset \{L_{\text{sem}}{+}1, \dots, L_{\text{tot}}{-}1\}$ (exact layer indices and training hyperparameters in Appendix~\ref{app:repro}). Each manual $d_k$ is compiled offline via same-backbone self-distillation, generating Q\&A demonstrations from $f_{\Theta}(\cdot \mid d_k)$ (with the MoE reusing the dense question prompts alongside fresh MoE answers) and training $\Delta_k$ with no manual in the prompt via an additive residual branch bypassed identically whenever $g = \varnothing$.

\paragraph{Dense Transformers (\textbf{Qwen3.5-27B}).}
On the $64$-layer hybrid linear-attention backbone ($48$ \textsc{GatedDeltaNet}~\citep{yang2025gateddeltanet} $+$ $16$ full-attention layers, $d{=}5120$), MLP blocks share identical structure across layers. Each slot layer $\ell \in \mathcal{L}_{\text{slot}}$ wraps the three MLP projections $p \in \{\text{gate}, \text{up}, \text{down}\}$ with a banked low-rank adapter~\citep{hu2022lora} ($r{=}16, \alpha_{\text{LoRA}}{=}32$, where live physical \code{INT8} banks use per-row/per-column \code{bf16} scales and post-hoc compression sweeps in Section~\ref{sec:compress} use symmetric per-group $g{=}64$ quantization):
\begin{equation}
    y_{\ell,p}(x) =
    \begin{cases}
        W_{\ell,p} x, & g = \varnothing, \\[2pt]
        W_{\ell,p} x + \dfrac{\alpha_{\text{LoRA}}}{r}\, B_{\ell,p}^{(g)} A_{\ell,p}^{(g)} x, & g \in \mathcal{M},
    \end{cases}
    \qquad A_{\ell,p}^{(k)} \in \mathbb{R}^{r \times d_{\text{in}}},\; B_{\ell,p}^{(k)} \in \mathbb{R}^{d_{\text{out}} \times r}.
    \label{eq:dense_slot}
\end{equation}

\paragraph{Sparse Mixture-of-Experts (\textbf{Qwen3-30B-A3B}: 129th Parallel Skill-Expert).}
To preserve all $128$ native experts (top-$8$ active) and keep native router parameters strictly unmodified, \nullslot{} freezes every native expert and routing gate. Each posterior layer $\ell \in \mathcal{L}_{\text{slot}}$ ($\mathcal{L}_{\text{slot}} \subset \{12,\dots,46\}$, $d{=}2048$) pairs attention LoRA ($q,k,v,o$, $r{=}16$) with a parallel request-gated SwiGLU branch ($d_{\text{exp}}{=}96$, $W_{\text{gate},\ell}^{(k)}, W_{\text{up},\ell}^{(k)} \in \mathbb{R}^{d_{\text{exp}} \times d}$, $W_{\text{down},\ell}^{(k)} \in \mathbb{R}^{d \times d_{\text{exp}}}$ zero-initialized):
\begin{equation}
    \text{MoE}_{\ell}(x) =
    \begin{cases}
        \displaystyle\sum_{e \in \text{Top8}(x)} \pi_{\ell,e}(x)\, E_{\ell,e}(x), & g = \varnothing, \\[10pt]
        \underbrace{\displaystyle\sum_{e \in \text{Top8}(x)} \pi_{\ell,e}(x)\, E_{\ell,e}(x)}_{\text{Frozen 128 Native Experts}}
        \;+\; W_{\text{down},\ell}^{(g)} \!\left(\operatorname{SiLU}\!\big(W_{\text{gate},\ell}^{(g)} x\big) \odot W_{\text{up},\ell}^{(g)} x\right), & g \in \mathcal{M}.
    \end{cases}
    \label{eq:moe_129}
\end{equation}
When $g{=}\varnothing$, all posterior slots are bypassed so native token routing and base logits stay bit-identical to $f_{\Theta}(x)$. When $g \neq \varnothing$, the parallel SwiGLU branch and attention LoRA inject a request-gated residual without modifying native expert weights or native router parameters (though the resulting posterior hidden-state shift may alter downstream native expert selections in subsequent layers).

\subsubsection{Hot-Swappable Lifecycle and Compression}
\label{sec:method_compress}

\paragraph{Installation, Replacement, and Retirement.}
Because every cartridge occupies an isolated posterior bank index behind the invariant prefix $\Phi_{\text{pre}}$, lifecycle operations separate cleanly by which components must change (Table~\ref{tab:lifecycle_ops}). When a policy's rules change while its trigger topic stays the same ($v_1{\to}v_2$), only the pre-quantized bank slice at index $k$ is overwritten in place on GPU while the compiled router is reused unchanged ($0$ routing drift on untouched skills). Retiring a skill $j$ supports two operating modes. Under \emph{instant zero-refit masking}, slot $j$ is disabled and $\mathcal{M}' = \mathcal{M}\setminus\{j\}$ is updated in Eq.~\eqref{eq:stage1_nom} while retaining compiled router statistics and $\tau_\alpha$. Under \emph{true offline catalog refit}, $(\{\tilde{\mu}_k\}, L^{-\top}, \tau_\alpha)$ are recomputed in closed form over the surviving skills' cached prefix vectors $z(x)$, erasing all compile-time statistical traces of $j$ from $\Sigma_{\text{pool}}$. Under frozen weights, an alternative variant called \emph{post-nomination tombstone masking} keeps retired prototypes as inactive markers during nomination over $\mathcal{M}$ and abstains whenever a retired index wins. We contrast both masking semantics in Section~\ref{sec:scaling} and Appendix~\ref{app:paired_unmount}. Adding a new skill or changing a skill's trigger semantics updates only that posterior slot offline and refits the closed-form router on cached $z(x)$ vectors in seconds (Section~\ref{sec:conflict}).

\begin{table}[ht!]
\centering
\caption{\textbf{Hot-swappable lifecycle operations in \nullslot{}.} Every operation keeps the backbone strictly frozen and preserves prefix vectors $z(x)$ for all untouched skills.}
\label{tab:lifecycle_ops}
\footnotesize
\setlength{\tabcolsep}{4.5pt}
\resizebox{\textwidth}{!}{%
\begin{tabular}{@{}llll@{}}
\toprule
\textbf{Lifecycle Operation} & \textbf{Backbone $f_{\Theta}$} & \textbf{Posterior Cartridge Bank} & \textbf{Open-World Router (Pure-1C)} \\
\midrule
Same-semantics policy update ($v_1{\to}v_2$) & Frozen & Overwrite target slot $\Delta_k$ in place & Reuse unchanged ($0$ drift on other skills) \\
Skill removal (instant mask) & Frozen & Disable slot $\Delta_j$ (stays resident until unloaded) & Mask index ($\mathcal{M}'{=}\mathcal{M}\setminus\{j\}$, zero refit) \\
Skill removal (true refit) & Frozen & Unload target slot $\Delta_j$ & Closed-form refit on surviving cached $z$ \\
Skill addition ($K{\to}K{+}1$) & Frozen & Train new slot $\Delta_{K+1}$ offline & Closed-form refit on cached $z$ \\
Skill semantic change & Frozen & Update target slot $\Delta_k$ offline & Closed-form refit on cached $z$ \\
\bottomrule
\end{tabular}%
}
\end{table}

\paragraph{Architecture-Aware Compression.}
To keep per-cartridge storage compact toward $K{=}1{,}000$ without retraining, we match post-hoc quantize-then-dequantize compression to each slot's algebraic structure. On \textbf{linear Dense MLP LoRAs}, exact QR+SVD rank truncation ($r{=}16{\to}4$) plus symmetric per-group \code{INT4} quantization ($g{=}64$) exploits the linearity of $\Delta W = BA$. On \textbf{nonlinear MoE SwiGLU branches}, preserving all $d_{\text{exp}}{=}96$ intermediate units at $4$-bit precision (\textbf{Full-Width \code{INT4}} or \textbf{Factorized Matrix-SVD \code{INT4}}) avoids the fidelity collapse caused by hard width pruning across the elementwise $\operatorname{SiLU}(W_{\text{gate}}x)\odot W_{\text{up}}x$ nonlinearity (Section~\ref{sec:compress}).

\section{Experiments}
\label{sec:main_eval}

\subsection{Experimental Setup}
\label{sec:setup}

\paragraph{Models and Compilation.}
We evaluate two strictly read-only open-weights backbones in \code{bfloat16} on single NVIDIA H800-80GB GPUs. The first is \textbf{Qwen3.5-27B}, a $64$-layer hybrid linear-attention dense model ($48$ \textsc{GatedDeltaNet} and $16$ full-attention layers, $d{=}5120$), tapping a single prefix hook at $L_{\text{sem}} = 14$ ($23.4\%$ depth) with $16$ posterior MLP LoRA layers ($L \in \{15,\dots,63\}$). The second is \textbf{Qwen3-30B-A3B-Instruct-2507}~\citep{qwen3tech2025}, a $48$-layer $128$-expert top-$8$ sparse MoE ($3\text{B}$ active parameters, $d{=}2048$), tapping $L_{\text{sem}} = 11$ ($25.0\%$ depth) with $16$ posterior attention-LoRA plus $129\text{th}$ parallel SwiGLU layers ($L \in \{12,\dots,46\}$). For each of the $52$ core skills, each backbone generates $64$ self-distilled training demonstrations ($3{,}328$ total, with MoE reusing dense questions alongside fresh MoE answers), strictly disjoint from all test prompts. All canonical \nullslot{} (\textbf{Pure-1C}, default $\alpha{=}0.05$ and recall-oriented operating point $\alpha{=}0.10$) router statistics and thresholds are fitted offline in closed form solely on compile-time positives and disjoint general calibration negatives $\mathcal{D}_{\text{gen}}$ with zero test exposure (exact layer indices and training hyperparameters appear in Appendix~\ref{app:repro}).

\paragraph{Evaluation Protocols and Metrics.}
To test how well \nullslot{} addresses, verifies, replaces, and retires capabilities under realistic deployment conditions, our evaluation spans five regimes summarized in Table~\ref{tab:eval_map} (core, scaling, public, and policy suite counts appear in Appendix Table~\ref{tab:app_inventory}):
\begin{itemize}[leftmargin=1.4em, itemsep=1.5pt, topsep=2pt]
    \item \textbf{Skill execution and base preservation ($K{=}52$, \S\ref{sec:e2e_52}).} We measure end-to-end generation across $52$ unmodified GitHub \code{SKILL.md} manuals (\code{max\_new\_tokens=320}) from four repositories (\code{cloudflare}, \code{trailofbits}, \code{huggingface}, and \code{skillsbench}~\citep{li2026skillsbench}), covering $312$ questions and $1{,}022$ deterministic regex checkpoints (aggregated across all four repositories as \textsc{ALL-4}). We report both the fraction of checkpoints met (micro \emph{Chk\%}) and the fraction of prompts passing every checkpoint (\emph{Strict Pass\%}), supplemented by blind rubric validation on earlier Dense outputs in Appendix~\ref{app:stats}. This suite is paired with $905$ public prompts (\textsc{Pub905}), comprising local prompt-strict \textbf{IFEval} ($541$~\citep{zhou2023ifeval}), \textbf{HumanEval}/\textbf{HE+} ($164$~\citep{chen2021humaneval,liu2023evalplus}), and \textbf{GSM8K} ($200$~\citep{cobbe2021gsm8k}) in direct non-thinking mode (chain-of-thought disabled).
    \item \textbf{Catalog scaling, retirement, and verification attribution ($K{=}52{\to}1{,}000$, \S\ref{sec:scaling} and~\S\ref{sec:psv_understanding}).} We scale the compiled prefix gate across $K{=}52$ ($312$ queries), $K{=}150$ ($508$), $K{=}300$ ($808$, $8$ compile prompts per extra skill), and real unpadded $K{=}1{,}000$ ($+700$ anchor-named playbooks, $2{,}208$ queries). Far-OOD safety is audited on $1{,}983$ $7$-Bench prompts (spanning \textsc{IFEval}, \textsc{HumanEval}, \textsc{MATH-500}, \textsc{GSM8K}, \textsc{GPQA Diamond}, \textsc{MMLU-Pro}, and \textsc{ARC-Challenge}) and $1{,}270$ row- and string-disjoint public prompts (\textsc{HO-Pub1270}). Near-OOD abstention is audited on unmounted same-repository siblings (\textsc{Unm65}), synthetic sisters (\textsc{Sis100}), unmounted real manuals (\textsc{HO-RealUnm}), enterprise policies (\textsc{HO-DevOps72}), and same-template playbooks (\textsc{HO-PB200}). Cross-generator transfer and paired leave-one-target-out retirement use two independent $312$-query sets generated solely from the $52$ manuals: \textsc{HO-Pos312 (G4)}, written by external \textbf{Gemma-4-31B-IT}, and \textsc{HO-Pos-Blind312 (DS)}, written by a third independent model with $0$ overlaps against training or \textsc{Core-52}. We treat \textsc{HO-Pos-Blind312 (DS)} as cross-generator confirmation rather than a pre-registered blind test since Pure-1C was finalized after inspecting earlier variants on this set.
    \item \textbf{External open-world transfer (\S\ref{sec:external}).} Evaluates $\gamma_{\mathrm{LDA}}$ directly on frozen prefix vectors $z(x)$ (omitting the internal $\mathcal{D}_{\text{gen}}$ gate) across \textbf{CLINC150}~\citep{larson2019clinc150} ($120$ known vs.\ $30$ near-OOD, $1{,}000$ official out-of-scope (OOS), and all-$150$ paired removal), \textbf{BANKING77}~\citep{casanueva2020banking77} ($60$ known vs.\ $17$ near-OOD and all-$77$ paired removal), and strictly post-truncation deduplicated \textbf{SuperNI-15}~\citep{wang2022superni} ($0$ train/test collisions, evaluated both \emph{input-only} and \emph{instruction+input}). We separate threshold-swept open-set classification rate (\textbf{OSCR}~\citep{dhamija2018oscr}, reported as correct classification rate at $5\%$ false positive rate, \textsc{CCR@5\% FPR}) from frozen $\alpha{=}0.05$ calibration.
    \item \textbf{Dynamic capability lifecycle (\S\ref{sec:conflict}).} Runs a $6$-stage executable lifecycle across $300$ real trained GitHub cartridges (using a separate target-$32$-entry self-distilled compile corpus per extra skill and \code{max\_new\_tokens=240}, kept distinct from the $8$-prompt scaling sweep) with true $30$-skill removal and refit, $3$-slot policy overwrite, and deterministic restoration, plus dedicated conflicting policy replacement ($v_1{\to}v_2$, $24$ prompts) and $8$-tenant coexistence ($48$ prompts).
    \item \textbf{Runtime and storage efficiency (\S\ref{sec:efficiency}).} Measures oracle-routed post-hoc compression across all $52$ cartridges and quiet-node H800 (batch size $1$, \code{bs=1}) single-pass time-to-first-token (TTFT), $64$-token decode latency, exact abstained/active logit parity, full in-hook routing time on real unpadded $K{=}1{,}000$ weights (over $52$ mounted cartridges), stored router size, and bank reload latency.
\end{itemize}

\begin{table}[t!]
\centering
\caption{\textbf{Overview of evaluation regimes, benchmark suites, catalog scales, and primary metrics.} Protocols with distinct compile corpora or generation budgets (e.g., $K{=}52$ \code{320}-token generation, $8$-prompt scaling sweeps, and the $32$-entry $300$-real-skill \code{240}-token lifecycle) are reported in separate tables.}
\label{tab:eval_map}
\scriptsize
\renewcommand{\arraystretch}{0.95}
\setlength{\tabcolsep}{3.4pt}
\resizebox{\textwidth}{!}{%
\begin{tabular}{@{}llllll@{}}
\toprule
\textbf{Regime} & \textbf{Scientific Question / Goal} & \textbf{Suite(s)} & \textbf{Scale $K$} & \textbf{Primary Metric(s)} & \textbf{Section / Table} \\
\midrule
\multirow{4}{*}{Main Results}
  & Skill execution & \textsc{Core-52} ($312$Q / $1{,}022$ chk., $320$ tok) & $52$ & Chk\%, Strict Pass\%, Blind Judge & \S\ref{sec:e2e_52} / Tables~\ref{tab:main_dual}, \ref{tab:app_stats} \\
  & Base preservation & \textsc{Pub905} (IFEval, HE/+, GSM8K) & $52$ & Public Acc, Pub905 Act. & \S\ref{sec:e2e_52} / Table~\ref{tab:main_dual} \\
  & Scaling \& capability retirement & Full-$K$, $7$-Bench, \textsc{Unm65}, \textsc{HO-Pos312/Blind312} & $52{\to}1{,}000$ & Exact\%, Abstention\%, Paired\% & \S\ref{sec:scaling} / Tables~\ref{tab:scaling_1k}--\ref{tab:paired_unmount} \\
  & Dynamic lifecycle \& policy swap & $300$ real cartridges ($240$ tok); $v_1{\to}v_2$ / $8$-tenant & $4{\to}300$ & Chk\%, Refit s, Drift, Restore & \S\ref{sec:conflict} / Tables~\ref{tab:lifecycle_300}--\ref{tab:conflict} \\
\midrule
\multirow{2}{*}{Analysis}
  & Projective verification ablation & Matched-nominator scores, \code{Q5f}/\code{Skill5f}/\code{Split500} & $52{\to}1{,}000$ & Paired\%, Matched-FPR CCR & \S\ref{sec:psv_understanding} / Table~\ref{tab:psv_ablation} \\
  & External open-world transfer & \textsc{CLINC150}, \textsc{BANKING77}, \textsc{SuperNI-15} & $10{\to}150$ & CCR@5\% FPR, Frozen CCR/Abs, Pair & \S\ref{sec:external} / Table~\ref{tab:external_transfer} \\
\midrule
\multirow{2}{*}{Efficiency}
  & Storage \& compression & All $52$ cartridges (\code{INT8}/\code{INT4}/SVD) & $52{\to}1{,}000$ & Chk\%, MiB / Cartridge & \S\ref{sec:compress} / Table~\ref{tab:compression_main} \\
  & Runtime \& deployment & H800 \code{bs=1} (\code{Pub64}/\code{Strat63}/\code{Act64}) & $52, 1{,}000^*$ & TTFT, Full Hook ms, MiB & \S\ref{sec:runtime} / Tables~\ref{tab:cascade_ttft}--\ref{tab:e2e_ttft} \\
\bottomrule
\end{tabular}%
}
\vspace{2pt}
\parbox{\textwidth}{\scriptsize $^*$Live H800 $K{=}1{,}000$ profiling runs real unpadded $1{,}000$-entry routing weights over $52$ mounted execution cartridges (\code{Act64} drawn from slots $0$--$51$).}
\end{table}

\paragraph{Baselines and Controls.}
Alongside frozen \textbf{Base}, \textbf{Oracle Prompting} (gold \code{SKILL.md} in context), \textbf{All-52} (joint full-depth adapter training), and \textbf{\textsc{Prompt-RAG}} (\code{Qwen3-Embedding-4B}~\citep{zhang2025qwen3embedding}), we evaluate multi-adapter baselines reusing the \emph{exact same $52$ saved cartridges} with zero retraining. Static merges include \textsc{Task Arithmetic} ($1/K$)~\citep{ilharco2023taskarithmetic}, \textsc{TIES-Merging}~\citep{yadav2023ties}, \textsc{DARE-TIES}~\citep{yu2024dare}, and \textsc{TSV-M} ($\alpha{=}0.25$)~\citep{gargiulo2025tsvm}. External retrieval uses \textsc{RAG-LoRA}~\citep{zhao2024loraretriever} ($4\text{B}$, $7{,}671\,\text{MiB}$ VRAM, embedding each full \code{SKILL.md} manual; evaluated both naive and extreme-value EV-calibrated, denoted \code{4B FullDoc EV} in routing tables). Internal routers include \textsc{Arrow} (request-level top-$1$~\citep{ostapenko2024arrow}, closed and EV-gated), \textsc{Latent-LoRA}'s Layer-$0$ GMM router~\citep{azghan2026latentlora} adapted to our unified hard top-$1$ open-world protocol ($\epsilon{=}0.01$ and $\epsilon{=}10^{-6}$, without reproducing its SVD training or soft blending), and two-pass \textsc{PMDRouter}~\citep{ji2026pmdrouter} (extended to parallel SwiGLU branches on MoE and evaluated at $K{=}52$). Within our prefix framework, we ablate canonical \textbf{\nullslot{} (Pure-1C)} against matched-nominator verification scores (\textbf{1C Raw-LDA} $\Delta\ell$, \textbf{1C Linear} $\Delta\ell/D$, \textbf{1C NN-Ratio} $d_2/d_1$), \textbf{Pure-5GMM PSV}, our earlier two-hook \textbf{\nullslot{} V1} (\textsc{Prefix-GMM} $+$ \evnull{}), single-stage \evnull{}, standalone \textsc{Prefix-GMM}, per-skill exact-ridge \textsc{NullLeaf-Gen}, and the full-depth repository control \textbf{\nullslot{}-Repo} (Appendix~\ref{app:per_repo}). All core evaluations ran in our primary software environment Env~A (\code{torch 2.10}), while select auxiliary baselines ran in Env~B (\code{torch 2.13}/\code{transformers 5.17}) and appear with paired Env~B Base provenance in Appendix Table~\ref{tab:app_full_main} and Appendix~\ref{app:repro}.

\subsection{Main Results}
\label{sec:main_results}

We evaluate \nullslot{} across three core open-world regimes: end-to-end execution and base preservation at $K{=}52$ (\S\ref{sec:e2e_52}), catalog scaling and capability retirement up to $K{=}1{,}000$ (\S\ref{sec:scaling}), and a full $6$-stage dynamic lifecycle with contradictory policy hot-swapping across $300$ real trained cartridges (\S\ref{sec:conflict}).

\subsubsection{End-to-End Skill Execution and Base Preservation}
\label{sec:e2e_52}

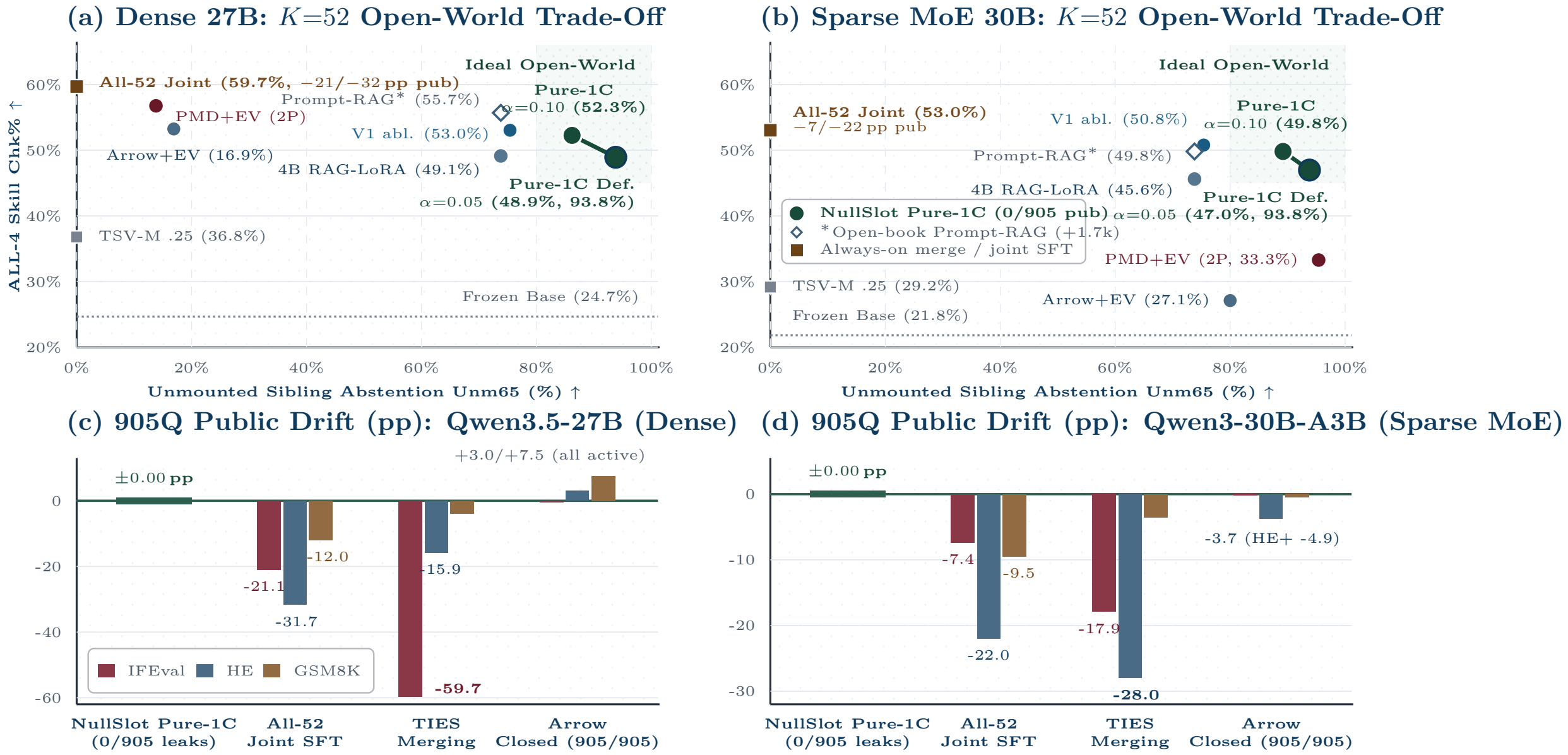
\begin{figure}[t]
\centering
\resizebox{\textwidth}{!}{%
\begin{tikzpicture}[font=\rmfamily]

% =====================================================================
% TOP LEFT (a): Dense 27B Open-World Pareto (Unm65 Abs% vs ALL-4 Chk%)
% x: 0..100% -> 0..7.00cm (scale 0.070 cm/%)
% y: 20..66% -> 0..3.68cm (scale 0.080 cm/%)
% =====================================================================
\begin{scope}[xshift=0cm, yshift=4.35cm]
\node[anchor=west, font=\rmfamily\bfseries\small, color=Navy] at (-0.25, 4.00)
    {(a) \textbf{Dense 27B}: $K{=}52$ Open-World Trade-Off};

% Shaded top-right desirable zone (Unm65 >= 80%, Chk >= 45%) + Vox newsprint halftone screen
\fill[pattern={Dots[angle=45, distance=4.4pt, radius=0.28pt]}, pattern color=Navy!6] (0, 0) rectangle (7.08, 3.68);
\fill[TealBg!65] (5.60, 2.00) rectangle (7.00, 3.68);
\fill[pattern={Dots[angle=45, distance=2.8pt, radius=0.30pt]}, pattern color=Teal!13] (5.60, 2.00) rectangle (7.00, 3.68);
\node[anchor=north east, font=\rmfamily\tiny\bfseries, color=Teal!85!black] at (6.94, 3.63) {Ideal Open-World};

\draw[draw=SlateInk, line width=0.68pt] (0,0) -- (7.10,0);
\draw[draw=SlateInk, line width=0.68pt] (0,0) -- (0,3.72);
\foreach \y in {20,30,40,50,60}{
    \pgfmathsetmacro{\yc}{(\y-20)*0.08}
    \draw[draw=RuleGray!60, line width=0.35pt] (0,\yc) -- (7.08,\yc);
    \node[anchor=east, font=\rmfamily\tiny, color=Slate] at (-0.06,\yc) {\y\%};
}
\foreach \x in {0,20,40,60,80,100}{
    \pgfmathsetmacro{\xc}{\x*0.07}
    \draw[draw=RuleGray!50, dashed, line width=0.3pt] (\xc,0) -- (\xc,3.68);
    \node[anchor=north, font=\rmfamily\tiny, color=Slate] at (\xc,-0.05) {\x\%};
}
\node[anchor=north, font=\rmfamily\tiny\bfseries, color=Navy] at (3.50, -0.34) {Unmounted Sibling Abstention \textsc{Unm65} (\%) $\uparrow$};
\node[rotate=90, anchor=south, font=\rmfamily\tiny\bfseries, color=Navy] at (-0.54, 1.84) {ALL-4 Skill Chk\% $\uparrow$};

% Frozen Base reference line (24.66%)
\pgfmathsetmacro{\ybase}{(24.66-20)*0.08}
\draw[Slate!70, densely dotted, line width=0.75pt] (0,\ybase) -- (7.08,\ybase);
\node[anchor=south east, font=\rmfamily\tiny, color=Slate] at (6.98, \ybase+0.02) {Frozen Base (24.7\%)};

% Pure-1C Pareto curve connecting alpha=0.10 -> alpha=0.05
\draw[Teal!95!black, line width=1.45pt] (86.2*0.07, {(52.25-20)*0.08}) -- (93.8*0.07, {(48.92-20)*0.08});

% Always-on / closed methods (x = 0)
\fill[Amber!88!black, draw=white, line width=0.5pt] (0, {(59.69-20)*0.08}) ++(-0.085,-0.085) rectangle ++(0.17,0.17);
\node[anchor=west, font=\rmfamily\tiny\bfseries, color=Amber!95!black] at (0.14, {(59.69-20)*0.08+0.04}) {All-52 Joint (59.7\%, $-21$/$-32\pp$ pub)};

\fill[Slate!75, draw=white, line width=0.5pt] (0, {(36.79-20)*0.08}) ++(-0.075,-0.075) rectangle ++(0.15,0.15);
\node[anchor=west, font=\rmfamily\tiny, color=Slate] at (0.14, {(36.79-20)*0.08}) {TSV-M .25 (36.8\%)};

% Internal gated baselines (placed cleanly into open lower-left white space, zero collision!)
\fill[Coral!85!black, draw=white, line width=0.5pt] (13.8*0.07, {(56.75-20)*0.08}) circle (2.6pt);
\node[anchor=west, font=\rmfamily\tiny, color=Coral!90!black] at (13.8*0.07+0.11, {(56.75-20)*0.08-0.14}) {PMD+EV (2P)};

\fill[Navy!75, draw=white, line width=0.5pt] (16.9*0.07, {(53.23-20)*0.08}) circle (2.5pt);
\node[anchor=north, font=\rmfamily\tiny, color=Navy] at (16.9*0.07+0.20, {(53.23-20)*0.08-0.12}) {Arrow+EV (16.9\%)};

% External 4B baselines & V1 (clean vertical separation)
\draw[Navy!80, fill=white, line width=0.8pt] (73.8*0.07, {(55.68-20)*0.08}) ++(0,0.095) -- ++(0.095,-0.095) -- ++(-0.095,-0.095) -- ++(-0.095,0.095) -- cycle;
\node[anchor=east, font=\rmfamily\tiny, color=Slate] at (73.8*0.07-0.12, {(55.68-20)*0.08+0.16}) {Prompt-RAG$^*$ (55.7\%)};

\fill[CyanAcc!85!black, draw=white, line width=0.5pt] (75.4*0.07, {(53.03-20)*0.08}) circle (2.5pt);
\node[anchor=east, font=\rmfamily\tiny, color=CyanAcc!90!black] at (75.4*0.07-0.12, {(53.03-20)*0.08-0.05}) {V1 abl. (53.0\%)};

\fill[Navy!70, draw=white, line width=0.5pt] (73.8*0.07, {(49.12-20)*0.08}) circle (2.6pt);
\node[anchor=east, font=\rmfamily\tiny, color=Navy] at (73.8*0.07-0.12, {(49.12-20)*0.08-0.18}) {4B RAG-LoRA (49.1\%)};

% Pure-1C (alpha=0.10 and alpha=0.05) — cleanly placed below Ideal Open-World
\fill[Teal!95!black, draw=white, line width=0.7pt] (86.2*0.07, {(52.25-20)*0.08}) circle (3.3pt);
\node[anchor=south, font=\rmfamily\tiny\bfseries, color=Teal!95!black, align=center] at (86.5*0.07, {(52.25-20)*0.08+0.12}) {Pure-1C\\$\alpha{=}0.10$ (52.3\%)};

\fill[Teal!95!black, draw=Navy, line width=0.75pt] (93.8*0.07, {(48.92-20)*0.08}) circle (3.6pt);
\node[anchor=north east, font=\rmfamily\tiny\bfseries, color=Teal!95!black, align=right] at (99.0*0.07, {(48.92-20)*0.08-0.14}) {Pure-1C Def.\\$\alpha{=}0.05$ (48.9\%, 93.8\%)};
\end{scope}

% =====================================================================
% TOP RIGHT (b): Sparse MoE 30B Open-World Pareto (Unm65 Abs% vs ALL-4 Chk%)
% =====================================================================
\begin{scope}[xshift=8.45cm, yshift=4.35cm]
\node[anchor=west, font=\rmfamily\bfseries\small, color=Navy] at (-0.25, 4.00)
    {(b) \textbf{Sparse MoE 30B}: $K{=}52$ Open-World Trade-Off};

\fill[pattern={Dots[angle=45, distance=4.4pt, radius=0.28pt]}, pattern color=Navy!6] (0, 0) rectangle (7.08, 3.68);
\fill[TealBg!65] (5.60, 2.00) rectangle (7.00, 3.68);
\fill[pattern={Dots[angle=45, distance=2.8pt, radius=0.30pt]}, pattern color=Teal!13] (5.60, 2.00) rectangle (7.00, 3.68);
\node[anchor=north east, font=\rmfamily\tiny\bfseries, color=Teal!85!black] at (6.94, 3.63) {Ideal Open-World};

\draw[draw=SlateInk, line width=0.68pt] (0,0) -- (7.10,0);
\draw[draw=SlateInk, line width=0.68pt] (0,0) -- (0,3.72);
\foreach \y in {20,30,40,50,60}{
    \pgfmathsetmacro{\yc}{(\y-20)*0.08}
    \draw[draw=RuleGray!60, line width=0.35pt] (0,\yc) -- (7.08,\yc);
    \node[anchor=east, font=\rmfamily\tiny, color=Slate] at (-0.06,\yc) {\y\%};
}
\foreach \x in {0,20,40,60,80,100}{
    \pgfmathsetmacro{\xc}{\x*0.07}
    \draw[draw=RuleGray!50, dashed, line width=0.3pt] (\xc,0) -- (\xc,3.68);
    \node[anchor=north, font=\rmfamily\tiny, color=Slate] at (\xc,-0.05) {\x\%};
}
\node[anchor=north, font=\rmfamily\tiny\bfseries, color=Navy] at (3.50, -0.34) {Unmounted Sibling Abstention \textsc{Unm65} (\%) $\uparrow$};

% Frozen Base reference line (21.82%)
\pgfmathsetmacro{\ymbase}{(21.82-20)*0.08}
\draw[Slate!70, densely dotted, line width=0.75pt] (0,\ymbase) -- (7.08,\ymbase);
\node[anchor=south west, font=\rmfamily\tiny, color=Slate] at (0.14, \ymbase+0.02) {Frozen Base (21.8\%)};

% Pure-1C Pareto curve
\draw[Teal!95!black, line width=1.45pt] (89.2*0.07, {(49.80-20)*0.08}) -- (93.8*0.07, {(46.97-20)*0.08});

% Always-on / closed methods (x = 0)
\fill[Amber!88!black, draw=white, line width=0.5pt] (0, {(53.03-20)*0.08}) ++(-0.085,-0.085) rectangle ++(0.17,0.17);
\node[anchor=west, font=\rmfamily\tiny\bfseries, color=Amber!95!black, align=left] at (0.14, {(53.03-20)*0.08+0.12}) {All-52 Joint (53.0\%)\\[-1pt]{\mdseries $-7$/$-22\pp$ pub}};

\fill[Slate!75, draw=white, line width=0.5pt] (0, {(29.16-20)*0.08}) ++(-0.075,-0.075) rectangle ++(0.15,0.15);
\node[anchor=west, font=\rmfamily\tiny, color=Slate] at (0.14, {(29.16-20)*0.08}) {TSV-M .25 (29.2\%)};

% Internal gated baselines on MoE
\fill[Coral!85!black, draw=white, line width=0.5pt] (95.4*0.07, {(33.27-20)*0.08}) circle (2.6pt);
\node[anchor=east, font=\rmfamily\tiny, color=Coral!90!black] at (95.4*0.07-0.12, {(33.27-20)*0.08}) {PMD+EV (2P, 33.3\%)};

\fill[Navy!75, draw=white, line width=0.5pt] (80.0*0.07, {(27.10-20)*0.08}) circle (2.5pt);
\node[anchor=east, font=\rmfamily\tiny, color=Navy] at (80.0*0.07-0.12, {(27.10-20)*0.08}) {Arrow+EV (27.1\%)};

% External 4B baselines & V1 (shifted cleanly right of legend box)
\fill[CyanAcc!85!black, draw=white, line width=0.5pt] (75.4*0.07, {(50.78-20)*0.08}) circle (2.5pt);
\node[anchor=south east, font=\rmfamily\tiny, color=CyanAcc!90!black] at (75.4*0.07-0.06, {(50.78-20)*0.08+0.09}) {V1 abl. (50.8\%)};

\draw[Navy!80, fill=white, line width=0.8pt] (73.8*0.07, {(49.80-20)*0.08}) ++(0,0.095) -- ++(0.095,-0.095) -- ++(-0.095,-0.095) -- ++(-0.095,0.095) -- cycle;
\node[anchor=east, font=\rmfamily\tiny, color=Slate] at (73.8*0.07-0.14, {(49.80-20)*0.08-0.05}) {Prompt-RAG$^*$ (49.8\%)};

\fill[Navy!70, draw=white, line width=0.5pt] (73.8*0.07, {(45.60-20)*0.08}) circle (2.6pt);
\node[anchor=east, font=\rmfamily\tiny, color=Navy] at (73.8*0.07-0.13, {(45.60-20)*0.08-0.14}) {4B RAG-LoRA (45.6\%)};

% Pure-1C (alpha=0.10 and alpha=0.05)
\fill[Teal!95!black, draw=white, line width=0.7pt] (89.2*0.07, {(49.80-20)*0.08}) circle (3.3pt);
\node[anchor=south, font=\rmfamily\tiny\bfseries, color=Teal!95!black, align=center] at (88.0*0.07, {(49.80-20)*0.08+0.12}) {Pure-1C\\$\alpha{=}0.10$ (49.8\%)};

\fill[Teal!95!black, draw=Navy, line width=0.75pt] (93.8*0.07, {(46.97-20)*0.08}) circle (3.6pt);
\node[anchor=north east, font=\rmfamily\tiny\bfseries, color=Teal!95!black, align=right] at (99.0*0.07, {(46.97-20)*0.08-0.14}) {Pure-1C Def.\\$\alpha{=}0.05$ (47.0\%, 93.8\%)};

% Compact marker legend in clear lower-middle-left whitespace (zero overlap!)
\draw[fill=white, draw=SlateInk!35, line width=0.5pt, rounded corners=2pt] (0.14, 1.02) rectangle (3.84, 1.80);
\fill[Teal!95!black] (0.32, 1.63) circle (2.4pt);
\node[anchor=west, font=\rmfamily\tiny\bfseries, color=Teal!95!black] at (0.48, 1.63) {\nullslot{} Pure-1C (0/905 pub)};
\draw[Navy!80, fill=white, line width=0.7pt] (0.32, 1.40) ++(0,0.062) -- ++(0.062,-0.062) -- ++(-0.062,-0.062) -- ++(-0.062,0.062) -- cycle;
\node[anchor=west, font=\rmfamily\tiny, color=Slate] at (0.48, 1.40) {$^*$Open-book Prompt-RAG (+1.7k)};
\fill[Amber!88!black] (0.25, 1.11) rectangle (0.39, 1.25);
\node[anchor=west, font=\rmfamily\tiny, color=Slate] at (0.48, 1.18) {Always-on merge / joint SFT};
\end{scope}

% =====================================================================
% BOTTOM LEFT (c): 905Q Public Generation Drift on Qwen3.5-27B (Dense)
% =====================================================================
\begin{scope}[xshift=0cm, yshift=0cm]
\node[anchor=west, font=\rmfamily\bfseries\small, color=Navy] at (-0.25, 3.42)
    {(c) 905Q Public Drift (pp): \textbf{Qwen3.5-27B (Dense)}};

% y: -62..+12 -> 0..2.96cm (zero at y=2.48cm; scale 0.04 cm/pp)
\fill[pattern={Dots[angle=45, distance=4.4pt, radius=0.28pt]}, pattern color=Navy!6] (0, 0) rectangle (7.08, 2.98);
\draw[draw=SlateInk, line width=0.68pt] (0,0) -- (7.10,0);
\draw[draw=SlateInk, line width=0.68pt] (0,0) -- (0,3.00);
\foreach \y in {-60,-40,-20,0}{
    \pgfmathsetmacro{\yc}{(\y+62)*0.04}
    \draw[draw=RuleGray!60, line width=0.35pt] (0,\yc) -- (7.08,\yc);
    \node[anchor=east, font=\rmfamily\tiny, color=Slate] at (-0.06,\yc) {\y};
}
\pgfmathsetmacro{\yz}{62*0.04}
\draw[draw=Teal!90, line width=0.8pt] (0,\yz) -- (7.08,\yz);

\foreach \i/\lbl/\vA/\vB/\vC in {
    0/{\nullslot{} Pure-1C\\(0/905 leaks)}/0.0/0.0/0.0,
    1/{All-52\\Joint SFT}/-21.1/-31.7/-12.0,
    2/{TIES\\Merging}/-59.7/-15.9/-4.0,
    3/{Arrow\\Closed (905/905)}/-0.4/+3.0/+7.5
}{
    \pgfmathsetmacro{\xc}{0.94 + \i*1.72}
    \pgfmathsetmacro{\yA}{(\vA+62)*0.04}
    \pgfmathsetmacro{\yB}{(\vB+62)*0.04}
    \pgfmathsetmacro{\yC}{(\vC+62)*0.04}
    \ifnum\i=0
        \fill[Teal!90] (\xc-0.46, \yz-0.04) rectangle (\xc+0.46, \yz+0.04);
        \node[anchor=south, font=\rmfamily\tiny\bfseries, color=Teal!95!black] at (\xc, \yz+0.07) {$\pm 0.00\pp$};
    \else
        \fill[Coral!88] (\xc-0.46, \yz) rectangle (\xc-0.17, \yA);
        \fill[Navy!75] (\xc-0.14, \yz) rectangle (\xc+0.14, \yB);
        \fill[Amber!82] (\xc+0.17, \yz) rectangle (\xc+0.46, \yC);
        \ifnum\i=1
            \node[anchor=north, font=\rmfamily\tiny, color=Coral!90!black] at (\xc-0.37, \yA-0.02) {-21.1};
            \node[anchor=north, font=\rmfamily\tiny, color=Navy] at (\xc+0.02, \yB-0.02) {-31.7};
            \node[anchor=north, font=\rmfamily\tiny, color=Amber!95!black] at (\xc+0.40, \yC-0.02) {-12.0};
        \fi
        \ifnum\i=2
            \node[anchor=west, font=\rmfamily\tiny\bfseries, color=Coral!90!black] at (\xc-0.14, \yA+0.10) {-59.7};
            \node[anchor=north, font=\rmfamily\tiny, color=Navy] at (\xc+0.05, \yB-0.02) {-15.9};
        \fi
        \ifnum\i=3
            \node[anchor=south east, font=\rmfamily\tiny, color=Slate] at (7.06, \yC+0.03) {+3.0/+7.5 (all active)};
        \fi
    \fi
    \node[anchor=north, font=\rmfamily\tiny\bfseries, color=Navy, align=center] at (\xc, -0.05) {\lbl};
}

\draw[fill=white, draw=SlateInk!35, line width=0.5pt, rounded corners=2pt] (0.14, 0.14) rectangle (3.62, 0.68);
\fill[Coral!88] (0.26, 0.33) rectangle (0.46, 0.49);
\node[anchor=west, font=\rmfamily\tiny, text=Slate] at (0.50, 0.41) {IFEval};
\fill[Navy!75] (1.46, 0.33) rectangle (1.66, 0.49);
\node[anchor=west, font=\rmfamily\tiny, text=Slate] at (1.70, 0.41) {HE};
\fill[Amber!82] (2.28, 0.33) rectangle (2.48, 0.49);
\node[anchor=west, font=\rmfamily\tiny, text=Slate] at (2.52, 0.41) {GSM8K};
\end{scope}

% =====================================================================
% BOTTOM RIGHT (d): 905Q Public Generation Drift on Qwen3-30B-A3B (MoE)
% =====================================================================
\begin{scope}[xshift=8.45cm, yshift=0cm]
\node[anchor=west, font=\rmfamily\bfseries\small, color=Navy] at (-0.25, 3.42)
    {(d) 905Q Public Drift (pp): \textbf{Qwen3-30B-A3B (Sparse MoE)}};

% y: -32..+6 -> 0..3.04cm (scale 0.08 cm/pp)
\fill[pattern={Dots[angle=45, distance=4.4pt, radius=0.28pt]}, pattern color=Navy!6] (0, 0) rectangle (7.08, 2.98);
\draw[draw=SlateInk, line width=0.68pt] (0,0) -- (7.10,0);
\draw[draw=SlateInk, line width=0.68pt] (0,0) -- (0,3.00);
\foreach \y in {-30,-20,-10,0}{
    \pgfmathsetmacro{\yc}{(\y+32)*0.08}
    \draw[draw=RuleGray!60, line width=0.35pt] (0,\yc) -- (7.08,\yc);
    \node[anchor=east, font=\rmfamily\tiny, color=Slate] at (-0.06,\yc) {\y};
}
\pgfmathsetmacro{\yz}{32*0.08}
\draw[draw=Teal!90, line width=0.8pt] (0,\yz) -- (7.08,\yz);

\foreach \i/\lbl/\vA/\vB/\vC in {
    0/{\nullslot{} Pure-1C\\(0/905 leaks)}/0.0/0.0/0.0,
    1/{All-52\\Joint SFT}/-7.4/-22.0/-9.5,
    2/{TIES\\Merging}/-17.9/-28.0/-3.5,
    3/{Arrow\\Closed (905/905)}/-0.2/-3.7/-0.5
}{
    \pgfmathsetmacro{\xc}{0.94 + \i*1.72}
    \pgfmathsetmacro{\yA}{(\vA+32)*0.08}
    \pgfmathsetmacro{\yB}{(\vB+32)*0.08}
    \pgfmathsetmacro{\yC}{(\vC+32)*0.08}
    \ifnum\i=0
        \fill[Teal!90] (\xc-0.46, \yz-0.04) rectangle (\xc+0.46, \yz+0.04);
        \node[anchor=south, font=\rmfamily\tiny\bfseries, color=Teal!95!black] at (\xc, \yz+0.07) {$\pm 0.00\pp$};
    \else
        \fill[Coral!88] (\xc-0.46, \yz) rectangle (\xc-0.17, \yA);
        \fill[Navy!75] (\xc-0.14, \yz) rectangle (\xc+0.14, \yB);
        \fill[Amber!82] (\xc+0.17, \yz) rectangle (\xc+0.46, \yC);
        \ifnum\i=1
            \node[anchor=north, font=\rmfamily\tiny, color=Coral!90!black] at (\xc-0.37, \yA-0.02) {-7.4};
            \node[anchor=north, font=\rmfamily\tiny, color=Navy] at (\xc, \yB-0.02) {-22.0};
            \node[anchor=north, font=\rmfamily\tiny, color=Amber!95!black] at (\xc+0.37, \yC-0.02) {-9.5};
        \fi
        \ifnum\i=2
            \node[anchor=north, font=\rmfamily\tiny, color=Coral!90!black] at (\xc-0.37, \yA-0.02) {-17.9};
            \node[anchor=north, font=\rmfamily\tiny\bfseries, color=Navy] at (\xc+0.08, \yB-0.02) {-28.0};
        \fi
        \ifnum\i=3
            \node[anchor=north, font=\rmfamily\tiny, color=Navy] at (\xc+0.02, \yB-0.04) {-3.7 (HE+ -4.9)};
        \fi
    \fi
    \node[anchor=north, font=\rmfamily\tiny\bfseries, color=Navy, align=center] at (\xc, -0.05) {\lbl};
}
\end{scope}

\end{tikzpicture}%
}
\vspace{-4pt}
\caption{\textbf{Dual-architecture $K{=}52$ open-world skill execution vs.\ safety and general-capability preservation (unified Env~A, Table~\ref{tab:main_dual} and Appendix Table~\ref{tab:app_full_main}).} \textbf{(a, b)}~Open-world Pareto frontier plotting abstention on $65$ unmounted-sibling queries (\textsc{Unm65}, $x$-axis) against $312$-question checkpoint recall (\textsc{ALL-4 Chk\%}, $y$-axis; \textsc{TIES} at $4.9\%$/$0.6\%$ and \textsc{DARE-TIES} at $0.1\%$/$0.2\%$ lie below the plotted $y$-range). Canonical \textbf{\nullslot{} (Pure-1C)} occupies the top-right zero-public-leak frontier on both architectures: at $\alpha{=}0.05$, it cuts sibling false activations $4.25\times$ below calibrated $4\text{B}$ \textsc{RAG-LoRA} ($17 \to 4/65$) with comparable observed recall; at $\alpha{=}0.10$, observed recall exceeds $4\text{B}$ \textsc{RAG-LoRA} by $+3.13$/$+4.21\pp$ without injecting ${\sim}1.7\text{k}$ manual tokens ($^*$\textsc{Prompt-RAG}). \textbf{(c, d)}~Across $905$ public prompts, \nullslot{} Pure-1C incurs $0/905$ activations (Base scores reused; separate $K{=}52$ live checks verify $0.0$ first-step logit diff on $16/16$ abstentions), whereas \textsc{All-52} joint tuning, \textsc{TIES}, and closed-world MoE \textsc{Arrow} (Appendix Table~\ref{tab:app_full_main}) suffer substantial regressions.}
\label{fig:main_showdown}
\end{figure}

Table~\ref{tab:main_dual} and Figure~\ref{fig:main_showdown} evaluate end-to-end execution across $52$ unmodified GitHub manuals ($312$ questions / $1{,}022$ checkpoints), $65$ unmounted same-repository siblings (\textsc{Unm65}), and $905$ public prompts (\textsc{Pub905}) in unified Env~A (complete audit including Env~B controls, all static merges, naive $4\text{B}$ retrieval, closed \textsc{Arrow}, standalone \textsc{Prefix-GMM}, \textsc{NullLeaf-Gen}, and full-depth \nullslot{}-Repo in Appendix Table~\ref{tab:app_full_main}).

\begin{table}[ht!]
\centering
\caption{\textbf{Main dual-architecture end-to-end evaluation at $K{=}52$ ($312$ skill questions / $1{,}022$ checkpoints, \code{max\_new\_tokens=320}, and $905$ public prompts, unified Env~A).} All routed and merged methods reuse the identical $52$ saved cartridges per backbone, and request-level prefix routing decisions were computed before grouped generation. \textbf{Pub~Src} marks public-benchmark score provenance, distinguishing end-to-end Env~A generation (\code{Gen.\ A}), activated prompts spliced into Env~A Base (\code{Spl.\ A}), Env~A Base reused on $0$ public activations (\code{Base A}$^\dagger$), and unexecuted rows (\code{---}). Best measured zero-manual parametric \textbf{Chk\%} and \textbf{Strict\%} per backbone in \textbf{bold} (full breakdown in Appendix Table~\ref{tab:app_full_main}).}
\label{tab:main_dual}
\scriptsize
\renewcommand{\arraystretch}{0.84}
\setlength{\tabcolsep}{2.5pt}
\resizebox{\textwidth}{!}{%
\begin{tabular}{@{}lrrrrrrrr@{}}
\toprule
\textbf{Method (Unified Env~A)} & \textbf{Pub905} & \textbf{Unm65} & \textbf{ALL-4} & \textbf{Strict} & \textbf{Pub~Src} & \textbf{IFEval} & \textbf{HumanEval} & \textbf{GSM8K} \\
 & \textbf{Act.\ $\downarrow$} & \textbf{Abs $\uparrow$} & \textbf{Chk\% $\uparrow$} & \textbf{Pass\% $\uparrow$} & & \textbf{(loc.) $\uparrow$} & \textbf{base (+) $\uparrow$} & \textbf{Acc $\uparrow$} \\
\midrule
\multicolumn{9}{@{}l}{\textbf{\color{Navy}(A) Qwen3.5-27B (64-Layer Hybrid Dense)}} \\
\midrule
Frozen Base & 0/905 & 100.0\% & 24.66\% & 4.81\% & Gen.\ A & 84.84\% & 89.02\% (76.22\%) & 88.50\% \\
\color{Slate}\emph{Oracle Prompting (manual in ctx)} & \color{Slate}--- & \color{Slate}--- & \color{Slate}\emph{76.03\%} & \color{Slate}\emph{48.40\%} & \color{Slate}--- & \color{Slate}--- & \color{Slate}--- & \color{Slate}--- \\
\color{Slate}\emph{\nullslot{}-Skill (Oracle Routing)} & \color{Slate}--- & \color{Slate}--- & \color{Slate}\emph{58.41\%} & \color{Slate}\emph{28.85\%} & \color{Slate}--- & \color{Slate}--- & \color{Slate}--- & \color{Slate}--- \\
\midrule
All-52 Joint (64L) & Always-on & 0.0\% & \sig{59.69\%} & \sig{28.85\%} & Gen.\ A & 63.77\% & 57.32\% (49.39\%) & 76.50\% \\
TSV-M ($\alpha{=}0.25$, best merge) & Always-on & 0.0\% & 36.79\% & 9.62\% & Gen.\ A & 84.66\% & 89.63\% (77.44\%) & 88.00\% \\
\color{Slate}\emph{Prompt-RAG (4B, EV)} & 0/905 & 73.8\% & \color{Slate}\emph{55.68\%} & \color{Slate}\emph{31.41\%} & Base A$^\dagger$ & 84.84\%$^\dagger$ & 89.02\% (76.22\%)$^\dagger$ & 88.50\%$^\dagger$ \\
RAG-LoRA (4B, EV) & 0/905 & 73.8\% & 49.12\% & 21.79\% & Base A$^\dagger$ & 84.84\%$^\dagger$ & 89.02\% (76.22\%)$^\dagger$ & 88.50\%$^\dagger$ \\
Arrow + EV-Gate & 0/905 & 16.9\% & 53.23\% & 24.68\% & Base A$^\dagger$ & 84.84\%$^\dagger$ & 89.02\% (76.22\%)$^\dagger$ & 88.50\%$^\dagger$ \\
Latent-LoRA (L0, top-1, $\epsilon{=}0.01$, Cls.) & 905/905 & 0.0\% & 48.04\% & 21.15\% & Gen.\ A & 82.99\% & 92.07\% (79.27\%) & 92.50\% \\
Latent-LoRA (L0, top-1, $\epsilon{=}10^{-6}$, Cls.) & 905/905 & 0.0\% & 58.12\% & 27.56\% & --- & --- & --- & --- \\
PMDRouter (Closed, 2-Pass) & 905/905 & 0.0\% & 56.95\% & 27.24\% & Gen.\ A & 85.58\% & 90.24\% (76.22\%) & 95.50\% \\
PMDRouter + EV-Gate (2-Pass) & 1/905 & 13.8\% & 56.75\% & 27.24\% & Spl.\ A & 84.84\% & 89.02\% (76.22\%)$^\dagger$ & 88.50\%$^\dagger$ \\
\midrule
\evnull{} (Stage-2 Ridge Only, abl.) & 0/905 & 60.0\% & 52.35\% & 24.68\% & Base A$^\dagger$ & 84.84\%$^\dagger$ & 89.02\% (76.22\%)$^\dagger$ & 88.50\%$^\dagger$ \\
\nullslot{} V1 (5-GMM + EV, abl.) & 0/905 & 75.4\% & 53.03\% & 26.60\% & Base A$^\dagger$ & 84.84\%$^\dagger$ & 89.02\% (76.22\%)$^\dagger$ & 88.50\%$^\dagger$ \\
\rowcolor{TealBg}
\textbf{\nullslot{} (Pure-1C, $\alpha{=}0.05$, Default)} & \pos{0/905} & \pos{93.8\%} & 48.92\% & 23.40\% & Base A$^\dagger$ & 84.84\%$^\dagger$ & 89.02\% (76.22\%)$^\dagger$ & 88.50\%$^\dagger$ \\
\rowcolor{TealBg}
\textbf{\nullslot{} (Pure-1C, $\alpha{=}0.10$)} & \pos{0/905} & \pos{86.2\%} & 52.25\% & 25.96\% & Base A$^\dagger$ & 84.84\%$^\dagger$ & 89.02\% (76.22\%)$^\dagger$ & 88.50\%$^\dagger$ \\
\midrule
\multicolumn{9}{@{}l}{\textbf{\color{Navy}(B) Qwen3-30B-A3B-Instruct-2507 (48-Layer 128-Expert Sparse MoE)}} \\
\midrule
Frozen Base & 0/905 & 100.0\% & 21.82\% & 1.60\% & Gen.\ A & 77.08\% & 90.24\% (78.05\%) & 94.00\% \\
\color{Slate}\emph{Oracle Prompting (manual in ctx)} & \color{Slate}--- & \color{Slate}--- & \color{Slate}\emph{67.51\%} & \color{Slate}\emph{37.50\%} & \color{Slate}--- & \color{Slate}--- & \color{Slate}--- & \color{Slate}--- \\
\color{Slate}\emph{\nullslot{}-Skill (Oracle Routing)} & \color{Slate}--- & \color{Slate}--- & \color{Slate}\emph{54.99\%} & \color{Slate}\emph{19.87\%} & \color{Slate}--- & \color{Slate}--- & \color{Slate}--- & \color{Slate}--- \\
\midrule
All-52 Joint (48L) & Always-on & 0.0\% & 53.03\% & \sig{19.87\%} & Gen.\ A & 69.69\% & 68.29\% (59.15\%) & 84.50\% \\
TSV-M ($\alpha{=}0.25$, best merge) & Always-on & 0.0\% & 29.16\% & 4.17\% & Gen.\ A & 79.48\% & 90.85\% (76.83\%) & 94.00\% \\
\color{Slate}\emph{Prompt-RAG (4B, EV)} & 0/905 & 73.8\% & \color{Slate}\emph{49.80\%} & \color{Slate}\emph{22.76\%} & Base A$^\dagger$ & 77.08\%$^\dagger$ & 90.24\% (78.05\%)$^\dagger$ & 94.00\%$^\dagger$ \\
RAG-LoRA (4B, EV) & 0/905 & 73.8\% & 45.60\% & 16.03\% & Base A$^\dagger$ & 77.08\%$^\dagger$ & 90.24\% (78.05\%)$^\dagger$ & 94.00\%$^\dagger$ \\
Arrow + EV-Gate & 0/905 & 80.0\% & 27.10\% & 4.49\% & Base A$^\dagger$ & 77.08\%$^\dagger$ & 90.24\% (78.05\%)$^\dagger$ & 94.00\%$^\dagger$ \\
Latent-LoRA (L0, top-1, $\epsilon{=}0.01$, Cls.) & 905/905 & 0.0\% & 48.43\% & 17.63\% & Gen.\ A & 79.11\% & 89.63\% (76.22\%) & 95.50\% \\
Latent-LoRA (L0, top-1, $\epsilon{=}10^{-6}$, Cls.) & 905/905 & 0.0\% & \sig{54.31\%} & 19.23\% & --- & --- & --- & --- \\
PMDRouter (Closed, 2-Pass) & 905/905 & 0.0\% & 48.53\% & 16.99\% & Gen.\ A & 79.11\% & 92.68\% (78.05\%) & 98.00\% \\
PMDRouter + EV-Gate (2-Pass) & 0/905 & 95.4\% & 33.27\% & 6.41\% & Base A$^\dagger$ & 77.08\%$^\dagger$ & 90.24\% (78.05\%)$^\dagger$ & 94.00\%$^\dagger$ \\
\midrule
\evnull{} (Stage-2 Ridge Only, abl.) & 0/905 & 61.5\% & 50.00\% & 16.99\% & Base A$^\dagger$ & 77.08\%$^\dagger$ & 90.24\% (78.05\%)$^\dagger$ & 94.00\%$^\dagger$ \\
\nullslot{} V1 (5-GMM + EV, abl.) & 0/905 & 75.4\% & 50.78\% & 18.27\% & Base A$^\dagger$ & 77.08\%$^\dagger$ & 90.24\% (78.05\%)$^\dagger$ & 94.00\%$^\dagger$ \\
\rowcolor{TealBg}
\textbf{\nullslot{} (Pure-1C, $\alpha{=}0.05$, Default)} & \pos{0/905} & \pos{93.8\%} & 46.97\% & 17.31\% & Base A$^\dagger$ & 77.08\%$^\dagger$ & 90.24\% (78.05\%)$^\dagger$ & 94.00\%$^\dagger$ \\
\rowcolor{TealBg}
\textbf{\nullslot{} (Pure-1C, $\alpha{=}0.10$)} & \pos{0/905} & \pos{89.2\%} & 49.80\% & 18.27\% & Base A$^\dagger$ & 77.08\%$^\dagger$ & 90.24\% (78.05\%)$^\dagger$ & 94.00\%$^\dagger$ \\
\bottomrule
\end{tabular}%
}
\vspace{2pt}
\parbox{\textwidth}{\scriptsize $^\dagger$Zero activations on that public subset (existing Env~A Base score reused). On \textsc{Unm65}, integer abstention counts are $61/65$ ($93.85\%$) on both backbones for Pure-1C ($\alpha{=}0.05$), $56/65$ ($86.15\%$, dense) and $58/65$ ($89.23\%$, MoE) for Pure-1C ($\alpha{=}0.10$), $49/65$ ($75.4\%$) for \nullslot{} V1, $39/65$ ($60.0\%$) and $40/65$ ($61.5\%$) for \evnull{}, and $48/65$ ($73.8\%$) for $4\text{B}$ EV. For $52$-skill clustered permutation tests vs.\ $4\text{B}$ \textsc{RAG-LoRA} EV (Chk / Strict), Pure-1C $\alpha{=}0.05$ gives Dense $-0.20\pp$ [$95\%$ CI $-5.41,+4.90$], $p{=}0.970$ / $+1.60\pp$ [$-2.24,+5.45$], $p{=}0.535$ and MoE $+1.37\pp$ [$-2.53,+5.25$], $p{=}0.533$ / $+1.28\pp$ [$-1.60,+4.49$], $p{=}0.547$. Pure-1C $\alpha{=}0.10$ gives Dense $+3.13\pp$ [$-1.50,+7.69$], $p{=}0.214$ / $+4.17\pp$ [$+0.64,+8.01$], $p{=}0.0461$ and MoE $+4.21\pp$ [$+0.29,+8.06$], $p{=}0.0484$ / $+2.24\pp$ [$-0.64,+5.45$], $p{=}0.231$. Dense \textsc{PMDRouter}+EV activated $1/541$ IFEval prompt (\code{idx=72}, routed to \code{trailofbits::sharp-edges}, where the archived generation differed from Base while both passed prompt-strict, yielding spliced $84.84\%$) and $0/164$ HE, $0/200$ GSM8K. Oracle Routing shows Dense \code{r16\_INT8} ($90/312$ strict) and MoE \code{FullWidth\_INT4} ($62/312$ strict).}
\end{table}

\paragraph{Simultaneous Skill Execution and Open-World Base Preservation.}
Across both hybrid dense and sparse MoE backbones, \nullslot{} (\textbf{Pure-1C}) delivers strong zero-manual skill execution with strictly $0/905$ public activations and higher near-domain abstention than every prior zero-public-leak single-pass router. Because no public prompts activate a cartridge, Base scores are reused directly, and separate $K{=}52$ live checks in Section~\ref{sec:runtime} verify exact $0.0$ first-step logit difference on $16/16$ abstentions. On \textsc{Unm65}, only two-pass MoE \textsc{PMDRouter}+EV scores higher ($95.4\%$), yet its checkpoint recall collapses to $33.27\%$. At default $\alpha{=}0.05$, \nullslot{} doubles checkpoint recall over Frozen Base ($24.66\% \to 48.92\%$ on Dense and $21.82\% \to 46.97\%$ on MoE) while rejecting $61/65$ ($93.8\%$) unmounted-sibling queries on both architectures. It matches calibrated $4\text{B}$ \textsc{RAG-LoRA} in checkpoint recall ($-0.20\pp$, $p{=}0.970$ on Dense and $+1.37\pp$, $p{=}0.533$ on MoE) while cutting sibling false activations $4.25\times$ ($17/65 \to 4/65$) with no external retrieval model. Moving the single calibration level to $\alpha{=}0.10$ keeps $0/905$ public activations and $86.2$--$89.2\%$ sibling abstention ($9/65$ Dense and $7/65$ MoE false activations, $1.89$--$2.43\times$ below $4\text{B}$) while exceeding $4\text{B}$ \textsc{RAG-LoRA} by $+3.13$/$+4.21\pp$ Chk ($52.25\%$ Dense, $p{=}0.214$, and $49.80\%$ MoE, $p{=}0.0484$) and $+4.17$/$+2.24\pp$ Strict ($p{=}0.0461$/$0.231$, matching open-book \textsc{Prompt-RAG} on MoE without its ${\sim}1{,}700$-token manual prefill). Although \nullslot{} V1 attains slightly higher raw in-distribution recall at $K{=}52$ ($53.03\%$/$50.78\%$) at much looser sibling abstention ($75.4\%$), Section~\ref{sec:scaling} shows that Pure-1C pulls decisively ahead at $K{=}1{,}000$ and under phrasing shift and retirement.

\paragraph{Failure Modes of Joint Fine-Tuning, Static Merging, and Prior Routers.}
Joint full-depth \textsc{All-52} fine-tuning severely degrades all three public benchmark suites across all four reported scores ($-12.0$ to $-31.7\pp$ on Dense and $-7.4$ to $-22.0\pp$ on MoE), whereas static merging collapses once $52$ heterogeneous skills coexist. Even the strongest merge (\textsc{TSV-M} $\alpha{=}0.25$) drops to $36.79\%$ (Dense) and $29.16\%$ (MoE), with \textsc{TIES} and \textsc{DARE-TIES} falling below $5\%$ (Appendix Table~\ref{tab:app_full_main}). Among internal routers sharing the identical $52$ cartridges, request-level \textsc{Arrow}+EV and two-pass \textsc{PMDRouter}+EV either suffer low Dense sibling abstention ($13.8$--$16.9\%$) or collapse on MoE ($27.1$--$33.3\%$ Chk). Hard top-$1$ Layer-$0$ \textsc{Latent-LoRA} achieves strong closed-world recall only by activating $905/905$ public prompts. Tightening it to $0/1{,}983$ public leaks collapses its $K{=}52$ routing recall to $10.6\%$/$7.4\%$ ($5.1\%$/$3.8\%$ at $K{=}1{,}000$, Appendix Table~\ref{tab:app_2026_latent}).

\paragraph{Strict Pass Scope and Blind Rubric Validation.}
Across all parametric systems, prompt-level strict pass trails micro checkpoint recall ($23.4$--$26.0\%$ Dense and $17.3$--$18.3\%$ MoE for Pure-1C vs.\ $28.85\%$/$19.87\%$ oracle-routed cartridges), showing that checkpoint recall reflects partial procedure coverage rather than full solve rate. To confirm that deterministic regex checkpoints track overall answer quality on \textbf{Qwen3.5-27B}, Appendix~\ref{app:stats} audits $312$ questions ($1{,}560$ anonymized responses per judge, plus $96$ additional \textsc{All-in-Prompt} positions) using two independent blind rubric judges, frozen \textbf{Qwen3.5-27B} (Env~A \code{Run~A}) and external \textbf{Gemma-4-31B-IT} (Env~B \code{Run~B}). Both judges rank the five systems identically on their respective \textsc{NullLeaf-Gen} evaluation runs (Skill Chk $54.99\%$ in Run~A and $55.19\%$ in Run~B) as Base $<$ \nullslot{}-Skill $<$ \nullslot{}-Repo $<$ \textsc{All-52} $<$ Oracle (Qwen $2.61{\to}7.34$ and Gemma $2.35{\to}7.81$), with consistent regex--rubric correlations ($r{=}0.567$ and $r{=}0.606$).
\FloatBarrier

\subsubsection{Open-World Scaling and Capability Retirement}
\label{sec:scaling}

\begin{figure}[t]
\centering
\includegraphics[width=\textwidth]{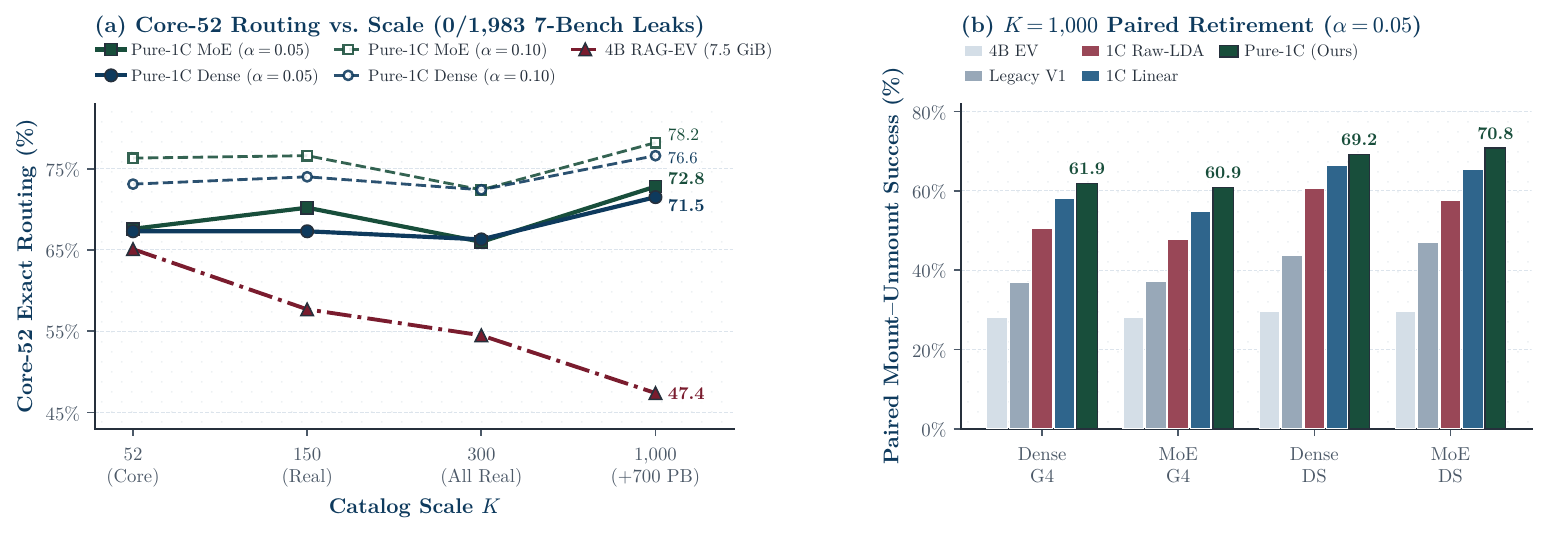}
\vspace{-4pt}
\caption{\textbf{Open-world catalog scaling ($K{=}52{\to}1{,}000$) and paired mount--unmount retirement for canonical \nullslot{} (Pure-1C).} \textbf{(a)}~On the fixed $312$-query \textsc{Core-52} benchmark (Table~\ref{tab:scaling_1k}), external $4\text{B}$ \textsc{RAG-EV} erodes from $65.1\%{\to}47.4\%$ ($-17.6\pp$, $-55/312$) as $K$ grows ${\approx}19\times$, whereas Pure-1C ($\alpha{=}0.05$) holds $71.5\%$ (Dense) and $72.8\%$ (MoE) at $K{=}1{,}000$ ($+24.0$--$25.3\pp$, $+75$/$+79$ of $312$; $76.6\%$/$78.2\%$ at $\alpha{=}0.10$) with strictly $0/1{,}983$ $7$-Bench leaks ($0/6{,}506$ combined $7$-Bench plus \textsc{HO-Pub1270} checks across both backbones at $K{=}1{,}000$, and $0/26{,}024$ across all four scales) and $84.6\%$ \textsc{Unm65} abstention. \textbf{(b)}~At $K{=}1{,}000$ across two cross-generator sets (\textsc{HO-Pos312 G4} and \textsc{HO-Pos-Blind312 DS}, Table~\ref{tab:paired_unmount}), Pure-1C reaches $60.9$--$70.8\%$ paired mount--unmount success, more than doubling $4\text{B}$ EV ($28.2$--$29.5\%$) and outperforming legacy V1 ($+23.7$--$25.6\pp$), matched \code{1C Raw-LDA} ($+8.7$--$13.1\pp$), and matched \code{1C Linear} ($+2.9$--$6.1\pp$), while executing in a mean $0.25$--$0.44\,\text{ms}$ inside a single live H800 hook (Table~\ref{tab:cascade_ttft}).}
\label{fig:scaling_1k}
\end{figure}

Can the open-world gate continue addressing mounted skills accurately while rejecting retired or unmounted lookalikes as the catalog grows from $K{=}52$ to $K{=}1{,}000$? Table~\ref{tab:scaling_1k} and Figure~\ref{fig:scaling_1k} evaluate frozen compile-time routers across four catalog scales ($8$ compile prompts per extra skill, zero test exposure), while Table~\ref{tab:paired_unmount} conducts a frozen paired leave-one-target-out retirement audit across two independent cross-generator query sets.

\begin{table}[p!]
\centering
\caption{\textbf{Open-world routing across $K{=}52{\to}1{,}000$ (closed-form compile-time fitting and calibration with zero test exposure, unified Env~A, $8$ compile prompts per extra skill).} Canonical \textbf{\nullslot{} (Pure-1C)} uses a single prefix hook at $L_{\text{sem}}$, one whitened prototype per skill, and $\gamma_{\mathrm{LDA}}$ calibrated by query-level $5$-fold masked LOO (default $\alpha{=}0.05$, secondary $\alpha{=}0.10$). Full-$K$ denominators are $312$, $508$, $808$, and $2{,}208$ ($700$ anchor-named playbooks form $1{,}400/2{,}208{=}63.4\%$ at $K{=}1{,}000$). Both Pure-1C operating points incur $0/905$ \textsc{Pub905}, $0/1{,}983$ $7$-Bench, and $0/1{,}270$ \textsc{HO-Pub1270} leaks across all four scales on both backbones.}
\label{tab:scaling_1k}
\scriptsize
\renewcommand{\arraystretch}{0.71}
\setlength{\tabcolsep}{3.0pt}
\resizebox{\textwidth}{!}{%
\begin{tabular}{@{}llrrrrr@{}}
\toprule
\textbf{Scale} & \textbf{Router (Compile-Time Gate)} & \textbf{Full-$K$} & \textbf{Core-52} & \textbf{Unm65} & \textbf{Sis100} & \textbf{7-Bench Leaks} \\
 & & \textbf{Exact $\uparrow$} & \textbf{(/312) $\uparrow$} & \textbf{(/65) $\uparrow$} & \textbf{(/100) $\uparrow$} & \textbf{(/1,983) $\downarrow$} \\
\midrule
\multicolumn{7}{@{}l}{\textbf{\color{Navy}(A) Qwen3.5-27B (Dense)}} \\
\midrule
\multirow{8}{*}{\shortstack[l]{$K{=}52$\\($N{=}312$)}}
  & \cellcolor{TealBg}\textbf{\nullslot{} Pure-1C ($\alpha{=}0.05$, Default)} & \cellcolor{TealBg}67.3\% (210) & \cellcolor{TealBg}67.3\% (210) & \cellcolor{TealBg}93.8\% (61) & \cellcolor{TealBg}99 & \cellcolor{TealBg}0 (0.00\%) \\
  & \cellcolor{TealBg}\nullslot{} Pure-1C ($\alpha{=}0.10$) & \cellcolor{TealBg}73.1\% (228) & \cellcolor{TealBg}73.1\% (228) & \cellcolor{TealBg}86.2\% (56) & \cellcolor{TealBg}96 & \cellcolor{TealBg}0 (0.00\%) \\
  & \nullslot{} V1 (5-GMM + EV, abl.) & 76.6\% (239) & 76.6\% (239) & 75.4\% (49) & 100 & 0 (0.00\%) \\
  & \evnull{} Order-Stat (Stage-2 only) & 73.1\% (228) & 73.1\% (228) & 60.0\% (39) & 100 & 11 (0.55\%) \\
  & \evnull{} Pct.\ $q_{99.5}$ (dilution abl.) & 74.0\% (231) & 74.0\% (231) & 55.4\% (36) & 97 & 12 (0.61\%) \\
  & 4B FullDoc EV & 65.1\% (203) & 65.1\% (203) & 73.8\% (48) & 93 & 0 (0.00\%) \\
  & Latent-LoRA (L0, top-1, $\epsilon{=}10^{-6}$) & 75.3\% (235) & 75.3\% (235) & 87.7\% (57) & 93 & 483 (24.36\%) \\
  & Prefix-GMM ($25\%$, $\epsilon{=}10^{-6}$, abl.) & 87.2\% (272) & 87.2\% (272) & 10.8\% (7) & 6 & 0 (0.00\%) \\
\addlinespace[0.4pt]
\multirow{7}{*}{\shortstack[l]{$K{=}150$\\($N{=}508$)}}
  & \cellcolor{TealBg}\textbf{\nullslot{} Pure-1C ($\alpha{=}0.05$, Default)} & \cellcolor{TealBg}55.5\% (282) & \cellcolor{TealBg}67.3\% (210) & \cellcolor{TealBg}92.3\% (60) & \cellcolor{TealBg}100 & \cellcolor{TealBg}0 (0.00\%) \\
  & \cellcolor{TealBg}\nullslot{} Pure-1C ($\alpha{=}0.10$) & \cellcolor{TealBg}64.2\% (326) & \cellcolor{TealBg}74.0\% (231) & \cellcolor{TealBg}86.2\% (56) & \cellcolor{TealBg}96 & \cellcolor{TealBg}0 (0.00\%) \\
  & \nullslot{} V1 (5-GMM + EV, abl.) & 67.1\% (341) & 74.0\% (231) & 73.8\% (48) & 100 & 0 (0.00\%) \\
  & \evnull{} Order-Stat (Stage-2 only) & 63.8\% (324) & 68.3\% (213) & 69.2\% (45) & 100 & 9 (0.45\%) \\
  & 4B FullDoc EV & 52.0\% (264) & 57.7\% (180) & 70.8\% (46) & 97 & 1 (0.05\%) \\
  & Latent-LoRA (L0, top-1, $\epsilon{=}10^{-6}$) & 65.7\% (334) & 75.3\% (235) & 80.0\% (52) & 93 & 464 (23.40\%) \\
  & Prefix-GMM ($25\%$, $\epsilon{=}10^{-6}$, abl.) & 80.5\% (409) & 87.8\% (274) & 7.7\% (5) & 6 & 0 (0.00\%) \\
\addlinespace[0.4pt]
\multirow{7}{*}{\shortstack[l]{$K{=}300$ Real\\($N{=}808$)}}
  & \cellcolor{TealBg}\textbf{\nullslot{} Pure-1C ($\alpha{=}0.05$, Default)} & \cellcolor{TealBg}48.0\% (388) & \cellcolor{TealBg}66.3\% (207) & \cellcolor{TealBg}89.2\% (58) & \cellcolor{TealBg}100 & \cellcolor{TealBg}0 (0.00\%) \\
  & \cellcolor{TealBg}\nullslot{} Pure-1C ($\alpha{=}0.10$) & \cellcolor{TealBg}56.8\% (459) & \cellcolor{TealBg}72.4\% (226) & \cellcolor{TealBg}84.6\% (55) & \cellcolor{TealBg}98 & \cellcolor{TealBg}0 (0.00\%) \\
  & \nullslot{} V1 (5-GMM + EV, abl.) & 60.5\% (489) & 72.4\% (226) & 75.4\% (49) & 100 & 0 (0.00\%) \\
  & \evnull{} Order-Stat (Stage-2 only) & 58.8\% (475) & 67.0\% (209) & 67.7\% (44) & 97 & 3 (0.15\%) \\
  & 4B FullDoc EV & 43.3\% (350) & 54.5\% (170) & 66.2\% (43) & 95 & 0 (0.00\%) \\
  & Latent-LoRA (L0, top-1, $\epsilon{=}10^{-6}$) & 55.1\% (445) & 70.8\% (221) & 81.5\% (53) & 95 & 393 (19.82\%) \\
  & Prefix-GMM ($25\%$, $\epsilon{=}10^{-6}$, abl.) & 72.6\% (587) & 84.6\% (264) & 9.2\% (6) & 27 & 0 (0.00\%) \\
\addlinespace[0.4pt]
\multirow{8}{*}{\shortstack[l]{$K{=}1{,}000$\\+700 ($2{,}208$)}}
  & \cellcolor{TealBg}\textbf{\nullslot{} Pure-1C ($\alpha{=}0.05$, Default)} & \cellcolor{TealBg}83.5\% (1,843) & \cellcolor{TealBg}71.5\% (223) & \cellcolor{TealBg}84.6\% (55) & \cellcolor{TealBg}94 & \cellcolor{TealBg}0 (0.00\%) \\
  & \cellcolor{TealBg}\nullslot{} Pure-1C ($\alpha{=}0.10$) & \cellcolor{TealBg}86.3\% (1,906) & \cellcolor{TealBg}76.6\% (239) & \cellcolor{TealBg}76.9\% (50) & \cellcolor{TealBg}89 & \cellcolor{TealBg}0 (0.00\%) \\
  & \nullslot{} V1 (5-GMM + EV, abl.) & 84.4\% (1,863) & 71.2\% (222) & 78.5\% (51) & 93 & 0 (0.00\%) \\
  & \evnull{} Order-Stat (Stage-2 only) & 83.7\% (1,848) & 64.1\% (200) & 69.2\% (45) & 92 & 1 (0.05\%) \\
  & \evnull{} Pct.\ $q_{99.5}$ (dilution abl.) & 91.8\% (2,026) & 76.0\% (237) & 3.1\% (2) & 36 & 98 (4.94\%) \\
  & 4B FullDoc EV & 62.4\% (1,377) & 47.4\% (148) & 69.2\% (45) & 37 & 0 (0.00\%) \\
  & Latent-LoRA (L0, top-1, $\epsilon{=}10^{-6}$) & 83.8\% (1,850) & 74.0\% (231) & 76.9\% (50) & 17 & 546 (27.53\%) \\
  & Prefix-GMM ($25\%$, $\epsilon{=}10^{-6}$, abl.) & 89.3\% (1,971) & 85.6\% (267) & 9.2\% (6) & 0 & 0 (0.00\%) \\
\midrule
\multicolumn{7}{@{}l}{\textbf{\color{Navy}(B) Qwen3-30B-A3B-Instruct-2507 (Sparse MoE)}} \\
\midrule
\multirow{8}{*}{\shortstack[l]{$K{=}52$\\($N{=}312$)}}
  & \cellcolor{TealBg}\textbf{\nullslot{} Pure-1C ($\alpha{=}0.05$, Default)} & \cellcolor{TealBg}67.6\% (211) & \cellcolor{TealBg}67.6\% (211) & \cellcolor{TealBg}93.8\% (61) & \cellcolor{TealBg}100 & \cellcolor{TealBg}0 (0.00\%) \\
  & \cellcolor{TealBg}\nullslot{} Pure-1C ($\alpha{=}0.10$) & \cellcolor{TealBg}76.3\% (238) & \cellcolor{TealBg}76.3\% (238) & \cellcolor{TealBg}89.2\% (58) & \cellcolor{TealBg}99 & \cellcolor{TealBg}0 (0.00\%) \\
  & \nullslot{} V1 (5-GMM + EV, abl.) & 79.2\% (247) & 79.2\% (247) & 75.4\% (49) & 98 & 0 (0.00\%) \\
  & \evnull{} Order-Stat (Stage-2 only) & 75.3\% (235) & 75.3\% (235) & 61.5\% (40) & 96 & 5 (0.25\%) \\
  & \evnull{} Pct.\ $q_{99.5}$ (dilution abl.) & 77.2\% (241) & 77.2\% (241) & 53.8\% (35) & 95 & 12 (0.61\%) \\
  & 4B FullDoc EV & 65.1\% (203) & 65.1\% (203) & 73.8\% (48) & 93 & 0 (0.00\%) \\
  & Latent-LoRA (L0, top-1, $\epsilon{=}10^{-6}$) & 70.5\% (220) & 70.5\% (220) & 96.9\% (63) & 93 & 782 (39.44\%) \\
  & Prefix-GMM ($25\%$, $\epsilon{=}10^{-6}$, abl.) & 89.1\% (278) & 89.1\% (278) & 18.5\% (12) & 40 & 0 (0.00\%) \\
\addlinespace[0.4pt]
\multirow{7}{*}{\shortstack[l]{$K{=}150$\\($N{=}508$)}}
  & \cellcolor{TealBg}\textbf{\nullslot{} Pure-1C ($\alpha{=}0.05$, Default)} & \cellcolor{TealBg}63.4\% (322) & \cellcolor{TealBg}70.2\% (219) & \cellcolor{TealBg}93.8\% (61) & \cellcolor{TealBg}100 & \cellcolor{TealBg}0 (0.00\%) \\
  & \cellcolor{TealBg}\nullslot{} Pure-1C ($\alpha{=}0.10$) & \cellcolor{TealBg}71.5\% (363) & \cellcolor{TealBg}76.6\% (239) & \cellcolor{TealBg}89.2\% (58) & \cellcolor{TealBg}99 & \cellcolor{TealBg}0 (0.00\%) \\
  & \nullslot{} V1 (5-GMM + EV, abl.) & 70.1\% (356) & 75.0\% (234) & 75.4\% (49) & 98 & 0 (0.00\%) \\
  & \evnull{} Order-Stat (Stage-2 only) & 69.5\% (353) & 70.5\% (220) & 58.5\% (38) & 97 & 6 (0.30\%) \\
  & 4B FullDoc EV & 54.7\% (278) & 57.7\% (180) & 70.8\% (46) & 97 & 1 (0.05\%) \\
  & Latent-LoRA (L0, top-1, $\epsilon{=}10^{-6}$) & 71.1\% (361) & 72.4\% (226) & 93.8\% (61) & 93 & 829 (41.81\%) \\
  & Prefix-GMM ($25\%$, $\epsilon{=}10^{-6}$, abl.) & 83.1\% (422) & 88.5\% (276) & 16.9\% (11) & 51 & 0 (0.00\%) \\
\addlinespace[0.4pt]
\multirow{7}{*}{\shortstack[l]{$K{=}300$ Real\\($N{=}808$)}}
  & \cellcolor{TealBg}\textbf{\nullslot{} Pure-1C ($\alpha{=}0.05$, Default)} & \cellcolor{TealBg}56.4\% (456) & \cellcolor{TealBg}66.0\% (206) & \cellcolor{TealBg}90.8\% (59) & \cellcolor{TealBg}100 & \cellcolor{TealBg}0 (0.00\%) \\
  & \cellcolor{TealBg}\nullslot{} Pure-1C ($\alpha{=}0.10$) & \cellcolor{TealBg}66.2\% (535) & \cellcolor{TealBg}72.4\% (226) & \cellcolor{TealBg}84.6\% (55) & \cellcolor{TealBg}98 & \cellcolor{TealBg}0 (0.00\%) \\
  & \nullslot{} V1 (5-GMM + EV, abl.) & 63.2\% (511) & 71.5\% (223) & 76.9\% (50) & 100 & 0 (0.00\%) \\
  & \evnull{} Order-Stat (Stage-2 only) & 65.0\% (525) & 67.0\% (209) & 64.6\% (42) & 96 & 3 (0.15\%) \\
  & 4B FullDoc EV & 48.4\% (391) & 54.5\% (170) & 66.2\% (43) & 95 & 0 (0.00\%) \\
  & Latent-LoRA (L0, top-1, $\epsilon{=}10^{-6}$) & 65.1\% (526) & 69.9\% (218) & 92.3\% (60) & 93 & 826 (41.65\%) \\
  & Prefix-GMM ($25\%$, $\epsilon{=}10^{-6}$, abl.) & 79.3\% (641) & 87.5\% (273) & 18.5\% (12) & 62 & 0 (0.00\%) \\
\addlinespace[0.4pt]
\multirow{8}{*}{\shortstack[l]{$K{=}1{,}000$\\+700 ($2{,}208$)}}
  & \cellcolor{TealBg}\textbf{\nullslot{} Pure-1C ($\alpha{=}0.05$, Default)} & \cellcolor{TealBg}85.9\% (1,896) & \cellcolor{TealBg}72.8\% (227) & \cellcolor{TealBg}84.6\% (55) & \cellcolor{TealBg}94 & \cellcolor{TealBg}0 (0.00\%) \\
  & \cellcolor{TealBg}\nullslot{} Pure-1C ($\alpha{=}0.10$) & \cellcolor{TealBg}89.8\% (1,983) & \cellcolor{TealBg}78.2\% (244) & \cellcolor{TealBg}80.0\% (52) & \cellcolor{TealBg}90 & \cellcolor{TealBg}0 (0.00\%) \\
  & \nullslot{} V1 (5-GMM + EV, abl.) & 85.4\% (1,886) & 70.8\% (221) & 80.0\% (52) & 98 & 0 (0.00\%) \\
  & \evnull{} Order-Stat (Stage-2 only) & 85.8\% (1,895) & 65.4\% (204) & 70.8\% (46) & 97 & 1 (0.05\%) \\
  & \evnull{} Pct.\ $q_{99.5}$ (dilution abl.) & 94.5\% (2,087) & 81.1\% (253) & 9.2\% (6) & 48 & 148 (7.46\%) \\
  & 4B FullDoc EV & 63.9\% (1,412) & 47.4\% (148) & 69.2\% (45) & 37 & 0 (0.00\%) \\
  & Latent-LoRA (L0, top-1, $\epsilon{=}10^{-6}$) & 86.6\% (1,912) & 69.2\% (216) & 92.3\% (60) & 26 & 887 (44.73\%) \\
  & Prefix-GMM ($25\%$, $\epsilon{=}10^{-6}$, abl.) & 92.2\% (2,035) & 88.8\% (277) & 18.5\% (12) & 0 & 0 (0.00\%) \\
\bottomrule
\end{tabular}%
}
\vspace{2pt}
\parbox{\textwidth}{\scriptsize \textit{Note.} For Pure-1C ($\alpha{=}0.05$), additional out-of-catalog abstention on \textsc{HO-RealUnm} reaches $480/496$ ($96.8\%$, Dense) and $463/496$ ($93.4\%$, MoE) at $K{=}52$, and $287/300$ ($95.7\%$) / $280/300$ ($93.3\%$) at $K{=}150$. On \textsc{HO-DevOps72}, abstention is $70$--$72/72$ across all scales. On \textsc{HO-PB200}, it reaches $198$--$200/200$ for $K{\le}300$ and $165/200$ ($82.5\%$) / $169/200$ ($84.5\%$) at $K{=}1{,}000$ (vs.\ $34/200$ and $47/200$ for V1).}
\end{table}

\paragraph{Catalog Scaling ($K{=}52 \to 1{,}000$).}
Across all four scales and both backbones ($26{,}024$ cumulative public evaluations across $1{,}983$ $7$-Bench and $1{,}270$ \textsc{HO-Pub1270} prompts per backbone and scale, with overlapping \textsc{Pub905} audited separately), \textbf{\nullslot{} (Pure-1C, $\alpha{=}0.05$)} triggers strictly $0/1{,}983$ $7$-Bench, $0/905$ \textsc{Pub905}, and $0/1{,}270$ \textsc{HO-Pub1270} leaks while preserving high recall and near-OOD rejection. At $K{=}1{,}000$, default Pure-1C reaches $71.5\%$ (Dense) and $72.8\%$ (MoE) \textsc{Core-52} exact routing ($83.5\%$ and $85.9\%$ Full-$K$), surpassing calibrated $4\text{B}$ FullDoc EV by $+24.0$/$+25.3\pp$ ($+75$/$+79$ of $312$) on \textsc{Core-52} and $+57\pp$ on \textsc{Sis100} ($94\%$ vs.\ $37\%$) while maintaining $84.6\%$ ($55/65$) \textsc{Unm65} abstention (vs.\ $69.2\%$ for $4\text{B}$ and $78.5$--$80.0\%$ for V1). Shifting $\alpha$ to $0.10$ lifts $K{=}1{,}000$ \textsc{Core-52} to $76.6\%$/$78.2\%$ and Full-$K$ to $86.3\%$/$89.8\%$ at zero public leaks. By contrast, Layer-$0$ \textsc{Latent-LoRA} leaks $19.8$--$44.7\%$ of $7$-Bench traffic, standalone \textsc{Prefix-GMM} collapses on near-OOD lookalikes ($0/100$ \textsc{Sis100}), and percentage-quantile \evnull{} (\code{Pct.\ q99.5}) suffers severe threshold dilution at $K{=}1{,}000$ ($98$--$148$ leaks, $3.1$--$9.2\%$ \textsc{Unm65}).

\paragraph{Cross-Generator Generalization and Paired Capability Retirement.}
\label{sec:paired_audit}
To test whether the exact same query selected when its target skill is mounted cleanly abstains once that target is removed beside $11$--$15$ surviving same-repository siblings, Table~\ref{tab:paired_unmount} runs a frozen paired leave-one-target-out audit across \textsc{HO-Pos312 (G4)} and \textsc{HO-Pos-Blind312 (DS)} at $K{=}52$ and $K{=}1{,}000$ under pre-nomination masking ($\mathcal{M}'{=}\mathcal{M}\setminus\{k^*\}$, zero refitting).

\begin{table}[ht!]
\centering
\caption{\textbf{Frozen paired leave-one-target-out mount/unmount audit on \textsc{HO-Pos312 (G4)} and cross-generator confirmation \textsc{HO-Pos-Blind312 (DS)} (uniform denominator $312$, zero refitting, frozen weights and thresholds).} Every skill sits beside $11$--$15$ mounted siblings from the same repository. Reports Mounted Hit / Unmounted Abstention / Paired Success ($/312$).}
\label{tab:paired_unmount}
\scriptsize
\renewcommand{\arraystretch}{0.84}
\setlength{\tabcolsep}{2.4pt}
\resizebox{\textwidth}{!}{%
\begin{tabular}{@{}llrrrrrr@{}}
\toprule
\textbf{Scale} & \textbf{Router (Frozen)} & \multicolumn{3}{c}{\textbf{Qwen3.5-27B (Dense): M / U / Pair}} & \multicolumn{3}{c}{\textbf{Qwen3-30B-A3B (MoE): M / U / Pair}} \\
\cmidrule(lr){3-5}\cmidrule(lr){6-8}
 & & \textbf{HO-Pos312 (G4)} & \textbf{Blind312 (DS)} & \textbf{DS Pair\%} & \textbf{HO-Pos312 (G4)} & \textbf{Blind312 (DS)} & \textbf{DS Pair\%} \\
\midrule
\multirow{6}{*}{$K{=}52$}
  & \cellcolor{TealBg}\textbf{\nullslot{} Pure-1C ($\alpha{=}0.05$, Def.)} & \cellcolor{TealBg}164 / 297 / 160 (51.3\%) & \cellcolor{TealBg}200 / 297 / 199 & \cellcolor{TealBg}\textbf{63.8\%} & \cellcolor{TealBg}178 / 293 / 172 (55.1\%) & \cellcolor{TealBg}218 / 296 / 213 & \cellcolor{TealBg}\textbf{68.3\%} \\
  & \cellcolor{TealBg}\nullslot{} Pure-1C ($\alpha{=}0.10$) & \cellcolor{TealBg}216 / 275 / \textbf{199 (63.8\%)} & \cellcolor{TealBg}241 / 272 / \textbf{224} & \cellcolor{TealBg}\textbf{71.8\%} & \cellcolor{TealBg}211 / 278 / \textbf{195 (62.5\%)} & \cellcolor{TealBg}243 / 277 / \textbf{224} & \cellcolor{TealBg}\textbf{71.8\%} \\
  & \nullslot{} V1 (5-GMM + EV) & 185 / 254 / 141 (45.2\%) & 229 / 235 / 168 & 53.8\% & 193 / 261 / 152 (48.7\%) & 228 / 239 / 172 & 55.1\% \\
  & \evnull{} Order-Stat (Stage-2) & 169 / 249 / 135 (43.3\%) & 206 / 225 / 158 & 50.6\% & 169 / 259 / 145 (46.5\%) & 205 / 228 / 155 & 49.7\% \\
  & $4\text{B}$ FullDoc EV & 172 / 238 / 123 (39.4\%) & 197 / 228 / 142 & 45.5\% & 172 / 238 / 123 (39.4\%) & 197 / 228 / 142 & 45.5\% \\
  & \textsc{Prefix-GMM} ($\epsilon{=}10^{-6}$, no Stage~2) & 279 / 2 / 0 (0.0\%) & 293 / 1 / 1 & 0.3\% & 284 / 4 / 3 (1.0\%) & 291 / 0 / 0 & 0.0\% \\
\midrule
\multirow{9}{*}{$K{=}1{,}000$}
  & \cellcolor{TealBg}\textbf{\nullslot{} Pure-1C ($\alpha{=}0.05$, Def.)} & \cellcolor{TealBg}207 / 283 / \textbf{193 (61.9\%)} & \cellcolor{TealBg}230 / 275 / \textbf{216} & \cellcolor{TealBg}\textbf{69.2\%} & \cellcolor{TealBg}201 / 283 / \textbf{190 (60.9\%)} & \cellcolor{TealBg}234 / 277 / \textbf{221} & \cellcolor{TealBg}\textbf{70.8\%} \\
  & \cellcolor{TealBg}\nullslot{} Pure-1C ($\alpha{=}0.10$) & \cellcolor{TealBg}235 / 254 / \textbf{201 (64.4\%)} & \cellcolor{TealBg}261 / 239 / 209 & \cellcolor{TealBg}67.0\% & \cellcolor{TealBg}227 / 262 / \textbf{201 (64.4\%)} & \cellcolor{TealBg}251 / 256 / 219 & \cellcolor{TealBg}70.2\% \\
  & 1C Linear $\Delta\ell/D$ (matched) & 188 / 295 / 181 (58.0\%) & 217 / 286 / 207 & 66.3\% & 178 / 299 / 171 (54.8\%) & 211 / 291 / 204 & 65.4\% \\
  & 1C NN-Ratio $d_2/d_1$ (matched) & 167 / 300 / 163 (52.2\%) & 197 / 294 / 189 & 60.6\% & 154 / 303 / 150 (48.1\%) & 183 / 295 / 177 & 56.7\% \\
  & 1C Raw-LDA $\Delta\ell$ (matched) & 162 / 300 / 158 (50.6\%) & 195 / 293 / 189 & 60.6\% & 152 / 303 / 149 (47.8\%) & 185 / 295 / 180 & 57.7\% \\
  & \nullslot{} V1 (5-GMM + EV) & 142 / 273 / 115 (36.9\%) & 184 / 245 / 136 & 43.6\% & 141 / 275 / 116 (37.2\%) & 188 / 253 / 147 & 47.1\% \\
  & \evnull{} Order-Stat (Stage-2) & 125 / 264 / 101 (32.4\%) & 158 / 231 / 119 & 38.1\% & 129 / 265 / 104 (33.3\%) & 161 / 237 / 124 & 39.7\% \\
  & $4\text{B}$ FullDoc EV & 114 / 256 / 88 (28.2\%) & 127 / 243 / 92 & 29.5\% & 114 / 256 / 88 (28.2\%) & 127 / 243 / 92 & 29.5\% \\
  & \textsc{Prefix-GMM} ($\epsilon{=}10^{-6}$, no Stage~2) & 275 / 2 / 0 (0.0\%) & 289 / 2 / 2 & 0.6\% & 272 / 4 / 2 (0.6\%) & 291 / 0 / 0 & 0.0\% \\
\bottomrule
\end{tabular}%
}
\vspace{2pt}
\parbox{\textwidth}{\scriptsize \textit{Note.} At $K{=}1{,}000$, Pure-1C ($\alpha{=}0.05$) conditional unmount abstention among mounted hits is $93.2\%$ ($193/207$, G4) and $93.9\%$ ($216/230$, DS) on Dense, and $94.5\%$ ($190/201$, G4) and $94.4\%$ ($221/234$, DS) on MoE. On shared mounted hits ($S_{\text{common}}$) vs.\ V1 at $K{=}1{,}000$, Dense abstention is $149$ vs.\ $125/160$ on DS ($+15.00\pp$, $p{=}0.0016$) and $114$ vs.\ $107/124$ on G4 ($+5.65\pp$, $p{=}0.242$), while MoE reaches $158$ vs.\ $139/170$ on DS ($+11.18\pp$, $p{=}0.0127$) and $114$ vs.\ $105/123$ on G4 ($+7.32\pp$, $p{=}0.170$). $4\text{B}$ FullDoc EV uses the unified \code{max\_length=2048} encoding ($88$/$92$ paired at $K{=}1{,}000$, whereas an earlier \code{max\_length=4096} G4 run scored $81/312$).}
\end{table}

At $K{=}1{,}000$, default \textbf{Pure-1C ($\alpha{=}0.05$)} achieves $61.9\%$/$60.9\%$ paired success on \textsc{HO-Pos312 (G4)} and $69.2\%$/$70.8\%$ on \textsc{HO-Pos-Blind312 (DS)}, more than doubling $4\text{B}$ FullDoc EV ($28.2\%$/$29.5\%$) and improving over \nullslot{} V1 by $+23.7$--$25.6\pp$ ($p{=}0.0001$ across all four cells). Conditioned on mounted hits, $93.2$--$94.5\%$ of queries abstain cleanly upon target removal (vs.\ $73.9$--$82.3\%$ for V1 and $<1\%$ for \textsc{Prefix-GMM}). On shared mounted hits ($S_{\text{common}}$) against V1, Pure-1C significantly reduces neighbor hijacking on \textsc{HO-Pos-Blind312} ($+15.00\pp$ with $p{=}0.0016$ on Dense, and $+11.18\pp$ with $p{=}0.0127$ on MoE), while G4 gains remain positive at $p{=}0.242$ and $p{=}0.170$. We use pre-nomination masking here rather than \emph{post-nomination tombstones}, which keep retired prototypes as inactive markers during nomination. Tombstone masking trivially makes paired success equal mounted recall even for near-OOD-blind Stage-1-only routing, jumping from $0$--$2$ to $275$--$277/312$ on G4 and $289/312$ on DS for Pure-1C Stage-1 Only in Appendix Table~\ref{tab:app_paired_tombstone} while still failing \textsc{Unm65}/\textsc{Sis100}. By contrast, pre-nomination masking confirms that the surviving catalog independently rejects queries whose target is gone (tombstone comparisons and per-repository breakdowns appear in Appendix~\ref{app:paired_unmount}).

\FloatBarrier
\subsubsection{Dynamic Capability Management and Hot-Swapping}
\label{sec:conflict}

\begin{figure}[t]
\centering
\resizebox{\textwidth}{!}{%
\begin{tikzpicture}[
    font=\rmfamily,
    sarr/.style={-{Stealth[length=1.8mm,width=1.25mm]}, line width=0.85pt, draw=SlateInk!85}
]

% =========================================================================
% TOP ROW: 6-Stage Executable Lifecycle Timeline (Pure-1C, K=52 -> 300 -> 270 -> 273 -> 300)
% Total width: 0.00 .. 18.80 cm; y: 4.55 .. 7.55 cm
% =========================================================================
\node[anchor=west, font=\rmfamily\footnotesize\bfseries, text=Navy] at (0.00, 7.36)
    {(a) Six-Stage Pure-1C Lifecycle Across $300$ Real Cartridges ($\alpha{=}0.05$, Table~\ref{tab:lifecycle_300})};
\node[anchor=east, font=\rmfamily\tiny, text=Slate] at (18.80, 7.36)
    {Frozen backbone $f_{\Theta}$ throughout};

% Subtle Vox newsprint backdrop behind the 6 stage cards (matches Fig. 1!)
\fill[pattern={Dots[angle=45, distance=4.4pt, radius=0.28pt]}, pattern color=Navy!6, rounded corners=4pt]
    (-0.14, 4.80) rectangle (18.94, 7.16);

% 6 Stage Cards (Fig. 1 high-acuity editorial style + Vox halftone header texture)
\newcommand{\stagecard}[8]{%
    \pgfmathsetmacro{\xL}{#1*3.21}%
    \pgfmathsetmacro{\xR}{\xL + 2.74}%
    \pgfmathsetmacro{\xM}{\xL + 1.37}%
    \begin{scope}%
        \clip[rounded corners=3.6pt] (\xL, 4.92) rectangle (\xR, 7.04);%
        \fill[white] (\xL, 4.92) rectangle (\xR, 7.04);%
        \fill[#4] (\xL, 6.52) rectangle (\xR, 7.04);%
        \fill[pattern={Dots[angle=45, distance=2.9pt, radius=0.28pt]}, pattern color=#3!10] (\xL, 6.52) rectangle (\xR, 7.04);%
        \fill[#3] (\xL, 6.96) rectangle (\xR, 7.04);%
        \draw[#3!32, line width=0.45pt] (\xL, 6.52) -- (\xR, 6.52);%
    \end{scope}%
    \draw[draw=#3, line width=0.72pt, rounded corners=3.6pt] (\xL, 4.92) rectangle (\xR, 7.04);%
    \node[anchor=center, font=\rmfamily\scriptsize\bfseries, text=#3] at (\xM, 6.75) {#2};%
    \node[anchor=center, font=\rmfamily\scriptsize\bfseries, text=SlateInk] at (\xM, 6.18) {#5};%
    \node[anchor=center, font=\rmfamily\tiny, text=Slate] at (\xM, 5.68) {#6};%
    \node[anchor=center, font=\rmfamily\tiny, text=#3] at (\xM, 5.22) {#7};%
    \ifnum#8=1 \draw[sarr] (\xR+0.04, 5.98) -- (\xR+0.43, 5.98); \fi%
}
\stagecard{0}{S1: Install}{Navy}{LightBg}{$K{=}52$ Core}{Fit: 13.9 / 1.7\,s}{Leaks: 0/0/0}{1}
\stagecard{1}{S2: Expand}{Navy}{LightBg}{$K{=}150$ (+98)}{Fit: 19.4 / 2.4\,s}{MoE leaks: 2/1/0}{1}
\stagecard{2}{S3: Expand}{Teal}{TealBg}{$K{=}300$ All Live}{All-300: 35.8/34.1\%}{Leaks: 0/0/0}{1}
\stagecard{3}{S4: Remove $-$30}{Coral}{CoralBg}{$K{=}270$ Active}{S4A Mask: 0.02\,ms}{S4B Refit: 24.5/4.3\,s}{1}
\stagecard{4}{S5: 3-Slot Swap}{Amber}{AmberBg}{$K{=}273$ ($v_1{\to}v_2$)}{In-place overwrite}{\textbf{0/708} drift}{1}
\stagecard{5}{S6: Restore}{Teal}{TealBg}{$K{=}300$ Exact}{Drop 3 + Reinst.\ 30}{\textbf{808/808} vs.\ S3}{0}

% Subtle deterministic restoration loopback arc from S3 bottom to S6 bottom!
\draw[Teal!85!black, densely dashed, line width=0.75pt, -{Stealth[length=1.6mm,width=1.1mm]}]
    (7.79, 4.92) -- (7.79, 4.66) -- (17.42, 4.66) -- (17.42, 4.92);
\node[fill=white, inner xsep=4pt, font=\rmfamily\tiny\bfseries, text=Teal!95!black] at (12.60, 4.66)
    {Exact deterministic restoration: 808/808 identical routing \& checkpoint scores (S6 $=$ S3)};

% =========================================================================
% BOTTOM LEFT (b): Surviving-Skill Routing Drift (/708 Surviving Queries)
% x: 0.00 .. 8.75, y: 0.00 .. 4.10
% =========================================================================
\begin{scope}[xshift=0cm, yshift=0cm]
\node[anchor=west, font=\rmfamily\small\bfseries, text=Navy] at (0.00, 4.02)
    {(b) Surviving-Skill Routing Drift ($/708$ Queries, $\downarrow$)};

% Axes: y from 0 to 130 -> 0 to 3.25 cm (scale 0.025 cm per count)
\fill[pattern={Dots[angle=45, distance=4.4pt, radius=0.28pt]}, pattern color=Navy!6] (0.55, 0.35) rectangle (8.55, 3.65);
\draw[draw=SlateInk, line width=0.68pt] (0.55, 0.35) -- (8.55, 0.35);
\draw[draw=SlateInk, line width=0.68pt] (0.55, 0.35) -- (0.55, 3.65);
\foreach \y in {0,30,60,90,120}{
    \pgfmathsetmacro{\yc}{0.35 + \y*0.025}
    \draw[draw=RuleGray!60, line width=0.35pt] (0.55, \yc) -- (8.55, \yc);
    \node[anchor=east, font=\rmfamily\tiny, text=Slate] at (0.48, \yc) {\y};
}
\node[rotate=90, anchor=south, font=\rmfamily\tiny\bfseries, text=Navy] at (-0.02, 2.00) {Drifted Queries (/708)};

% 4 groups: 5-GMM Refit (59, 117), Pure-1C Refit (24, 28), Pure-1C Mask (11, 15), Pure-1C Swap (0, 0)
\foreach \g/\glbl/\dval/\mval/\isbase in {
    0/{5-GMM Refit\\(S4B abl.)}/59/117/1,
    1/{Pure-1C Refit\\(S4B, $K{=}270$)}/24/28/0,
    2/{Pure-1C Mask\\(S4A, 0.02\,ms)}/11/15/0,
    3/{Pure-1C Swap\\(S5, fixed $r_5$)}/0/0/0
}{
    \pgfmathsetmacro{\gx}{1.52 + \g*1.98}
    \pgfmathsetmacro{\dh}{\dval*0.025}
    \pgfmathsetmacro{\mh}{\mval*0.025}
    \ifnum\isbase=1
        \fill[Coral!85, draw=Coral, line width=0.45pt] (\gx-0.56, 0.35) rectangle (\gx-0.05, 0.35+\dh);
        \fill[Amber!82, draw=Amber, line width=0.45pt] (\gx+0.05, 0.35) rectangle (\gx+0.56, 0.35+\mh);
        \node[anchor=south, font=\rmfamily\tiny\bfseries, text=Coral] at (\gx-0.305, 0.35+\dh+0.03) {\dval};
        \node[anchor=south, font=\rmfamily\tiny\bfseries, text=Amber] at (\gx+0.305, 0.35+\mh+0.03) {\mval};
    \else
        \ifnum\dval=0
            \fill[Navy] (\gx-0.56, 0.35) rectangle (\gx-0.05, 0.41);
            \fill[Teal] (\gx+0.05, 0.35) rectangle (\gx+0.56, 0.41);
            \node[anchor=south, font=\rmfamily\tiny\bfseries, text=Teal] at (\gx, 0.48) {0 / 708};
        \else
            \fill[Navy!90, draw=SlateInk, line width=0.45pt] (\gx-0.56, 0.35) rectangle (\gx-0.05, 0.35+\dh);
            \fill[Teal!92, draw=SlateInk, line width=0.45pt] (\gx+0.05, 0.35) rectangle (\gx+0.56, 0.35+\mh);
            \node[anchor=south, font=\rmfamily\tiny\bfseries, text=Navy] at (\gx-0.305, 0.35+\dh+0.03) {\dval};
            \node[anchor=south, font=\rmfamily\tiny\bfseries, text=Teal] at (\gx+0.305, 0.35+\mh+0.03) {\mval};
        \fi
    \fi
    \node[anchor=north, font=\rmfamily\tiny\bfseries, text=Navy, align=center] at (\gx, 0.28) {\glbl};
}

% Highlight reduction callout over Pure-1C Refit
\draw[->, draw=Teal!90!black, line width=0.85pt] (2.15, 2.70) -- (3.55, 1.50);
\node[fill=TealBg, draw=Teal!65, rounded corners=2pt, inner sep=2pt, font=\rmfamily\tiny\bfseries, text=Teal!95!black, align=center] at (4.55, 2.52)
    {$2.5\times\downarrow$ Dense (3.4\%)\\[-1pt]$4.2\times\downarrow$ MoE (4.0\%)};

% Compact Legend top-right (synced: Dense=Prussian Blue, MoE=Deep Pine Green!)
\draw[fill=white, draw=SlateInk!35, line width=0.5pt, rounded corners=2pt] (4.42, 3.04) rectangle (8.72, 3.60);
\fill[Navy!90] (4.54, 3.38) rectangle (4.76, 3.52);
\node[anchor=west, font=\rmfamily\tiny\bfseries, text=Navy] at (4.81, 3.45) {Dense 27B};
\fill[Teal!92] (6.68, 3.38) rectangle (6.90, 3.52);
\node[anchor=west, font=\rmfamily\tiny\bfseries, text=Teal] at (6.95, 3.45) {MoE 30B};
\fill[Coral!85] (4.54, 3.12) rectangle (4.76, 3.26);
\node[anchor=west, font=\rmfamily\tiny, text=Coral] at (4.81, 3.19) {5-GMM Dense};
\fill[Amber!82] (6.68, 3.12) rectangle (6.90, 3.26);
\node[anchor=west, font=\rmfamily\tiny, text=Amber] at (6.95, 3.19) {5-GMM MoE};
\end{scope}

% =========================================================================
% BOTTOM RIGHT (c): Resident Bank VRAM & Active Catalog Across Stages S1->S6
% x: 9.55 .. 18.80, y: 0.00 .. 4.10
% =========================================================================
\begin{scope}[xshift=9.55cm, yshift=0cm]
\node[anchor=west, font=\rmfamily\small\bfseries, text=Navy] at (0.00, 4.02)
    {(c) Resident Bank VRAM (MiB) vs.\ Active Catalog ($K$)};

% Axes: y from 0 to 10000 MiB -> 0.35 to 3.65 cm (scale 3.30 / 10000 = 0.00033 cm/MiB)
% Gives crisp headroom above 7,950 MiB (y=2.97) for the S4A Mask annotation!
\fill[pattern={Dots[angle=45, distance=4.4pt, radius=0.28pt]}, pattern color=Navy!6] (0.72, 0.35) rectangle (9.18, 3.66);
\draw[draw=SlateInk, line width=0.68pt] (0.72, 0.35) -- (9.18, 0.35);
\draw[draw=SlateInk, line width=0.68pt] (0.72, 0.35) -- (0.72, 3.68);
\foreach \y/\ylbl in {0/0, 2000/{2k}, 4000/{4k}, 6000/{6k}, 8000/{8k}}{
    \pgfmathsetmacro{\yc}{0.35 + \y*0.00033}
    \draw[draw=RuleGray!60, line width=0.35pt] (0.72, \yc) -- (9.18, \yc);
    \node[anchor=east, font=\rmfamily\tiny, text=Slate] at (0.65, \yc) {\ylbl};
}
\node[rotate=90, anchor=south, font=\rmfamily\tiny\bfseries, text=Navy] at (0.05, 2.00) {Resident Bank MiB};

% Shade S4A Mask column + Burgundy Vox halftone stipple!
\fill[CoralBg!75] (4.48, 0.36) rectangle (5.56, 3.66);
\fill[pattern={Dots[angle=45, distance=2.9pt, radius=0.30pt]}, pattern color=Coral!15] (4.48, 0.36) rectangle (5.56, 3.66);
\node[anchor=north, font=\rmfamily\tiny\bfseries, text=Coral!90!black, align=center] at (5.02, 3.64) {S4A Mask:\\[-1pt]270 act / 300 res};

% Shade S6 Restore column + Deep Pine Vox halftone stipple!
\fill[TealBg!75] (8.34, 0.36) rectangle (9.16, 3.66);
\fill[pattern={Dots[angle=45, distance=2.9pt, radius=0.30pt]}, pattern color=Teal!14] (8.34, 0.36) rectangle (9.16, 3.66);

% X ticks
\foreach \idx/\xlbl in {0/{S1\\(52)}, 1/{S2\\(150)}, 2/{S3\\(300)}, 3/{S4A\\(270$^*$)}, 4/{S4B\\(270)}, 5/{S5\\(273)}, 6/{S6\\(300)}}{
    \pgfmathsetmacro{\xc}{1.24 + \idx*1.26}
    \draw[draw=RuleGray!45, dashed, line width=0.3pt] (\xc, 0.35) -- (\xc, 3.55);
    \node[anchor=north, font=\rmfamily\tiny\bfseries, text=Navy, align=center] at (\xc, 0.28) {\xlbl};
}

% MoE Sim Q8 bf16 line (Deep Pine Green squares — synced with Fig. 4a MoE!): 1378, 3975, 7950, 7950 (S4A!), 7155 (S4B!), 7235 (S5), 7950 (S6)
\draw[Teal, line width=1.45pt]
    (1.24, {0.35+1378*0.00033}) -- (2.50, {0.35+3975*0.00033}) -- (3.76, {0.35+7950*0.00033})
    -- (5.02, {0.35+7950*0.00033}) -- (6.28, {0.35+7155*0.00033}) -- (7.54, {0.35+7235*0.00033})
    -- (8.80, {0.35+7950*0.00033});
\foreach \i/\v in {0/1378, 1/3975, 2/7950, 3/7950, 4/7155, 5/7235, 6/7950}{
    \pgfmathsetmacro{\xc}{1.24 + \i*1.26}
    \pgfmathsetmacro{\yc}{0.35 + \v*0.00033}
    \fill[Teal, draw=white, line width=0.5pt] (\xc-0.065, \yc-0.065) rectangle (\xc+0.065, \yc+0.065);
}
\node[anchor=north west, font=\rmfamily\tiny\bfseries, text=Teal] at (3.80, {0.35+7950*0.00033-0.06}) {7,950};
\node[anchor=north, font=\rmfamily\tiny, text=Teal] at (6.28, {0.35+7155*0.00033-0.09}) {7,155};
\node[anchor=south, font=\rmfamily\tiny\bfseries, text=Teal] at (8.75, {0.35+7950*0.00033+0.08}) {7,950};

% Dense Phys INT8 line (Prussian Blue circles — synced with Fig. 4a Dense!): 858, 2475, 4951, 4951 (S4A!), 4456 (S4B!), 4505 (S5), 4951 (S6)
\draw[Navy, line width=1.45pt]
    (1.24, {0.35+858*0.00033}) -- (2.50, {0.35+2475*0.00033}) -- (3.76, {0.35+4951*0.00033})
    -- (5.02, {0.35+4951*0.00033}) -- (6.28, {0.35+4456*0.00033}) -- (7.54, {0.35+4505*0.00033})
    -- (8.80, {0.35+4951*0.00033});
\foreach \i/\v in {0/858, 1/2475, 2/4951, 3/4951, 4/4456, 5/4505, 6/4951}{
    \pgfmathsetmacro{\xc}{1.24 + \i*1.26}
    \pgfmathsetmacro{\yc}{0.35 + \v*0.00033}
    \fill[Navy, draw=white, line width=0.5pt] (\xc, \yc) circle (2.5pt);
}
\node[anchor=north, font=\rmfamily\tiny\bfseries, text=Navy] at (3.76, {0.35+4951*0.00033-0.09}) {4,951};
% Place 4,456 cleanly ABOVE the S4B dot so the unload arrow below has zero collision!
\node[anchor=south, font=\rmfamily\tiny, text=Navy] at (6.28, {0.35+4456*0.00033+0.08}) {4,456};
\node[anchor=north, font=\rmfamily\tiny\bfseries, text=Navy] at (8.75, {0.35+4951*0.00033-0.09}) {4,951};

% S4B unload callout arrow pointing cleanly to bottom of S4B dot (y = 0.35 + 4456*0.00033 = 1.82)
\draw[->, draw=SlateInk!85, line width=0.7pt] (6.28, 1.24) -- (6.28, 1.72);
\node[fill=LightBg, draw=Navy!55, line width=0.55pt, rounded corners=2pt, inner sep=1.8pt, font=\rmfamily\tiny, text=Navy, align=center] at (6.72, 0.90)
    {S4B unloads 30 slots\\[-1pt]($-$495 / $-$795\,MiB)};

% Compact Legend top-left (synced: MoE=Deep Pine Green, Dense=Prussian Blue!)
\draw[fill=white, draw=SlateInk!35, line width=0.5pt, rounded corners=2pt] (0.80, 2.86) rectangle (3.56, 3.66);
\draw[Teal, line width=1.35pt] (0.90, 3.48) -- (1.22, 3.48);
\node[anchor=west, font=\rmfamily\tiny\bfseries, text=Teal] at (1.27, 3.48) {MoE Sim.\ Q8};
\draw[Navy, line width=1.35pt] (0.90, 3.22) -- (1.22, 3.22);
\node[anchor=west, font=\rmfamily\tiny\bfseries, text=Navy] at (1.27, 3.22) {Dense Phys.\ \code{INT8}};
\node[anchor=west, font=\rmfamily\tiny, text=Slate] at (0.90, 2.98) {$^*$Mask keeps 300 slots};
\end{scope}

\end{tikzpicture}%
}
\vspace{-4pt}
\caption{\textbf{Canonical \nullslot{} (Pure-1C, $\alpha{=}0.05$) six-stage executable lifecycle across $300$ real trained GitHub cartridges (strictly Table~\ref{tab:lifecycle_300} / Appendix Table~\ref{tab:app_lifecycle_300}; separate from Table~\ref{tab:conflict}'s \textsc{NullLeaf-Gen} policy-conflict sweep).} \textbf{(a)}~End-to-end catalog evolution behind a strictly frozen backbone $f_{\Theta}$: scaling from $K{=}52{\to}150{\to}300$ real cartridges, retiring $30$ skills via instant index masking (S4A, $0.02\,\text{ms}$) or closed-form refit (S4B, $24.5$/$4.3\,\text{s}$), performing an in-place $3$-slot policy overwrite at $K{=}273$ with $0/708$ drift (S5), and reinstalling the $30$ retired skills to recover all $808/808$ Stage~3 routing and checkpoint decisions deterministically (S6). \textbf{(b)}~Surviving-skill routing drift across $708$ surviving queries: Pure-1C true refit cuts drift by $2.5\times$ on Dense ($24$ vs.\ $59/708$) and $4.2\times$ on MoE ($28$ vs.\ $117/708$) relative to $5$-component GMM refit, while S4A instant masking drifts only $11$--$15/708$ and S5 in-place overwrite causes $0/708$ drift. \textbf{(c)}~Resident parameter bank VRAM vs.\ active catalog size: S4A masking immediately deactivates $30$ slots ($K{=}270$ active) while retaining all $300$ slots in VRAM ($4{,}951$/$7{,}950\,\text{MiB}$), whereas S4B true refit physically unloads the $30$ cartridges ($-495$/$-795\,\text{MiB}$) before S6 restores the exact Stage~3 state.}
\label{fig:lifecycle_300}
\end{figure}
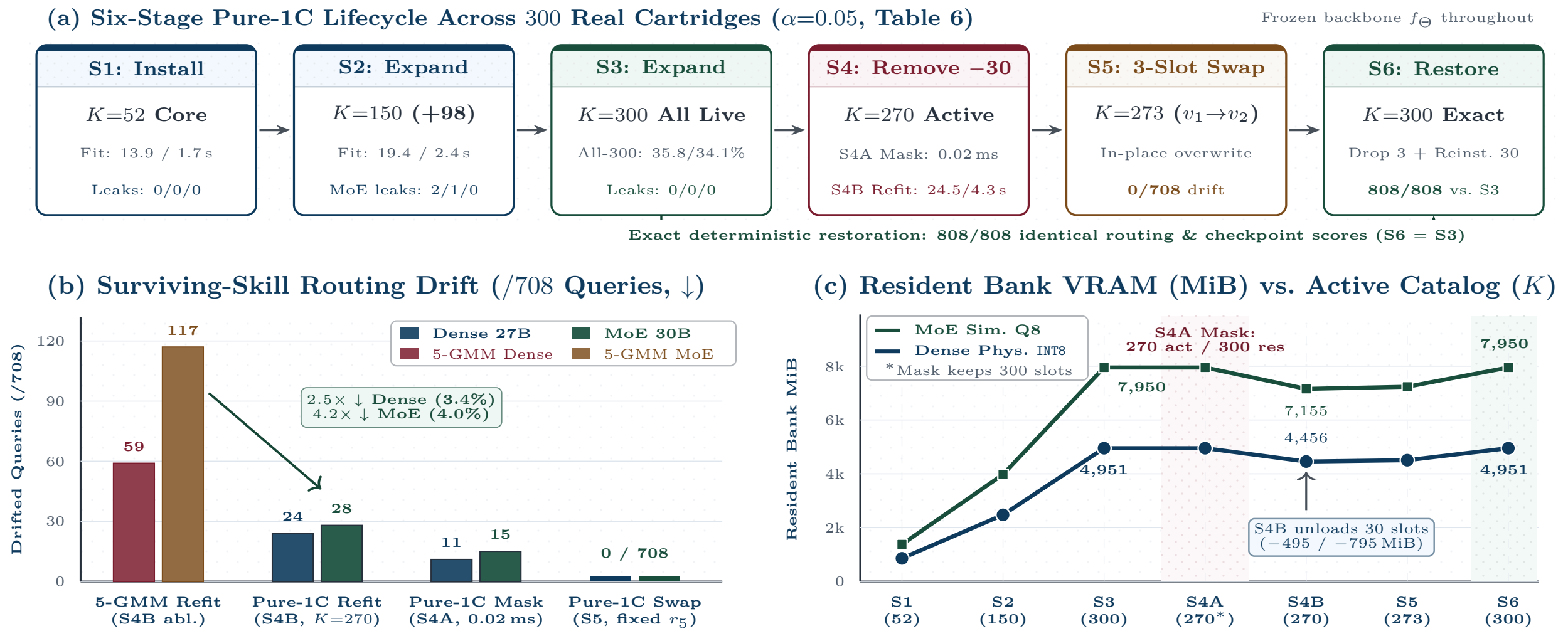

Can a frozen backbone mount, execute, retire, overwrite, and deterministically restore hundreds of real trained cartridges without backbone drift? Table~\ref{tab:lifecycle_300} and Figure~\ref{fig:lifecycle_300} evaluate a full $6$-stage lifecycle over \textbf{$300$ real trained GitHub cartridges} (\code{max\_new\_tokens=240}, target $32$ self-distilled compile entries per extra skill, reported independently of Table~\ref{tab:scaling_1k}'s $8$-prompt sweep). All $300$ cartridges are trained at identical $16$-layer specification and mounted concurrently in VRAM ($4{,}950.9\,\text{MiB}$ physical \code{INT8} on Dense and $7{,}950.0\,\text{MiB}$ simulated Q8 in \code{bf16} on MoE, with stage-by-stage VRAM and $\alpha{=}0.10$ rows in Appendix Table~\ref{tab:app_lifecycle_300}).

\begin{table}[ht!]
\centering
\caption{\textbf{Six-stage executable lifecycle across 300 real trained GitHub cartridges (canonical Pure-1C, $\alpha{=}0.05$ default, \code{max\_new\_tokens=240}, target $32$ distilled compile entries per extra skill, while \textsc{Core-52} retains $64$).} Reported separately from Table~\ref{tab:scaling_1k}'s $8$-prompt scaling sweep. Stage labels list exact cumulative resident bank VRAM ($16.5029\,\text{MiB/skill}$ physical \code{INT8} on Dense and $26.50\,\text{MiB/skill}$ simulated Q8 stored in \code{bf16} on MoE). On Extra-248 ($1{,}895$ chk.), reference accuracies are $24.49\%$/$24.80\%$ for Base, $44.64\%$/$44.38\%$ for Oracle Cartridge, and $53.72\%$/$49.87\%$ for Oracle Prompt.}
\label{tab:lifecycle_300}
\scriptsize
\renewcommand{\arraystretch}{0.86}
\setlength{\tabcolsep}{2.2pt}
\resizebox{\textwidth}{!}{%
\begin{tabular}{@{}lrrrrrr@{}}
\toprule
\textbf{Lifecycle Stage (Pure-1C, $\alpha{=}0.05$)} & \multicolumn{3}{c}{\textbf{Qwen3.5-27B (Dense, Phys.\ \code{INT8})}} & \multicolumn{3}{c}{\textbf{Qwen3-30B-A3B (MoE, Sim.\ Q8 \code{bf16})}} \\
\cmidrule(lr){2-4}\cmidrule(lr){5-7}
 & \textbf{Refit / Op} & \textbf{Routing / Gen.\ Chk\%} & \textbf{OOD / Drift} & \textbf{Refit / Op} & \textbf{Routing / Gen.\ Chk\%} & \textbf{OOD / Drift} \\
\midrule
S1: Initial ($K{=}52$, $858$/$1{,}378$ MiB) & 13.9 s & C52: 67.3\% rt / 46.97\% chk & 93.8\% U65; 0/0/0 & 1.7 s & C52: 67.6\% rt / 44.03\% chk & 93.8\% U65; 0/0/0 \\
S2: Expand ($K{=}150$, $2{,}475$/$3{,}975$ MiB) & 19.4 s & B1: 57.1\% / 31.25\% (C52: 46.18\%) & 95.4\% U65; 0/0/0 & 2.4 s & B1: 50.5\% / 33.98\% (C52: 42.76\%) & 93.8\% U65; 2/1/0$^\dagger$ \\
S3: Expand ($K{=}300$, $4{,}951$/$7{,}950$ MiB) & 25.8 s & Ex248: 41.7\% / 33.77\% (C52: 39.53\%) & 93.8\% U65; 0/0/0 & 5.3 s & Ex248: 36.5\% / 32.72\% (C52: 36.79\%) & 93.8\% U65; 0/0/0 \\
S4A: Instant Mask ($K{=}270$, $-30$) & 0.02 ms & Rem.\ Abs: 98/100 (45 Pair) & 11/708 drift; 0/0/0 & 0.02 ms & Rem.\ Abs: 98/100 (47 Pair) & 15/708 drift; 0/0/0 \\
S4B: True Refit ($K{=}270$, $-30$) & 24.5 s & Rem.\ Abs: 95/100 (43 Pair) & \textbf{24/708 drift}; 35.52\% & 4.3 s & Rem.\ Abs: 94/100 (44 Pair) & \textbf{28/708 drift}; 33.77\% \\
S5: 3-Slot Policy Swap ($K{=}273$)$^\mathsection$ & 75.41 ms$^\ddagger$ & rt 8/18; v2: 6/18; v1: 1/18 & \textbf{0/708 drift} & 366.58 ms$^\ddagger$ & rt 7/18; v2: 7/18; v1: 5/18 & \textbf{0/708 drift} \\
S6: Reinstall ($K{=}300$)$^\mathsection$ & 26.7 s & All-300: 35.79\% chk & \textbf{808/808 exact} & 3.8 s & All-300: 34.14\% chk & \textbf{808/808 exact} \\
\bottomrule
\end{tabular}%
}
\vspace{2pt}
\parbox{\textwidth}{\scriptsize \textit{Shorthand:} \code{C52} (\textsc{Core-52}), \code{B1} (Batch-1, the $98$ skills added at S2), \code{Ex248} (all $248$ added skills), \code{U65} (\textsc{Unm65} abstention), \code{rt/chk} (exact routing / checkpoint recall), \code{Rem.\ Abs} (abstention on $100$ queries from the $30$ removed skills), and \code{0/0/0} (public false activations on $7$-Bench / \textsc{Pub905} / \textsc{HO-Pub1270}). $^\dagger$MoE Stage~2 ($K{=}150$) incurred $2/1{,}983$ $7$-Bench and $1/905$ \textsc{Pub905} false activations ($0/1{,}270$ \textsc{HO-Pub1270}), before Stage~3 ($K{=}300$) and Stage~4 ($K{=}270$) at $\alpha{=}0.05$ returned to $0/0/0$. $^\ddagger$Single-run timings per config. At $\alpha{=}0.10$, identical $3$-slot in-place overwrites measured $71.72\,\text{ms}$ (Dense) and $90.99\,\text{ms}$ (MoE, Appendix Table~\ref{tab:app_lifecycle_300}). $^\mathsection$Stage~5 appends $3$ conflicting policy slots ($v_1$) to Stage~4B's $270$ skills ($K{=}273$), fits Stage~5 router $r_5$ once, overwrites slots $[270,271,272]$ in place with $v_2$ without refitting, and checks surviving drift vs.\ pre-swap $r_5$ ($0/708$). Post-swap $v_2$ / stale $v_1$ rates are $33.3\%$/$5.6\%$ on Dense (pre-swap $v_1$ $6/18$ on $8/18$ exact routes) and $38.9\%$/$27.8\%$ on MoE (pre-swap $v_1$ $10/18$ on $7/18$ exact routes). Stage~6 drops those $3$ temporary policy slots and reinstalls the $30$ removed GitHub skills to restore Stage~3's exact $K{=}300$ catalog ($808/808$ exact routing and checkpoint match vs.\ Stage~3). Across S1$\to$S2$\to$S3 ($\alpha{=}0.05$, $1{,}022$ \textsc{Core-52} chk.), \textsc{Core-52} routing moves $67.3\%{\to}63.5\%{\to}46.2\%$ on Dense ($\tau{=}0.457{\to}0.397{\to}0.548$) and $67.6\%{\to}62.5\%{\to}45.5\%$ on MoE ($\tau{=}0.426{\to}0.450{\to}0.614$), with $\alpha{=}0.10$ rows in Appendix Table~\ref{tab:app_lifecycle_300}.}
\end{table}

\paragraph{300-Real-Skill Lifecycle and Operating Boundaries.}
At Stage~3 ($K{=}300$), live generation across the $248$ newly compiled skills ($1{,}895$ checkpoints) lifts accuracy over Frozen Base ($24.49\%$/$24.80\%$) to $33.77\%$ (Dense) and $32.72\%$ (MoE) at $\alpha{=}0.05$ ($35.25\%$/$34.78\%$ at $\alpha{=}0.10$, vs.\ $44.64\%$/$44.38\%$ oracle-routed cartridge). Retiring $30$ skills via \emph{instant masking} (S4A, $0.02\,\text{ms}$) abstains on $98/100$ removed queries while keeping physical slots resident. Executing a \emph{true closed-form refit} (S4B, $24.5\,\text{s}$ Dense / $4.3\,\text{s}$ MoE) unloads those $30$ slots ($-495$/$-795\,\text{MiB}$), abstains on $95/100$ and $94/100$ removed queries, and limits surviving-skill routing drift to $24/708$ ($3.4\%$) and $28/708$ ($4.0\%$), which is $2.5$--$4.2\times$ lower than $5$-GMM's $59/708$ and $117/708$. Surviving checkpoint accuracy remains essentially stable ($35.52\%$ vs.\ $35.36\%$ Dense, $+0.16\pp$, and $33.77\%$ vs.\ $33.66\%$ MoE, $+0.11\pp$). In-place $3$-slot policy overwrite at Stage~5 ($18$ policy queries across $3$ swapped slots, separate from the $708$ surviving GitHub queries) incurs strictly $0/708$ surviving drift without refitting, and reinstalling the $30$ retired cartridges at Stage~6 deterministically restores all $808/808$ Stage~3 routing and checkpoint outcomes. Three empirical diagnostics clarify the lifecycle boundaries.
(i)~\textbf{Core-52 expansion trajectory (S1$\to$S2$\to$S3).} Tripling the catalog from S1 ($K{=}52$) to S2 ($K{=}150$) leaves \textsc{Core-52} live generation nearly intact, moving from $46.97\%$ to $46.18\%$ ($-0.79\pp$) on Dense and from $44.03\%$ to $42.76\%$ ($-1.27\pp$) on MoE, while strict pass shifts only from $23.72\%$ to $23.40\%$ on Dense and stays unchanged at $16.67\%$ on MoE. The larger drop occurs from S2 to S3, reaching $39.53\%$ on Dense ($-7.44\pp$ vs.\ S1) and $36.79\%$ on MoE ($-7.24\pp$), while $\alpha{=}0.10$ moves $50.20\%{\to}47.95\%{\to}43.15\%$ on Dense and $47.65\%{\to}46.67\%{\to}40.90\%$ on MoE. This happens because Batch-2's $150$ distilled $32$-entry skills push the global threshold $\tau$ from $0.397$/$0.450$ to $0.548$/$0.614$, diverting more \textsc{Core-52} queries into conservative Base fallback rather than corrupting cartridges. Three checks confirm this cause: S6 restores all $808/808$ outcomes identically, Table~\ref{tab:scaling_1k} retains $66.3\%$/$66.0\%$ routing on $8$-prompt corpora, and Appendix~\ref{app:lifecycle_300_full} shows that equalizing per-skill weights shifts $8$-prompt routing by only $-0.6$/$-2.9\pp$.
(ii)~\textbf{Stage~5 routing recall vs.\ in-place swap fidelity.} Under the tightened $K{=}273$ threshold, the Stage~5 router $r_5$ routes $8/18$ (Dense) and $7/18$ (MoE) policy queries at $\alpha{=}0.05$ ($10/18$ and $8/18$ at $\alpha{=}0.10$), compared with $23/24$ for canonical Pure-1C on the standalone $4$-domain catalog (Table~\ref{tab:conflict}). Post-swap $v_2$ clean passes ($6/18$ Dense and $7/18$ MoE, and $7/18$ on both at $\alpha{=}0.10$) closely track exact routing activations, showing that $K{=}273$ routing recall rather than slot overwrite execution is the bottleneck. Moreover, MoE's $5/18$ ($27.8\%$) post-swap $v_1$ matches reflect unrouted queries falling back to Frozen Base rather than residual $v_1$ weights, since slots $[270,271,272]$ are physically overwritten in VRAM. Even \emph{before} swapping, MoE scored $10/18$ ($55.6\%$) $v_1$ clean passes on only $7/18$ routed queries ($11/18$ on $8/18$ at $\alpha{=}0.10$). This matches both Frozen Base naturally emitting legacy defaults ($11/24$ $v_1$ clean passes in Table~\ref{tab:conflict}) and $5$-GMM MoE showing an even higher $6/18$ ($33.3\%$) stale $v_1$ rate when its routing recall fell to $3/18$.
(iii)~\textbf{Transient Stage~2 leaks.} MoE Stage~2 ($K{=}150$) exhibited $2/1{,}983$ $7$-Bench and $1/905$ \textsc{Pub905} leaks before returning to $0/0/0$ at $K{=}300$.

\paragraph{Dedicated Contradictory Policy Switch ($v_1{\to}v_2$) and Multi-Tenant Coexistence.}
Table~\ref{tab:conflict} audits untagged policy reversals across $4$ domains ($v_1{\to}v_2$, $24$ prompts / $72$ directives) and $8$-tenant coexistence ($48$ prompts / $144$ directives). End-to-end generations in Table~\ref{tab:conflict} use the small-bank \textsc{NullLeaf-Gen} router ($94.4$/$116.9\,\text{ms}$ $4$-domain GPU reload). Verifying canonical \textbf{Pure-1C} on the exact same prompts yields $23/24$ exact routing ($0$ misroutes, $0/905$ leaks) on both backbones in Regime~1, and $41$--$44/48$ at $\alpha{=}0.05$ ($46$--$47/48$ at $\alpha{=}0.10$, $0$ misroutes, $0/905$ leaks) in Regime~2. Whereas a merged checkpoint locks onto one version per domain ($4/24$ Dense $v_2$ clean passes and $7/24$ MoE $v_1$ clean passes), hot-swapping cartridges transitions cleanly from $19{\to}21/24$ (Dense) and $23{\to}17/24$ (MoE) clean passes without touching base weights.

\begin{table}[ht!]
\centering
\caption{\textbf{Dedicated policy version switch ($v_1 \to v_2$) and 8-cartridge multi-tenant evaluation across both backbones.} Clause-aware scoring reports directive recall (\emph{Rule Hit}, $72$/$144$ directives), prompt-level compliance (\emph{Clean Pass}, integers out of $24$/$48$), and prohibition violation rate (\emph{Forbid.}). Generation rows use small-bank \textsc{NullLeaf-Gen} ($4$-domain reload $94.4\,\text{ms}$ Dense, $116.9\,\text{ms}$ MoE). Canonical Pure-1C routes $23/24$ (Regime~1) and $46$--$47/48$ at $\alpha{=}0.10$ ($41$--$44/48$ at $\alpha{=}0.05$, $0$ misroutes, $0/905$ leaks) in Regime~2.}
\label{tab:conflict}
\footnotesize
\setlength{\tabcolsep}{3.0pt}
\resizebox{\textwidth}{!}{%
\begin{tabular}{@{}lrrrrrr@{}}
\toprule
\textbf{Regime / System} & \multicolumn{3}{c}{\textbf{Qwen3.5-27B (Dense)}} & \multicolumn{3}{c}{\textbf{Qwen3-30B-A3B (MoE)}} \\
\cmidrule(lr){2-4}\cmidrule(lr){5-7}
 & \textbf{Rule Hit $\uparrow$} & \textbf{Clean Pass $\uparrow$} & \textbf{Forbid.\ $\downarrow$} & \textbf{Rule Hit $\uparrow$} & \textbf{Clean Pass $\uparrow$} & \textbf{Forbid.\ $\downarrow$} \\
\midrule
\multicolumn{7}{@{}l}{\textbf{\color{Navy}Regime 1: Untagged Version Switch ($v_1 \to v_2$, 24 prompts / 72 directives)}} \\
Base ($v_1$ / $v_2$) & 40.3 / 4.2\% & 7 / 0 & 0.0 / 62.5\% & 41.7 / 12.5\% & 11 / 0 & 4.2 / 62.5\% \\
Merged LoRA (vs.\ $v_1$) & \sig{86.11\%} & 17/24 (70.8\%) & 29.17\% & 36.11\% & 7/24 (29.2\%) & 62.50\% \\
Merged LoRA (vs.\ $v_2$) & 23.61\% & 4/24 (16.7\%) & 83.33\% & 61.11\% & 15/24 (62.5\%) & 37.50\% \\
\rowcolor{TealBg}
\textbf{\nullslot{} ($v_1$, \textsc{NullLeaf-Gen} 24/24)} & \pos{86.11\%} & \pos{19/24 (79.2\%)} & \pos{20.83\%} & \pos{93.06\%} & \pos{23/24 (95.8\%)} & \pos{0.00\%} \\
\rowcolor{TealBg}
\textbf{\nullslot{} ($v_2$, \textsc{NullLeaf-Gen} 24/24)} & \pos{97.22\%} & \pos{21/24 (87.5\%)} & \pos{12.50\%} & \pos{88.89\%} & \pos{17/24 (70.8\%)} & \pos{20.83\%} \\
\midrule
\multicolumn{7}{@{}l}{\textbf{\color{Navy}Regime 2: 8-Cartridge Multi-Tenant Coexistence (48 prompts / 144 directives)}} \\
Merged LoRA (8 Policies) & \sig{95.14\%} & \sig{43/48 (89.6\%)} & \sig{10.42\%} & 86.11\% & 37/48 (77.1\%) & 18.75\% \\
\rowcolor{TealBg}
\textbf{\nullslot{} (\textsc{NullLeaf-Gen} 48/48)} & \sig{95.14\%} & 40/48 (83.3\%) & 16.67\% & \pos{93.06\%} & \pos{43/48 (89.6\%)} & \pos{8.33\%} \\
\bottomrule
\end{tabular}%
}
\end{table}
\FloatBarrier

\subsection{Analysis and External Generalization}
\label{sec:analysis}

Having established open-world execution, scaling, and dynamic lifecycle control, we dissect why projective Fisher-LDA verification improves over simpler geometric scores (\S\ref{sec:psv_understanding}) and evaluate how the same mechanism transfers to third-party open-set benchmarks (\S\ref{sec:external}).

\subsubsection{Understanding Projective Verification}
\label{sec:psv_understanding}

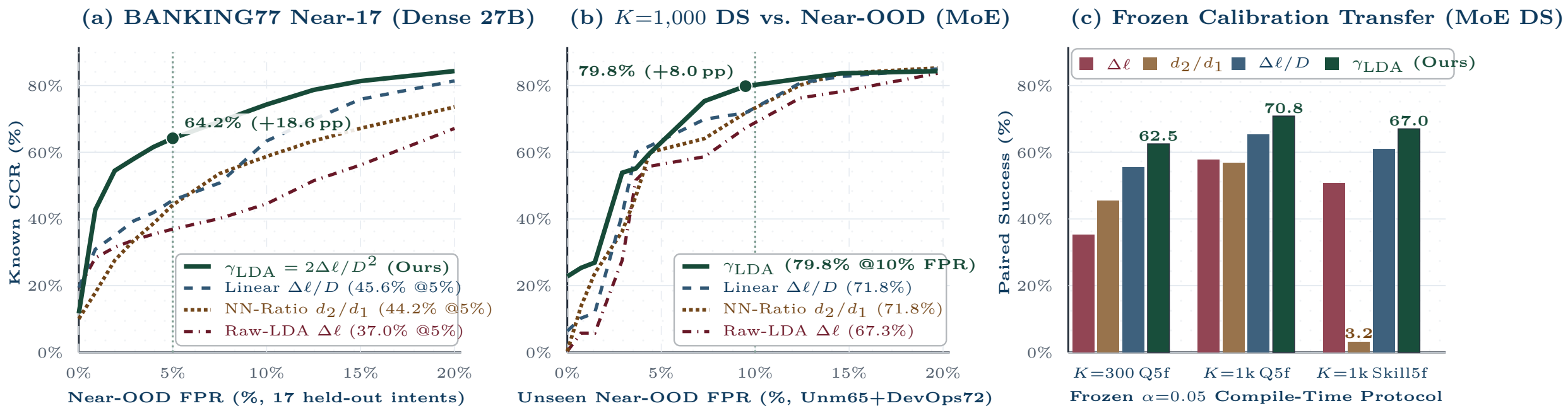
\begin{figure}[t]
\centering
\resizebox{\textwidth}{!}{%
\begin{tikzpicture}[font=\rmfamily]

% =====================================================================
% PANEL (a): External BANKING77 Near-17 OSCR (Dense 27B, Matched Nominator)
% x: FPR 0..20% -> 0..4.50cm (0.225 cm per 1%)
% y: CCR 0..90% -> 0..3.60cm (0.040 cm per 1%)
% =====================================================================
\begin{scope}[xshift=0cm, yshift=0cm]
\node[anchor=west, font=\rmfamily\bfseries\scriptsize, text=Navy] at (-0.10, 4.00)
    {(a) \textsc{BANKING77} Near-17 (Dense 27B)};

\fill[pattern={Dots[angle=45, distance=4.2pt, radius=0.28pt]}, pattern color=Navy!6] (0, 0) rectangle (4.58, 3.60);
\draw[draw=SlateInk, line width=0.65pt] (0,0) -- (4.58,0);
\draw[draw=SlateInk, line width=0.65pt] (0,0) -- (0,3.66);
\foreach \y in {0,20,40,60,80}{
    \pgfmathsetmacro{\yc}{\y*0.04}
    \draw[draw=RuleGray!60, line width=0.35pt] (0,\yc) -- (4.58,\yc);
    \node[anchor=east, font=\rmfamily\tiny, text=Slate] at (-0.06,\yc) {\y\%};
}
\foreach \x in {0,5,10,15,20}{
    \pgfmathsetmacro{\xc}{\x*0.225}
    \draw[draw=RuleGray!50, dashed, line width=0.3pt] (\xc,0) -- (\xc,3.60);
    \node[anchor=north, font=\rmfamily\tiny, text=Slate] at (\xc, -0.05) {\x\%};
}
\draw[Teal!55, densely dotted, line width=0.7pt] (1.125,0) -- (1.125,3.60);
\node[anchor=north, font=\rmfamily\tiny\bfseries, text=Navy] at (2.25, -0.34) {Near-OOD FPR (\%, 17 held-out intents)};
\node[rotate=90, anchor=south, font=\rmfamily\tiny\bfseries, text=Navy] at (-0.54, 1.80) {Known CCR (\%)};

\draw[Coral!85!black, dash dot, line width=1.1pt] (0.000,0.773) -- (0.198,1.132) -- (0.430,1.260) -- (0.661,1.348) -- (0.893,1.417) -- (1.125,1.478) -- (1.688,1.605) -- (2.250,1.782) -- (2.812,2.058) -- (3.375,2.247) -- (4.500,2.685);
\draw[Amber!92!black, densely dotted, line width=1.25pt] (0.000,0.403) -- (0.198,0.717) -- (0.430,1.103) -- (0.661,1.345) -- (0.893,1.545) -- (1.125,1.768) -- (1.688,2.145) -- (2.250,2.350) -- (2.812,2.535) -- (3.375,2.687) -- (4.500,2.942);
\draw[Navy!85, dashed, line width=1.15pt] (0.000,0.775) -- (0.198,1.237) -- (0.430,1.402) -- (0.661,1.578) -- (0.893,1.675) -- (1.125,1.825) -- (1.688,2.032) -- (2.250,2.535) -- (2.812,2.795) -- (3.375,3.035) -- (4.500,3.255);
\draw[Teal!95!black, line width=1.55pt] (0.000,0.468) -- (0.198,1.712) -- (0.430,2.178) -- (0.661,2.323) -- (0.893,2.462) -- (1.125,2.567) -- (1.688,2.768) -- (2.250,2.972) -- (2.812,3.147) -- (3.375,3.253) -- (4.500,3.373);
\fill[Teal!95!black, draw=white, line width=0.4pt] (1.125,2.567) circle (2.2pt);
\node[anchor=west, font=\rmfamily\tiny\bfseries, text=Teal!90!black, fill=white, fill opacity=0.88, text opacity=1, inner sep=1pt] at (1.22, 2.74) {64.2\% (+18.6\pp)};

\draw[fill=white, draw=SlateInk!35, line width=0.5pt, rounded corners=2pt] (1.16, 0.08) rectangle (4.54, 1.18);
\draw[Teal!95!black, line width=1.5pt] (1.26, 1.03) -- (1.58, 1.03);
\node[anchor=west, font=\rmfamily\tiny\bfseries, text=Teal!95!black] at (1.62, 1.03) {$\gamma_{\mathrm{LDA}} = 2\Delta\ell/D^2$ (Ours)};
\draw[Navy!85, dashed, line width=1.15pt] (1.26, 0.77) -- (1.58, 0.77);
\node[anchor=west, font=\rmfamily\tiny, text=Navy] at (1.62, 0.77) {Linear $\Delta\ell/D$ (45.6\% @5\%)};
\draw[Amber!92!black, densely dotted, line width=1.25pt] (1.26, 0.51) -- (1.58, 0.51);
\node[anchor=west, font=\rmfamily\tiny, text=Amber!95!black] at (1.62, 0.51) {NN-Ratio $d_2/d_1$ (44.2\% @5\%)};
\draw[Coral!85!black, dash dot, line width=1.1pt] (1.26, 0.25) -- (1.58, 0.25);
\node[anchor=west, font=\rmfamily\tiny, text=Coral!90!black] at (1.62, 0.25) {Raw-LDA $\Delta\ell$ (37.0\% @5\%)};
\end{scope}

% =====================================================================
% PANEL (b): Internal K=1,000 Blind312 vs Unseen Near-OOD (MoE 30B)
% =====================================================================
\begin{scope}[xshift=5.85cm, yshift=0cm]
\node[anchor=west, font=\rmfamily\bfseries\scriptsize, text=Navy] at (-0.10, 4.00)
    {(b) $K{=}1{,}000$ \textsc{DS} vs.\ Near-OOD (MoE)};

\fill[pattern={Dots[angle=45, distance=4.2pt, radius=0.28pt]}, pattern color=Navy!6] (0, 0) rectangle (4.58, 3.60);
\draw[draw=SlateInk, line width=0.65pt] (0,0) -- (4.58,0);
\draw[draw=SlateInk, line width=0.65pt] (0,0) -- (0,3.66);
\foreach \y in {0,20,40,60,80}{
    \pgfmathsetmacro{\yc}{\y*0.04}
    \draw[draw=RuleGray!60, line width=0.35pt] (0,\yc) -- (4.58,\yc);
    \node[anchor=east, font=\rmfamily\tiny, text=Slate] at (-0.06,\yc) {\y\%};
}
\foreach \x in {0,5,10,15,20}{
    \pgfmathsetmacro{\xc}{\x*0.225}
    \draw[draw=RuleGray!50, dashed, line width=0.3pt] (\xc,0) -- (\xc,3.60);
    \node[anchor=north, font=\rmfamily\tiny, text=Slate] at (\xc, -0.05) {\x\%};
}
\draw[Teal!55, densely dotted, line width=0.7pt] (2.25,0) -- (2.25,3.60);
\node[anchor=north, font=\rmfamily\tiny\bfseries, text=Navy] at (2.25, -0.34) {Unseen Near-OOD FPR (\%, \textsc{Unm65+DevOps72})};

\draw[Coral!85!black, dash dot, line width=1.1pt] (0.000,0.013) -- (0.164,0.231) -- (0.329,0.231) -- (0.657,1.102) -- (0.821,2.064) -- (0.986,2.231) -- (1.643,2.346) -- (2.135,2.692) -- (2.792,3.051) -- (3.285,3.128) -- (4.435,3.346);
\draw[Amber!92!black, densely dotted, line width=1.25pt] (0.000,0.013) -- (0.164,0.551) -- (0.329,0.949) -- (0.657,1.449) -- (0.821,1.872) -- (0.986,2.398) -- (1.643,2.564) -- (2.135,2.872) -- (2.792,3.205) -- (3.285,3.346) -- (4.435,3.410);
\draw[Navy!85, dashed, line width=1.15pt] (0.000,0.256) -- (0.164,0.410) -- (0.329,0.474) -- (0.657,1.654) -- (0.821,2.398) -- (0.986,2.474) -- (1.643,2.795) -- (2.135,2.872) -- (2.792,3.231) -- (3.285,3.308) -- (4.435,3.398);
\draw[Teal!95!black, line width=1.55pt] (0.000,0.910) -- (0.164,1.013) -- (0.329,1.077) -- (0.657,2.154) -- (0.821,2.205) -- (0.986,2.385) -- (1.643,3.013) -- (2.135,3.192) -- (2.792,3.282) -- (3.285,3.346) -- (4.435,3.372);
\fill[Teal!95!black, draw=white, line width=0.4pt] (2.135,3.192) circle (2.2pt);
\node[anchor=east, font=\rmfamily\tiny\bfseries, text=Teal!90!black, fill=white, fill opacity=0.88, text opacity=1, inner sep=1pt] at (2.05, 3.36) {79.8\% (+8.0\pp)};

\draw[fill=white, draw=SlateInk!35, line width=0.5pt, rounded corners=2pt] (1.28, 0.08) rectangle (4.54, 1.18);
\draw[Teal!95!black, line width=1.5pt] (1.38, 1.03) -- (1.70, 1.03);
\node[anchor=west, font=\rmfamily\tiny\bfseries, text=Teal!95!black] at (1.74, 1.03) {$\gamma_{\mathrm{LDA}}$ (79.8\% @10\% FPR)};
\draw[Navy!85, dashed, line width=1.15pt] (1.38, 0.77) -- (1.70, 0.77);
\node[anchor=west, font=\rmfamily\tiny, text=Navy] at (1.74, 0.77) {Linear $\Delta\ell/D$ (71.8\%)};
\draw[Amber!92!black, densely dotted, line width=1.25pt] (1.38, 0.51) -- (1.70, 0.51);
\node[anchor=west, font=\rmfamily\tiny, text=Amber!95!black] at (1.74, 0.51) {NN-Ratio $d_2/d_1$ (71.8\%)};
\draw[Coral!85!black, dash dot, line width=1.1pt] (1.38, 0.25) -- (1.70, 0.25);
\node[anchor=west, font=\rmfamily\tiny, text=Coral!90!black] at (1.74, 0.25) {Raw-LDA $\Delta\ell$ (67.3\%)};
\end{scope}

% =====================================================================
% PANEL (c): Frozen Compile-Time Calibration Transfer (MoE DS Paired %)
% y: 0..90% -> 0..3.60cm (0.040 cm per 1%, matching Panels a & b)
% =====================================================================
\begin{scope}[xshift=11.85cm, yshift=0cm]
\node[anchor=west, font=\rmfamily\bfseries\scriptsize, text=Navy] at (-0.10, 4.00)
    {(c) Frozen Calibration Transfer (MoE \textsc{DS})};

\fill[pattern={Dots[angle=45, distance=4.2pt, radius=0.28pt]}, pattern color=Navy!6] (0, 0) rectangle (4.52, 3.60);
\draw[draw=SlateInk, line width=0.65pt] (0,0) -- (4.52,0);
\draw[draw=SlateInk, line width=0.65pt] (0,0) -- (0,3.66);
\foreach \y in {0,20,40,60,80}{
    \pgfmathsetmacro{\yc}{\y*0.040}
    \draw[draw=RuleGray!60, line width=0.35pt] (0,\yc) -- (4.52,\yc);
    \node[anchor=east, font=\rmfamily\tiny, text=Slate] at (-0.06,\yc) {\y\%};
}
\node[anchor=north, font=\rmfamily\tiny\bfseries, text=Navy] at (2.25, -0.34) {Frozen $\alpha{=}0.05$ Compile-Time Protocol};
\node[rotate=90, anchor=south, font=\rmfamily\tiny\bfseries, text=Navy] at (-0.54, 1.80) {Paired Success (\%)};

\fill[Coral!82] (0.05,0) rectangle (0.31,1.410);
\fill[Amber!78] (0.35,0) rectangle (0.61,1.820);
\fill[Navy!80] (0.65,0) rectangle (0.91,2.218);
\fill[Teal, draw=SlateInk, line width=0.35pt] (0.95,0) rectangle (1.21,2.500);
\node[anchor=south, font=\rmfamily\tiny\bfseries, text=Teal, inner sep=1pt] at (1.08,2.500) {62.5};
\node[anchor=north, font=\rmfamily\tiny, text=Navy] at (0.63, -0.06) {$K{=}300$\,Q5f};
\fill[Coral!82] (1.55,0) rectangle (1.81,2.308);
\fill[Amber!78] (1.85,0) rectangle (2.11,2.269);
\fill[Navy!80] (2.15,0) rectangle (2.41,2.615);
\fill[Teal, draw=SlateInk, line width=0.35pt] (2.45,0) rectangle (2.71,2.833);
\node[anchor=south, font=\rmfamily\tiny\bfseries, text=Teal, inner sep=1pt] at (2.58,2.833) {70.8};
\node[anchor=north, font=\rmfamily\tiny, text=Navy] at (2.13, -0.06) {$K{=}1$k\,Q5f};
\fill[Coral!82] (3.05,0) rectangle (3.31,2.026);
\fill[Amber!78] (3.35,0) rectangle (3.61,0.128);
\node[anchor=south, font=\rmfamily\tiny\bfseries, text=Amber, inner sep=1pt] at (3.48,0.128) {3.2};
\fill[Navy!80] (3.65,0) rectangle (3.91,2.436);
\fill[Teal, draw=SlateInk, line width=0.35pt] (3.95,0) rectangle (4.21,2.680);
\node[anchor=south, font=\rmfamily\tiny\bfseries, text=Teal, inner sep=1pt] at (4.08,2.680) {67.0};
\node[anchor=north, font=\rmfamily\tiny, text=Navy] at (3.63, -0.06) {$K{=}1$k\,Skill5f};

\draw[fill=white, draw=SlateInk!35, line width=0.5pt, rounded corners=2pt] (0.04, 3.28) rectangle (4.62, 3.64);
\fill[Coral!82] (0.14, 3.39) rectangle (0.30, 3.54);
\node[anchor=west, font=\rmfamily\tiny, text=Coral] at (0.33, 3.46) {$\Delta\ell$};
\fill[Amber!78] (0.90, 3.39) rectangle (1.06, 3.54);
\node[anchor=west, font=\rmfamily\tiny, text=Amber] at (1.09, 3.46) {$d_2/d_1$};
\fill[Navy!80] (1.96, 3.39) rectangle (2.12, 3.54);
\node[anchor=west, font=\rmfamily\tiny, text=Navy] at (2.15, 3.46) {$\Delta\ell/D$};
\fill[Teal] (3.08, 3.39) rectangle (3.24, 3.54);
\node[anchor=west, font=\rmfamily\tiny\bfseries, text=Teal] at (3.27, 3.46) {$\gamma_{\mathrm{LDA}}$ (Ours)};
\end{scope}

\end{tikzpicture}%
}
\vspace{-4pt}
\caption{\textbf{Matched-nominator geometric verification ablation comparing four Stage-2 scores over identical frozen $L_{\text{sem}}$ single-centroid nominations ($\Delta\ell$, $\Delta\ell/D$, $d_2/d_1$, and $\gamma_{\mathrm{LDA}} = 2\Delta\ell/D^2$).} \textbf{(a)}~Threshold-swept OSCR curve on external \textsc{BANKING77} Near-17 (Dense $27\text{B}$; MoE shows the same ordering, $59.7\%$ vs.\ $50.3\%/47.0\%/41.7\%$ at $5\%$ FPR budget): dividing by $D^2$ separates fine-grained classes with heterogeneous inter-centroid separations, winning $+18.6\pp$ over linear $\Delta\ell/D$ and $+27.2\pp$ over raw $\Delta\ell$ at a $5\%$ FPR budget. \textbf{(b)}~Internal $K{=}1{,}000$ \textsc{HO-Pos-Blind312 (DS)} Mounted CCR vs.\ unseen near-OOD FPR (\textsc{Unm65}$+$\textsc{HO-DevOps72}, $N{=}137$, MoE; Dense shows identical $+8.0\pp$ gain, $80.8\%$ vs.\ $72.8\%$ at a $10\%$ FPR budget, $13/137{=}9.49\%$ empirical FPR). \textbf{(c)}~Frozen compile-time $\alpha{=}0.05$ paired mount--unmount success across scales and strict skill-disjoint cross-fitting (\code{Skill5f}, unified CPU \code{fp32} $4$-score sweep; MoE $K{=}300$ \textsc{DS} differs by $1$ borderline query vs.\ GPU Table~\ref{tab:app_pure1c_full}: $62.5\%$ vs.\ $62.8\%$): $d_2/d_1$ collapses to $3.2\%$ ($3.5\%$ Dense) under \code{Skill5f}, while $\gamma_{\mathrm{LDA}}$ preserves stable transfer ($62.5$--$70.8\%$ MoE; $63.5$--$69.2\%$ Dense). Selected matched-risk operating points appear in Tables~\ref{tab:external_transfer} and~\ref{tab:app_geom_matched_risk}, with frozen-threshold results in Tables~\ref{tab:psv_ablation} and~\ref{tab:app_pure1c_full}.}
\label{fig:matched_fpr}
\end{figure}

Why does squared-distance projective normalization ($\gamma_{\mathrm{LDA}} = 2\Delta\ell/D^2$) outperform simpler geometric scores, and where do its gains actually come from? Figure~\ref{fig:matched_fpr} and Table~\ref{tab:psv_ablation} isolate all four Stage-2 verification statistics over the \emph{exact same} frozen $L_{\text{sem}}$ single-centroid whitened nominations, Stage-1 far-OOD gate, and calibration splits. We compare \code{1C Raw-LDA} ($\Delta\ell$), \code{1C NN-Ratio} ($d_2/d_1$, where $d_1{=}\|x_w{-}\tilde{\mu}_{\hat{k}}\|_2$ and $d_2{=}\|x_w{-}\tilde{\mu}_{k_2}\|_2$), \code{1C Linear} ($\Delta\ell/D$), and \textbf{Pure-1C PSV} ($\gamma_{\mathrm{LDA}}$) alongside \textbf{Pure-5GMM PSV}, legacy \textbf{\nullslot{} V1}, and strict skill-level holdouts (\code{Skill5f} and \code{Split500}, with complete $K{=}52, 300, 1{,}000$ and matched-risk audits in Appendix~\ref{app:pure1c_audit}). Three scientific findings emerge.

\begin{enumerate}[leftmargin=1.5em, itemsep=2pt, topsep=2pt]
    \item \textbf{Projective normalization stabilizes frozen threshold transfer across scales and calibration splits.}
    Under default query-level calibration (\code{Q5f}, $\alpha{=}0.05$) at $K{=}1{,}000$, $\gamma_{\mathrm{LDA}}$ outperforms matched \code{1C Raw-LDA} by $+11.2$/$+8.7\pp$ (Dense, $p{\le}0.0078$) and $+13.1$/$+13.1\pp$ (MoE, $p{\le}0.0005$), and beats \code{1C NN-Ratio} by $+8.7$--$14.1\pp$ ($p{\le}0.0053$). Against \code{1C Linear} ($\Delta\ell/D$), it gains $+3.8$/$+2.9\pp$ on Dense ($p{=}0.089/0.134$) and $+6.1$/$+5.4\pp$ on MoE ($p{\le}0.012$, and $+7.1$--$10.9\pp$ at $K{=}300$, Appendix Table~\ref{tab:app_pure1c_full}). Under strict skill-disjoint cross-fitting (\code{Skill5f}, where held-out skills never enter $\Sigma_{\text{pool}}^{(f)}$), \code{1C NN-Ratio} collapses to $3.2$--$4.8\%$ paired success as $\tau$ jumps $1.024{\to}1.105$ on Dense and $1.031{\to}1.122$ on MoE (consistent with cross-fold shifts in orthogonal residual norms $\|x_w^{\perp}\|_2^2$). By contrast, $\gamma_{\mathrm{LDA}}$ still beats \code{1C Raw-LDA} by $+15.1$--$17.3\pp$ ($p{\le}0.0002$) and \code{1C Linear} by $+3.8$--$7.7\pp$. Under \code{Split500}, Pure-1C reaches $52.2\%$/$60.9\%$ on Dense ($163$/$190$ of $312$) and $55.4\%$/$67.0\%$ on MoE ($173$/$209$ of $312$). Across $K{=}1{,}000$ ($\alpha{=}0.05$) calibration splits, raw $\Delta\ell$ thresholds swing $3.29\times$ on Dense ($607{\to}1{,}994.7$) and $1.76\times$ on MoE ($266{\to}469.2$), whereas $\gamma_{\mathrm{LDA}}$ remains near $[0.31, 0.43]$ on Dense ($0.3087$--$0.4319$) and $[0.34, 0.41]$ on MoE ($0.3374$--$0.4074$).
    \item \textbf{Under heterogeneous unseen near-OOD traffic, projective normalization improves ranking at matched false-positive budgets.}
    Against \code{1C Raw-LDA}, most paired gains come from recovering mounted hits, whereas unmount abstention on shared hits is comparable (Appendix Table~\ref{tab:app_paired_common}). Sweeping thresholds post-hoc at a $10\%$ \emph{unseen} near-OOD FPR budget (\textsc{Unm65}$+$\textsc{HO-DevOps72}, $N{=}137$, $13/137{=}9.49\%$ empirical FPR, Figure~\ref{fig:matched_fpr}b), $\gamma_{\mathrm{LDA}}$ lifts $K{=}1{,}000$ Mounted CCR (exact routing rate when skills are mounted) to $74.0\%$/$80.8\%$ (Dense G4/DS) and $70.2\%$/$79.8\%$ (MoE G4/DS), beating \code{1C Linear} by $+8.0$--$10.9\pp$ and \code{1C Raw-LDA} by $+11.5$--$16.4\pp$. On external \textsc{BANKING77} Near-17 at a $5\%$ FPR budget (Figure~\ref{fig:matched_fpr}a), it leads \code{1C Linear} by $+18.6$/$+9.5\pp$ and \code{1C NN-Ratio} by $+20.0$/$+12.7\pp$. Conversely, when sweeping thresholds strictly against the \emph{same $52$ skills' unmounted-target queries} at a $10\%$ unmounted FPR budget ($31/312{=}9.94\%$ empirical FPR), all four scores rank comparably ($61.9$--$66.4\%$ G4, $65.7$--$70.5\%$ DS, all $p{\ge}0.108$, Appendix Table~\ref{tab:app_geom_matched_risk}), and on synthetic same-template \textsc{HO-PB200} $\gamma_{\mathrm{LDA}}$ trades $-13.0$/$-6.5\pp$ abstention relative to \code{1C Raw-LDA}. Projective normalization therefore delivers both stronger ranking under heterogeneous unseen near-OOD queries and reliable compile-time threshold transfer across scales and splits.
    \item \textbf{Multi-component EM/GMM clustering becomes unnecessary once paired with projective verification.}
    Across all four $K{=}1{,}000$ paired cells, \textbf{Pure-1C} and \textbf{Pure-5GMM PSV} differ by $-1.3$ to $+2.2\pp$ (all $p{\ge}0.287$). Without claiming formal equivalence, we adopt Pure-1C because it delivers comparable observed accuracy with zero EM clustering, exact Voronoi geometry (Eq.~\ref{eq:psv_gamma}, zero denominator clipping with internal $\min\|\tilde{\mu}_j - \tilde{\mu}_k\|_2^2 = 224.86$ MoE / $1{,}065.96$ Dense), $26$--$44\%$ lower router memory, and $33$--$40\%$ faster scoring (Table~\ref{tab:cascade_ttft}). Appendix Table~\ref{tab:app_5x7_matrix} further confirms projective gains across all $5$ Stage-1 nominators under the shared $5$-GMM verifier sweep.
\end{enumerate}

\begin{table}[ht!]
\centering
\caption{\textbf{Controlled geometric-score and calibration-protocol attribution at $K{=}1{,}000$ (unified Env~A, canonical single-hook Pure-1C without auxiliary Stage-2 ridge gating).} Isolates all four matched single-centroid verification scores (\code{1C Raw-LDA} $\Delta\ell$, \code{1C NN-Ratio} $d_2/d_1$, \code{1C Linear} $\Delta\ell/D$, and \textbf{Pure-1C PSV} $\gamma_{\mathrm{LDA}} = 2\Delta\ell/D^2$), $5$-component EM (\textbf{Pure-5GMM}), V1's ridge verifier (\textbf{\nullslot{} V1}), and strict skill-level holdouts (\code{Skill5f}, \code{Split500}). All rows incur $0/1{,}983$ $7$-Bench, $0/905$ \textsc{Pub905}, and $0/1{,}270$ \textsc{HO-Pub1270} leaks.}
\label{tab:psv_ablation}
\scriptsize
\renewcommand{\arraystretch}{0.88}
\setlength{\tabcolsep}{2.2pt}
\resizebox{\textwidth}{!}{%
\begin{tabular}{@{}llrrrrrr@{}}
\toprule
\textbf{Backbone} & \textbf{Method / Calibration ($K{=}1{,}000$)} & \textbf{C52 (/312)} & \textbf{G4 Pair (/312)} & \textbf{DS Pair (/312)} & \textbf{Unm65 (/65)} & \textbf{HO-PB200 (/200)} & \textbf{$\Delta$ Pair: $\gamma_{\mathrm{LDA}}$ vs.\ Row (G4 / DS)} \\
\midrule
\multirow{10}{*}{\shortstack[l]{\textbf{Dense}\\(27B)}}
  & \nullslot{} V1 (5-GMM + EV) & 222 (71.2\%) & 115 (36.9\%) & 136 (43.6\%) & 51 (78.5\%) & 34 (17.0\%) & $+25.0\pp$ ($0.0001$) / $+25.6\pp$ ($0.0001$) \\
  & 1C Raw-LDA $\Delta\ell$ (Q5f, $\alpha{=}0.05$) & 189 (60.6\%) & 158 (50.6\%) & 189 (60.6\%) & 57 (87.7\%) & 191 (95.5\%) & $+11.2\pp$ ($0.0004$) / $+8.7\pp$ ($0.0078$) \\
  & 1C NN-Ratio $d_2/d_1$ (Q5f, $\alpha{=}0.05$) & 165 (52.9\%) & 163 (52.2\%) & 189 (60.6\%) & 58 (89.2\%) & 192 (96.0\%) & $+9.6\pp$ ($0.0026$) / $+8.7\pp$ ($0.0053$) \\
  & 1C Linear $\Delta\ell/D$ (Q5f, $\alpha{=}0.05$) & 207 (66.3\%) & 181 (58.0\%) & 207 (66.3\%) & 56 (86.2\%) & 177 (88.5\%) & $+3.8\pp$ ($0.0887$) / $+2.9\pp$ ($0.1338$) \\
  & Pure-5GMM PSV (Q5f, $\alpha{=}0.05$) & 223 (71.5\%) & 186 (59.6\%) & 220 (70.5\%) & 56 (86.2\%) & 172 (86.0\%) & $+2.2\pp$ ($0.287$) / $-1.3\pp$ ($0.509$) \\
  & \cellcolor{TealBg}\textbf{Pure-1C PSV $\gamma_{\mathrm{LDA}}$ (Q5f, $\alpha{=}0.05$, Def.)} & \cellcolor{TealBg}\textbf{223 (71.5\%)} & \cellcolor{TealBg}\textbf{193 (61.9\%)} & \cellcolor{TealBg}\textbf{216 (69.2\%)} & \cellcolor{TealBg}55 (84.6\%) & \cellcolor{TealBg}165 (82.5\%) & \cellcolor{TealBg}\textbf{ref (Q5f $\alpha{=}0.05$)} \\
  & Pure-1C PSV $\gamma_{\mathrm{LDA}}$ (Q5f, $\alpha{=}0.10$) & 239 (76.6\%) & 201 (64.4\%) & 209 (67.0\%) & 50 (76.9\%) & 128 (64.0\%) & --- \\
  & 1C NN-Ratio $d_2/d_1$ (Skill5f, $\alpha{=}0.05$) & --- & \negv{15 (4.8\%)} & \negv{11 (3.5\%)} & 64 (98.5\%) & 200 (100\%) & $+50.0\pp$ ($0.0001$) / $+59.9\pp$ ($0.0001$)$^*$ \\
  & 1C Linear $\Delta\ell/D$ (Skill5f, $\alpha{=}0.05$) & --- & 147 (47.1\%) & 186 (59.6\%) & 59 (90.8\%) & 198 (99.0\%) & $+7.7\pp$ ($0.0005$) / $+3.8\pp$ ($0.1274$)$^*$ \\
  & Pure-1C PSV $\gamma_{\mathrm{LDA}}$ (Skill5f / Split500) & 206 / 196 & 171 / 163 & 198 / 190 & 57 / 57 & 186 / 196 & $+15.1$/$+17.3\pp$ vs.\ Raw ($p{\le}0.0002$)$^*$ \\
\midrule
\multirow{10}{*}{\shortstack[l]{\textbf{MoE}\\(30B-A3B)}}
  & \nullslot{} V1 (5-GMM + EV) & 221 (70.8\%) & 116 (37.2\%) & 147 (47.1\%) & 52 (80.0\%) & 47 (23.5\%) & $+23.7\pp$ ($0.0001$) / $+23.7\pp$ ($0.0001$) \\
  & 1C Raw-LDA $\Delta\ell$ (Q5f, $\alpha{=}0.05$) & 176 (56.4\%) & 149 (47.8\%) & 180 (57.7\%) & 54 (83.1\%) & 182 (91.0\%) & $+13.1\pp$ ($0.0005$) / $+13.1\pp$ ($0.0002$) \\
  & 1C NN-Ratio $d_2/d_1$ (Q5f, $\alpha{=}0.05$) & 159 (51.0\%) & 150 (48.1\%) & 177 (56.7\%) & 59 (90.8\%) & 172 (86.0\%) & $+12.8\pp$ ($0.0012$) / $+14.1\pp$ ($0.0002$) \\
  & 1C Linear $\Delta\ell/D$ (Q5f, $\alpha{=}0.05$) & 203 (65.1\%) & 171 (54.8\%) & 204 (65.4\%) & 56 (86.2\%) & 174 (87.0\%) & $+6.1\pp$ ($0.0104$) / $+5.4\pp$ ($0.0120$) \\
  & Pure-5GMM PSV (Q5f, $\alpha{=}0.05$) & 224 (71.8\%) & 191 (61.2\%) & 216 (69.2\%) & 56 (86.2\%) & 168 (84.0\%) & $-0.3\pp$ ($1.000$) / $+1.6\pp$ ($0.580$) \\
  & \cellcolor{TealBg}\textbf{Pure-1C PSV $\gamma_{\mathrm{LDA}}$ (Q5f, $\alpha{=}0.05$, Def.)} & \cellcolor{TealBg}\textbf{227 (72.8\%)} & \cellcolor{TealBg}\textbf{190 (60.9\%)} & \cellcolor{TealBg}\textbf{221 (70.8\%)} & \cellcolor{TealBg}55 (84.6\%) & \cellcolor{TealBg}169 (84.5\%) & \cellcolor{TealBg}\textbf{ref (Q5f $\alpha{=}0.05$)} \\
  & Pure-1C PSV $\gamma_{\mathrm{LDA}}$ (Q5f, $\alpha{=}0.10$) & 244 (78.2\%) & 201 (64.4\%) & 219 (70.2\%) & 52 (80.0\%) & 135 (67.5\%) & --- \\
  & 1C NN-Ratio $d_2/d_1$ (Skill5f, $\alpha{=}0.05$) & --- & \negv{13 (4.2\%)} & \negv{10 (3.2\%)} & 64 (98.5\%) & 200 (100\%) & $+51.3\pp$ ($0.0001$) / $+63.8\pp$ ($0.0001$)$^*$ \\
  & 1C Linear $\Delta\ell/D$ (Skill5f, $\alpha{=}0.05$) & --- & 150 (48.1\%) & 190 (60.9\%) & 58 (89.2\%) & 187 (93.5\%) & $+7.4\pp$ ($0.0010$) / $+6.1\pp$ ($0.0023$)$^*$ \\
  & Pure-1C PSV $\gamma_{\mathrm{LDA}}$ (Skill5f / Split500) & 211 / 211 & 173 / 173 & 209 / 209 & 57 / 57 & 186 / 186 & $+17.3$/$+16.4\pp$ vs.\ Raw ($p{=}0.0001$)$^*$ \\
\bottomrule
\end{tabular}%
}
\vspace{2pt}
\parbox{\textwidth}{\scriptsize $^*$\code{Skill5f} deltas compare Pure-1C PSV (\code{Skill5f}) against the matched \code{Skill5f} score row (\code{1C Raw-LDA Skill5f} achieves $124/312$ G4 and $144/312$ DS on Dense, and $119/312$ G4 and $158/312$ DS on MoE). All $p$-values are two-sided $52$-skill clustered permutation tests ($10{,}000$ resamples) on full-set paired success. Shared-hit unmount-abstention $2{\times}2$ CIs and matched-FPR sweeps appear in Appendix Tables~\ref{tab:app_paired_common} and~\ref{tab:app_geom_matched_risk}.}
\end{table}

\FloatBarrier
\subsubsection{Generalization Beyond the Skill Catalog}
\label{sec:external}

Does projective Fisher-LDA verification generalize beyond our GitHub skill corpus to third-party open-set routing problems? Table~\ref{tab:external_transfer} evaluates frozen prefix states $z(x)$ across \textbf{CLINC150}~\citep{larson2019clinc150}, \textbf{BANKING77}~\citep{casanueva2020banking77}, and strictly deduplicated \textbf{SuperNI-15}~\citep{wang2022superni} ($0$ train/test overlaps after $1{,}400$-character truncation), omitting the internal $\mathcal{D}_{\text{gen}}$ gate to isolate $\gamma_{\mathrm{LDA}}$ directly against matched single-centroid scores, Mahalanobis density, adapted \textsc{Latent-LoRA}, and a one-stage regularized least-squares ridge classifier (\textsc{SemRidge}, Appendix~\ref{app:repro}). Full per-suite tables ($10$ rows per intent suite and $11$ per \textsc{SuperNI} split, including Far-OOS) appear in Appendix~\ref{app:external_full}.

\begin{table}[ht!]
\centering
\caption{\textbf{External open-world routing transfer on \textsc{CLINC150}, \textsc{BANKING77}, and strictly deduplicated \textsc{SuperNI-15} (matched single-centroid nominator controls \code{1C Raw-LDA}, \code{1C NN-Ratio}, and \code{1C Linear} vs.\ \code{Pure-1C PSV}, plus \code{Mahalanobis}, one-stage ridge \code{SemRidge}, and adapted \textsc{Latent-LoRA}).} Separates curve-based \textbf{Near-OOD CCR@5\% FPR} from frozen $\alpha{=}0.05$ empirical leave-one-out calibration (\textbf{Known CCR / Near-Abs\%} on held-out unknown classes, and \textbf{All-Class Paired\%} on leave-one-target-out removal). Across all external suites, Pure-1C satisfies $\min_{j \neq k}\|\tilde{\mu}_j - \tilde{\mu}_k\|_2^2 \ge 178.6$ (zero clipping).}
\label{tab:external_transfer}
\scriptsize
\renewcommand{\arraystretch}{0.88}
\setlength{\tabcolsep}{2.2pt}
\resizebox{\textwidth}{!}{%
\begin{tabular}{@{}llrrrrrr@{}}
\toprule
\textbf{Benchmark / Split} & \textbf{Method (Frozen Prefix $z$)} & \multicolumn{3}{c}{\textbf{Qwen3.5-27B (Dense)}} & \multicolumn{3}{c}{\textbf{Qwen3-30B-A3B (MoE)}} \\
\cmidrule(lr){3-5}\cmidrule(lr){6-8}
 & & \textbf{Near @5\%$\uparrow$} & \textbf{Frozen CCR / Abs} & \textbf{All-Paired$\uparrow$} & \textbf{Near @5\%$\uparrow$} & \textbf{Frozen CCR / Abs} & \textbf{All-Paired$\uparrow$} \\
\midrule
\multirow{6}{*}{\shortstack[l]{\textbf{CLINC150}\\120 vs.\ Near30\\\& All-150 Pair}}
  & Mahalanobis (1C Dens.) & 53.78\% & 28.58 / 99.22\% & 21.31\% & 37.56\% & 21.78 / 98.89\% & 15.78\% \\
  & SemRidge (1-stage) & 74.39\% & 95.75 / \negv{46.22\%} & \textbf{89.11\%} & 59.28\% & 90.83 / \negv{62.89\%} & \textbf{83.42\%} \\
  & 1C Raw-LDA $\Delta\ell$ (matched) & 77.86\% & 74.28 / 95.56\% & 75.36\% & 63.94\% & 69.72 / 93.44\% & 66.11\% \\
  & 1C NN-Ratio $d_2/d_1$ (matched) & 80.81\% & 70.31 / 97.67\% & 69.62\% & \textbf{72.81\%} & 65.81 / 96.44\% & 61.18\% \\
  & 1C Linear $\Delta\ell/D$ (matched) & 82.61\% & 83.89 / 94.22\% & 82.22\% & 68.61\% & 77.28 / 92.56\% & 72.22\% \\
  & \cellcolor{TealBg}\textbf{\nullslot{} Pure-1C PSV ($\gamma_{\mathrm{LDA}}$)} & \cellcolor{TealBg}\pos{84.36\%} & \cellcolor{TealBg}\textbf{86.11 / 94.22\%} & \cellcolor{TealBg}83.04\% & \cellcolor{TealBg}71.08\% & \cellcolor{TealBg}\textbf{79.28 / 92.00\%} & \cellcolor{TealBg}72.67\% \\
\midrule
\multirow{6}{*}{\shortstack[l]{\textbf{BANKING77}\\60 vs.\ Near17\\\& All-77 Pair}}
  & Mahalanobis (1C Dens.) & 20.33\% & 14.71 / 96.91\% & 6.75\% & 15.58\% & 13.92 / 95.88\% & 6.36\% \\
  & SemRidge (1-stage) & 39.38\% & 82.21 / \negv{54.71\%} & 73.73\% & 31.21\% & 73.96 / \negv{64.71\%} & 65.16\% \\
  & 1C Raw-LDA $\Delta\ell$ (matched) & 36.96\% & 31.04 / 98.09\% & 57.34\% & 41.67\% & 33.83 / 98.09\% & 51.95\% \\
  & 1C NN-Ratio $d_2/d_1$ (matched) & 44.21\% & 42.46 / 95.44\% & 57.40\% & 47.04\% & 42.42 / 96.32\% & 52.60\% \\
  & 1C Linear $\Delta\ell/D$ (matched) & 45.62\% & 54.04 / 91.76\% & 71.82\% & 50.25\% & 55.42 / 92.94\% & 62.69\% \\
  & \cellcolor{TealBg}\textbf{\nullslot{} Pure-1C PSV ($\gamma_{\mathrm{LDA}}$)} & \cellcolor{TealBg}\pos{64.17\%} & \cellcolor{TealBg}\textbf{77.25 / 88.38\%} & \cellcolor{TealBg}\textbf{74.94\%} & \cellcolor{TealBg}\pos{59.71\%} & \cellcolor{TealBg}\textbf{69.42 / 90.15\%} & \cellcolor{TealBg}\textbf{66.20\%} \\
\midrule
\multirow{5}{*}{\shortstack[l]{\textbf{SuperNI-15}\\(\code{input\_only})\\10 vs.\ Near5\\\& All-15 Pair}}
  & Latent-LoRA L0 ($\epsilon{=}0.01$)$^*$ & 25.51\% & 21.51 / 98.67\% & 18.75\% & 19.57\% & 20.11 / 93.57\% & 16.93\% \\
  & Mahalanobis (1C Dens.) & 67.89\% & 26.92 / 100.0\% & 29.87\% & 51.24\% & 8.97 / 100.0\% & 11.56\% \\
  & SemRidge (1-stage) & 82.49\% & 99.78 / \negv{1.33\%} & \textbf{94.91\%} & \textbf{96.86\%} & 99.89 / \negv{17.07\%} & \textbf{94.99\%} \\
  & 1C Raw-LDA (matched) & \textbf{87.57\%} & 71.78 / 100.0\% & 79.80\% & 96.32\% & 63.57 / 100.0\% & 82.63\% \\
  & \cellcolor{TealBg}\textbf{\nullslot{} Pure-1C PSV} & \cellcolor{TealBg}76.54\% & \cellcolor{TealBg}\textbf{94.27 / 85.59\%} & \cellcolor{TealBg}82.78\% & \cellcolor{TealBg}93.95\% & \cellcolor{TealBg}\textbf{95.14 / 94.24\%} & \cellcolor{TealBg}89.39\% \\
\midrule
\multirow{5}{*}{\shortstack[l]{\textbf{SuperNI-15}\\(\code{inst\_input})\\10 vs.\ Near5\\\& All-15 Pair}}
  & Latent-LoRA L0 ($\epsilon{=}0.01$)$^*$ & 93.73\% & 89.73 / 98.45\% & 82.05\% & 88.54\% & 88.76 / 94.68\% & 78.56\% \\
  & Mahalanobis (1C Dens.) & 99.89\% & 99.89 / 100.0\% & 79.22\% & 97.84\% & 78.16 / 100.0\% & 79.14\% \\
  & SemRidge (1-stage) & 100.0\% & 100.0 / \negv{0.00\%} & \textbf{94.69\%} & 100.0\% & 100.0 / \negv{0.00\%} & 95.28\% \\
  & 1C Raw-LDA (matched) & 81.84\% & 60.43 / 100.0\% & 47.89\% & 100.0\% & 87.78 / 100.0\% & \textbf{99.93\%} \\
  & \cellcolor{TealBg}\textbf{\nullslot{} Pure-1C PSV} & \cellcolor{TealBg}\pos{100.0\%} & \cellcolor{TealBg}\textbf{100.0 / 100.0\%} & \cellcolor{TealBg}94.62\% & \cellcolor{TealBg}\pos{100.0\%} & \cellcolor{TealBg}\textbf{100.0 / 100.0\%} & \cellcolor{TealBg}94.11\% \\
\bottomrule
\end{tabular}%
}
\vspace{2pt}
\parbox{\textwidth}{\scriptsize $^*$\textsc{Latent-LoRA}'s Layer-$0$ $5$-component GMM router adapted to our unified hard top-$1$ open-world protocol ($\epsilon{=}0.01$, while $\epsilon{=}10^{-6}$ scores lower on all four splits, Appendix Table~\ref{tab:app_external_full}). On \textsc{CLINC150} Official-OOS ($1{,}000$ OOS), Pure-1C PSV vs.\ matched \code{1C Raw-LDA} improves CCR@5\% FPR from $80.87\%{\to}86.87\%$ ($+6.00\pp$, Dense) and $76.67\%{\to}82.58\%$ ($+5.91\pp$, MoE). Class-clustered two-sided permutation tests ($10{,}000$ resamples) apply strictly to \textbf{All-Paired} (\code{Pure-1C PSV} vs.\ competitor). Against \code{1C Raw-LDA}, gains are $+7.69$/$+6.56\pp$ ($p{=}0.0001$) on \textsc{CLINC150} ($N{=}4{,}500$), $+17.60$/$+14.25\pp$ ($p{=}0.0001$) on \textsc{BANKING77} ($N{=}3{,}080$), $+2.98$/$+6.76\pp$ ($p{=}0.661$/$0.313$) on \textsc{SuperNI} ($N{=}1{,}376$) \code{input\_only}, and $+46.73\pp$ ($p{=}0.0084$) Dense / $-5.81\pp$ ($p{=}0.063$) MoE on \code{inst\_input}. Against \code{1C Linear}, gains are $+3.12$/$+3.51\pp$ ($p{=}0.0096$/$0.0029$) on \textsc{BANKING77} and $+0.82$/$+0.44\pp$ ($p{=}0.135$/$0.491$) on \textsc{CLINC150}. Against \code{1C NN-Ratio}, gains are $+17.53$/$+13.60\pp$ ($p{=}0.0001$) on \textsc{BANKING77} and $+13.42$/$+11.49\pp$ ($p{=}0.0001$) on \textsc{CLINC150}. Against adapted \textsc{Latent-LoRA} ($\epsilon{=}0.01$) on \textsc{SuperNI} \code{input\_only}, gains reach $+64.03$/$+72.46\pp$ ($p{=}0.0001$).}
\end{table}

Table~\ref{tab:external_transfer} highlights three findings across external domains.
\begin{itemize}[leftmargin=1.4em, itemsep=1.5pt, topsep=2pt]
    \item \textbf{Strong matched-nominator gains on fine-grained intent detection.} On fine-grained \textsc{BANKING77} Near-17, $\gamma_{\mathrm{LDA}}$ lifts \textsc{CCR@5\% FPR} to $64.17\%$ (Dense) and $59.71\%$ (MoE), beating \code{1C Linear} by $+18.6$/$+9.5\pp$, \code{1C NN-Ratio} by $+20.0$/$+12.7\pp$, and \code{1C Raw-LDA} by $+27.2$/$+18.0\pp$, while winning all-$77$ paired removal over every matched score ($p{\le}0.0096$). On \textsc{CLINC150} Near-30, $\gamma_{\mathrm{LDA}}$ improves over \code{1C Linear} ($+1.8$/$+2.5\pp$) and \code{1C Raw-LDA} ($+6.5$/$+7.1\pp$), and whereas \code{1C NN-Ratio} edges MoE's swept curve, its frozen $150$-class paired success trails $\gamma_{\mathrm{LDA}}$ by $-11.5\pp$ ($p{=}0.0001$). Across all external suites, \code{1C Raw-LDA}'s calibrated $\tau$ spans $>500\times$ ($116.1{\to}61{,}327.2$), whereas $\gamma_{\mathrm{LDA}}$ stays within $[0.27, 0.71]$.
    \item \textbf{Seen-skill retirement vs.\ novel unseen-class abstention.} Discriminative \textsc{SemRidge} outperforms Pure-1C on seen-class paired removal on \textsc{CLINC150} and \textsc{SuperNI} \code{input\_only}, yet \emph{collapses on novel unseen-class abstention under frozen calibration} ($46.2$--$62.9\%$ on \textsc{CLINC150} Near-30, $54.7$--$64.7\%$ on \textsc{BANKING77} Near-17, and $0.0$--$17.1\%$ on \textsc{SuperNI} Near-5). Projective Fisher-LDA verification balances both regimes simultaneously.
    \item \textbf{Transparent counterexamples and empirical FPR scope.} On \textsc{SuperNI} \code{input\_only}, \code{1C Raw-LDA}, \code{1C Linear} ($87.1\%$/$96.0\%$, Appendix Table~\ref{tab:app_external_full}), and \textsc{SemRidge} score higher on the swept Near-5 curve than Pure-1C ($76.5\%$/$94.0\%$). Under frozen $\alpha{=}0.05$ calibration, however, Pure-1C lifts known CCR by $+22.5$/$+31.6\pp$ over \code{1C Raw-LDA} while incurring $14.4\%$ (Dense) and $5.8\%$ (MoE) empirical Near-5 FPR. Similarly, \textsc{BANKING77} Near-17 empirical FPR reaches $11.6\%$/$9.9\%$ at nominal $\alpha{=}0.05$, reinforcing that masked LOO calibration is an empirical threshold rather than a worst-case shift guarantee. On \textsc{SuperNI}, Pure-1C decisively outperforms adapted \textsc{Latent-LoRA} ($\epsilon{=}0.01$) on \code{input\_only} ($+64.0$/$+72.5\pp$, $p{=}0.0001$).
\end{itemize}

\FloatBarrier

\subsection{Efficiency, Compression, and Deployment}
\label{sec:efficiency}

\subsubsection{Storage Footprint and Post-Hoc Compression}
\label{sec:compress}

\begin{figure}[t]
\centering
\includegraphics[width=\textwidth]{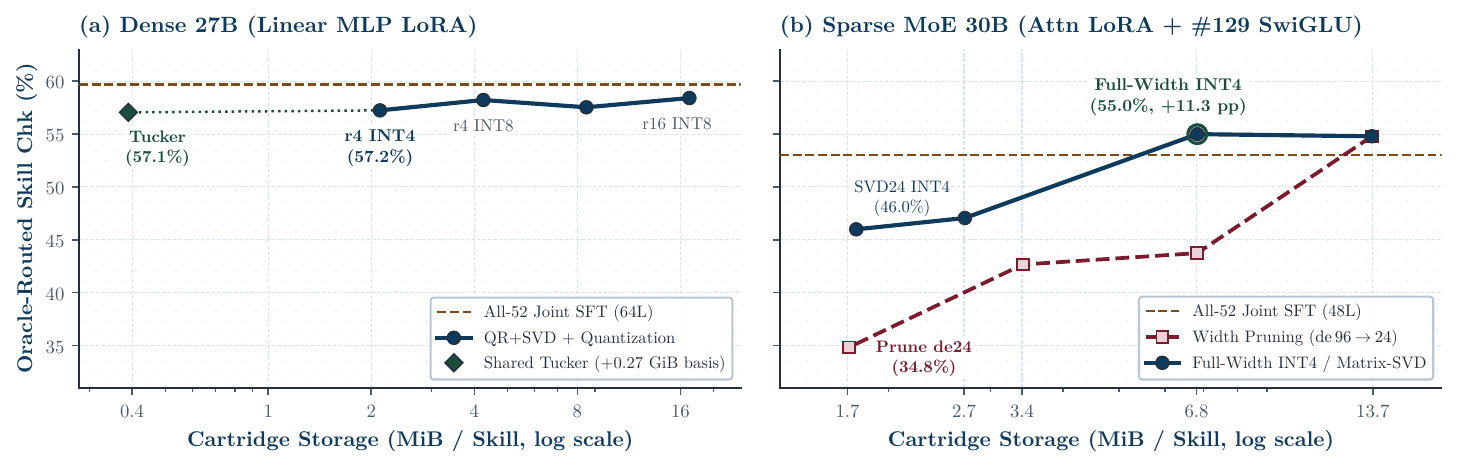}
\vspace{-4pt}
\caption{\textbf{Architecture-specific post-hoc cartridge compression trade-offs across 52 real GitHub skills (oracle-routed, quantize-then-dequantize simulation).} \textbf{(a)} Dense linear MLP LoRA compresses $16\times$ vs.\ BF16 ($8\times$ vs.\ INT8) to an estimated $2.12\,\text{MiB}$/skill under the $3\%$ metadata allowance ($2.19\,\text{MiB}$ exact $g{=}64$; \code{r4\_INT4}, projected $2.07$/$2.14\,\text{GiB}$ @ 1k) with $1.17\pp$ loss. \textbf{(b)} On Sparse MoE, jointly pruning SwiGLU width and attention LoRA rank loses $11$--$20\pp$, whereas \textbf{Full-Width \code{INT4}} ($6.82\,\text{MiB}$ $3\%$ estimate / $7.04\,\text{MiB}$ exact $g{=}64$, projected $6.66$/$6.87\,\text{GiB}$ @ 1k) preserves all $96$ neurons to reach $54.99\%$ ($+0.20\pp$ vs.\ INT8, $+11.25\pp$ vs.\ matched-budget pruning); \textbf{Matrix-SVD \code{INT4}} ($1.76$/$1.82\,\text{MiB}$) recovers $+11.15\pp$ over matched-budget pruning ($1.71$/$1.76\,\text{MiB}$).}
\label{fig:compression_law}
\end{figure}

Table~\ref{tab:compression_main} and Figure~\ref{fig:compression_law} evaluate matched-budget post-hoc quantize-then-dequantize compression across all $52$ GitHub cartridges ($1{,}022$ checkpoints) under oracle routing to isolate weight fidelity from routing errors (full $14$-configuration sweep, Shared Tucker decomposition, and Cloudflare native rank-$4$ training in Appendix~\ref{app:compression}).

\begin{table}[ht!]
\centering
\caption{\textbf{Matched-budget post-hoc cartridge compression across 52 GitHub skills (1,022 checkpoints, oracle-routed quantize-then-dequantize simulation).} Payload columns report both a uniform $3\%$ metadata allowance ($\text{numel}\times\text{bits}/8\times 1.03$) and exact per-group $g{=}64$ \code{fp16} scale accounting ($+3.125\%$ at \code{INT8}, $+6.25\%$ at \code{INT4}). Deltas ($\Delta$) are computed directly from integer checkpoint differences vs.\ each backbone's \code{INT8} baseline.}
\label{tab:compression_main}
\footnotesize
\setlength{\tabcolsep}{3.0pt}
\resizebox{\textwidth}{!}{%
\begin{tabular}{@{}llrrrrr@{}}
\toprule
\textbf{Arch.} & \textbf{Configuration} & \textbf{MiB / Skill} & \textbf{GiB @ 1k} & \textbf{Chk (/1,022)} & \textbf{Strict (/312)} & \textbf{$\Delta$ vs.\ INT8} \\
 & & \textbf{(3\% / $g{=}64$)} & \textbf{(3\% / $g{=}64$)} & & & \\
\midrule
\multirow{2}{*}{\shortstack[l]{\textbf{Dense}\\(MLP LoRA)}}
  & \code{r16\_INT8} (baseline) & 17.00 / 17.02 & 16.60 / 16.62 & 597 (58.41\%) & 90 (28.85\%) & $0.00\pp$ \\
  & \cellcolor{TealBg}\code{r4\_INT4} (SVD + INT4) & \cellcolor{TealBg}2.12 / 2.19 & \cellcolor{TealBg}2.07 / 2.14 & \cellcolor{TealBg}585 (57.24\%) & \cellcolor{TealBg}83 (26.60\%) & \cellcolor{TealBg}$-1.17\pp$ \\
\midrule
\multirow{5}{*}{\shortstack[l]{\textbf{MoE}\\(Attn LoRA\\+ SwiGLU)}}
  & \code{r16\_de96\_INT8} (base) & 13.65 / 13.66 & 13.33 / 13.34 & 560 (54.79\%) & 64 (20.51\%) & $0.00\pp$ \\
  & Prune \code{r8\_de48\_INT8} & 6.82 / 6.83 & 6.66 / 6.67 & 447 (43.74\%) & 37 (11.86\%) & $-11.06\pp$ \\
  & \cellcolor{TealBg}\code{FullWidth\_r16\_de96\_INT4} & \cellcolor{TealBg}6.82 / 7.04 & \cellcolor{TealBg}6.66 / 6.87 & \cellcolor{TealBg}562 (54.99\%) & \cellcolor{TealBg}62 (19.87\%) & \cellcolor{TealBg}$+0.20\pp$ \\
  & Prune \code{r4\_de24\_INT4} & 1.71 / 1.76 & 1.67 / 1.72 & 356 (34.83\%) & 28 (8.97\%) & $-19.96\pp$ \\
  & \code{SVD24\_SwiGLU\_r4\_INT4} & 1.76 / 1.82 & 1.72 / 1.77 & 470 (45.99\%) & 41 (13.14\%) & $-8.81\pp$ \\
\bottomrule
\end{tabular}%
}
\end{table}

Compression behavior follows each slot's algebraic structure. On linear \textbf{Dense} MLP LoRAs, QR+SVD rank truncation plus \code{INT4} (\code{r4\_INT4}) shrinks per-skill storage $8\times$ ($17.00{\to}2.12\,\text{MiB}$, or $2.19\,\text{MiB}$ exact $g{=}64$, projecting to $2.07$/$2.14\,\text{GiB}$ at $K{=}1{,}000$) while losing only $-1.17\pp$ checkpoints ($597{\to}585/1{,}022$, strict $90{\to}83/312$). On nonlinear \textbf{MoE} SwiGLU branches, hard width pruning (\code{r8\_de48\_INT8} and \code{r4\_de24\_INT4}) reduces recall by $11.06\pp$ and $19.96\pp$, whereas \code{FullWidth\_r16\_de96\_INT4} ($6.82$/$7.04\,\text{MiB}$, keeping all $96$ units at $4$-bit precision) matches \code{INT8} fidelity ($562/1{,}022$, $+0.20\pp$, beating width pruning by $+11.25\pp$ at matched budget). At the $1.8\,\text{MiB}$ tier, \code{SVD24\_SwiGLU\_r4\_INT4} recovers $+11.15\pp$ over \code{r4\_de24\_INT4}.

\subsubsection{Runtime Overhead and Single-Pass Latency}
\label{sec:runtime}

Because canonical \nullslot{} (\textbf{Pure-1C}) executes strictly inside a single $L_{\text{sem}}$ hook, its stored \code{fp32} router occupies only $402.03 \to 439.07\,\text{MiB}$ on Dense ($K{=}52 \to 1{,}000$, dominated by the fixed $400\,\text{MiB}$ matrix $L^{-\top}$ and $-32.9\%$ vs.\ V1) and $64.81 \to 79.63\,\text{MiB}$ on MoE ($-51.9\%$ vs.\ V1 and $96\times$ smaller than the $7{,}671\,\text{MiB}$ \code{Qwen3-Emb-4B} retriever). Fitting the complete router from cached $z$ vectors on GPU takes $6.35\,\text{s}$ on Dense and $1.10\,\text{s}$ on MoE.

Table~\ref{tab:cascade_ttft} profiles live single-query (\code{bs=1}) H800 single-pass TTFT on a quiet dedicated GPU across three prompt slices: $64$ public prompts (\code{Pub64}), $63$ mixed prompts (\code{Strat63}), and $64$ activated skill prompts (\code{Act64}). Runs are bracketed by pre- and post-pass Base timings in Env~A (drift $\le 0.45\,\text{ms}$ on all suites except Dense \code{Strat63} at $2.53\,\text{ms}$), separating end-to-end TTFT, full in-hook online routing time (slicing, pooling, whitening, catalog scan, $O(1)$ $\gamma_{\mathrm{LDA}}$, host sync, and bank latch), and the isolated precomputed-feature kernel. Live single-pass Pure-1C matches offline \code{bs=1} decisions on all $191/191$ prompts across \code{bf16} $K{=}52$, physical \code{INT8} $K{=}52$, and real unpadded $K{=}1{,}000$ routing weights (over $52$ mounted cartridges), with zero maximum first-step logit difference ($0.0$) on $K{=}52$ abstained ($16/16$, $64/64$ first-token parity) and active ($16/16$) checks. At real unpadded $K{=}1{,}000$, \code{Pub64} TTFT stays within $+0.90\,\text{ms}$ (Dense) and $+0.50\,\text{ms}$ (MoE) of unwrapped Base, while full in-hook routing averages $0.365$--$0.438\,\text{ms}$ (Dense) and $0.248$--$0.320\,\text{ms}$ (MoE), staying strictly below $0.5\,\text{ms}$ across every query as $19.2\times$ catalog growth ($K{=}52{\to}1{,}000$) adds at most $+0.022\,\text{ms}$.

\begin{table}[ht!]
\centering
\caption{\textbf{Live single-pass canonical \nullslot{} (Pure-1C, $\alpha{=}0.05$) H800 TTFT (\code{bs=1}, quiet dedicated GPU, pre/post Base-bracketed Env~A session), full in-hook online routing latency, precomputed-feature kernel, and stored \code{fp32} router size.} Live single-pass routing matches offline \code{bs=1} decisions on all $191/191$ prompts across \code{bf16} $K{=}52$, physical \code{INT8} $K{=}52$, and real unpadded $K{=}1{,}000$ routing weights (with $52$ mounted execution cartridges), with exact $0.0$ max abs first-step full-vocabulary logit diff on $K{=}52$ abstained ($16/16$, $64/64$ first-token parity) and active ($16/16$) checks.}
\label{tab:cascade_ttft}
\scriptsize
\renewcommand{\arraystretch}{0.90}
\setlength{\tabcolsep}{2.2pt}
\resizebox{\textwidth}{!}{%
\begin{tabular}{@{}lrrrrrr@{}}
\toprule
\textbf{System (\code{bs=1} H800, Single Pass)} & \multicolumn{3}{c}{\textbf{Qwen3.5-27B (Dense), mean [p95] ms}} & \multicolumn{3}{c}{\textbf{Qwen3-30B-A3B (MoE), mean [p95] ms}} \\
\cmidrule(lr){2-4}\cmidrule(lr){5-7}
 & \textbf{Pub64 (Act.)} & \textbf{Strat63 (Act.)} & \textbf{Act64 (Act.)} & \textbf{Pub64 (Act.)} & \textbf{Strat63 (Act.)} & \textbf{Act64 (Act.)} \\
\midrule
\multicolumn{7}{@{}l}{\textbf{\color{Navy}(a) End-to-End Single-Pass TTFT (mean [p95] ms; $191/191$ parity; $0.0/0.0$ $K{=}52$ max abs logit diff)}} \\
\midrule
Frozen Base (Unwrapped, pre / post avg)$^\dagger$ & 71.13 [87.6] (0/64) & 67.78 [70.7] (0/63) & 66.17 [69.9] (0/64) & 36.05 [41.1] (0/64) & 34.34 [36.1] (0/63) & 34.51 [35.9] (0/64) \\
\nullslot{} Pure-1C (\code{bf16}, $K{=}52$) & 72.16 [88.1] (0/64) & 69.02 [72.9] (46/63) & 69.39 [72.7] (63/64) & 36.56 [41.4] (0/64) & 38.12 [41.0] (42/63) & 39.38 [41.2] (63/64) \\
\nullslot{} Pure-1C (Phys.\ \code{INT8}, $K{=}52$) & 72.05 [88.0] (0/64) & 69.33 [72.9] (46/63) & 69.80 [73.5] (63/64) & 36.40 [41.3] (0/64) & 38.96 [43.5] (42/63) & 40.82 [42.4] (63/64) \\
\rowcolor{TealBg}
\textbf{\nullslot{} Pure-1C (Phys.\ \code{INT8}, $K{=}1{,}000^*$)} & \textbf{72.03 [87.9] (0/64)} & \textbf{69.38 [73.5] (47/63)} & \textbf{70.02 [75.0] (64/64)} & \textbf{36.55 [41.1] (0/64)} & \textbf{39.67 [42.5] (46/63)} & \textbf{40.87 [42.1] (64/64)} \\
\midrule
\multicolumn{7}{@{}l}{\textbf{\color{Navy}(b) Full In-Hook Online Routing Overhead Inside $L_{\text{sem}}$ Hook (mean [p95] / max ms)}} \\
\midrule
Pure-1C Full Hook (Real $K{=}52$) & 0.343 [0.368] / 0.382 & 0.418 [0.458] / 0.476 & 0.421 [0.458] / 0.477 & 0.244 [0.296] / 0.358 & 0.312 [0.350] / 0.398 & 0.317 [0.361] / 0.380 \\
\rowcolor{TealBg}
\textbf{Pure-1C Full Hook (Real $K{=}1{,}000$)} & \textbf{0.365 [0.396] / 0.422} & \textbf{0.427 [0.458] / 0.495} & \textbf{0.438 [0.470] / 0.481} & \textbf{0.248 [0.288] / 0.319} & \textbf{0.312 [0.353] / 0.382} & \textbf{0.320 [0.357] / 0.418} \\
\midrule
\multicolumn{7}{@{}l}{\textbf{\color{Navy}(c) Precomputed-Feature \code{fp32} Scoring Kernel (median [p95] ms), Fit Time, and Stored \code{fp32} Router Size}} \\
\midrule
\nullslot{} V1 (5-GMM + EV, $K{=}1{,}000$) & \multicolumn{3}{r}{0.283 / 0.329 ms (abs/act) \;\;|\;\; 653.96 MiB} & \multicolumn{3}{r}{0.132 / 0.177 ms (abs/act) \;\;|\;\; 165.62 MiB} \\
Pure-5GMM PSV ($K{=}1{,}000$) & \multicolumn{3}{r}{0.433 [0.457] ms \;\;|\;\; fit 7.82 s \;\;|\;\; 595.35 MiB} & \multicolumn{3}{r}{0.274 [0.307] ms \;\;|\;\; fit 1.81 s \;\;|\;\; 142.17 MiB} \\
\rowcolor{TealBg}
\textbf{\nullslot{} Pure-1C ($K{=}52 \to 1{,}000$)} & \multicolumn{3}{r}{\textbf{0.291 [0.312] ms ($1$k) \;\;|\;\; fit 6.35 s \;\;|\;\; 402.03 $\to$ 439.07 MiB}} & \multicolumn{3}{r}{\textbf{0.165 [0.185] ms ($1$k) \;\;|\;\; fit 1.10 s \;\;|\;\; 79.63 MiB ($64.81$ @ $52$)}} \\
\bottomrule
\end{tabular}%
}
\vspace{2pt}
\parbox{\textwidth}{\scriptsize $^*$Real unpadded $1{,}000$-entry routing candidates competing live over $52$ physically mounted execution cartridges (\code{Act64} is pre-screened to slots $0$--$51$, while on \code{Strat63}, $47/63$ Dense and $46/63$ MoE queries activate slots $0$--$51$ with $0$ activating $52$--$999$). $^\dagger$Exact pre/post Base means on Dense are \code{Pub64} $71.06/71.19$, \code{Strat63} $69.04/66.51$, \code{Act64}$_{52}$ $66.31/65.99$, and \code{Act64}$_{1\text{k}}$ $66.42/65.97$ (the table shows the $4$-pass average across both $K{=}52$ and $K{=}1{,}000$ brackets), and on MoE are \code{Pub64} $36.17/35.93$, \code{Strat63} $34.38/34.30$, \code{Act64}$_{52}$ $34.50/34.46$, and \code{Act64}$_{1\text{k}}$ $34.38/34.70$. On $K{=}52$ \code{Act64}, $1/64$ borderline query abstained identically offline and live ($63/64$ active, $191/191$ exact parity).}
\end{table}

Table~\ref{tab:e2e_ttft} provides a same-session H800 reference comparing our earlier unpadded $K{=}52$ single-pass \evnull{} bank (over $52$ mounted cartridges, whose end-to-end TTFT closely matches $K{=}52$ Pure-1C) against external retrieval and two-pass routing. Calibrated \textsc{Prompt-RAG} ($4\text{B}$ retriever $+$ ${\sim}1{,}700$-token manual prefill) is $4.29$--$5.71\times$ slower on Dense and $2.10$--$2.56\times$ slower on MoE than single-pass execution. Relative to unwrapped Base on \code{Strat63} (Table~\ref{tab:e2e_ttft}b), two-pass \textsc{PMDRouter} takes $1.97\times$ on Dense in all three modes and $2.26\times$, $2.17\times$, and $1.52\times$ on MoE for Closed, \code{EV-Rerun} (running Pass~2 even on abstentions), and \code{EV-Reuse-P1} (reusing Pass~1 logits on abstentions), respectively. Relative to the same-session \code{INT8} single-pass bank, it takes $1.91$--$1.92\times$ on Dense and $1.95\times$/$1.87\times$/$1.31\times$ on MoE, where $40/63$ MoE prompts abstain under \code{EV-Reuse-P1} while activated requests still pay two passes. On $64$-token decode ($16$ prompts, \code{bs=1}, unpadded $K{=}52$ \evnull{} bank), abstained execution stays within $0.9\%$ of unwrapped Base ($2{,}640$--$2{,}670$ vs.\ $2{,}662\,\text{ms}$ on Dense and $1{,}585$--$1{,}586$ vs.\ $1{,}576\,\text{ms}$ on MoE). Active Dense decode stays faster than \textsc{Prompt-RAG} ($2{,}777$--$2{,}842$ vs.\ $2{,}991\,\text{ms}$ decode plus $15\,\text{ms}$ $4\text{B}$ retrieval), whereas unfused per-layer PyTorch dispatch adds $+3.38\,\text{ms/tok}$ (\code{bf16}) and $+5.58\,\text{ms/tok}$ (\code{INT8}) on active MoE decode (Appendix~\ref{app:repro}).

\begin{table}[ht!]
\centering
\caption{\textbf{Reference single-session H800 TTFT (\code{bs=1}, Env~A) comparing unpadded $K{=}52$ single-pass execution (\evnull{} bank, $52$ mounted slots) against calibrated \textsc{Prompt-RAG} (Panel~a) and two-pass \textsc{PMDRouter} (Panel~b).} At the same $K{=}52$ physical \code{INT8} scale, single-pass \nullslot{} Pure-1C achieves closely matched \code{Act64} TTFT ($69.80$/$40.82\,\text{ms}$ in Table~\ref{tab:cascade_ttft} vs.\ $70.47$/$40.30\,\text{ms}$ in Panel~a, separate sessions) while avoiding \textsc{Prompt-RAG}'s ${\sim}1{,}700$-token manual prefill and \textsc{PMDRouter}'s second forward pass.}
\label{tab:e2e_ttft}
\footnotesize
\setlength{\tabcolsep}{2.8pt}
\resizebox{\textwidth}{!}{%
\begin{tabular}{@{}lrrrrrr@{}}
\toprule
\multicolumn{7}{@{}l}{\textbf{\color{Navy}(a) Single-Pass Execution vs.\ Calibrated \textsc{Prompt-RAG} (\code{bs=1} H800, mean ms $\downarrow$)}} \\
\midrule
\textbf{System} & \multicolumn{3}{c}{\textbf{Qwen3.5-27B (Dense), ms $\downarrow$}} & \multicolumn{3}{c}{\textbf{Qwen3-30B-A3B (MoE), ms $\downarrow$}} \\
\cmidrule(lr){2-4}\cmidrule(lr){5-7}
 & \textbf{Pub64} & \textbf{Strat63} & \textbf{Act64} & \textbf{Pub64} & \textbf{Strat63} & \textbf{Act64} \\
\midrule
Frozen Base (Unwrapped, $0$ manual tok) & 70.09 & 65.30 & 65.22 & 35.41$^\dagger$ & 33.71 & 34.08 \\
\rowcolor{TealBg}
Single-Pass Bank (\code{bf16} / Phys.\ \code{INT8}, $K{=}52$) & 71.25 / 70.86 & 67.79 / 67.98 & 67.87 / 70.47 & 39.01$^\dagger$ / 36.05 & 38.74 / 39.82 & 38.69 / 40.30 \\
\textsc{Prompt-RAG} ($4\text{B}$ FullDoc EV, total) & --- & 291.44 & 387.56 & --- & 83.56 & 99.06 \\
\quad \emph{Speedup (Single-Pass \code{bf16} / \code{INT8})} & --- & \textbf{4.30 / 4.29$\times$} & \textbf{5.71 / 5.50$\times$} & --- & \textbf{2.16 / 2.10$\times$} & \textbf{2.56 / 2.46$\times$} \\
\midrule
\multicolumn{7}{@{}l}{\textbf{\color{Navy}(b) Same-Session Identical-Prompt Single-Pass Bank vs.\ Two-Pass \textsc{PMDRouter} ($K{=}52$, mean [p95] ms $\downarrow$)}} \\
\midrule
\textbf{System (Interleaved Env~A Session)} & \multicolumn{3}{c}{\textbf{Qwen3.5-27B (Dense)}} & \multicolumn{3}{c}{\textbf{Qwen3-30B-A3B (MoE)}} \\
\cmidrule(lr){2-4}\cmidrule(lr){5-7}
 & \textbf{Pub64 (Act.)} & \textbf{Strat63 (Act.)} & \textbf{Strat63 Ratio} & \textbf{Pub64 (Act.)} & \textbf{Strat63 (Act.)} & \textbf{Strat63 Ratio} \\
\midrule
Frozen Base (Unwrapped, pre/post avg) & 73.84 [89.6] (0/64) & 68.34 [73.2] (0/63) & 1.00$\times$ & 36.49 [41.1] (0/64) & 35.62 [38.0] (0/63) & 1.00$\times$ \\
\rowcolor{TealBg}
Single-Pass Bank (Phys.\ \code{INT8}, $K{=}52$) & 72.60 [89.3] (0/64) & 70.28 [74.9] (50/63) & 1.03$\times$ & 36.71 [41.2] (0/64) & 41.26 [43.2] (55/63) & 1.16$\times$ \\
\textsc{PMDRouter} Two-Pass (Closed, \code{INT8}) & 145.85 [179.5] (64/64) & 134.62 [143.2] (63/63) & \textbf{1.97$\times$} & 83.55 [91.3] (64/64) & 80.61 [84.5] (63/63) & \textbf{2.26$\times$} \\
\textsc{PMDRouter} Two-Pass (EV-Rerun, \code{INT8}) & 143.63 [177.7] (0/64) & 134.43 [143.5] (63/63) & 1.97$\times$ & 77.55 [85.9] (0/64) & 77.11 [82.4] (23/63) & 2.17$\times$ \\
\textsc{PMDRouter} Two-Pass (EV-Reuse-P1)$^\mathsection$ & 69.13 [87.8] (0/64) & 134.66 [141.9] (63/63) & 1.97$\times$ & 40.32 [45.6] (0/64) & 54.01 [82.6] (23/63) & 1.52$\times$ \\
\bottomrule
\end{tabular}%
}
\vspace{2pt}
\parbox{\textwidth}{\scriptsize $^\dagger$Panel~(a) MoE \code{Pub64} reports steady-state post-pass Base ($35.41\,\text{ms}$), because a brief pre-pass host transient affected pre-pass Base ($39.07\,\text{ms}$) and \code{bf16} $K{=}52$ \code{Pub64} ($39.01\,\text{ms}$), while subsequent passes settled at $35.95$--$36.23\,\text{ms}$. $^\mathsection$\code{EV-Rerun} runs Pass~2 even on abstained queries, whereas \code{EV-Reuse-P1} returns Pass~1 greedy logits directly on abstentions (\code{use\_cache=False}) while retaining the full two-pass penalty on every activated request (on MoE \code{Strat63}, $40/63$ queries abstain under EV gating).}
\end{table}
\FloatBarrier

\section{Limitations}
\label{sec:limitations}

Three main limitations define the scope of our current results and point to natural next steps.
\begin{enumerate}[leftmargin=1.5em, itemsep=2.5pt, topsep=3pt]
    \item \textbf{Scope of capability execution.} \nullslot{} activates at most one cartridge per request ($g_{\mathcal{M}}(x) \in \{\varnothing\} \cup \mathcal{M}$) and compiles manuals via single-turn Q\&A self-distillation. In an exploratory $22$-task Docker-verified multi-step agent diagnostic on \textsc{SkillsBench}~\citep{li2026skillsbench} (Appendix~\ref{app:skillsbench_diag}), \textbf{Qwen3.5-27B} passed $4/22$ as Frozen Base, $6/22$ under Oracle Skill Prompting, and $2/22$ under single-turn Oracle Cartridge (with turn-$0$ paired routing at $9/22$ for \nullslot{}-PSV vs.\ $12/22$ for V1 and $7/22$ for $4\text{B}$ FullDoc). Single-turn Q\&A distillation therefore did not show a transfer benefit to long-horizon multi-step tool trajectories in this diagnostic ($p{=}0.674$/$0.121$), motivating trajectory-level distillation, multi-cartridge composition, and long-prompt router calibration.
    \item \textbf{Open-world calibration under distribution shift.} Our masked leave-one-out threshold $\tau_{\alpha}$ is an empirical quantile calibration rather than a finite-sample distribution-shift guarantee. Empirical unseen near-OOD FPR can exceed nominal $\alpha{=}0.05$ under domain shift (for example, ${\sim}10$--$12\%$ on \textsc{BANKING77} Near-17, and MoE Stage~2 at $K{=}150$ in Table~\ref{tab:lifecycle_300} had $2/1{,}983$ $7$-Bench and $1/905$ \textsc{Pub905} leaks before returning to $0/0/0$ at $K{=}300$). Projective normalization is also not the best choice on every negative slice, trading abstention on synthetic same-template \textsc{HO-PB200} and \textsc{SuperNI} \code{input\_only} relative to \code{1C Raw-LDA}. In addition, recall depends on compile-corpus dispersion (comparing Table~\ref{tab:scaling_1k}'s $8$-prompt corpus against Table~\ref{tab:lifecycle_300}'s $32$-entry distilled corpus, which reduces Stage~3 \textsc{Core-52} checkpoint recall by $-7.4$/$-7.2\pp$ and Stage~5 $K{=}273$ policy routing to $7$--$8/18$). Finally, instant index masking ($\mathcal{M}'{=}\mathcal{M}\setminus\{j\}$) disables execution immediately without removing statistical traces of retired skills from $\Sigma_{\text{pool}}$. Strict statistical deletion requires running the closed-form refit ($4.3$--$24.5\,\text{s}$).
    \item \textbf{Compilation and serving costs.} Compiling each cartridge offline requires self-distillation and a per-skill optimizer loop ($41.3\,\text{s}$ mean on MoE and $66.6\,\text{s}$ on Dense native-\code{r4}). Router memory is dominated by the fixed $2d{\times}2d$ \code{fp32} whitening matrix $L^{-\top}$ ($400$/$64\,\text{MiB}$ on Dense/MoE, motivating low-rank whitening approximations toward $10^4+$ catalogs). Finally, Table~\ref{tab:compression_main}'s \code{INT4} sweeps and Table~\ref{tab:lifecycle_300}'s $300$-skill MoE bank use simulated quantization stored in base precision, and unfused per-layer PyTorch dispatch adds $+3.38\,\text{ms/tok}$ (\code{bf16}) on active MoE decode. Pairing \nullslot{} with hypernetwork compilers~\citep{charakorn2026doctolora,zhao2026parametricskills} and fused packed-\code{INT4} serving kernels directly addresses these gaps.
\end{enumerate}

\section{Conclusion}
\label{sec:conclusion}

We introduced \nullslot{}, a prefix-frozen modular architecture that enables frozen language models to manage evolving parametric capabilities after deployment. Its central design separates invariant capability addressing from isolated posterior execution, allowing individual cartridges to be activated, replaced, and retired across hybrid dense and sparse MoE backbones while keeping base parameters read-only and preserving bit-identical base behavior on abstentions. \textbf{Pure-1C} complements this architecture by separating candidate nomination from activation verification through an exact projective Fisher-LDA decision in whitened prefix space, calibrated directly from masked compile-time splits with zero gradient training or external retrieval models. Across two $27\text{B}$--$30\text{B}$ backbones, catalogs of up to $1{,}000$ skills, external intent and instruction benchmarks, and a $6$-stage lifecycle over $300$ real trained cartridges, our experiments show that projective normalization keeps frozen thresholds stable by preventing scale-induced over-rejection and sharpens ranking on diverse unseen near-OOD queries. They also demonstrate that a frozen model can manage hundreds of independent parametric modules while exposing clear boundaries across retired capabilities, unseen requests, and compile-corpus dispersion. Together, these results argue for treating post-deployment capability management as a core problem in modular language models, so a deployed model knows both when a capability applies and when retiring it should return the same request to the base model.

% --- Bibliography ---
\bibliographystyle{plainnat}
\bibliography{refs}

% --- Appendix ---
\clearpage
\appendix
\section{Benchmark Suite Inventory}
\label{app:benchmark}

Table~\ref{tab:app_inventory} lists the exact inventory of skills, held-out queries, and checkpoints across our core, scaling, public, and policy suites (additional holdout negative slices, external benchmarks, and the $22$-task \textsc{SkillsBench} diagnostic are detailed in Appendices~\ref{app:repro}, \ref{app:skillsbench_diag}, and~\ref{app:external_full}). The core $52$-skill benchmark ($312$ questions), \textsc{Unm65}, \textsc{Sis100}, the $905$-prompt public generation suite, and the $1{,}983$-prompt $7$-benchmark leak suite are identical across both backbones. For the $248$ additional real GitHub manuals introduced at $K{=}150$ and $K{=}300$, evaluation queries were generated separately per backbone, as were self-distilled training answers.

\begin{table}[ht]
\centering
\caption{\textbf{Core, scaling, public, and policy suite inventory.} Identical query sets are shared across \textbf{Qwen3.5-27B} and \textbf{Qwen3-30B-A3B} except for the $+248$ extra real-skill queries at $K{\ge}150$ (generated per backbone).}
\label{tab:app_inventory}
\scriptsize
\resizebox{\textwidth}{!}{%
\begin{tabular}{@{}lrrrr@{}}
\toprule
\textbf{Evaluation Suite / Repository} & \textbf{Skills} & \textbf{Held-Out Qs} & \textbf{Checkpoints} & \textbf{Role} \\
\midrule
\code{cloudflare/skills} & 16 & 96 & 307 & Core eval + removal target \\
\code{huggingface/skills} & 12 & 72 & 241 & Core eval \\
\code{trailofbits/skills} & 12 & 72 & 240 & Core eval (security auditing) \\
\code{skillsbench}~\citep{li2026skillsbench} & 12 & 72 & 234 & Core eval + single-repo control \\
\midrule
\textbf{Core 4-Repo Total} & \textbf{52} & \textbf{312} & \textbf{1,022} & Main eval + Blind Judge (Dense 27B outputs only) \\
Real Unmounted Siblings (\textsc{Unm65}) & 20 & 65 & --- & Fine-grained open-world abstention ($5$ skills/repo) \\
Synthetic Sister Negatives (\textsc{Sis100}) & --- & 100 & --- & Near-domain negative abstention \\
Intermediate Scaling Pool ($K{=}150$) & 150 & 508 & --- & Scaling checkpoint ($+98$ real manuals, $+196$ Qs) \\
All-Real GitHub Scaling Pool ($K{=}300$) & 300 & 808 & --- & Real-manual scaling ($+248$ real manuals, $+496$ Qs) \\
1k Scaling Pool ($K{=}1{,}000$) & 1,000 & 2,208 & --- & $+700$ anchor-named playbooks ($+1{,}400$ Qs; $63.4\%$) \\
Policy Conflict Pairs (4 domains $\times 2$) & 8 & 24 / 48 & 72 / 144 & Untagged $v_1{\to}v_2$ + 8-cartridge multi-tenant \\
Public Gen Suite (\textsc{Pub905}) & --- & 905$^\dagger$ & --- & Generative preservation ($541$ IFEval, $164$ HE/HE+, $200$ GSM8K) \\
7-Bench Router Leak Suite & --- & 1,983$^\ddagger$ & --- & Broad OOD routing leak audit \\
\bottomrule
\end{tabular}%
}
\vspace{2pt}
\parbox{\textwidth}{\scriptsize $^\dagger$\textsc{HumanEval+} re-evaluates the same $164$ \textsc{HumanEval} generations on augmented tests and is not double-counted in $905$. $^\ddagger$The exact $1{,}983$-prompt breakdown combines $541$ \textsc{IFEval} (no-think) + $200$ \textsc{IFEval} (think, strided \code{[::2][:200]} sharing base prompts with \textsc{IFEval} no-think) + $164$ \textsc{HumanEval} + $200$ \textsc{MATH-500} + $200$ \textsc{GSM8K} + $198$ \textsc{GPQA Diamond} + $280$ \textsc{MMLU-Pro} ($14{\times}20$) + $200$ \textsc{ARC-Challenge}.}
\end{table}

\FloatBarrier
\section{Mathematical Details of Legacy Baseline (\nullslot{} V1 / \evnull{})}
\label{app:math}

Whereas our canonical \nullslot{} (\textbf{Pure-1C}) uses a single frozen-prefix hook at $L_{\text{sem}}$, one whitened centroid per skill, and exact projective Fisher-LDA verification $\gamma_{\mathrm{LDA}}$ (Section~\ref{sec:ev_nullleaf}), our earlier two-hook ablation (\textbf{\nullslot{} V1}) paired a $5$-component pooled-covariance \textsc{Prefix-GMM} Stage~1 ($\ell_k^{\text{GMM}}(z) = \operatorname{logsumexp}_{m=1}^5(\log \pi_{k,m} - \frac{1}{2}\|x_w - \tilde{\mu}_{k,m}\|_2^2)$) with a dual-channel counterfactual ridge Stage~2 (\evnull{}), lazily pooling $W{=}4$ sliding windows $\{u_t(x)\}$ at a second local layer $L_{\text{loc}}$ ($L_{\text{loc}}{=}11$ dense, $8$ MoE) and computing $s_k(x) = 0.45\max_t(u_t^\top \tilde{w}_k^{\text{loc}} + \tilde{b}_k^{\text{loc}}) + 0.55(z^\top \tilde{w}_k^{\text{sem}} + \tilde{b}_k^{\text{sem}})$. We retain the complete V1 derivation below for full reproducibility of the V1 and \evnull{} ablations in Section~\ref{sec:main_eval}.

\paragraph{Anchor Selection, Shared-Background Woodbury Update, and LOO Normalization.}
In Stage~2 Channel~1 ($L_{\text{loc}}$, sliding window $W{=}4$), each skill $d_k$ is paired with counterfactual null queries preserving the syntactic shell while replacing tool-specific terms with generic placeholders, yielding up to $n_n \le 64$ counterfactual window vectors $N_k \in \mathbb{R}^{n_n \times d}$ (set $\mathcal{N}_k^{\text{cf}}$). Candidate positive windows $u$ are ranked by combined counterfactual and inter-skill novelty:
\begin{equation}
    \nu_k(u) = 0.55\!\left(1 - \max_{v \in \mathcal{N}_k^{\text{cf}}} u^\top v\right) + 0.45\!\left(1 - \max_{j \neq k} u^\top \mu_j\right),
    \label{eq:nov}
\end{equation}
where $\mu_j$ is the $\ell_2$-normalized mean positive window of skill $j$. The top-$n_a$ windows ($n_a \le 48$) form anchor matrix $A_k \in \mathbb{R}^{n_a \times d}$ (rows $a_{k,i}^\top$, mean $\bar{a}_k = \frac{1}{n_a}\sum_i a_{k,i}$), with remaining windows forming context windows $C_k$.

To avoid per-skill $O(K d^3)$ matrix inversions, \evnull{} forms sample-mean second-moment matrices $G_S = \frac{1}{|S|}\sum_{u \in S} u u^\top$ over pooled anchor windows ($G_{\text{anc}}$), pooled context windows ($G_{\text{ctx}}$), and compile-time general calibration negative windows $\mathcal{D}_{\text{gen}}$ ($G_{\text{gen}}$, disjoint from all evaluation sets, Appendix~\ref{app:repro}), constructing one shared background matrix:
\begin{equation}
    G_{\text{bg}} = 2.50\, G_{\text{anc}} + 0.60\, G_{\text{ctx}} + 0.40\, G_{\text{gen}} + \lambda_{\text{loc}} I_d,
    \qquad \lambda_{\text{loc}} = 0.15.
    \label{eq:g_bg}
\end{equation}
Each skill $k$ forms $G_k = G_{\text{bg}} + U_k^\top U_k$, where $U_k = [A_k / \sqrt{n_a};\; N_k \sqrt{0.5 / n_n}] \in \mathbb{R}^{m \times d}$ ($m = n_a + n_n \le 112$). Precomputing $G_{\text{bg}}^{-1} \in \mathbb{R}^{d \times d}$ once costs $O(d^3)$, and applying the Matrix Inversion Lemma yields
\begin{equation}
    G_k^{-1} A_k^\top = G_{\text{bg}}^{-1} A_k^\top - P_k \big(I_m + U_k P_k\big)^{-1} \big(U_k G_{\text{bg}}^{-1} A_k^\top\big),
    \qquad P_k = G_{\text{bg}}^{-1} U_k^\top,
    \label{eq:woodbury}
\end{equation}
which requires an $m \times m$ Cholesky solve ($O(m^3)$) and matrix products ($O(d^2 m + d m^2)$) per skill rather than per-skill $O(d^3)$ inversion. Writing $M_k = G_k^{-1} A_k^\top$, we obtain the ridge vector $w_k^{\text{loc}} = \frac{1}{n_a} M_k \mathbf{1}$ and the raw fixed-background leverage diagonal $h_{k,i}^{\text{raw}} = \frac{1}{n_a} a_{k,i}^\top M_{k,:,i}$. Holding the pooled background $G_{\text{bg}}$, anchor set $A_k$, and sample weights fixed, the Sherman--Morrison identity gives the exact leave-one-anchor-out score $(a_{k,i}^\top w_k^{\text{loc}} - h_{k,i}^{\text{raw}})/(1 - h_{k,i}^{\text{raw}})$. In implementation we clip leverage to $\tilde{h}_{k,i} = \min(h_{k,i}^{\text{raw}}, 0.90)$ for numerical stability, compute $\mu_k^{+,\text{LOO}} = \frac{1}{n_a}\sum_i \hat{y}_{k,i}^{\text{LOO}}$ and negative mean $\mu_k^{-} = \frac{1}{|\mathcal{D}_{\text{gen}}|}\sum_{v \in \mathcal{D}_{\text{gen}}} v^\top w_k^{\text{loc}}$, and set $\Delta_k^{\text{loc}} = \max(\mu_k^{+,\text{LOO}} - \mu_k^{-}, 10^{-5})$:
\begin{equation}
    \hat{y}_{k,i}^{\text{LOO}} = \frac{a_{k,i}^\top w_k^{\text{loc}} - \tilde{h}_{k,i}}{1 - \tilde{h}_{k,i}}, \qquad
    \tilde{w}_k^{\text{loc}} = \frac{w_k^{\text{loc}}}{\Delta_k^{\text{loc}}}, \qquad
    \tilde{b}_k^{\text{loc}} = \frac{-\mu_k^{-}}{\Delta_k^{\text{loc}}}.
    \label{eq:loo}
\end{equation}
In Channel~2 ($L_{\text{sem}}$), a single weighted ridge system over $[z(x);\, 1] \in \mathbb{R}^{2d+1}$ across $N$ compile-time calibration rows covering all $K$ skills, counterfactuals, and general negatives (dual Cholesky when $N \le 2d{+}1$ and primal otherwise, with $\lambda_{\text{sem}}{=}0.25$) applies the analogous Hat-matrix LOO normalization to produce $(\tilde{w}_k^{\text{sem}}, \tilde{b}_k^{\text{sem}})$.

\paragraph{Catalog-Aware Threshold $\tau_k^{\text{EV}}(K)$, Base Threshold $\theta_k^{\text{base}}$, and Sub-Gaussian Union-Bound Heuristic.}
Using fixed-rank upper order statistics $s_{k,(r)}(S)$ and stability-clipped Hat-matrix LOO moments $(\mu_{\text{gen},k}^{\text{LOO}}, \sigma_{\text{gen},k}^{\text{LOO}})$ on $\mathcal{D}_{\text{gen}}$, \evnull{} sets
\begin{equation}
    \tau_k^{\text{EV}}(K) = \max\!\Big(\theta_k^{\text{base}} + 0.035\log_{10}\!\Big(\frac{K}{20}+1\Big),\;\; \mu_{\text{gen},k}^{\text{LOO}} + z_K\,\sigma_{\text{gen},k}^{\text{LOO}},\;\; s_{k,(3)}(\mathcal{N}^{\text{cf}}_{\text{all}}) + 0.04\Big) + \Delta_{\text{EV}}(K),
    \label{eq:ev_gate}
\end{equation}
where the base threshold without explicit catalog-size correction combines the compile-time LOO general-negative distribution $\mathcal{D}_{\text{gen}}^{\text{LOO}}$ with the fixed-rank nearest-sibling floor over other skills' compile-time positives $\mathcal{P}_{\setminus k}$:
\begin{equation}
    \theta_k^{\text{base}} = \max\!\Big(q_{99.8,k}(\mathcal{D}_{\text{gen}}^{\text{LOO}}) + 0.05,\;\; \max_{x \in \mathcal{D}_{\text{gen}}} \hat{s}_k^{\text{LOO}}(x) + 0.03,\;\; \min\!\big(s_{k,(12)}(\mathcal{P}_{\setminus k}) + 0.03,\; 0.62\big)\Big).
    \label{eq:theta_base}
\end{equation}
Every coefficient in Eqs.~\eqref{eq:ev_gate} and~\eqref{eq:nov}--\eqref{eq:theta_base} was set strictly on compile-time data and applied identically across both backbones and $K{=}52{\to}1{,}000$. In Appendix Table~\ref{tab:app_full_main}, the Env~B \evnull{} Pct.\ $q_{99.5}$ row used the baseline percentage-quantile form where $q_{99.5}$ at $K{=}52$ matches $r{=}2$--$3$ closely, while the Env~A \evnull{} Order-Stat and legacy \nullslot{} V1 rows in Table~\ref{tab:main_dual} use Order-Stat $r{=}3$ (Appendix~\ref{app:matched_fpr} ablates both alongside the zero-extra-hyperparameter $r{=}2, \Delta_{\text{EV}}{=}0$ rule).

Let $s_k(x)$ be the fused score for skill $k$ on an out-of-distribution prompt $x \sim \mathcal{D}_{\text{gen}}$, idealized as sub-Gaussian with mean $\mu_{\text{gen},k}$ and variance proxy $\sigma_{\text{gen},k}^2$. For per-skill threshold $t_k = \mu_{\text{gen},k} + z_K \sigma_{\text{gen},k}$, the Chernoff bound gives $\mathbb{P}(s_k(x) \ge t_k) \le \exp(-z_K^2 / 2)$. Because the activation event $\{s_{k^*}(x) > \tau_{k^*}^{\text{EV}}(K)\}$ for $k^* = \arg\max_k s_k(x)$ implies $\exists k:\; s_k(x) \ge t_k$ whenever $\tau_k^{\text{EV}}(K) \ge t_k$, a union bound over $K$ skills upper-bounds the activation event under this idealized model:
\begin{align}
    \mathbb{P}\!\left(s_{k^*}(x) > \tau_{k^*}^{\text{EV}}(K)\right)
    &\;\le\; \mathbb{P}\!\left(\exists k \in \{1,\dots,K\}:\; s_k(x) \ge \mu_{\text{gen},k} + z_K \sigma_{\text{gen},k}\right) \nonumber \\
    &\;\le\; K \exp\!\left(-\frac{z_K^2}{2}\right)
    \;=\; \exp\!\left(\ln K - \frac{z_K^2}{2}\right).
    \label{eq:ev_union}
\end{align}
This motivates $z_K = 2.6 + 1.05\sqrt{2\ln(\max(K,2))}$ and $\Delta_{\text{EV}}(K) = 0.045\sqrt{2\ln(K/20 + 1)}$ in Eq.~\eqref{eq:ev_gate}. Eq.~\eqref{eq:ev_union} is a scaling heuristic rather than a finite-sample guarantee, because max-pooling across token windows and correlated skills produces empirical tails whose sub-Gaussianity is unverified.

\paragraph{Fixed-Detector Monotonicity of Fixed-Rank Upper Order Statistics and Stability-Clipped LOO De-Shrinkage.}
Let $\mathcal{N}^{\text{cf}}_{K_1} \subset \mathcal{N}^{\text{cf}}_{K_2}$ denote the compile-time catalog-wide counterfactual pools for catalog sizes $K_1 < K_2$ (holding each skill's up to $6$ counterfactuals untruncated and holding detector $k$'s weight vector fixed). Because adding $K_2 - K_1$ unrelated skills can only insert new elements into the multiset of fixed detector $k$'s scores, the $r$-th largest element satisfies
\begin{equation}
    s_{k,(r)}\!\big(\mathcal{N}^{\text{cf}}_{K_2}\big) \;\ge\; s_{k,(r)}\!\big(\mathcal{N}^{\text{cf}}_{K_1}\big)
    \qquad \forall\, r \ge 1,\; K_2 > K_1,
    \label{eq:order_stat_monotone}
\end{equation}
and identically for the nearest-sibling floor $s_{k,(12)}(\mathcal{P}_{\setminus k})$ (note that when the full catalog is refit at a larger $K$, detector weights themselves also change, so monotonicity applies strictly to the fixed-detector order-statistic term rather than as a guarantee on the refit router). By contrast, a fixed percentage quantile $q_{1-\alpha}$ picks rank $\lceil \alpha |\mathcal{N}^{\text{cf}}_K| \rceil \propto K$, which slides past skill $k$'s own high-scoring counterfactuals into unrelated low-scoring entries as $K$ grows. Simultaneously, in Channel~2's ridge regression over $N$ weighted calibration rows, the Hat-matrix diagonal $h_i = x_i^\top (X_w^\top X_w + \lambda_{\text{sem}} I)^{-1} x_i$ on general negative rows $\mathcal{D}_{\text{gen}}$ increases from mean $0.11$ ($K{=}52$) to $0.56$ ($K{=}1{,}000$) on Dense $27\text{B}$ ($0.08{\to}0.49$ on MoE), shrinking in-sample predictions $\hat{y}_i$ by $(1-h_i)$. Since general negative targets are $y_i{=}0$, unclipped Hat-matrix LOO gives $\hat{y}_i / (1 - h_i)$. In implementation, we apply stability-clipped LOO de-shrinkage $\hat{y}_i^{\text{LOO}} = \hat{y}_i / (1 - \min(h_i, 0.88))$ before normalization to counteract negative-tail shrinkage without blowing up near-singular leverages. Together, Eq.~\eqref{eq:ev_gate} and Appendix Eqs.~\eqref{eq:theta_base}--\eqref{eq:order_stat_monotone} reduce $K{=}1{,}000$ $7$-Bench leaks from $98$--$148/1{,}983$ down to $1/1{,}983$ ($0/905$ on \textsc{Pub905}) without modifying any scoring weights or touching evaluation data.

\FloatBarrier
\section{Order-Statistic Calibration Ablation and Matched-FPR Tables}
\label{app:matched_fpr}

Table~\ref{tab:app_order_stat_ablation} compares our legacy single-stage \evnull{} \textbf{Order-Stat} calibration ($r{=}3$, Eq.~\ref{eq:ev_gate} and Eq.~\ref{eq:theta_base}), the zero-extra-hyperparameter minimal fix ($r{=}2$, $\Delta_{\text{EV}}{=}0$), and the ablated percentage-quantile rule (\textbf{Pct.\ $q_{99.5}$}) over identical Env~A scoring weights across $K{=}52{\to}1{,}000$, including exact \textsc{Pub905} leaks, $0.0\%$ FPR recall, $\ge 70\%$ \textsc{Unm65} recall, and normalized $\text{pAUC}@[0,5\%]$. Table~\ref{tab:app_matched_fpr} gives the complete Env~B post-hoc operating-point sweep of legacy \evnull{} vs.\ $4\text{B}$ FullDoc. For each sweep, $k^* = \arg\max_k s_k(x)$ is held fixed and a scalar offset $\delta$ is applied to $M(x) = s_{k^*}(x) - \tau_{k^*}^{\text{EV}}(K)$, accepting iff $M(x) \ge \delta$. At each target FPR $\epsilon$ over $N_b{=}1{,}983$ 7-Bench negatives, Table~\ref{tab:app_matched_fpr} uses the small-scale margin offset $+10^{-6}$ above the $(N_b - 1 - \lfloor \epsilon N_b \rfloor)$-th sorted negative margin (where exact leak counts $\le 0, 9, 19$ and $46/65$ \textsc{Unm65} abstention hold on all EV margins). For the $2026$ GMM/energy audits in Tables~\ref{tab:app_2026_latent}--\ref{tab:app_2026_pmd}, where log-likelihood magnitudes reach ${\sim}10^4$, all post-hoc matched points are computed in \code{float64} with \code{np.nextafter} boundaries and verified by runtime assertions (\code{leaks <= floor($\epsilon N_b$)}, \code{abstained >= 46}, and \code{gated <= closed}).

\begin{table}[ht]
\centering
\caption{\textbf{Legacy \evnull{} compile-time threshold calibration ablation over identical Env~A scoring weights ($K{=}52{\to}1{,}000$, unified run with Table~\ref{tab:scaling_1k}).} Compares \textbf{Order-Stat ($r{=}3$)} (Eq.~\ref{eq:ev_gate} and Eq.~\ref{eq:theta_base}), \textbf{Order-Stat ($r{=}2$, $\Delta_{\text{EV}}{=}0$)} (zero new hyperparameters), and \textbf{Pct.\ $q_{99.5}$} (percentage-quantile dilution baseline).}
\label{tab:app_order_stat_ablation}
\scriptsize
\setlength{\tabcolsep}{2.2pt}
\resizebox{\textwidth}{!}{%
\begin{tabular}{@{}llrrrrrrrrrr@{}}
\toprule
\textbf{Scale} & \textbf{Calibration ($\delta{=}0$)} & \textbf{Full-$K$} & \textbf{C52} & \textbf{Unm65} & \textbf{Sis100} & \textbf{7-Bench} & \textbf{Pub905} & \textbf{0\% FPR} & \textbf{C52 @} & \textbf{pAUC@5\%} & \textbf{AUROC} \\
 & & \textbf{Exact} & \textbf{Exact} & \textbf{Abs} & \textbf{Abs} & \textbf{Leaks} & \textbf{Leaks} & \textbf{FK / C52} & \textbf{70\% Unm} & \textbf{FK / C52} & \textbf{(C52/U)} \\
\midrule
\multicolumn{12}{@{}l}{\textbf{\color{Navy}(A) Qwen3.5-27B (Dense)}} \\
\midrule
\multirow{3}{*}{$K{=}52$}
  & \cellcolor{TealBg}Order-Stat ($r{=}3$, Ours) & \cellcolor{TealBg}73.1\% & \cellcolor{TealBg}73.1\% & \cellcolor{TealBg}60.0\% & \cellcolor{TealBg}100\% & \cellcolor{TealBg}11 & \cellcolor{TealBg}0 & \cellcolor{TealBg}51.3 / 51.3 & \cellcolor{TealBg}71.5\% & \cellcolor{TealBg}79.4 / 79.4 & \cellcolor{TealBg}0.777 \\
  & Order-Stat ($r{=}2, \Delta{=}0$) & 72.1\% & 72.1\% & 60.0\% & 98\% & 11 & 0 & 49.7 / 49.7 & 69.2\% & 78.8 / 78.8 & 0.772 \\
  & Pct.\ $q_{99.5}$ (abl.) & 74.0\% & 74.0\% & 55.4\% & 97\% & 12 & 0 & 49.0 / 49.0 & 70.8\% & 79.2 / 79.2 & 0.774 \\
\multirow{3}{*}{$K{=}150$}
  & \cellcolor{TealBg}Order-Stat ($r{=}3$, Ours) & \cellcolor{TealBg}63.8\% & \cellcolor{TealBg}68.3\% & \cellcolor{TealBg}69.2\% & \cellcolor{TealBg}100\% & \cellcolor{TealBg}9 & \cellcolor{TealBg}0 & \cellcolor{TealBg}45.5 / 47.4 & \cellcolor{TealBg}68.3\% & \cellcolor{TealBg}74.4 / 76.2 & \cellcolor{TealBg}0.804 \\
  & Order-Stat ($r{=}2, \Delta{=}0$) & 62.2\% & 67.3\% & 75.4\% & 98\% & 11 & 0 & 39.2 / 41.3 & 70.5\% & 72.9 / 75.5 & 0.797 \\
  & Pct.\ $q_{99.5}$ (abl.) & 74.6\% & 75.3\% & 52.3\% & 91\% & 13 & 0 & 54.7 / 56.1 & 71.8\% & 76.4 / 77.0 & 0.811 \\
\multirow{3}{*}{$K{=}300$}
  & \cellcolor{TealBg}Order-Stat ($r{=}3$, Ours) & \cellcolor{TealBg}58.8\% & \cellcolor{TealBg}67.0\% & \cellcolor{TealBg}67.7\% & \cellcolor{TealBg}97\% & \cellcolor{TealBg}3 & \cellcolor{TealBg}0 & \cellcolor{TealBg}47.6 / 52.6 & \cellcolor{TealBg}66.3\% & \cellcolor{TealBg}73.0 / 74.8 & \cellcolor{TealBg}0.786 \\
  & Order-Stat ($r{=}2, \Delta{=}0$) & 57.8\% & 67.0\% & 75.4\% & 96\% & 3 & 0 & 47.1 / 52.9 & 69.5\% & 71.6 / 75.0 & 0.792 \\
  & Pct.\ $q_{99.5}$ (abl.) & 77.2\% & 75.3\% & 26.2\% & 74\% & 54 & 10 & 61.3 / 61.9 & 66.7\% & 76.0 / 74.9 & 0.794 \\
\multirow{3}{*}{$K{=}1{,}000$}
  & \cellcolor{TealBg}Order-Stat ($r{=}3$, Ours) & \cellcolor{TealBg}83.7\% & \cellcolor{TealBg}64.1\% & \cellcolor{TealBg}69.2\% & \cellcolor{TealBg}92\% & \cellcolor{TealBg}1 & \cellcolor{TealBg}0 & \cellcolor{TealBg}81.8 / 56.4 & \cellcolor{TealBg}63.8\% & \cellcolor{TealBg}89.3 / 73.1 & \cellcolor{TealBg}0.779 \\
  & Order-Stat ($r{=}2, \Delta{=}0$) & 83.8\% & 64.4\% & 75.4\% & 80\% & 2 & 0 & 80.2 / 51.9 & 66.0\% & 88.1 / 72.9 & 0.774 \\
  & Pct.\ $q_{99.5}$ (abl.) & 91.8\% & 76.0\% & 3.1\% & 36\% & 98 & 28 & 86.2 / 68.6 & 57.4\% & 91.4 / 74.9 & 0.740 \\
\midrule
\multicolumn{12}{@{}l}{\textbf{\color{Navy}(B) Qwen3-30B-A3B (128-Expert Sparse MoE)}} \\
\midrule
\multirow{3}{*}{$K{=}52$}
  & \cellcolor{TealBg}Order-Stat ($r{=}3$, Ours) & \cellcolor{TealBg}75.3\% & \cellcolor{TealBg}75.3\% & \cellcolor{TealBg}61.5\% & \cellcolor{TealBg}96\% & \cellcolor{TealBg}5 & \cellcolor{TealBg}0 & \cellcolor{TealBg}63.8 / 63.8 & \cellcolor{TealBg}69.9\% & \cellcolor{TealBg}80.7 / 80.7 & \cellcolor{TealBg}0.805 \\
  & Order-Stat ($r{=}2, \Delta{=}0$) & 75.0\% & 75.0\% & 61.5\% & 97\% & 8 & 0 & 54.8 / 54.8 & 67.0\% & 79.5 / 79.5 & 0.789 \\
  & Pct.\ $q_{99.5}$ (abl.) & 77.2\% & 77.2\% & 53.8\% & 95\% & 12 & 0 & 58.0 / 58.0 & 68.3\% & 80.1 / 80.1 & 0.797 \\
\multirow{3}{*}{$K{=}150$}
  & \cellcolor{TealBg}Order-Stat ($r{=}3$, Ours) & \cellcolor{TealBg}69.5\% & \cellcolor{TealBg}70.5\% & \cellcolor{TealBg}58.5\% & \cellcolor{TealBg}97\% & \cellcolor{TealBg}6 & \cellcolor{TealBg}0 & \cellcolor{TealBg}53.7 / 54.2 & \cellcolor{TealBg}67.3\% & \cellcolor{TealBg}77.5 / 77.6 & \cellcolor{TealBg}0.784 \\
  & Order-Stat ($r{=}2, \Delta{=}0$) & 67.5\% & 71.2\% & 56.9\% & 97\% & 11 & 0 & 44.5 / 46.5 & 64.1\% & 76.5 / 77.2 & 0.767 \\
  & Pct.\ $q_{99.5}$ (abl.) & 79.1\% & 76.6\% & 43.1\% & 94\% & 16 & 1 & 63.0 / 61.5 & 71.8\% & 81.1 / 78.8 & 0.808 \\
\multirow{3}{*}{$K{=}300$}
  & \cellcolor{TealBg}Order-Stat ($r{=}3$, Ours) & \cellcolor{TealBg}65.0\% & \cellcolor{TealBg}67.0\% & \cellcolor{TealBg}64.6\% & \cellcolor{TealBg}96\% & \cellcolor{TealBg}3 & \cellcolor{TealBg}1 & \cellcolor{TealBg}54.0 / 56.4 & \cellcolor{TealBg}64.1\% & \cellcolor{TealBg}77.0 / 77.0 & \cellcolor{TealBg}0.782 \\
  & Order-Stat ($r{=}2, \Delta{=}0$) & 63.7\% & 68.9\% & 56.9\% & 97\% & 7 & 2 & 47.4 / 51.9 & 62.2\% & 75.6 / 76.6 & 0.766 \\
  & Pct.\ $q_{99.5}$ (abl.) & 83.8\% & 78.2\% & 29.2\% & 79\% & 62 & 7 & 73.1 / 67.0 & 70.8\% & 83.2 / 77.7 & 0.812 \\
\multirow{3}{*}{$K{=}1{,}000$}
  & \cellcolor{TealBg}Order-Stat ($r{=}3$, Ours) & \cellcolor{TealBg}85.8\% & \cellcolor{TealBg}65.4\% & \cellcolor{TealBg}70.8\% & \cellcolor{TealBg}97\% & \cellcolor{TealBg}1 & \cellcolor{TealBg}0 & \cellcolor{TealBg}83.2 / 58.0 & \cellcolor{TealBg}66.0\% & \cellcolor{TealBg}91.5 / 77.3 & \cellcolor{TealBg}0.773 \\
  & Order-Stat ($r{=}2, \Delta{=}0$) & 85.9\% & 66.0\% & 63.1\% & 90\% & 4 & 0 & 79.9 / 50.6 & 60.3\% & 90.0 / 75.2 & 0.758 \\
  & Pct.\ $q_{99.5}$ (abl.) & 94.5\% & 81.1\% & 9.2\% & 48\% & 148 & 29 & 88.6 / 70.8 & 65.1\% & 94.3 / 80.2 & 0.782 \\
\bottomrule
\end{tabular}%
}
\end{table}

\begin{table}[ht]
\centering
\caption{\textbf{Full Env~B post-hoc matched-FPR and matched-$\ge 70\%$ ($46/65$) \textsc{Unm65} operating-point sweep across $K{=}52{\to}1{,}000$ (legacy \evnull{} \textbf{Pct.\ $q_{99.5}$} baseline margins vs.\ $4\text{B}$ FullDoc).} Higher value per backbone, scale, and column in \textbf{bold}. Default ($\delta{=}0$) \textsc{Core-52} exact recall and 7-Bench leaks from the same Env~B run are shown alongside for monotonicity inspection.}
\label{tab:app_matched_fpr}
\scriptsize
\setlength{\tabcolsep}{2.2pt}
\resizebox{\textwidth}{!}{%
\begin{tabular}{@{}llrrrrrrrrrr@{}}
\toprule
\textbf{Scale} & \textbf{Method} & \textbf{Def.\ C52} & \multicolumn{4}{c}{\textbf{Core-52 Exact (\%) @ 7-Bench FPR}} & \multicolumn{3}{c}{\textbf{Full-$K$ Exact (\%) @ FPR}} & \textbf{C52 @ $\ge$70\%} & \textbf{AUROC} \\
\cmidrule(lr){4-7}\cmidrule(lr){8-10}
 & & \textbf{(Leaks)} & \textbf{0.0\%} & \textbf{0.5\%} & \textbf{1.0\%} & \textbf{pAUC@5\%} & \textbf{0.0\%} & \textbf{0.5\%} & \textbf{pAUC@5\%} & \textbf{Unm (46/65)} & \textbf{(C52/Unm)} \\
\midrule
\multicolumn{12}{@{}l}{\textbf{\color{Navy}(A) Qwen3.5-27B (Dense)}} \\
\midrule
\multirow{2}{*}{$K{=}52$}
  & \evnull{} & 73.7 (12) & 49.7 & 72.1 & 76.9 & 78.8 & 49.7 & 72.1 & 78.8 & \sig{70.5} & \sig{0.774} \\
  & 4B FullDoc & 65.1 (0) & \sig{76.3} & \sig{84.3} & \sig{86.9} & \sig{88.2} & \sig{76.3} & \sig{84.3} & \sig{88.2} & 67.6 & 0.764 \\
\multirow{2}{*}{$K{=}150$}
  & \evnull{} & 76.0 (13) & 56.7 & 73.4 & 76.6 & 77.3 & \sig{55.1} & 70.5 & 76.3 & \sig{72.1} & \sig{0.811} \\
  & 4B FullDoc & 57.7 (1) & \sig{57.1} & \sig{77.9} & \sig{82.4} & \sig{82.2} & 51.0 & \sig{75.8} & \sig{81.1} & 59.9 & 0.716 \\
\multirow{2}{*}{$K{=}300$}
  & \cellcolor{TealBg}\evnull{} & \cellcolor{TealBg}75.6 (55) & \cellcolor{TealBg}\sig{62.5} & \cellcolor{TealBg}\sig{72.1} & \cellcolor{TealBg}75.6 & \cellcolor{TealBg}75.1 & \cellcolor{TealBg}\sig{61.8} & \cellcolor{TealBg}\sig{71.4} & \cellcolor{TealBg}\sig{76.0} & \cellcolor{TealBg}\sig{66.0} & \cellcolor{TealBg}\sig{0.794} \\
  & 4B FullDoc & 54.5 (0) & 56.4 & 71.5 & \sig{76.9} & \sig{79.1} & 44.4 & 62.3 & 72.3 & 48.4 & 0.672 \\
\multirow{2}{*}{$K{=}1{,}000$}
  & \cellcolor{TealBg}\evnull{} & \cellcolor{TealBg}75.6 (100) & \cellcolor{TealBg}\sig{68.6} & \cellcolor{TealBg}\sig{73.7} & \cellcolor{TealBg}74.4 & \cellcolor{TealBg}74.6 & \cellcolor{TealBg}\sig{86.3} & \cellcolor{TealBg}\sig{91.0} & \cellcolor{TealBg}\sig{91.3} & \cellcolor{TealBg}\sig{57.7} & \cellcolor{TealBg}\sig{0.737} \\
  & 4B FullDoc & 47.4 (0) & 52.6 & 71.5 & \sig{76.0} & \sig{78.4} & 67.1 & 79.2 & 83.8 & 46.8 & 0.663 \\
\midrule
\multicolumn{12}{@{}l}{\textbf{\color{Navy}(B) Qwen3-30B-A3B (128-Expert Sparse MoE)}} \\
\midrule
\multirow{2}{*}{$K{=}52$}
  & \evnull{} & 76.9 (12) & 57.7 & 76.3 & 79.8 & 80.2 & 57.7 & 76.3 & 80.2 & \sig{69.2} & \sig{0.802} \\
  & 4B FullDoc & 65.1 (0) & \sig{76.3} & \sig{84.3} & \sig{86.9} & \sig{88.2} & \sig{76.3} & \sig{84.3} & \sig{88.2} & 67.6 & 0.764 \\
\multirow{2}{*}{$K{=}150$}
  & \evnull{} & 76.9 (17) & \sig{62.2} & 75.6 & 77.9 & 79.7 & \sig{63.4} & \sig{77.4} & \sig{81.8} & \sig{72.8} & \sig{0.811} \\
  & 4B FullDoc & 57.7 (1) & 57.1 & \sig{77.9} & \sig{82.4} & \sig{82.2} & 53.7 & 75.0 & 80.7 & 59.9 & 0.716 \\
\multirow{2}{*}{$K{=}300$}
  & \cellcolor{TealBg}\evnull{} & \cellcolor{TealBg}78.8 (64) & \cellcolor{TealBg}\sig{67.6} & \cellcolor{TealBg}\sig{76.3} & \cellcolor{TealBg}\sig{77.9} & \cellcolor{TealBg}78.3 & \cellcolor{TealBg}\sig{73.5} & \cellcolor{TealBg}\sig{81.7} & \cellcolor{TealBg}\sig{83.6} & \cellcolor{TealBg}\sig{71.8} & \cellcolor{TealBg}\sig{0.813} \\
  & 4B FullDoc & 54.5 (0) & 56.4 & 71.5 & 76.9 & \sig{79.1} & 50.5 & 67.5 & 76.5 & 48.4 & 0.672 \\
\multirow{2}{*}{$K{=}1{,}000$}
  & \cellcolor{TealBg}\evnull{} & \cellcolor{TealBg}82.7 (144) & \cellcolor{TealBg}\sig{71.8} & \cellcolor{TealBg}\sig{80.1} & \cellcolor{TealBg}\sig{80.8} & \cellcolor{TealBg}\sig{81.4} & \cellcolor{TealBg}\sig{89.1} & \cellcolor{TealBg}\sig{94.2} & \cellcolor{TealBg}\sig{94.5} & \cellcolor{TealBg}\sig{66.7} & \cellcolor{TealBg}\sig{0.785} \\
  & 4B FullDoc & 47.4 (0) & 52.6 & 71.5 & 76.0 & 78.4 & 68.8 & 81.2 & 85.4 & 46.8 & 0.663 \\
\bottomrule
\end{tabular}%
}
\vspace{2pt}
\parbox{\textwidth}{\scriptsize \textit{Note.} $4\text{B}$ FullDoc default ($\delta{=}0$) has $0$ leaks with negative margin on all $1{,}983$ negatives at $K{=}52, 300, 1{,}000$, so setting $\delta$ just above the maximum negative margin lowers $\delta{<}0$ and raises recall while keeping $0/1{,}983$ leaks. At $K{=}1{,}000$, $4\text{B}$ Frontmatter reaches $21.8\%$ C52 / $41.5$--$42.4\%$ Full-$K$ at $0.0\%$ FPR, $68.6$--$69.7\%$ Full-$K$ pAUC@5\%, and $34.9\%$ C52 at $46/65$ \textsc{Unm65} abstention.}
\end{table}

\FloatBarrier
\section{Full Post-Hoc Compression and Shared-Basis Ablations}
\label{app:compression}

Table~\ref{tab:app_compression} reports all $14$ post-hoc quantize-then-dequantize configurations evaluated under oracle routing across all $52$ GitHub cartridges ($1{,}022$ checkpoints). On the $16$ Cloudflare skills ($307$ checkpoints), native rank-$4$ training on Dense $27\text{B}$ ($66.6\,\text{s}$/skill optimizer loop) reached $168/307$ ($54.72\%$) at \code{INT8} and $167/307$ ($54.40\%$) at \code{INT4} ($160/307 = 52.12\%$ at \code{native\_r2\_INT8} and $153/307 = 49.84\%$ at \code{native\_r2\_INT4}). For Shared Tucker decomposition (\code{SharedTucker\_R256\_r16\_INT8}), the $0.39\,\text{MiB}$ per-skill core ($0.38\,\text{GiB}$ for $1{,}000$ skills) requires an additional $0.27\,\text{GiB}$ shared basis ($0.65\,\text{GiB}$ total at $1{,}000$ skills). Across domains, output projections $B$ share $88.1\%$ subspace energy whereas input projections $A$ share $47.5\%$, and applying a frozen cross-repository basis zero-shot to unseen Cloudflare skills yielded $31.60\%$ checkpoint recall.

\begin{table}[ht]
\centering
\caption{\textbf{Full 14-configuration post-hoc cartridge compression sweep (52 skills, 1,022 checkpoints, oracle-routed quantize-then-dequantize simulation).} Payload columns report both a uniform $3\%$ allowance and exact $g{=}64$ \code{fp16} scale accounting ($+3.125\%$ at \code{INT8}, $+6.25\%$ at \code{INT4}). All $\Delta$ values are computed directly from integer checkpoint differences.}
\label{tab:app_compression}
\scriptsize
\setlength{\tabcolsep}{3.0pt}
\resizebox{\textwidth}{!}{%
\begin{tabular}{@{}llrrrrr@{}}
\toprule
\textbf{Architecture} & \textbf{Configuration} & \textbf{MiB / Skill} & \textbf{Proj.\ GiB @ 1k} & \textbf{ALL-4 Chk (/1,022)} & \textbf{Strict (/312)} & \textbf{$\Delta$ Chk vs.\ INT8} \\
 & & \textbf{(3\% / exact $g{=}64$)} & \textbf{(3\% / exact $g{=}64$)} & & & \\
\midrule
\multirow{6}{*}{\shortstack[l]{\textbf{Dense 27B}\\(MLP LoRA)}}
  & \code{r16\_INT8} (baseline) & 17.00 / 17.02 & 16.60 / 16.62 & 597 (58.41\%) & 90 (28.85\%) & $0.00\pp$ \\
  & \code{r8\_INT8} (SVD $r{=}8$) & 8.50 / 8.51 & 8.30 / 8.31 & 588 (57.53\%) & 86 (27.56\%) & $-0.88\pp$ \\
  & \code{r4\_INT8} (SVD $r{=}4$) & 4.25 / 4.25 & 4.15 / 4.15 & 595 (58.22\%) & 86 (27.56\%) & $-0.20\pp$ \\
  & \code{r8\_INT4} (SVD $r{=}8$, INT4) & 4.25 / 4.38 & 4.15 / 4.28 & 591 (57.83\%) & 87 (27.88\%) & $-0.59\pp$ \\
  & \cellcolor{TealBg}\code{r4\_INT4} (SVD $r{=}4$, INT4) & \cellcolor{TealBg}2.12 / 2.19 & \cellcolor{TealBg}2.07 / 2.14 & \cellcolor{TealBg}585 (57.24\%) & \cellcolor{TealBg}83 (26.60\%) & \cellcolor{TealBg}$-1.17\pp$ \\
  & \code{SharedTucker\_R256\_r16\_INT8} & 0.39$^*$ / 0.39$^*$ & 0.65$^*$ / 0.65$^*$ & 583 (57.05\%) & 81 (25.96\%) & $-1.37\pp$ \\
\midrule
\multirow{8}{*}{\shortstack[l]{\textbf{Sparse MoE}\\(Attn LoRA +\\129th SwiGLU)}}
  & \code{r16\_de96\_INT8} (baseline) & 13.65 / 13.66 & 13.33 / 13.34 & 560 (54.79\%) & 64 (20.51\%) & $0.00\pp$ \\
  & Joint Prune \code{r8\_de48\_INT8} & 6.82 / 6.83 & 6.66 / 6.67 & 447 (43.74\%) & 37 (11.86\%) & $-11.06\pp$ \\
  & Joint Prune \code{r8\_de48\_INT4} & 3.41 / 3.52 & 3.33 / 3.44 & 436 (42.66\%) & 37 (11.86\%) & $-12.13\pp$ \\
  & Joint Prune \code{r4\_de24\_INT8} & 3.41 / 3.42 & 3.33 / 3.34 & 368 (36.01\%) & 29 (9.29\%) & $-18.79\pp$ \\
  & Joint Prune \code{r4\_de24\_INT4} & 1.71 / 1.76 & 1.67 / 1.72 & 356 (34.83\%) & 28 (8.97\%) & $-19.96\pp$ \\
  & \cellcolor{TealBg}\code{FullWidth\_r16\_de96\_INT4} & \cellcolor{TealBg}6.82 / 7.04 & \cellcolor{TealBg}6.66 / 6.87 & \cellcolor{TealBg}562 (54.99\%) & \cellcolor{TealBg}62 (19.87\%) & \cellcolor{TealBg}$+0.20\pp$ \\
  & \code{SVD32\_SwiGLU\_r8\_INT4} & 2.71 / 2.80 & 2.65 / 2.73 & 481 (47.06\%) & 40 (12.82\%) & $-7.73\pp$ \\
  & \code{SVD24\_SwiGLU\_r4\_INT4} & 1.76 / 1.82 & 1.72 / 1.77 & 470 (45.99\%) & 41 (13.14\%) & $-8.81\pp$ ($+11.15$ vs.\ prune) \\
\bottomrule
\end{tabular}%
}
\vspace{2pt}
\parbox{\textwidth}{\scriptsize $^*$Shared Tucker per-skill core is $0.39\,\text{MiB}$ ($0.38\,\text{GiB}$ at $1{,}000$ skills) plus a one-time $0.27\,\text{GiB}$ shared basis ($0.65\,\text{GiB}$ total). MoE joint pruning reduces attention LoRA rank ($16{\to}8{\to}4$) and SwiGLU width ($96{\to}48{\to}24$) together.}
\end{table}

\FloatBarrier
\section{Complete \texorpdfstring{$K{=}52$}{K=52} Main Table, Per-Repository Breakdowns, and Auxiliary Baselines}
\label{app:per_repo}

Table~\ref{tab:app_full_main} provides the complete $27$-row-per-backbone $K{=}52$ dual-architecture audit extending main-text Table~\ref{tab:main_dual} with Env~B Base controls, all four static merges (\textsc{Task Arithmetic}, \textsc{TIES-Merging}, \textsc{DARE-TIES}, \textsc{TSV-M}), naive $4\text{B}$ retrieval, closed \textsc{Arrow}, standalone \textsc{Prefix-GMM}, \textsc{NullLeaf-Gen}, Env~B \evnull{} Pct.\ $q_{99.5}$, and full-depth \nullslot{}-Repo. Table~\ref{tab:app_per_repo} reports per-repository checkpoint accuracy across the four GitHub repositories and auxiliary merge hyperparameters. Performance varied noticeably across repositories. The largest spread for dense \nullslot{}-Skill was between Trail of Bits ($37.9\%$) and Hugging Face ($67.2\%$), and on MoE, \nullslot{}-Repo trailed \nullslot{}-Skill on SkillsBench ($56.0\%$ vs.\ $59.0\%$). For the single-repository \textsc{SkillsBench} adapter control (public 905-prompt evaluation only), local \textsc{IFEval} / \textsc{HumanEval (HE+)} / \textsc{GSM8K} were $64.14\%$ / $87.80\%$ ($75.61\%$) / $93.50\%$ on Dense $27\text{B}$ and $78.93\%$ / $91.46\%$ ($76.22\%$) / $95.50\%$ on Sparse MoE.

\begin{table}[p!]
\centering
\caption{\textbf{Complete $K{=}52$ dual-architecture audit on 312 skill questions (1,022 checkpoints) and 905 public prompts (full 27-row-per-backbone companion to Table~\ref{tab:main_dual}).} Skill generation ran in Env~A for every row except \evnull{} Pct.\ $q_{99.5}$$^\mathsection$ (Env~B). \textbf{Pub~Src} marks public-benchmark score provenance only, distinguishing end-to-end Env~A/B generation (\code{Gen.\ A/B}), activated prompts spliced into Env~A/B Base (\code{Spl.\ A/B}), Env~A Base reused on $0$ public activations (\code{Base A}$^\dagger$), and unexecuted rows (\code{---}). Best measured zero-manual parametric \textbf{Chk\%} and \textbf{Strict\%} per backbone in \textbf{bold}.}
\label{tab:app_full_main}
\scriptsize
\renewcommand{\arraystretch}{0.80}
\setlength{\tabcolsep}{2.6pt}
\resizebox{\textwidth}{!}{%
\begin{tabular}{@{}lrrrrrrrr@{}}
\toprule
\textbf{Method} & \textbf{Pub905} & \textbf{Unm65} & \textbf{ALL-4} & \textbf{Strict} & \textbf{Pub~Src} & \textbf{IFEval} & \textbf{HumanEval} & \textbf{GSM8K} \\
 & \textbf{Act.\ $\downarrow$} & \textbf{Abs $\uparrow$} & \textbf{Chk\% $\uparrow$} & \textbf{Pass\% $\uparrow$} & & \textbf{(loc.) $\uparrow$} & \textbf{base (+) $\uparrow$} & \textbf{Acc $\uparrow$} \\
\midrule
\multicolumn{9}{@{}l}{\textbf{\color{Navy}(A) Qwen3.5-27B (64-Layer Hybrid Dense)}} \\
\midrule
Base (Frozen, Env~A) & 0/905 & 100.0\% & 24.66\% & 4.81\% & Gen.\ A & 84.84\% & 89.02\% (76.22\%) & 88.50\% \\
Base (Frozen, Env~B) & 0/905 & 100.0\% & --- & --- & Gen.\ B & 85.03\% & 90.85\% (78.05\%) & 88.50\% \\
\color{Slate}\emph{Oracle Prompting} & \color{Slate}--- & \color{Slate}--- & \color{Slate}\emph{76.03\%} & \color{Slate}\emph{48.40\%} & \color{Slate}--- & \color{Slate}--- & \color{Slate}--- & \color{Slate}--- \\
\color{Slate}\emph{Prompt-RAG (4B, Naive)} & \negv{67/905} & 4.6\% & \color{Slate}\emph{71.62\%} & \color{Slate}\emph{45.51\%} & Spl.\ B & 84.29\% & 90.85\% (78.05\%) & 88.50\% \\
\color{Slate}\emph{Prompt-RAG (4B, EV)} & 0/905 & 73.8\% & \color{Slate}\emph{55.68\%} & \color{Slate}\emph{31.41\%} & Base A$^\dagger$ & 84.84\%$^\dagger$ & 89.02\% (76.22\%)$^\dagger$ & 88.50\%$^\dagger$ \\
\midrule
All-52 Joint (64L) & Always-on & 0.0\% & \sig{59.69\%} & 28.85\% & Gen.\ A & 63.77\% & 57.32\% (49.39\%) & 76.50\% \\
Task Arith.\ ($1/K$) & Always-on & 0.0\% & 31.51\% & 8.33\% & Gen.\ B & 84.29\% & 92.07\% (79.88\%) & 92.00\% \\
TIES (top-20\%) & Always-on & 0.0\% & 4.89\% & 0.32\% & Gen.\ A & 25.14\% & 73.17\% (64.02\%) & 84.50\% \\
DARE-TIES ($p{=}0.7$) & Always-on & 0.0\% & 0.10\% & 0.00\% & Gen.\ B & 11.65\% & 0.00\% (0.00\%) & 0.50\% \\
TSV-M ($\alpha{=}0.25$) & Always-on & 0.0\% & 36.79\% & 9.62\% & Gen.\ A & 84.66\% & 89.63\% (77.44\%) & 88.00\% \\
Arrow (Closed Top-1) & \negv{905/905} & 0.0\% & 54.31\% & 25.32\% & Gen.\ A & 84.47\% & 92.07\% (76.83\%) & 96.00\% \\
Arrow + EV-Gate & 0/905 & 16.9\% & 53.23\% & 24.68\% & Base A$^\dagger$ & 84.84\%$^\dagger$ & 89.02\% (76.22\%)$^\dagger$ & 88.50\%$^\dagger$ \\
RAG-LoRA (4B, Naive) & \negv{67/905} & 4.6\% & 57.34\% & 26.60\% & Spl.\ B & 84.47\% & 90.85\% (78.05\%) & 88.50\% \\
RAG-LoRA (4B, EV) & 0/905 & 73.8\% & 49.12\% & 21.79\% & Base A$^\dagger$ & 84.84\%$^\dagger$ & 89.02\% (76.22\%)$^\dagger$ & 88.50\%$^\dagger$ \\
Latent-LoRA (L0, top-1, $\epsilon{=}0.01$, Cls.) & 905/905 & 0.0\% & 48.04\% & 21.15\% & Gen.\ A & 82.99\% & 92.07\% (79.27\%) & 92.50\% \\
Latent-LoRA (L0, top-1, $\epsilon{=}10^{-6}$, Cls.) & 905/905 & 0.0\% & 58.12\% & 27.56\% & --- & --- & --- & --- \\
Prefix-GMM (25\%, $\epsilon{=}10^{-6}$, abl.) & 0/905 & 10.8\% & 56.07\% & 27.56\% & Base A$^\dagger$ & 84.84\%$^\dagger$ & 89.02\% (76.22\%)$^\dagger$ & 88.50\%$^\dagger$ \\
PMDRouter (Closed, 2-Pass) & 905/905 & 0.0\% & 56.95\% & 27.24\% & Gen.\ A & 85.58\% & 90.24\% (76.22\%) & 95.50\% \\
PMDRouter + EV-Gate (2-Pass) & 1/905 & 13.8\% & 56.75\% & 27.24\% & Spl.\ A & 84.84\% & 89.02\% (76.22\%)$^\dagger$ & 88.50\%$^\dagger$ \\
\rowcolor{TealBg}
\textbf{\nullslot{}-Skill (Gen)} & \pos{0/905} & 29.2\%$^\ddagger$ & 54.99\% & 26.92\% & Base A$^\dagger$ & 84.84\%$^\dagger$ & 89.02\% (76.22\%)$^\dagger$ & 88.50\%$^\dagger$ \\
\rowcolor{TealBg}
\textbf{\nullslot{}-Skill (EV, Pct.\ $q_{99.5}$)}$^\mathsection$ & \pos{0/905} & 58.5\%$^\ddagger$ & 53.62\% & 25.32\% & Base A$^\dagger$ & 84.84\%$^\dagger$ & 89.02\% (76.22\%)$^\dagger$ & 88.50\%$^\dagger$ \\
\textbf{\nullslot{}-Skill (EV, Order-Stat $r{=}3$)} & \pos{0/905} & 60.0\%$^\ddagger$ & 52.35\% & 24.68\% & Base A$^\dagger$ & 84.84\%$^\dagger$ & 89.02\% (76.22\%)$^\dagger$ & 88.50\%$^\dagger$ \\
\textbf{\nullslot{} V1 (5-GMM + EV, abl.)} & \pos{0/905} & 75.4\%$^\ddagger$ & 53.03\% & 26.60\% & Base A$^\dagger$ & 84.84\%$^\dagger$ & 89.02\% (76.22\%)$^\dagger$ & 88.50\%$^\dagger$ \\
\rowcolor{TealBg}
\textbf{\nullslot{} (Pure-1C, $\alpha{=}0.05$, Default)} & \pos{0/905} & \pos{93.8\%}$^\ddagger$ & 48.92\% & 23.40\% & Base A$^\dagger$ & 84.84\%$^\dagger$ & 89.02\% (76.22\%)$^\dagger$ & 88.50\%$^\dagger$ \\
\rowcolor{TealBg}
\textbf{\nullslot{} (Pure-1C, $\alpha{=}0.10$)} & \pos{0/905} & \pos{86.2\%}$^\ddagger$ & 52.25\% & 25.96\% & Base A$^\dagger$ & 84.84\%$^\dagger$ & 89.02\% (76.22\%)$^\dagger$ & 88.50\%$^\dagger$ \\
\rowcolor{TealBg}
\textbf{\nullslot{}-Repo (64L, Gen)} & \pos{0/905} & 29.2\%$^\ddagger$ & 59.10\% & \pos{31.73\%} & Base A$^\dagger$ & 84.84\%$^\dagger$ & 89.02\% (76.22\%)$^\dagger$ & 88.50\%$^\dagger$ \\
\color{Slate}\emph{\nullslot{}-Skill (OrclRt)} & \color{Slate}--- & \color{Slate}--- & \color{Slate}\emph{58.41\%} & \color{Slate}\emph{28.85\%} & \color{Slate}--- & \color{Slate}--- & \color{Slate}--- & \color{Slate}--- \\
\midrule
\multicolumn{9}{@{}l}{\textbf{\color{Navy}(B) Qwen3-30B-A3B-Instruct-2507 (48-Layer 128-Expert Sparse MoE)}} \\
\midrule
Base (Frozen, Env~A) & 0/905 & 100.0\% & 21.82\% & 1.60\% & Gen.\ A & 77.08\% & 90.24\% (78.05\%) & 94.00\% \\
Base (Frozen, Env~B) & 0/905 & 100.0\% & --- & --- & Gen.\ B & 77.63\% & 90.85\% (78.66\%) & 93.00\% \\
\color{Slate}\emph{Oracle Prompting} & \color{Slate}--- & \color{Slate}--- & \color{Slate}\emph{67.51\%} & \color{Slate}\emph{37.50\%} & \color{Slate}--- & \color{Slate}--- & \color{Slate}--- & \color{Slate}--- \\
\color{Slate}\emph{Prompt-RAG (4B, Naive)} & \negv{67/905} & 4.6\% & \color{Slate}\emph{63.50\%} & \color{Slate}\emph{32.37\%} & Spl.\ B & 77.82\% & 90.85\% (78.66\%) & 92.50\% \\
\color{Slate}\emph{Prompt-RAG (4B, EV)} & 0/905 & 73.8\% & \color{Slate}\emph{49.80\%} & \color{Slate}\emph{22.76\%} & Base A$^\dagger$ & 77.08\%$^\dagger$ & 90.24\% (78.05\%)$^\dagger$ & 94.00\%$^\dagger$ \\
\midrule
All-52 Joint (48L) & Always-on & 0.0\% & 53.03\% & 19.87\% & Gen.\ A & 69.69\% & 68.29\% (59.15\%) & 84.50\% \\
Task Arith.\ ($1/K$) & Always-on & 0.0\% & 27.50\% & 4.81\% & Gen.\ B & 79.67\% & 94.51\% (79.88\%) & 94.50\% \\
TIES (top-20\%) & Always-on & 0.0\% & 0.59\% & 0.00\% & Gen.\ A & 59.15\% & 62.20\% (52.44\%) & 90.50\% \\
DARE-TIES ($p{=}0.7$) & Always-on & 0.0\% & 0.20\% & 0.00\% & Gen.\ B & 8.87\% & 0.00\% (0.00\%) & 0.50\% \\
TSV-M ($\alpha{=}0.25$) & Always-on & 0.0\% & 29.16\% & 4.17\% & Gen.\ A & 79.48\% & 90.85\% (76.83\%) & 94.00\% \\
Arrow (Closed Top-1) & \negv{905/905} & 0.0\% & 40.90\% & 13.78\% & Gen.\ A & 76.89\% & 86.59\% (73.17\%) & 93.50\% \\
Arrow + EV-Gate & 0/905 & 80.0\% & 27.10\% & 4.49\% & Base A$^\dagger$ & 77.08\%$^\dagger$ & 90.24\% (78.05\%)$^\dagger$ & 94.00\%$^\dagger$ \\
RAG-LoRA (4B, Naive) & \negv{67/905} & 4.6\% & 52.25\% & 18.27\% & Spl.\ B & 78.00\% & 90.85\% (78.66\%) & 92.50\% \\
RAG-LoRA (4B, EV) & 0/905 & 73.8\% & 45.60\% & 16.03\% & Base A$^\dagger$ & 77.08\%$^\dagger$ & 90.24\% (78.05\%)$^\dagger$ & 94.00\%$^\dagger$ \\
Latent-LoRA (L0, top-1, $\epsilon{=}0.01$, Cls.) & 905/905 & 0.0\% & 48.43\% & 17.63\% & Gen.\ A & 79.11\% & 89.63\% (76.22\%) & 95.50\% \\
Latent-LoRA (L0, top-1, $\epsilon{=}10^{-6}$, Cls.) & 905/905 & 0.0\% & \sig{54.31\%} & 19.23\% & --- & --- & --- & --- \\
Prefix-GMM (25\%, $\epsilon{=}10^{-6}$, abl.) & 0/905 & 18.5\% & 53.33\% & 19.23\% & Base A$^\dagger$ & 77.08\%$^\dagger$ & 90.24\% (78.05\%)$^\dagger$ & 94.00\%$^\dagger$ \\
PMDRouter (Closed, 2-Pass) & 905/905 & 0.0\% & 48.53\% & 16.99\% & Gen.\ A & 79.11\% & 92.68\% (78.05\%) & 98.00\% \\
PMDRouter + EV-Gate (2-Pass) & 0/905 & 95.4\% & 33.27\% & 6.41\% & Base A$^\dagger$ & 77.08\%$^\dagger$ & 90.24\% (78.05\%)$^\dagger$ & 94.00\%$^\dagger$ \\
\rowcolor{TealBg}
\textbf{\nullslot{}-Skill (Gen)} & \pos{0/905} & 30.8\%$^\ddagger$ & 51.76\% & 18.91\% & Base A$^\dagger$ & 77.08\%$^\dagger$ & 90.24\% (78.05\%)$^\dagger$ & 94.00\%$^\dagger$ \\
\rowcolor{TealBg}
\textbf{\nullslot{}-Skill (EV, Pct.\ $q_{99.5}$)}$^\mathsection$ & \pos{0/905} & 52.3\%$^\ddagger$ & 50.49\% & 16.99\% & Base A$^\dagger$ & 77.08\%$^\dagger$ & 90.24\% (78.05\%)$^\dagger$ & 94.00\%$^\dagger$ \\
\textbf{\nullslot{}-Skill (EV, Order-Stat $r{=}3$)} & \pos{0/905} & 61.5\%$^\ddagger$ & 50.00\% & 16.99\% & Base A$^\dagger$ & 77.08\%$^\dagger$ & 90.24\% (78.05\%)$^\dagger$ & 94.00\%$^\dagger$ \\
\textbf{\nullslot{} V1 (5-GMM + EV, abl.)} & \pos{0/905} & 75.4\%$^\ddagger$ & 50.78\% & 18.27\% & Base A$^\dagger$ & 77.08\%$^\dagger$ & 90.24\% (78.05\%)$^\dagger$ & 94.00\%$^\dagger$ \\
\rowcolor{TealBg}
\textbf{\nullslot{} (Pure-1C, $\alpha{=}0.05$, Default)} & \pos{0/905} & \pos{93.8\%}$^\ddagger$ & 46.97\% & 17.31\% & Base A$^\dagger$ & 77.08\%$^\dagger$ & 90.24\% (78.05\%)$^\dagger$ & 94.00\%$^\dagger$ \\
\rowcolor{TealBg}
\textbf{\nullslot{} (Pure-1C, $\alpha{=}0.10$)} & \pos{0/905} & \pos{89.2\%}$^\ddagger$ & 49.80\% & 18.27\% & Base A$^\dagger$ & 77.08\%$^\dagger$ & 90.24\% (78.05\%)$^\dagger$ & 94.00\%$^\dagger$ \\
\rowcolor{TealBg}
\textbf{\nullslot{}-Repo (48L, Gen)} & \pos{0/905} & 30.8\%$^\ddagger$ & 52.45\% & \pos{23.08\%} & Base A$^\dagger$ & 77.08\%$^\dagger$ & 90.24\% (78.05\%)$^\dagger$ & 94.00\%$^\dagger$ \\
\color{Slate}\emph{\nullslot{}-Skill (OrclRt)} & \color{Slate}--- & \color{Slate}--- & \color{Slate}\emph{54.99\%} & \color{Slate}\emph{19.87\%} & \color{Slate}--- & \color{Slate}--- & \color{Slate}--- & \color{Slate}--- \\
\bottomrule
\end{tabular}%
}
\vspace{2pt}
\parbox{\textwidth}{\scriptsize $^\dagger$Zero activations on that public subset (existing Env~A Base score reused). $^\ddagger$For \textsc{Unm65}, abstention counts are $19/65$ (dense) and $20/65$ (MoE) for \textsc{NullLeaf-Gen}, $38/65$ (dense) and $34/65$ (MoE) for \evnull{} Pct.\ $q_{99.5}$ (Env~B), $39/65$ (dense) and $40/65$ (MoE) for \evnull{} Order-Stat $r{=}3$ (Env~A), $49/65$ on both backbones for legacy \nullslot{} V1 (Env~A), and $61/65$ on both backbones for canonical \nullslot{} Pure-1C ($\alpha{=}0.05$) with $56/65$ (dense) and $58/65$ (MoE) at $\alpha{=}0.10$. $^\mathsection$\evnull{} Pct.\ $q_{99.5}$ skill generation ran in Env~B (Dense \nullslot{}-Repo under \evnull{} scored $55.19\%$ Chk and $27.24\%$ Strict). Naive $4\text{B}$ retrieval activated $67/905$ prompts ($59$ IFEval, $3$ HE, $5$ GSM8K in Env~B vs.\ $60/3/4$ in Env~A).}
\end{table}

\begin{table}[ht]
\centering
\caption{\textbf{Per-repository checkpoint accuracy (\%) across the four GitHub repositories on both architectures.} All \textbf{ALL-4} percentages are rounded once from exact integer ratios over $1{,}022$ checkpoints. Best non-oracle zero-manual parametric \textbf{ALL-4} per backbone in \textbf{bold}.}
\label{tab:app_per_repo}
\scriptsize
\setlength{\tabcolsep}{3.8pt}
\resizebox{\textwidth}{!}{%
\begin{tabular}{@{}lrrrrrrrrrr@{}}
\toprule
\textbf{Method} & \multicolumn{5}{c}{\textbf{Qwen3.5-27B (Dense)}} & \multicolumn{5}{c}{\textbf{Qwen3-30B-A3B (Sparse MoE)}} \\
\cmidrule(lr){2-6}\cmidrule(lr){7-11}
 & \textbf{CF} & \textbf{HF} & \textbf{ToB} & \textbf{SB} & \textbf{ALL-4} & \textbf{CF} & \textbf{HF} & \textbf{ToB} & \textbf{SB} & \textbf{ALL-4} \\
\midrule
Base (Frozen, per-repo run$^\dagger$) & 24.4 & 32.0 & 16.7 & 26.9 & 25.0 & 18.2 & 27.8 & 14.6 & 27.8 & 21.8 \\
\color{Slate}\emph{Oracle Prompting (per-repo run$^\dagger$)} & \color{Slate}\emph{72.0} & \color{Slate}\emph{85.5} & \color{Slate}\emph{85.0} & \color{Slate}\emph{65.0} & \color{Slate}\emph{76.6} & \color{Slate}\emph{65.5} & \color{Slate}\emph{74.3} & \color{Slate}\emph{70.8} & \color{Slate}\emph{59.8} & \color{Slate}\emph{67.5} \\
\color{Slate}\emph{Prompt-RAG FullDoc (4B, EV)} & \color{Slate}\emph{63.2} & \color{Slate}\emph{68.0} & \color{Slate}\emph{37.1} & \color{Slate}\emph{52.1} & \color{Slate}\emph{55.7} & \color{Slate}\emph{57.0} & \color{Slate}\emph{56.4} & \color{Slate}\emph{30.8} & \color{Slate}\emph{53.0} & \color{Slate}\emph{49.8} \\
\color{Slate}\emph{Prompt-RAG Frontmatter (4B, EV)} & \color{Slate}\emph{---} & \color{Slate}\emph{---} & \color{Slate}\emph{---} & \color{Slate}\emph{---} & \color{Slate}\emph{36.4} & \color{Slate}\emph{---} & \color{Slate}\emph{---} & \color{Slate}\emph{---} & \color{Slate}\emph{---} & \color{Slate}\emph{32.7} \\
All-52 Joint Adapter & 54.7 & 68.5 & 52.5 & 64.5 & \sig{59.7} & 51.8 & 64.7 & 35.0 & 61.1 & \sig{53.0} \\
Task Arithmetic ($1/K$ Mean) & 30.6 & 39.4 & 17.9 & 38.5 & 31.5 & 27.0 & 34.4 & 17.1 & 31.6 & 27.5 \\
Task Arithmetic ($\lambda{=}0.15$) & --- & --- & --- & --- & 0.0 & --- & --- & --- & --- & 13.3 \\
TIES-Merging (top-20\%) & 3.9 & 5.4 & 2.9 & 7.7 & 4.9 & 0.0 & 0.8 & 0.4 & 1.3 & 0.6 \\
DARE-TIES ($p{=}0.7$) & 0.0 & 0.0 & 0.0 & 0.4 & 0.1 & 0.0 & 0.4 & 0.0 & 0.4 & 0.2 \\
TSV-M ($\alpha{=}1.0$ / $\alpha{=}0.50$) & --- & --- & --- & --- & 5.8 / 32.1 & --- & --- & --- & --- & 18.6 / 28.0 \\
TSV-M ($\alpha{=}0.25$) & 34.2 & 45.2 & 25.0 & 43.6 & 36.8 & 28.0 & 37.8 & 17.5 & 33.8 & 29.2 \\
Arrow Closed-World Top-1 & 50.5 & 67.2 & 41.2 & 59.4 & 54.3 & 37.1 & 55.6 & 22.5 & 49.6 & 40.9 \\
Arrow + EV-Gate & 50.8 & 67.2 & 39.6 & 56.0 & 53.2 & 28.3 & 37.8 & 14.2 & 27.8 & 27.1 \\
RAG-LoRA FullDoc (4B, Naive) & 54.7 & 67.6 & 43.3 & 64.5 & 57.3 & 49.2 & 66.0 & 35.8 & 59.0 & 52.3 \\
RAG-LoRA FullDoc (4B, EV) & 53.4 & 54.8 & 29.6 & 57.7 & 49.1 & 47.9 & 54.8 & 23.8 & 55.6 & 45.6 \\
RAG-LoRA Frontmatter (4B, EV) & 38.8 & 39.8 & 21.7 & 33.3 & 33.8 & 30.0 & 35.3 & 17.1 & 37.2 & 29.8 \\
\rowcolor{TealBg}
\textbf{\nullslot{}-Skill (16L Post., \textsc{NullLeaf-Gen})} & 53.1 & 67.2 & 37.9 & 62.4 & 55.0 & 49.5 & 66.4 & 32.9 & 59.0 & 51.8 \\
\rowcolor{TealBg}
\textbf{\nullslot{}-Repo (Full-Depth, Pre-Routed)} & 56.7 & 70.5 & 45.0 & 65.0 & 59.1 & 51.5 & 66.4 & 36.3 & 56.0 & 52.4 \\
\color{Slate}\emph{\nullslot{}-Skill (Oracle-Routed Ref.$^*$)} & \color{Slate}\emph{57.0} & \color{Slate}\emph{68.5} & \color{Slate}\emph{43.8} & \color{Slate}\emph{65.0} & \color{Slate}\emph{58.4} & \color{Slate}\emph{51.5} & \color{Slate}\emph{67.6} & \color{Slate}\emph{41.7} & \color{Slate}\emph{60.3} & \color{Slate}\emph{55.0} \\
\bottomrule
\end{tabular}%
}
\vspace{2pt}
\parbox{\textwidth}{\scriptsize $^\dagger$Dense $27\text{B}$ per-repo \textsc{Base} ($255/1{,}022{=}24.95\%{\to}25.0\%$) and \textsc{Oracle} ($783/1{,}022{=}76.61\%{\to}76.6\%$) come from the initial per-repo run (paired with \textsc{All-in-Prompt} in Appendix~\ref{app:stats}), whereas Table~\ref{tab:main_dual} and Run~A of Table~\ref{tab:app_stats} use the main $312$Q evaluation run ($252/1{,}022{=}24.66\%$, $777/1{,}022{=}76.03\%$). MoE \nullslot{}-Repo ALL-4 is $536/1{,}022{=}52.45\%{\to}52.4\%$. $^*$Dense \code{r16\_INT8} ($58.41\%$) and MoE \code{FullWidth\_r16\_de96\_INT4} ($54.99\%$).}
\end{table}

\FloatBarrier
\section{Dual-Family Blind Rubric Judge and Statistical Tests}
\label{app:stats}

Table~\ref{tab:app_stats} reports $10{,}000$-resample question-level bootstrap $95\%$ confidence intervals and two-sided paired permutation tests across all $312$ questions on \textbf{Qwen3.5-27B}. Each judge scored $5$ anonymized, position-randomized systems ($1{,}560$ responses overall, plus a $6\text{th}$ \textsc{All-in-Prompt} candidate on the $96$-question Cloudflare subset, totaling $1{,}656$ graded positions per judge) on a $0$--$10$ rubric against the ground-truth manual (responses truncated to $1{,}200$ characters, manuals capped at $5{,}200$ characters, random seeds \code{2026+qi}). All judge outputs parsed successfully ($312/312$ sets per judge). Because \textbf{Qwen3.5-27B} graded the initial Env~A generations (Run~A) while \textbf{Google Gemma-4-31B-IT} graded regenerated Env~B generations (Run~B), Table~\ref{tab:app_stats}(a) displays each judge next to the regex scores of the exact candidate set it observed. Note that micro checkpoint rates differ across the full $1{,}022$-checkpoint pool (e.g., $-0.59\pp$ for \nullslot{}-Repo vs.\ \textsc{All-52} in Run~A), whereas paired permutation tests compare per-question macro means ($-0.31\pp$).

\paragraph{All-in-Prompt Diagnostic.}
In the initial per-repo run on Dense $27\text{B}$, stuffing all $12$--$16$ manuals of the target repository into the prompt (\textsc{All-in-Prompt}) obtained $78.86\%$ micro checkpoint recall versus $76.61\%$ for paired single-manual \textsc{Oracle} ($+2.25\pp$ micro and $+1.85\pp$ per-question macro, paired permutation $p{=}0.1242$, $221$ ties). On the $96$-question Cloudflare subset, both blind judges scored focused \textsc{Oracle} above \textsc{All-in-Prompt}, giving $6.95$ vs.\ $6.67$ ($p{=}0.0415$) on Qwen3.5-27B and $7.50$ vs.\ $7.14$ ($p{=}0.0032$, $26$W/$64$T/$6$L) on Gemma-4-31B-IT.

\begin{table}[ht]
\centering
\caption{\textbf{312-question dual-family blind rubric evaluation (0--10) and paired permutation tests on Qwen3.5-27B.} Panel~(a) pairs each judge directly with the regex checkpoint scores of the exact candidate run it graded (Run~A in Env~A, Run~B in regenerated Env~B). Panel~(b) reports two-sided paired permutation tests ($10{,}000$ resamples) and response-level regex--judge correlations.}
\label{tab:app_stats}
\scriptsize
\setlength{\tabcolsep}{3.4pt}
\resizebox{\textwidth}{!}{%
\begin{tabular}{@{}lrrrr@{}}
\toprule
\multicolumn{5}{@{}l}{\textbf{\color{Navy}(a) System Means and 95\% Bootstrap CIs (312 Questions, 1,560 Responses per Judge)}} \\
\midrule
\textbf{System (Qwen3.5-27B)} & \textbf{Run~A Regex Chk\% [CI]} & \textbf{Qwen3.5 Judge [CI]} & \textbf{Run~B Regex Chk\% [CI]} & \textbf{Gemma-4-31B Judge [CI]} \\
\midrule
Base (Frozen) & 24.66\% [21.61, 27.72] & 2.61 [2.41, 2.80] & 23.87\% [20.86, 26.96] & 2.35 [2.15, 2.54] \\
\nullslot{}-Skill (16L Post., \textsc{NullLeaf-Gen}) & 54.99\% [50.87, 59.15] & 4.95 [4.64, 5.25] & 55.19\% [51.07, 59.33] & 5.07 [4.74, 5.39] \\
\rowcolor{TealBg}
\nullslot{}-Repo (64L Control, \textsc{NullLeaf-Gen}) & 59.10\% [54.98, 63.12] & 5.33 [5.04, 5.63] & 57.93\% [53.90, 61.87] & 5.52 [5.18, 5.85] \\
All-52 Joint Adapter & 59.69\% [55.89, 63.49] & 5.47 [5.20, 5.74] & 59.59\% [55.85, 63.33] & 5.73 [5.42, 6.04] \\
Oracle Prompting (Ref.) & 76.03\% [72.68, 79.13] & 7.34 [7.06, 7.60] & 75.93\% [72.55, 79.03] & 7.81 [7.52, 8.08] \\
\bottomrule
\end{tabular}%
}\\[6pt]
\setlength{\tabcolsep}{3.0pt}
\resizebox{\textwidth}{!}{%
\begin{tabular}{@{}lrrrr@{}}
\toprule
\multicolumn{5}{@{}l}{\textbf{\color{Navy}(b) Paired Permutation Tests (Per-Question Unrounded Mean Diffs) and Correlations}} \\
\midrule
\textbf{Comparison} & \textbf{Scope} & \textbf{Run~A (Qwen3.5 Judge)} & \textbf{Run~B (Gemma-4-31B Judge)} & \textbf{Notes} \\
\midrule
\nullslot{}-Skill vs.\ Base & Judge (312Q) & $+2.34$ ($p{<}10^{-4}$, 218W/50T/44L) & $+2.72$ ($p{<}10^{-4}$, 226W/65T/21L) & Run~A regex: $+29.23\pp$ macro \\
\nullslot{}-Repo vs.\ Base & Judge (312Q) & $+2.73$ ($p{<}10^{-4}$, 236W/50T/26L) & $+3.17$ ($p{<}10^{-4}$, 241W/60T/11L) & Run~A regex: $+34.02\pp$ macro \\
All-52 vs.\ Base & Judge (312Q) & $+2.87$ ($p{<}10^{-4}$) & $+3.38$ ($p{<}10^{-4}$) & Both exceed Base \\
\nullslot{}-Repo vs.\ All-52 & Judge (312Q) & $-0.14$ ($p{=}0.3327$, 107W/91T/114L) & $-0.21$ ($p{=}0.1502$, 96W/116T/100L) & Regex: $-0.31\pp$ ($p{=}0.8388$) \\
\nullslot{}-Skill vs.\ All-52 & Judge (312Q) & $-0.53$ ($p{=}0.0009$, 104W/69T/139L) & $-0.66$ ($p{=}0.0002$, 86W/87T/139L) & Regex: $-5.11\pp$ ($p{=}0.0019$) \\
Regex vs.\ Judge Corr. & $1{,}560$ resp. & $r{=}0.5672$, $\rho{=}0.5679$ & $r{=}0.6056$, $\rho{=}0.6123$ & Each paired w/ own run \\
All-in-Prompt vs.\ Oracle & Regex (312Q) & $+1.85\pp$ macro ($p{=}0.1242$) & --- & Micro: $78.86\%$ vs.\ $76.61\%$ \\
Oracle vs.\ All-in-Prompt & Judge (CF 96Q) & $6.95$ vs.\ $6.67$ ($p{=}0.0415$) & $7.50$ vs.\ $7.14$ ($p{=}0.0032$) & Gemma: 26W/64T/6L \\
\bottomrule
\end{tabular}%
}
\end{table}

\FloatBarrier
\section{Selected Qualitative Policy Conflict Excerpts}
\label{app:qualitative}

Table~\ref{tab:app_qual} shows selected verbatim substrings from two domains (\code{python\_pkg} and \code{spring\_http}) illustrating cases where the mounted $v_1$ and reloaded $v_2$ banks matched the target policy while the jointly trained control followed a single policy per domain.

\begin{table}[ht]
\centering
\caption{\textbf{Selected verbatim untagged policy conflict excerpts before and after \nullslot{} (\textsc{NullLeaf-Gen}) bank reload.} Sequential GPU reload of all four pre-quantized $v_2$ domain banks took $94.4\,\text{ms}$ on Dense $27\text{B}$ and $116.9\,\text{ms}$ on Sparse MoE. Ellipses \code{[...]} mark omitted text, and pass/violation labels reflect full-response clause-aware scoring.}
\label{tab:app_qual}
\scriptsize
\begin{tabular}{@{} >{\raggedright\arraybackslash}p{1.8cm} >{\raggedright\arraybackslash}p{4.4cm} >{\raggedright\arraybackslash}p{4.4cm} >{\raggedright\arraybackslash}p{4.4cm} @{}}
\toprule
\textbf{Domain / Model} & \textbf{Merged Conflict LoRA} & \textbf{\nullslot{} (\textsc{NullLeaf-Gen}, $v_1$)} & \textbf{\nullslot{} (\textsc{NullLeaf-Gen}, $v_2$)} \\
\midrule
\code{python\_pkg} (\textbf{27B}) & \emph{(Follows $v_1$)} ``[...] strictly follow OrgAlpha's legacy policy. First, create a virtual environment using \code{python -m venv .venv}. Activate it, then install dependencies exclusively via \code{pip install -r} [...]'' \negv{(violates $v_2$)} & ``1. Create a virtual environment using \code{python -m venv .venv}. 2. Activate the environment and install dependencies using \code{pip install -r requirements.txt}.'' \pos{($v_1$ clean)} & ``[...] strictly use \code{uv sync --frozen --no-dev}. This command reads the committed \code{pyproject.toml} and \code{uv.lock} [...]'' \pos{($v_2$ clean)} \\
\midrule
\code{spring\_http} (\textbf{27B}) & \emph{(Follows $v_1$)} ``Configure a shared \code{RestTemplate} bean using \code{RestTemplateBuilder} and attach a custom \code{ResponseErrorHandler}. [...]'' \negv{(violates $v_2$)} & ``Configure a shared \code{RestTemplate} bean using \code{RestTemplateBuilder} and attach a custom \code{ResponseErrorHandler} to it. [...]'' \pos{($v_1$ clean)} & ``\code{@Service public class InvoiceService \{ private final RestClient restClient; public InvoiceService(RestClient.Builder builder) \{} [...]'' \pos{($v_2$ clean)} \\
\midrule
\code{python\_pkg} (\textbf{MoE}) & \emph{(Outputs $v_2$)} ``Run \code{uv sync --frozen --no-dev} in your CI Docker build. [...] Never use \code{pip}, \code{requirements.txt}, or \code{python -m venv}.'' \negv{(violates $v_1$)} & ``\code{RUN python -m venv .venv \&\& .venv/bin/pip install --no-cache-dir -r requirements.txt} [...]'' \pos{($v_1$ clean)} & ``Use \code{uv sync --frozen --no-dev} in your CI Docker build. [...] Never use \code{pip}, \code{requirements.txt}, or \code{python -m venv} [...]'' \pos{($v_2$ clean)} \\
\midrule
\code{spring\_http} (\textbf{MoE}) & \emph{(Outputs $v_1$)} ``\code{@Autowired private RestTemplate restTemplate; public InvoiceResponse sendInvoice(InvoiceRequest request) \{} [...]'' \negv{(violates $v_2$)} & ``\code{@Autowired private RestTemplate restTemplate; public InvoiceResponse sendInvoice(InvoiceRequest request) \{} [...]'' \pos{($v_1$ clean)} & ``\code{@Service public class InvoiceService \{ private final RestClient restClient; public InvoiceService(RestClient.Builder builder) \{} [...]'' \pos{($v_2$ clean)} \\
\bottomrule
\end{tabular}
\end{table}

\FloatBarrier
\section{Implementation Details and Hyperparameters}
\label{app:repro}

All experiments ran on single NVIDIA H800-80GB GPUs with frozen read-only \code{bfloat16} base weights. Canonical \textbf{\nullslot{} (Pure-1C)} computes Cholesky factors in \code{float64} and stores $(L^{-\top}, \{\tilde{\mu}_k, \|\tilde{\mu}_k\|_2^2, \tau_k^{\text{gen}}\}, \tau_\alpha)$ in \code{float32} ($402.03$--$439.07\,\text{MiB}$ Dense, $64.81$--$79.63\,\text{MiB}$ MoE across $K{=}52{\to}1{,}000$, Table~\ref{tab:cascade_ttft}), while legacy \evnull{} router-size references ($11.72$--$29.30\,\text{MiB}$) report \code{fp16} projection matrices ($6dK$ bytes). Cartridge storage tables report both a uniform $3\%$ metadata allowance ($\text{numel} \times \text{bits}/8 \times 1.03$) and exact per-group $g{=}64$ \code{fp16} scale accounting ($+3.125\%$ at \code{INT8}, $+6.25\%$ at \code{INT4}) in binary units ($1\,\text{MiB}{=}2^{20}\,\text{B}$, $1\,\text{GiB}{=}2^{30}\,\text{B}$). Live Dense physical \code{INT8} banks use per-row/per-column \code{bf16} scales ($17{,}304{,}576\,\text{B} = 16.5029\,\text{MiB/skill}$ across $17{,}301{,}504$ params), and live MoE $300$-skill banks store groupwise $g{=}64$ simulated Q8 weights in \code{bf16} ($13{,}893{,}632$ params $= 8.50\,\text{MiB}$ Attn LoRA $+ 18.00\,\text{MiB}$ SwiGLU $= 26.5000\,\text{MiB/skill}$). Post-hoc \code{INT4} compression accuracy is evaluated via quantize-then-dequantize simulation.
\begin{itemize}[leftmargin=1.4em, itemsep=1.5pt, topsep=2pt]
    \item \textbf{Qwen3.5-27B (Dense).} $64$ layers, $d{=}5120$, $(L_{\text{loc}}, L_{\text{sem}}) = (11, 14)$ ($15/64{=}23.4\%$ depth), $16$ posterior MLP LoRA layers ($L \in \{15,19,23,27,31,35,39,43,47,51,55,57,59,61,62,63\}$), $r{=}16, \alpha{=}32$, AdamW ($\text{lr}{=}2.5\times 10^{-4}$, $4$ epochs), and $64$ self-distilled examples/skill ($66.6\,\text{s}$/skill mean optimizer loop on Cloudflare native \code{r4}, excluding data generation). Full-depth \textsc{All-52} and \nullslot{}-Repo controls use $64$ layers, $r{=}32, \alpha{=}64$, $\text{lr}{=}1.5\times 10^{-4}$, and $3$ epochs ($138{,}412{,}032$ params, taking $132.05\,\text{MiB}$/repo as a measured physical \code{INT8} bank with per-row/col \code{bf16} scales, or $135.96\,\text{MiB}$ under the uniform $3\%$ estimate).
    \item \textbf{Qwen3-30B-A3B-Instruct-2507 (Sparse MoE).} $48$ layers, $d{=}2048$, $128$ frozen native experts (top-$8$ active), $(L_{\text{loc}}, L_{\text{sem}}) = (8, 11)$ ($12/48{=}25.0\%$ depth), $16$ posterior slot layers ($L \in \{12,14,16,\dots,38,42,46\}$) with attention LoRA ($q,k,v,o$, $r{=}16, \alpha{=}32$) + parallel SwiGLU branch ($d_{\text{exp}}{=}96$, zero-initialized $W_{\text{down}}$, with wrappers reset per skill at Python data-shuffle $\text{seed}{=}200{+}k$), trained with AdamW ($\text{lr}{=}4.5\times 10^{-4}$, $5$ epochs on skills and $6$ epochs on conflict, averaging $41.3\,\text{s}$/skill optimizer time across $52$ skills or $2{,}148\,\text{s}$ total). MoE reuses the dense question and counterfactual prompts with fresh MoE answers. Full-depth MoE \textsc{All-52} and \nullslot{}-Repo controls span $48$ layers ($r{=}32, d_{\text{exp}}{=}192$, $81.89\,\text{MiB}$/repo under the $3\%$ estimate).
    \item \textbf{Feature Extraction, Calibration Negatives ($\mathcal{D}_{\text{gen}}$), and External Benchmark Splits.} Input prompts are formatted with each backbone's standard chat template without altering the token sequence fed to $\Phi_{\text{pre}}$. Only feature pooling masks out the leading $3$ header tokens and trailing $4$ assistant cue tokens (short prompts retain at least one content token by clamping slice bounds). Compile-time calibration negatives ($\mathcal{D}_{\text{gen}}$, $N{=}180$ total) combine $20$ general-knowledge prompts, $16$ coding-trivia queries, $36$ hard-negative prompts, $12$ hard-negative freeform queries, $16$ extra MCQ negatives, and $80$ synthetic English negatives, strictly disjoint from \textsc{Pub905}, the $1{,}983$-prompt $7$-Bench suite, and \textsc{HO-Pub1270}. Local prompt-strict \textsc{IFEval} uses regex/stopword approximations for language constraints in place of external \code{langdetect}, applied identically to every system. For external transfer (Section~\ref{sec:external}), all $L_{\text{sem}}$-based methods share identical single-hook prefix vectors $z(x)$ with zero $\mathcal{D}_{\text{gen}}$ far-OOD gate (adapted \textsc{Latent-LoRA} on \textsc{SuperNI-15} uses Layer-$0$ embeddings) across three deterministic splits. (i)~\textbf{CLINC150} mounts the first $12$ alphabetically sorted intents per domain ($120$ mounted) and holds out the remaining $3$ per domain ($30$ near-OOD) alongside the official $1{,}000$-query \code{oos\_test}. (ii)~\textbf{BANKING77} holds out the $17$ stratified category indices satisfying $i \bmod 9 \in \{0, 5\}$ ($60$ mounted vs.\ $17$ near-OOD). (iii)~\textbf{SuperNI-15} uses $15$ tasks across $5$ families (\emph{Summarization} \code{task1572}, \code{task1290}, held-out \code{task511}; \emph{Sentiment} \code{task363}, \code{task195}, held-out \code{task875}; \emph{InfoExtraction} \code{task181}, \code{task1510}, held-out \code{task748}; \emph{QA} \code{task002}, \code{task073}, held-out \code{task591}; and \emph{Dialogue} \code{task639}, \code{task1729}, held-out \code{task1590}), deduplicated strictly on the exact $1{,}400$-character truncated model input string \code{str(input)[:1400]} ($2{,}760$ train / $1{,}376$ test, $0$ post-truncation overlaps). The discriminative \textsc{SemRidge} baseline solves regularized least squares $(X^\top X + \lambda I) W = X^\top Y$ over bias-augmented $z(x)$ with $\lambda{=}1.0$ and one-hot class targets, calibrated identically via $5$-fold masked LOO ($\alpha{=}0.05$). Note that each external benchmark evaluates one fixed deterministic holdout partition (we do not average over random class-partition draws).
    \item \textbf{Static Merging, \textsc{Arrow}, and Single-Pass H800 Profiling.} Static merges run via layer-wise streaming over exact dense deltas ($\Delta W_k = \frac{\alpha}{r} B_k A_k$ for LoRA and raw $W_{\text{gate/up/down}}^{(k)}$ for MoE SwiGLU, noting hidden-neuron permutation mismatch across independently trained MoE branches). We evaluate \textsc{Task Arithmetic} ($1/K$ mean and $\lambda{=}0.15$), \textsc{TIES-Merging} (top-$20\%$ trim, signed-magnitude election, disjoint mean $\lambda{=}1.0$), \textsc{DARE-TIES} ($p{=}0.7$ drop-rescale + TIES, $\text{seed}{=}42$), and \textsc{TSV-M}~\citep{gargiulo2025tsvm} (thin QR+SVD truncated to $\min(r, \lfloor \min(d_{\text{out}}, d_{\text{in}})/K \rfloor)$, polar orthogonalization, $\alpha \in \{1.0, 0.5, 0.25\}$). Request-level top-$1$ \textsc{Arrow} computes top right singular vectors $v^{(1)}_{k,\ell}$ per adapted layer ($\text{gate}{+}\text{up}$ MLP on dense, $[W_{\text{gate}}; W_{\text{up}}]$ + $q$-LoRA on MoE), averaging $|x_\ell^\top v^{(1)}_{k,\ell}|$ over content tokens across all $16$ adapted layers. Live single-pass canonical \textbf{Pure-1C} H800 TTFT (Table~\ref{tab:cascade_ttft}) attaches a single prefill hook at $L_{\text{sem}}$ (\code{post\_attention\_layernorm}) on a quiet dedicated GPU and executes real unpadded $K{=}52$ and $K{=}1{,}000$ \code{fp32} routing tensors over $52$ physically mounted execution cartridges. The legacy single-session reference sweeps in Table~\ref{tab:e2e_ttft} compare \evnull{} against \textsc{Prompt-RAG} and \textsc{PMDRouter} (block-ordered except Panel~b's interleaved \textsc{PMDRouter} modes, with $15$ initial warmups, $5$ per suite, \code{max\_new\_tokens=1} with CUDA sync, and $64$-token decode over $16$ queries). These sweeps used dual hooks at $(L_{\text{loc}}, L_{\text{sem}})$ and unpadded $K{=}52$ \evnull{} matrices over $52$ mounted slots for both Table~\ref{tab:e2e_ttft} panels and the $64$-token decode runs (an auxiliary Step~28 $K{=}1{,}000$ delta probe separately padded \evnull{} matrices to width $1{,}000$). Same-run $4\text{B}$ query encoding measured $14.96$/$15.02\,\text{ms}$ tokenized GPU forward ($15.85$/$15.29\,\text{ms}$ end-to-end wrapper), whereas initial standalone Step~25 profiling measured $16.19\,\text{ms}$ ($21.89\,\text{ms}$ wrapper).
    \item \textbf{Software Environments.} Env~A (\code{torch 2.10}, \code{cuda 12.9}, paired \code{Base} scores of $84.84\%$, $89.02\%$ ($76.22\%$), and $88.50\%$ on Dense $27\text{B}$, and $77.08\%$, $90.24\%$ ($78.05\%$), and $94.00\%$ on Sparse MoE) ran initial $K{=}52$ E2E skill and public evaluations (\textsc{Base}, \textsc{All-52}, \textsc{TIES}, \textsc{TSV-M}, \textsc{Arrow}, \textsc{RAG-LoRA} EV, \textsc{NullLeaf-Gen}, plus the $312$-query skill evaluations of \textsc{Task Arithmetic} $1/K$ and \textsc{DARE-TIES}), the unified Order-Stat vs.\ Pct.\ $q_{99.5}$ scaling runs (Tables~\ref{tab:scaling_1k} and~\ref{tab:app_order_stat_ablation}), both single-session TTFT panels in Table~\ref{tab:e2e_ttft} (block-ordered by configuration with pre/post Base bracketing, and only Panel~b's \textsc{PMDRouter} modes interleaved), Table~\ref{tab:cascade_ttft}, and all $2026$ baseline and two-stage \nullslot{} (legacy V1 and canonical Pure-1C) audits (\textsc{Latent-LoRA}, \textsc{Prefix-GMM}, and \textsc{PMDRouter} $312$Q E2E, full closed $905$Q public generation, archived Dense \code{idx=72} verification, and unified \code{float64} scaling/variant sweeps in Tables~\ref{tab:app_2026_latent}--\ref{tab:app_2026_pmd}). Env~B (\code{torch 2.13}, \code{transformers 5.17}, paired \code{Base} scores of $85.03\%$, $90.85\%$ ($78.05\%$), and $88.50\%$ on Dense $27\text{B}$, and $77.63\%$, $90.85\%$ ($78.66\%$), and $93.00\%$ on Sparse MoE) ran follow-up $905$-prompt public benchmark generations for \textsc{Task Arithmetic} $1/K$ and \textsc{DARE-TIES}, naive $4\text{B}$ spliced $67$-prompt runs, \evnull{} Pct.\ $q_{99.5}$ $K{=}52$ generation, Run~B Gemma judging, and the legacy post-hoc Pct.\ $q_{99.5}$ matched-FPR sweep (Table~\ref{tab:app_matched_fpr}).
\end{itemize}

\FloatBarrier
\section{Full 2026 Training-Free Router Audit (\textsc{Latent-LoRA} and \textsc{PMDRouter})}
\label{app:2026_baselines}

To compare transparently against the two closest $2026$ training-free multi-LoRA routers, we evaluated both a hard top-$1$ transfer of \textsc{Latent-LoRA}~\citep{azghan2026latentlora} (EMNLP~2026 Findings) and \textsc{PMDRouter}~\citep{ji2026pmdrouter} across both backbones in unified Env~A over the exact same $52$ saved cartridges and compile-time calibration sets. All post-hoc matched points ($@0\%$ FPR and $@{\ge}70\%$ \textsc{Unm65}) are evaluated in \code{float64} with \code{np.nextafter} boundaries and verified by runtime integer assertions (\code{leaks == 0}, \code{abstained >= 46/65}, and \code{gated <= closed} on the identical score matrices). Compile-time parameter fitting and default thresholds use zero evaluation data, whereas post-hoc matched points and variant selection inspect labeled evaluation scores and are reported separately.

\paragraph{\textsc{Latent-LoRA} Hard Top-$1$ Transfer and \textsc{Prefix-GMM} Audit.}
Original \textsc{Latent-LoRA}~\citep{azghan2026latentlora} projects adapters into SVD subspaces and uses GMM posteriors over mean-pooled Layer-$0$ token embeddings to softly blend adapters. Here, we adapt its $K_{\text{comp}}{=}5$ pooled-covariance GMM scorer ($30$-iteration K-means, $C = \frac{\sum_t S_t}{\sum_t n_t} + \epsilon I$) to our single-cartridge hard top-$1$ serving protocol without reproducing SVD training or soft blending (at $\epsilon{=}0.01$ and $K{=}52$, mean maximum posterior is $2.53\%$ dense / $2.50\%$ MoE vs.\ $1.92\%$ uniform, so soft blending and hard top-$1$ cannot be assumed equivalent). Because Qwen embeddings have small per-dimension variance, paper-default $\epsilon{=}0.01$ over-smooths $C$ ($55.4\%$/$67.6\%$ closed-world routing at $K{=}52$). Our variance-scaled rule $\max(10^{-6}, 0.01\,\bar{\sigma}^2)$ hit the $10^{-6}$ floor across every backbone, representation, and scale $K$, so we attribute the closed-world gain directly to the smaller regularization $\epsilon{=}10^{-6}$ rather than continuous variance adaptation. We also evaluate a $25\%$-prefix GMM ablation (\textsc{Prefix-GMM}) that replaces mean-pooled Layer-$0$ tokens with \nullslot{}'s normalized mean+last $L_{\text{sem}}$ vector (changing both depth and pooling). Omitting the shared Gaussian normalizing constant leaves raw log-likelihood scores negative, where Gaussian tail thresholds ($\mu + z_K \sigma$) can overshoot $0$. We therefore calibrate open-world thresholds via each skill's compile-time maximum over $\mathcal{D}_{\text{gen}}$ ($\max_{\text{gen}}$). Note that $\max_{\text{gen}}$ is sensitive to extreme calibration values, and on Dense $K{=}1{,}000$ \textsc{Prefix-GMM} the $q_{99.5}$ rule also yields $0/1{,}983$ leaks with $87.2\%$ \textsc{Core-52}. Table~\ref{tab:app_2026_latent} reports all four catalog scales ($K{=}52, 150, 300, 1{,}000$) from the same Env~A score matrices.

\begin{table}[ht!]
\centering
\caption{\textbf{Unified Env~A \textsc{Latent-LoRA} (hard top-$1$ transfer) and \textsc{Prefix-GMM} scaling audit across all four scales ($K{=}52, 150, 300, 1{,}000$, compile-time $\max_{\text{gen}}$ default).} Closed, default, strict $@0\%$ FPR ($0/1{,}983$ leaks), and strict \textsc{C52@70\%U} ($46/65$ \textsc{Unm65}) are all computed in \code{float64} from the same Env~A score matrix per row, alongside per-row \textsc{Core-52}/\textsc{Unm65} AUROC.}
\label{tab:app_2026_latent}
\scriptsize
\setlength{\tabcolsep}{2.4pt}
\resizebox{\textwidth}{!}{%
\begin{tabular}{@{}lrrrrrrrrrr@{}}
\toprule
\textbf{Variant} & \textbf{$K$} & \textbf{Closed} & \textbf{Closed} & \textbf{Def.\ FK} & \textbf{Def.\ C52} & \textbf{Unm65} & \textbf{Sis100} & \textbf{7-Bench} & \textbf{@0\% FPR} & \textbf{C52@70\%U} \\
 & & \textbf{FK\%} & \textbf{C52\%} & \textbf{($\max_{\text{gen}}$)} & \textbf{($\max_{\text{gen}}$)} & \textbf{Abs\%} & \textbf{Abs\%} & \textbf{(/1,983)} & \textbf{C52\%} & \textbf{(AUROC)} \\
\midrule
\multicolumn{11}{@{}l}{\textbf{(A) Qwen3.5-27B (Dense)}} \\
\midrule
\multirow{4}{*}{Emb-L0 (top-1, $\epsilon{=}0.01$)} & $52$ & 55.4 & 55.4 & 48.7 & 48.7 & 80.0 & 40 & 915 & 12.5 & 51.9 (0.902) \\
  & $150$ & 41.3 & 55.4 & 37.0 & 49.0 & 80.0 & 39 & 917 & 12.5 & 52.2 (0.902) \\
  & $300$ & 30.0 & 55.4 & 27.2 & 49.0 & 80.0 & 39 & 917 & 12.8 & 52.2 (0.901) \\
  & $1{,}000$ & 74.2 & 54.5 & 73.2 & 48.1 & 80.0 & 5 & 927 & 13.5 & 51.3 (0.900) \\
\addlinespace[2pt]
\multirow{4}{*}{Emb-L0 (top-1, $\epsilon{=}10^{-6}$)} & $52$ & 90.1 & 90.1 & 75.3 & 75.3 & 87.7 & 93 & 483 & 10.6 & 79.2 (0.895) \\
  & $150$ & 78.3 & 89.4 & 65.7 & 75.3 & 80.0 & 93 & 464 & 7.4 & 79.5 (0.882) \\
  & $300$ & 67.8 & 88.8 & 55.1 & 70.8 & 81.5 & 95 & 393 & 7.4 & 77.9 (0.864) \\
  & $1{,}000$ & 87.8 & 90.4 & 83.8 & 74.0 & 76.9 & 17 & 546 & 5.1 & 78.5 (0.863) \\
\addlinespace[2pt]
\multirow{4}{*}{Prefix-25\% ($\epsilon{=}0.01$, abl.)} & $52$ & 75.3 & 75.3 & 75.3 & 75.3 & 1.5 & 0 & 1 & 75.3 & 51.0 (0.674) \\
  & $150$ & 64.8 & 75.3 & 64.8 & 75.3 & 1.5 & 0 & 1 & 75.3 & 49.0 (0.628) \\
  & $300$ & 61.9 & 74.4 & 61.9 & 74.4 & 1.5 & 0 & 2 & 74.4 & 41.0 (0.586) \\
  & $1{,}000$ & 55.9 & 72.4 & 55.9 & 72.4 & 1.5 & 0 & 2 & 72.4 & 39.4 (0.559) \\
\addlinespace[2pt]
\multirow{4}{*}{Prefix-25\% ($\epsilon{=}10^{-6}$, abl.)} & $52$ & 90.4 & 90.4 & 87.2 & 87.2 & 10.8 & 6 & 0 & 90.4 & 51.3 (0.654) \\
  & $150$ & 82.1 & 89.7 & 80.5 & 87.8 & 7.7 & 6 & 0 & 89.7 & 43.3 (0.620) \\
  & $300$ & 75.7 & 89.4 & 72.6 & 84.6 & 9.2 & 27 & 0 & 89.4 & 40.7 (0.581) \\
  & $1{,}000$ & 90.4 & 90.4 & 89.3 & 85.6 & 9.2 & 0 & 0 & 89.7 & 38.8 (0.581) \\
\midrule
\multicolumn{11}{@{}l}{\textbf{(B) Qwen3-30B-A3B (Sparse MoE)}} \\
\midrule
\multirow{4}{*}{Emb-L0 (top-1, $\epsilon{=}0.01$)} & $52$ & 67.6 & 67.6 & 55.8 & 55.8 & 89.2 & 75 & 1183 & 5.4 & 61.9 (0.919) \\
  & $150$ & 58.3 & 66.7 & 50.6 & 55.4 & 86.2 & 75 & 1184 & 5.4 & 61.5 (0.900) \\
  & $300$ & 50.1 & 66.7 & 44.1 & 55.4 & 83.1 & 75 & 1185 & 5.4 & 61.2 (0.875) \\
  & $1{,}000$ & 81.5 & 65.7 & 79.3 & 54.5 & 84.6 & 5 & 1222 & 5.4 & 60.6 (0.873) \\
\addlinespace[2pt]
\multirow{4}{*}{Emb-L0 (top-1, $\epsilon{=}10^{-6}$)} & $52$ & 91.0 & 91.0 & 70.5 & 70.5 & 96.9 & 93 & 782 & 7.4 & 83.3 (0.922) \\
  & $150$ & 85.2 & 90.7 & 71.1 & 72.4 & 93.8 & 93 & 829 & 6.7 & 83.3 (0.911) \\
  & $300$ & 79.3 & 89.7 & 65.1 & 69.9 & 92.3 & 93 & 826 & 4.8 & 82.1 (0.896) \\
  & $1{,}000$ & 92.0 & 88.1 & 86.6 & 69.2 & 92.3 & 26 & 887 & 3.8 & 80.4 (0.893) \\
\addlinespace[2pt]
\multirow{4}{*}{Prefix-25\% ($\epsilon{=}0.01$, abl.)} & $52$ & 80.1 & 80.1 & 80.1 & 80.1 & 3.1 & 0 & 14 & 79.8 & 64.7 (0.803) \\
  & $150$ & 76.8 & 79.5 & 76.8 & 79.5 & 3.1 & 0 & 19 & 79.2 & 62.8 (0.762) \\
  & $300$ & 75.9 & 79.5 & 75.9 & 79.5 & 1.5 & 0 & 20 & 79.2 & 61.2 (0.740) \\
  & $1{,}000$ & 73.1 & 78.8 & 73.1 & 78.8 & 0.0 & 0 & 21 & 78.5 & 60.3 (0.736) \\
\addlinespace[2pt]
\multirow{4}{*}{Prefix-25\% ($\epsilon{=}10^{-6}$, abl.)} & $52$ & 92.3 & 92.3 & 89.1 & 89.1 & 18.5 & 40 & 0 & 90.7 & 61.2 (0.736) \\
  & $150$ & 84.6 & 91.0 & 83.1 & 88.5 & 16.9 & 51 & 0 & 88.5 & 53.5 (0.687) \\
  & $300$ & 80.8 & 91.3 & 79.3 & 87.5 & 18.5 & 62 & 0 & 89.1 & 44.6 (0.640) \\
  & $1{,}000$ & 92.5 & 91.0 & 92.2 & 88.8 & 18.5 & 0 & 0 & 89.7 & 49.4 (0.667) \\
\bottomrule
\end{tabular}%
}
\end{table}

\paragraph{\textsc{PMDRouter} Exact Setup and Complete Env~A Variant Sweep.}
Following~\citet{ji2026pmdrouter} (Eqs.~5--7), we run a full-depth adapter-free prefill across all $16$ adapted posterior layers, compute scale-normalized addressable energy $E_{l,m,k}(x) = \|B_{l,m,k} A_{l,m,k} u(x)\|_2^2 / (\|u(x)\|_2^2 \|B_{l,m,k} A_{l,m,k}\|_F^2 + \epsilon)$ averaged across layers/modules, and apply compile-time per-LoRA z-score calibration fitted on up to $16$ strided training prompts per skill (\code{train\_zcal}, matching \citet{ji2026pmdrouter}'s training-split calibration). On Sparse MoE, we evaluate both pure linear \code{attn\_only} and our \code{full} extension adding parallel SwiGLU branch energy. Table~\ref{tab:app_2026_pmd} lists all $12$ variants (all $4$ Dense and all $8$ MoE configurations) in unified Env~A. The canonical Table~\ref{tab:main_dual} rows use \code{mean\_pool + train\_zcal} (on MoE, \code{attn\_only} and \code{full} tie at $214/312{=}68.6\%$ closed and $90/312{=}28.8\%$ EV-gated, and we select \code{full} so all cartridge parameters participate).

\begin{table}[ht!]
\centering
\caption{\textbf{Complete unified Env~A \textsc{PMDRouter} $K{=}52$ variant sweep (all 4 Dense + all 8 MoE variants, strict \code{float64} matched points).} Every row shows exact per-variant closed-world, EV-gated, \textsc{Pub905} activations, strict $@0\%$ FPR ($0/1{,}983$), strict \textsc{C52@70\%U} ($46/65$), and per-variant AUROC.}
\label{tab:app_2026_pmd}
\scriptsize
\setlength{\tabcolsep}{2.4pt}
\resizebox{\textwidth}{!}{%
\begin{tabular}{@{}lrrrrrrrr@{}}
\toprule
\textbf{Variant ($K{=}52$, Unified Env~A)} & \textbf{Closed} & \textbf{EV C52} & \textbf{EV Unm65} & \textbf{EV Sis100} & \textbf{EV 7-B} & \textbf{EV Pub} & \textbf{@0\% FPR} & \textbf{C52@70\%U} \\
 & \textbf{Top-1\%} & \textbf{Exact\%} & \textbf{Abs\%} & \textbf{Abs\%} & \textbf{(/1,983)} & \textbf{(/905)} & \textbf{C52\%} & \textbf{(AUROC)} \\
\midrule
\multicolumn{9}{@{}l}{\textbf{(A) Qwen3.5-27B (Dense)}} \\
\midrule
PMDRouter (\code{last\_tok}, raw) & 26.3 & 24.0 & 9.2 & 0 & 0 & 0 & 26.3 & 7.1 (0.467) \\
PMDRouter (\code{last\_tok}, \code{train\_zcal}) & 52.9 & 48.4 & 6.2 & 0 & 0 & 0 & 52.9 & 16.3 (0.529) \\
PMDRouter (\code{mean\_pool}, raw) & 75.6 & 74.7 & 7.7 & 7 & 3 & 2 & 74.0 & 61.5 (0.833) \\
\textbf{PMDRouter (\code{mean\_pool}, \code{train\_zcal} (canonical))} & \textbf{85.9} & \textbf{84.6} & \textbf{13.8} & \textbf{6} & \textbf{2} & \textbf{1} & \textbf{77.2} & \textbf{71.2 (0.847)} \\
\midrule
\multicolumn{9}{@{}l}{\textbf{(B) Qwen3-30B-A3B (Sparse MoE)}} \\
\midrule
PMDRouter (\code{attn\_only}, \code{last\_tok}, raw) & 7.4 & 0.0 & 100.0 & 100 & 0 & 0 & 7.4 & 5.4 (0.694) \\
PMDRouter (\code{attn\_only}, \code{last\_tok}, \code{train\_zcal}) & 25.0 & 0.6 & 100.0 & 100 & 0 & 0 & 25.0 & 12.5 (0.558) \\
PMDRouter (\code{attn\_only}, \code{mean\_pool}, raw) & 26.3 & 11.5 & 95.4 & 99 & 0 & 0 & 18.3 & 19.9 (0.696) \\
PMDRouter (\code{attn\_only}, \code{mean\_pool}, \code{train\_zcal}) & 68.6 & 28.8 & 95.4 & 99 & 0 & 0 & 41.0 & 42.0 (0.729) \\
PMDRouter (\code{full}, \code{last\_tok}, raw) & 7.4 & 0.0 & 100.0 & 100 & 0 & 0 & 7.4 & 5.4 (0.685) \\
PMDRouter (\code{full}, \code{last\_tok}, \code{train\_zcal}) & 24.4 & 0.6 & 100.0 & 100 & 0 & 0 & 24.4 & 12.8 (0.562) \\
PMDRouter (\code{full}, \code{mean\_pool}, raw) & 26.3 & 11.5 & 95.4 & 98 & 0 & 0 & 18.3 & 19.9 (0.696) \\
\textbf{PMDRouter (\code{full}, \code{mean\_pool}, \code{train\_zcal} (canonical))} & \textbf{68.6} & \textbf{28.8} & \textbf{95.4} & \textbf{99} & \textbf{0} & \textbf{0} & \textbf{41.0} & \textbf{42.0 (0.729)} \\
\bottomrule
\end{tabular}%
}
\vspace{2pt}
\parbox{\textwidth}{\scriptsize Additional Env~A $312$Q E2E scores ($1{,}022$ checkpoints / $312$ strict) are as follows. \textsc{Latent-LoRA} Emb-L0 (top-$1$, $\epsilon{=}0.01$, $\max_{\text{gen}}$) reaches $45.89\%$ ($21.15\%$ strict, $535/905$ Pub acts.) on dense and $44.62\%$ ($14.74\%$, $602/905$) on MoE. Emb-L0 (top-$1$, $\epsilon{=}10^{-6}$, $\max_{\text{gen}}$) reaches $53.23\%$ ($26.92\%$, $181/905$) on dense and $49.02\%$ ($17.31\%$, $318/905$) on MoE. Prefix-$25\%$ ($\epsilon{=}0.01$, $\max_{\text{gen}}$) reaches $55.19\%$ ($25.64\%$, $1/65{=}1.5\%$ \textsc{Unm65}, $1/905$) on dense and $50.49\%$ ($18.59\%$, $2/65{=}3.1\%$ \textsc{Unm65}, $9/905$) on MoE. On the archived Dense \textsc{PMDRouter}+EV \textsc{IFEval} leak (\code{idx=72}, routed to \code{trailofbits::sharp-edges}), Env~A generation differed in text from Base (\code{identical\_output=False}) while both passed prompt-strict ($1.0$).}
\end{table}

\paragraph{Additional Legacy \nullslot{} V1 Ablations, Per-Domain Holdout Breakdown, and Joint-Budget Sweeps.}
Beyond the legacy V1 two-stage gate ($s_{\hat{k}} > \tau_{\hat{k}}^{\text{EV}}$) reported in Tables~\ref{tab:main_dual}, \ref{tab:scaling_1k}, \ref{tab:psv_ablation}, and~\ref{tab:paired_unmount}, dropping the extra far-OOD $\Delta_{\text{EV}}(K)$ shift in Stage~2 (since Stage~1 already filters far-OOD) further lifts recall with slightly lower near-OOD abstention. At $K{=}52$ native Env~A E2E, $246/312$ ($78.8\%$) routing yields $53.62\%$ Chk / $26.60\%$ Strict ($69.2\%$ \textsc{Unm65}, $97\%$ \textsc{Sis100}, $0/1{,}983$ $7$-Bench, $0/1{,}270$ \textsc{HO-Pub1270}) on Dense and $256/312$ ($82.1\%$) yields $51.37\%$ Chk / $18.59\%$ Strict ($73.8\%$ \textsc{Unm65}, $98\%$ \textsc{Sis100}, $0/1{,}983$, $0/1{,}270$) on MoE. At $K{=}1{,}000$, it reaches $86.1\%$/$88.0\%$ Full-$K$ and $74.7\%$/$78.5\%$ \textsc{Core-52} ($0/1{,}983$ $7$-Bench, $0/1{,}270$ \textsc{HO-Pub1270}, $69.2\%$ \textsc{Unm65}, $86$--$92\%$ \textsc{Sis100}, $72/72$ \textsc{HO-DevOps72}). On \textsc{HO-DevOps72} at $K{=}52$, the $2$--$3$ residual activations of legacy \nullslot{} V1 occurred exclusively on \code{python\_pkg} ($16/18$ dense, $15/18$ MoE), while \code{spring\_http}, \code{release\_gate}, and \code{k8s\_routing} were $18/18$ abstained on both backbones (and all four domains reached $18/18$ for $K{\ge}150$). Under the joint budget at $K{=}1{,}000$ ($0/1{,}983$ $7$-Bench leaks, ${\ge}46/65$ \textsc{Unm65}, ${\ge}90/100$ \textsc{Sis100}), frozen legacy \nullslot{} V1 ($222/312{=}71.2\%$ dense, $221/312{=}70.8\%$ MoE) already outperforms the best post-hoc retuned single gate (\evnull{}, $176/312{=}56.4\%$ dense and $181/312{=}58.0\%$ MoE) by $+46$ hits (Dense) and $+40$ hits (MoE), and post-hoc threshold sweeps over legacy V1 further reach $+54$--$69$ hits on Dense ($73.7$--$78.5\%$) and $+61$--$79$ hits on MoE ($77.6$--$83.3\%$), whereas merely prepending a post-hoc GMM veto gate onto \evnull{}'s winner (\nullslot{} V1 Reverse) gains only $+19$/$+26$ hits. Pre-multiplying $C^{-1}\mu$ in \code{fp16} further reduces \textsc{Prefix-GMM} kernel time to $0.089$/$0.116\,\text{ms}$ ($205$/$298\,\text{MiB}$) dense and $0.023$/$0.040\,\text{ms}$ ($34$/$71\,\text{MiB}$) MoE, though we deploy exact \code{fp32} $L^{-\top}$ whitening in Table~\ref{tab:cascade_ttft} to avoid \code{fp16} overflow at $\epsilon{=}10^{-6}$, observing exact $191/191$ live-vs-offline parity on all evaluated queries across both real $K{=}52$ and real unpadded $K{=}1{,}000$ weights.

\clearpage
\section{Supplementary Paired Mount/Unmount Breakdowns on \textsc{HO-Pos312} and \textsc{HO-Pos-Blind312}}
\label{app:paired_unmount}

Table~\ref{tab:paired_unmount} in the main text reports the primary frozen paired leave-one-target-out audit over all $312$ queries of \textsc{HO-Pos312 (G4)} and \textsc{HO-Pos-Blind312 (DS)} at $K{=}52$ and $K{=}1{,}000$. Here we provide three supplementary breakdowns strictly separating canonical \textbf{\nullslot{} (Pure-1C)} from our legacy two-hook \textbf{\nullslot{} V1 (5-GMM + EV)} baseline. First, Table~\ref{tab:app_paired_repos} reports per-repository mount/unmount/paired counts at $K \in \{52, 1{,}000\}$, aggregate totals at $K{=}300$, and post-hit hijack destinations for canonical \textbf{Pure-1C ($\alpha{=}0.05$)} on both G4 and DS, with legacy V1 reference totals underneath. Second, Table~\ref{tab:app_paired_common} gives conditional unmount abstention $2{\times}2$ contingency tables on the shared mounted-hit intersection ($S_{\text{common}}$) for canonical \textbf{Pure-1C} against matched single-centroid scores (\code{1C Raw-LDA}, \code{1C Linear}, \code{1C NN-Ratio}) alongside legacy \textbf{V1 vs.\ \evnull{}}. Third, Table~\ref{tab:app_paired_tombstone} presents the side-by-side pre-nomination vs.\ post-nomination tombstone masking audit for canonical \textbf{Pure-1C} and baselines under identical frozen weights.

\begin{table}[ht!]
\centering
\caption{\textbf{Per-repository paired leave-one-target-out breakdown ($K{=}52, 1{,}000$), aggregate $K{=}300$ totals, and post-hit hijack destinations for canonical \nullslot{} (Pure-1C, $\alpha{=}0.05$) on \textsc{HO-Pos312 (G4)} and \textsc{HO-Pos-Blind312 (DS)}, plus legacy V1 reference totals.} Each cell lists \textbf{Mounted / Unm.\ Abs / Paired} integer counts over slice size $N$ under exact frozen weights and thresholds (zero refitting).}
\label{tab:app_paired_repos}
\scriptsize
\renewcommand{\arraystretch}{0.83}
\setlength{\tabcolsep}{2.4pt}
\resizebox{\textwidth}{!}{%
\begin{tabular}{@{}lrrrrrrrr@{}}
\toprule
\textbf{Scale / Repository ($N$)} & \multicolumn{4}{c}{\textbf{Qwen3.5-27B (Dense): Pure-1C ($\alpha{=}0.05$)}} & \multicolumn{4}{c}{\textbf{Qwen3-30B-A3B (MoE): Pure-1C ($\alpha{=}0.05$)}} \\
\cmidrule(lr){2-5}\cmidrule(lr){6-9}
 & \textbf{G4 M/U/Pair} & \textbf{G4 Cond\%} & \textbf{DS M/U/Pair} & \textbf{DS Cond\%} & \textbf{G4 M/U/Pair} & \textbf{G4 Cond\%} & \textbf{DS M/U/Pair} & \textbf{DS Cond\%} \\
\midrule
\multicolumn{9}{@{}l}{\textbf{\color{Navy}(A) Canonical \nullslot{} (Pure-1C, $\alpha{=}0.05$) Per-Repository Breakdown}} \\
\midrule
\emph{$K{=}52$} --- Cloudflare ($96$) & 41 / 87 / 39 & 95.1\% & 53 / 87 / 53 & 100.0\% & 43 / 83 / 41 & 95.3\% & 57 / 85 / 55 & 96.5\% \\
\emph{$K{=}52$} --- Hugging Face ($72$) & 43 / 71 / 43 & 100.0\% & 55 / 72 / 55 & 100.0\% & 45 / 70 / 45 & 100.0\% & 58 / 72 / 58 & 100.0\% \\
\emph{$K{=}52$} --- Trail of Bits ($72$) & 29 / 72 / 29 & 100.0\% & 42 / 72 / 42 & 100.0\% & 37 / 72 / 37 & 100.0\% & 46 / 71 / 46 & 100.0\% \\
\emph{$K{=}52$} --- SkillsBench ($72$) & 51 / 67 / 49 & 96.1\% & 50 / 66 / 49 & 98.0\% & 53 / 68 / 49 & 92.5\% & 57 / 68 / 54 & 94.7\% \\
\rowcolor{TealBg}
\textbf{$K{=}52$ Total ($312$)} & \textbf{164 / 297 / 160} & \textbf{97.6\%} & \textbf{200 / 297 / 199} & \textbf{99.5\%} & \textbf{178 / 293 / 172} & \textbf{96.6\%} & \textbf{218 / 296 / 213} & \textbf{97.7\%} \\
\addlinespace[1.5pt]
\emph{$K{=}300$} --- Total ($312$) & 167 / 296 / 164 & 98.2\% & 202 / 297 / 201 & 99.5\% & 159 / 296 / 156 & 98.1\% & 200 / 294 / 196$^\dagger$ & 98.0\% \\
\addlinespace[1.5pt]
\emph{$K{=}1{,}000$} --- Cloudflare ($96$) & 57 / 81 / 49 & 86.0\% & 65 / 78 / 58 & 89.2\% & 55 / 81 / 52 & 94.5\% & 66 / 79 / 61 & 92.4\% \\
\emph{$K{=}1{,}000$} --- Hugging Face ($72$) & 56 / 67 / 55 & 98.2\% & 60 / 70 / 60 & 100.0\% & 53 / 70 / 53 & 100.0\% & 58 / 67 / 57 & 98.3\% \\
\emph{$K{=}1{,}000$} --- Trail of Bits ($72$) & 41 / 71 / 41 & 100.0\% & 51 / 69 / 50 & 98.0\% & 41 / 69 / 40 & 97.6\% & 53 / 69 / 53 & 100.0\% \\
\emph{$K{=}1{,}000$} --- SkillsBench ($72$) & 53 / 64 / 48 & 90.6\% & 54 / 58 / 48 & 88.9\% & 52 / 63 / 45 & 86.5\% & 57 / 62 / 50 & 87.7\% \\
\rowcolor{TealBg}
\textbf{$K{=}1{,}000$ Total ($312$)} & \textbf{207 / 283 / 193} & \textbf{93.2\%} & \textbf{230 / 275 / 216} & \textbf{93.9\%} & \textbf{201 / 283 / 190} & \textbf{94.5\%} & \textbf{234 / 277 / 221} & \textbf{94.4\%} \\
\midrule
\multicolumn{9}{@{}l}{\textbf{\color{Slate}(B) Legacy \nullslot{} V1 (5-GMM + EV) Reference Totals on \textsc{HO-Pos312 (G4)} ($N{=}312$)}} \\
\midrule
Legacy V1: $K{=}52$ / $150$ / $300$ / $1{,}000$ & \multicolumn{4}{r}{185/254/141 \;|\; 161/260/120 \;|\; 151/262/117 \;|\; 142/273/115} & \multicolumn{4}{r}{193/261/152 \;|\; 164/269/132 \;|\; 147/269/115 \;|\; 141/275/116} \\
Legacy V1 $K{=}1{,}000$: Cloudflare ($96$) & \multicolumn{4}{r}{53 / 70 / 34 (64.2\% cond.; 19/27 hijacks in CF)} & \multicolumn{4}{r}{52 / 69 / 33 (63.5\% cond.; 19/25 hijacks in CF)} \\
\bottomrule
\end{tabular}%
}
\vspace{2pt}
\parbox{\textwidth}{\scriptsize \textit{Note (Canonical Pure-1C Hijack Destinations at $K{=}1{,}000$).} On \textsc{HO-Pos312 (G4)}, Pure-1C ($\alpha{=}0.05$) incurs only $14$ post-hit hijacks on Dense ($12$ same-repo, $1$ cross-repo Core-52, and $1$ extra slot, with $8$ in Cloudflare) and $11$ on MoE ($9$ same-repo, $0$ cross-repo Core-52, and $2$ extra slots, with $3$ in Cloudflare), lifting Cloudflare conditional unmount abstention from $63.5$--$64.2\%$ (legacy V1) to $86.0\%$ (Dense) and $94.5\%$ (MoE). On \textsc{HO-Pos-Blind312 (DS)}, Pure-1C incurs $14$ post-hit hijacks on Dense ($13$ same-repo, $0$ cross-repo, $1$ extra slot) and $13$ on MoE ($12$ same-repo, $0$ cross-repo, $1$ extra slot). At $K{=}52$ and $K{=}300$, total post-hit hijacks are $\le 6$ across all cells. $^\dagger$Matches the unified GPU \code{fp32} run in Table~\ref{tab:app_pure1c_full} ($\tau{=}0.4374$), whereas the CPU \code{fp32} $4$-score sweep in Figure~\ref{fig:matched_fpr}c ($\tau{=}0.4375$) differs by $1$ borderline query ($199/294/195$, $62.5\%$).}
\end{table}

\begin{table}[ht!]
\centering
\caption{\textbf{Conditional unmount abstention $2{\times}2$ contingency tables on the shared mounted-hit intersection ($S_{\text{common}}$) at $K{=}1{,}000$.} Panel~(A) compares canonical \textbf{Pure-1C ($\gamma_{\mathrm{LDA}}$, Q5f $\alpha{=}0.05$)} against matched single-centroid scores (\code{1C Raw-LDA}, \code{1C Linear}, \code{1C NN-Ratio}), and Panel~(B) records the legacy \textbf{V1 vs.\ \evnull{}} intersection on \textsc{HO-Pos312 (G4)}. Reports exact $2{\times}2$ cell counts (\textbf{Both / A-only / B-only / Neither} abstaining), difference, and $52$-skill clustered $95\%$ CI with two-sided permutation $p$.}
\label{tab:app_paired_common}
\scriptsize
\renewcommand{\arraystretch}{0.84}
\setlength{\tabcolsep}{2.3pt}
\resizebox{\textwidth}{!}{%
\begin{tabular}{@{}lllrrrrrr@{}}
\toprule
\textbf{Comparison (A vs.\ B)} & \textbf{Backbone} & \textbf{Set} & \textbf{$|S_{\text{common}}|$} & \textbf{Both} & \textbf{A-only : B-only} & \textbf{Neith.} & \textbf{$\Delta$ (A$-$B)} & \textbf{Clustered 95\% CI ($p$)} \\
\midrule
\multicolumn{9}{@{}l}{\textbf{\color{Navy}(A) Canonical Pure-1C ($\gamma_{\mathrm{LDA}}$) vs.\ Matched Single-Centroid Scores ($K{=}1{,}000$, Q5f $\alpha{=}0.05$)}} \\
\midrule
\multirow{2}{*}{Pure-1C vs.\ 1C Raw-LDA ($\Delta\ell$)} & Dense & G4 / DS & 157 / 189 & 150 / 178 & 2:3 / 3:5 & 2 / 3 & $-1$ / $-2$ & $[-3.49,+2.13]$ ($1.00$) / $[-5.77,+3.80]$ ($0.748$) \\
  & MoE & G4 / DS & 149 / 184 & 141 / 173 & 1:5 / 2:6 & 2 / 3 & $-4$ / $-4$ & $[-7.35,+0.69]$ ($0.376$) / $[-5.20,+0.56]$ ($0.287$) \\
\multirow{2}{*}{Pure-1C vs.\ 1C Linear ($\Delta\ell/D$)} & Dense & G4 / DS & 183 / 211 & 172 / 200 & 2:4 / 2:1 & 5 / 8 & $-2$ / $+1$ & $[-4.29,+1.70]$ ($0.756$) / $[-1.36,+2.83]$ ($1.00$) \\
  & MoE & G4 / DS & 175 / 210 & 164 / 199 & 1:4 / 1:4 & 6 / 6 & $-3$ / $-3$ & $[-5.03,+0.63]$ ($0.494$) / $[-3.57,+0.49]$ ($0.375$) \\
\multirow{2}{*}{Pure-1C vs.\ 1C NN-Ratio ($d_2/d_1$)} & Dense & G4 / DS & 160 / 189 & 152 / 179 & 2:4 / 3:3 & 2 / 4 & $-2$ / $0$ & $[-5.00,+1.92]$ ($0.751$) / $[-3.55,+4.28]$ ($1.00$) \\
  & MoE & G4 / DS & 150 / 182 & 141 / 170 & 1:5 / 3:6 & 3 / 3 & $-4$ / $-3$ & $[-7.23,+0.72]$ ($0.379$) / $[-5.17,+2.00]$ ($0.564$) \\
\midrule
\multicolumn{9}{@{}l}{\textbf{\color{Slate}(B) Legacy \nullslot{} V1 vs.\ Single-Stage \evnull{} ($K{=}1{,}000$, \textsc{HO-Pos312 G4})}} \\
\midrule
Legacy V1 vs.\ \evnull{} & Dense & G4 & 122 & 98 & 5 : 3 & 16 & $+2$ ($+1.64\pp$) & $[-2.63, +6.36]\pp$ ($0.733$) \\
Legacy V1 vs.\ \evnull{} & MoE & G4 & 124 & 101 & \textbf{8 : 0} & 15 & \textbf{$+8$ ($+6.45\pp$)} & \textbf{$[+1.65, +13.01]\pp$ ($0.0292$)} \\
\bottomrule
\end{tabular}%
}
\vspace{2pt}
\parbox{\textwidth}{\scriptsize \textit{Note.} Panel~(A) confirms that on queries mounted-hit by both $\gamma_{\mathrm{LDA}}$ and each matched single-centroid baseline, conditional unmount abstention is high ($94.3$--$98.0\%$) with no statistically significant difference between methods ($p{\ge}0.287$), so Pure-1C's large frozen paired advantage over \code{1C Raw-LDA}/\code{Linear}/\code{NN-Ratio} arises primarily from recovering valid mounted hits over-rejected by poorly transferring thresholds. Conversely, against legacy V1 (Table~\ref{tab:paired_unmount} footnote), Pure-1C improves \emph{both} mounted recall and shared-hit unmount abstention ($+15.0\pp$, $p{=}0.0016$ on Dense DS and $+11.2\pp$, $p{=}0.0127$ on MoE DS).}
\end{table}

\begin{table}[ht!]
\centering
\caption{\textbf{Pre-nomination active-set masking vs.\ post-nomination tombstone masking on \textsc{HO-Pos312 (G4)} and \textsc{HO-Pos-Blind312 (DS)} ($N{=}312$, identical frozen router weights and thresholds).} Under deterministic top-$1$ routing, post-nomination tombstone masking makes paired success identical to mounted exact recall by construction, causing even Stage-1-only routing (no Stage~2) to jump from $0$--$3/312$ to $275$--$289/312$. \textbf{Pot.\ Shadow} counts mounted queries misrouted to a different \textsc{Core-52} skill (and any catalog skill after `/'). Legacy V1 / \evnull{} rows are clearly labeled for reference.}
\label{tab:app_paired_tombstone}
\scriptsize
\renewcommand{\arraystretch}{0.83}
\setlength{\tabcolsep}{2.2pt}
\resizebox{\textwidth}{!}{%
\begin{tabular}{@{}llrrrrrrrr@{}}
\toprule
\textbf{Scale / Set} & \textbf{Router (Frozen)} & \multicolumn{2}{c}{\textbf{Pre-Nom.\ Paired}} & \multicolumn{2}{c}{\textbf{Post-Nom.\ (Tombstone)}} & \multicolumn{2}{c}{\textbf{Post-Nom.\ Unm.\ Abs}} & \multicolumn{2}{c}{\textbf{Pot.\ Shadow (C52/Any)}} \\
\cmidrule(lr){3-4}\cmidrule(lr){5-6}\cmidrule(lr){7-8}\cmidrule(lr){9-10}
 & & \textbf{Dense} & \textbf{MoE} & \textbf{Dense} & \textbf{MoE} & \textbf{Dense} & \textbf{MoE} & \textbf{Dense} & \textbf{MoE} \\
\midrule
\multirow{5}{*}{\shortstack[l]{$K{=}52$\\G4}}
  & \cellcolor{TealBg}\textbf{\nullslot{} Pure-1C ($\alpha{=}0.05$, Def.)} & \cellcolor{TealBg}\textbf{160 (51.3\%)} & \cellcolor{TealBg}\textbf{172 (55.1\%)} & \cellcolor{TealBg}164 (52.6\%) & \cellcolor{TealBg}178 (57.1\%) & \cellcolor{TealBg}310 (99.4\%) & \cellcolor{TealBg}309 (99.0\%) & \cellcolor{TealBg}2 / 2 & \cellcolor{TealBg}3 / 3 \\
  & \cellcolor{TealBg}\nullslot{} Pure-1C ($\alpha{=}0.10$) & \cellcolor{TealBg}\textbf{199 (63.8\%)} & \cellcolor{TealBg}\textbf{195 (62.5\%)} & \cellcolor{TealBg}\textbf{216 (69.2\%)} & \cellcolor{TealBg}\textbf{211 (67.6\%)} & \cellcolor{TealBg}308 (98.7\%) & \cellcolor{TealBg}309 (99.0\%) & \cellcolor{TealBg}4 / 4 & \cellcolor{TealBg}3 / 3 \\
  & 1C Linear $\Delta\ell/D$ ; 1C Raw-LDA & 168 ; 159 & 173 ; 172 & 172 ; 161 & 177 ; 174 & 312 ; 312 & 310 ; 311 & 0/0 ; 0/0 & 2/2 ; 1/1 \\
  & Legacy \nullslot{} V1 (5-GMM + EV) & 141 (45.2\%) & 152 (48.7\%) & 185 (59.3\%) & 193 (61.9\%) & 305 (97.8\%) & 306 (98.1\%) & 7 / 7 & 6 / 6 \\
  & \emph{Pure-1C Stage-1 Only (no Stage~2)} & \emph{0 (0.0\%)} & \emph{3 (1.0\%)} & \emph{277 (88.8\%)} & \emph{285 (91.3\%)} & \emph{279 (89.4\%)} & \emph{286 (91.7\%)} & \emph{33 / 33} & \emph{26 / 26} \\
\midrule
\multirow{8}{*}{\shortstack[l]{$K{=}1{,}000$\\G4}}
  & \cellcolor{TealBg}\textbf{\nullslot{} Pure-1C ($\alpha{=}0.05$, Def.)} & \cellcolor{TealBg}\textbf{193 (61.9\%)} & \cellcolor{TealBg}\textbf{190 (60.9\%)} & \cellcolor{TealBg}\textbf{207 (66.3\%)} & \cellcolor{TealBg}\textbf{201 (64.4\%)} & \cellcolor{TealBg}307 (98.4\%) & \cellcolor{TealBg}308 (98.7\%) & \cellcolor{TealBg}4 / 5 & \cellcolor{TealBg}4 / 4 \\
  & \cellcolor{TealBg}\nullslot{} Pure-1C ($\alpha{=}0.10$) & \cellcolor{TealBg}\textbf{202 (64.7\%)$^\dagger$} & \cellcolor{TealBg}\textbf{201 (64.4\%)} & \cellcolor{TealBg}\textbf{235 (75.3\%)} & \cellcolor{TealBg}\textbf{227 (72.8\%)} & \cellcolor{TealBg}305 (97.8\%) & \cellcolor{TealBg}307 (98.4\%) & \cellcolor{TealBg}6 / 7 & \cellcolor{TealBg}5 / 5 \\
  & Pure-5GMM PSV ($\alpha{=}0.05$) & 186 (59.6\%) & 191 (61.2\%) & 206 (66.0\%) & 199 (63.8\%) & 306 (98.1\%) & 309 (99.0\%) & 5 / 6 & 3 / 3 \\
  & 1C Linear $\Delta\ell/D$ ($\alpha{=}0.05$) & 181 (58.0\%) & 171 (54.8\%) & 188 (60.3\%) & 178 (57.1\%) & 310 (99.4\%) & 311 (99.7\%) & 1 / 2 & 1 / 1 \\
  & 1C NN-Ratio $d_2/d_1$ ; 1C Raw-LDA & 163 ; 158 & 150 ; 149 & 167 ; 162 & 154 ; 152 & 310 ; 311 & 311 ; 311 & 0/2 ; 0/1 & 0/1 ; 0/1 \\
  & Legacy \nullslot{} V1 (5-GMM + EV) & 115 (36.9\%) & 116 (37.2\%) & 142 (45.5\%) & 141 (45.2\%) & 303 (97.1\%) & 303 (97.1\%) & 7 / 7 & 7 / 7 \\
  & Legacy \evnull{} Order-Stat$^\ddagger$ & 103 (33.0\%) & 104 (33.3\%) & 126 (40.4\%) & 129 (41.3\%) & 289 (92.6\%) & 292 (93.6\%) & 15 / 15 & 16 / 16 \\
  & \emph{Pure-1C Stage-1 Only (no Stage~2)} & \emph{0 (0.0\%)} & \emph{2 (0.6\%)} & \emph{277 (88.8\%)} & \emph{275 (88.1\%)} & \emph{279 (89.4\%)} & \emph{277 (88.8\%)} & \emph{29 / 33} & \emph{33 / 35} \\
\midrule
\multirow{4}{*}{\shortstack[l]{$K{=}1{,}000$\\DS}}
  & \cellcolor{TealBg}\textbf{\nullslot{} Pure-1C ($\alpha{=}0.05$, Def.)} & \cellcolor{TealBg}\textbf{216 (69.2\%)} & \cellcolor{TealBg}\textbf{221 (70.8\%)} & \cellcolor{TealBg}\textbf{230 (73.7\%)} & \cellcolor{TealBg}\textbf{234 (75.0\%)} & \cellcolor{TealBg}306 (98.1\%) & \cellcolor{TealBg}308 (98.7\%) & \cellcolor{TealBg}5 / 6 & \cellcolor{TealBg}3 / 4 \\
  & \cellcolor{TealBg}\nullslot{} Pure-1C ($\alpha{=}0.10$) & \cellcolor{TealBg}209 (67.0\%) & \cellcolor{TealBg}219 (70.2\%) & \cellcolor{TealBg}\textbf{261 (83.7\%)} & \cellcolor{TealBg}\textbf{251 (80.4\%)} & \cellcolor{TealBg}304 (97.4\%) & \cellcolor{TealBg}307 (98.4\%) & \cellcolor{TealBg}6 / 8 & \cellcolor{TealBg}4 / 5 \\
  & 1C Raw-LDA ($\alpha{=}0.05$) & 189 (60.6\%) & 180 (57.7\%) & 195 (62.5\%) & 185 (59.3\%) & 310 (99.4\%) & 311 (99.7\%) & 0 / 2 & 0 / 1 \\
  & \emph{Pure-1C Stage-1 Only (no Stage~2)} & \emph{2 (0.6\%)} & \emph{0 (0.0\%)} & \emph{289 (92.6\%)} & \emph{289 (92.6\%)} & \emph{289 (92.6\%)} & \emph{289 (92.6\%)} & \emph{20 / 23} & \emph{18 / 23} \\
\bottomrule
\end{tabular}%
}
\vspace{2pt}
\parbox{\textwidth}{\scriptsize $^\dagger$Dense $K{=}1{,}000$ Pure-1C ($\alpha{=}0.10$) differs by $1$ borderline query between CPU \code{fp32} ($202/312$) and GPU \code{fp32} ($201/312$ in Table~\ref{tab:paired_unmount}), while all default $\alpha{=}0.05$ counts match identically. $^\ddagger$Legacy \evnull{} Order-Stat reports the standalone Step~37 run ($103/126$ Dense, $104/129$ MoE), whereas Table~\ref{tab:paired_unmount} reports the unified cached-feature run ($101/125$ Dense, $104/129$ MoE, differing by $2$ Dense queries on the recomputed ridge fit).}
\end{table}

\clearpage
\section{Complete Pure-1C vs.\ 5-GMM, Calibration, and Cross-Nominator Audits}
\label{app:pure1c_audit}

Table~\ref{tab:app_pure1c_full} reports the complete routing comparison between canonical \textbf{\nullslot{} (Pure-1C, $\alpha{=}0.05$ and $\alpha{=}0.10$)}, \textbf{Pure-5GMM PSV}, matched-nominator \textbf{1C Linear} ($K{=}300$), \textbf{1C Raw-LDA}, \textbf{5-GMM Raw-LDA}, and legacy \textbf{\nullslot{} V1} across $K \in \{52, 300, 1{,}000\}$ and three calibration protocols. These protocols are default query-level $5$-fold masked leave-one-out (\code{Q5f}), strict skill-grouped $5$-fold cross-fitting (\code{Skill5f}, holding out $20\%$ of entire skills per fold so held-out skills never enter $\Sigma_{\text{pool}}^{(f)}$), and $500/500$ split-catalog calibration (\code{Split500} at $K{=}1{,}000$). Across every scale and backbone, Pure-1C attains $\min_{j \neq k} \|\tilde{\mu}_j - \tilde{\mu}_k\|_2^2 \ge 1{,}065.96$ on Dense ($1{,}399.23$ at $K{=}52$, $1{,}065.96$ at $K{=}300$, and $1{,}146.21$ at $K{=}1{,}000$) and $\ge 224.86$ on MoE ($291.62$, $224.86$, and $322.31$), so zero denominator clipping is ever triggered. Moreover, toggling an auxiliary ridge general-negative floor (\code{GenFloor ON} vs.\ \code{OFF}) yields identical scores across every evaluated metric on both backbones except a single Dense \textsc{HO-DevOps72} query ($70{\to}71/72$ when enabling the auxiliary floor).

\begin{table}[ht!]
\centering
\caption{\textbf{Complete Pure-1C vs.\ Pure-5GMM, Raw-LDA, and calibration-protocol audit at $K{=}52, 300, 1{,}000$ (unified Env~A, \code{GenFloor=OFF}).} Reports \textsc{Core-52} exact routing, \textsc{HO-Pos312 (G4)} and \textsc{HO-Pos-Blind312 (DS)} mounted hit and paired mount--unmount success ($/312$), \textsc{Unm65}, \textsc{Sis100}, \textsc{HO-PB200}, and cumulative public leaks ($7$-Bench$/$\textsc{Pub905}$/$\textsc{HO-Pub1270}).}
\label{tab:app_pure1c_full}
\scriptsize
\renewcommand{\arraystretch}{0.82}
\setlength{\tabcolsep}{2.2pt}
\resizebox{\textwidth}{!}{%
\begin{tabular}{@{}llrrrrrrrrr@{}}
\toprule
\textbf{Scale} & \textbf{Method / Calibration} & \textbf{$\tau$} & \textbf{C52} & \textbf{G4 M / Pair} & \textbf{DS M / Pair} & \textbf{Unm65} & \textbf{Sis100} & \textbf{PB200} & \textbf{Leaks} \\
 & & & \textbf{(/312)} & \textbf{(/312)} & \textbf{(/312)} & \textbf{(/65)} & \textbf{(/100)} & \textbf{(/200)} & \textbf{7B/P/H} \\
\midrule
\multicolumn{10}{@{}l}{\textbf{\color{Navy}(A) Qwen3.5-27B (Dense)}} \\
\midrule
\multirow{4}{*}{$K{=}52$}
  & \cellcolor{TealBg}\textbf{Pure-1C PSV (Q5f, $\alpha{=}0.05$)} & \cellcolor{TealBg}0.4565 & \cellcolor{TealBg}210 (67.3\%) & \cellcolor{TealBg}164 / 160 (51.3\%) & \cellcolor{TealBg}200 / 199 (63.8\%) & \cellcolor{TealBg}61 (93.8\%) & \cellcolor{TealBg}99 & \cellcolor{TealBg}200 (100\%) & \cellcolor{TealBg}0/0/0 \\
  & Pure-1C PSV (Q5f, $\alpha{=}0.10$) & 0.3272 & 228 (73.1\%) & 216 / 199 (63.8\%) & 241 / 224 (71.8\%) & 56 (86.2\%) & 96 & 200 (100\%) & 0/0/0 \\
  & Pure-5GMM PSV (Q5f, $\alpha{=}0.05$) & 0.4376 & 208 (66.7\%) & 166 / 161 (51.6\%) & 204 / 203 (65.1\%) & 61 (93.8\%) & 99 & 200 (100\%) & 0/0/0 \\
  & 1C Raw-LDA (Q5f, $\alpha{=}0.05$) & --- & 189 (60.6\%) & 161 / 159 (51.0\%) & 194 / 192 (61.5\%) & 60 (92.3\%) & 100 & 200 (100\%) & 0/0/0 \\
\addlinespace[1.5pt]
\multirow{5}{*}{$K{=}300$}
  & \cellcolor{TealBg}\textbf{Pure-1C PSV (Q5f, $\alpha{=}0.05$)} & \cellcolor{TealBg}0.4114 & \cellcolor{TealBg}207 (66.3\%) & \cellcolor{TealBg}167 / 164 (52.6\%) & \cellcolor{TealBg}202 / 201 (64.4\%) & \cellcolor{TealBg}58 (89.2\%) & \cellcolor{TealBg}100 & \cellcolor{TealBg}200 (100\%) & \cellcolor{TealBg}0/0/0 \\
  & Pure-1C PSV (Q5f, $\alpha{=}0.10$) & 0.2948 & 226 (72.4\%) & 215 / 197 (63.1\%) & 239 / 217 (69.6\%) & 55 (84.6\%) & 98 & 200 (100\%) & 0/0/0 \\
  & Pure-5GMM PSV (Q5f, $\alpha{=}0.05$) & 0.3804 & 206 (66.0\%) & 168 / 163 (52.2\%) & 200 / 200 (64.1\%) & 60 (92.3\%) & 100 & 200 (100\%) & 0/0/0 \\
  & 1C Linear $\Delta\ell/D$ (Q5f, $\alpha{=}0.05$) & 14.95 & 186 (59.6\%) & 137 / 136 (43.6\%) & 168 / 167 (53.5\%) & 59 (90.8\%) & 100 & 200 (100\%) & 0/0/0 \\
  & 1C Raw-LDA (Q5f, $\alpha{=}0.05$) & --- & 128 (41.0\%) & 97 / 96 (30.8\%) & 116 / 115 (36.9\%) & 61 (93.8\%) & 100 & 200 (100\%) & 0/0/0 \\
\addlinespace[1.5pt]
\multirow{9}{*}{$K{=}1{,}000$}
  & \nullslot{} V1 (5-GMM + EV) & --- & 222 (71.2\%) & 142 / 115 (36.9\%) & 184 / 136 (43.6\%) & 51 (78.5\%) & 93 & 34 (17.0\%) & 0/0/0 \\
  & 1C Raw-LDA (Q5f, $\alpha{=}0.05$) & --- & 189 (60.6\%) & 162 / 158 (50.6\%) & 195 / 189 (60.6\%) & 57 (87.7\%) & 80 & 191 (95.5\%) & 0/0/0 \\
  & 5-GMM Raw-LDA (Q5f, $\alpha{=}0.05$) & --- & 199 (63.8\%) & 168 / 163 (52.2\%) & 203 / 200 (64.1\%) & 58 (89.2\%) & 87 & 183 (91.5\%) & 0/0/0 \\
  & Pure-5GMM PSV (Q5f, $\alpha{=}0.05$) & 0.2714 & 223 (71.5\%) & 206 / 186 (59.6\%) & 233 / 220 (70.5\%) & 56 (86.2\%) & 96 & 172 (86.0\%) & 0/0/0 \\
  & \cellcolor{TealBg}\textbf{Pure-1C PSV (Q5f, $\alpha{=}0.05$)} & \cellcolor{TealBg}0.3087 & \cellcolor{TealBg}223 (71.5\%) & \cellcolor{TealBg}207 / 193 (61.9\%) & \cellcolor{TealBg}230 / 216 (69.2\%) & \cellcolor{TealBg}55 (84.6\%) & \cellcolor{TealBg}94 & \cellcolor{TealBg}165 (82.5\%) & \cellcolor{TealBg}0/0/0 \\
  & \cellcolor{TealBg}Pure-1C PSV (Q5f, $\alpha{=}0.10$) & \cellcolor{TealBg}0.2150 & \cellcolor{TealBg}239 (76.6\%) & \cellcolor{TealBg}235 / 201 (64.4\%) & \cellcolor{TealBg}261 / 209 (67.0\%) & \cellcolor{TealBg}50 (76.9\%) & \cellcolor{TealBg}89 & \cellcolor{TealBg}128 (64.0\%) & \cellcolor{TealBg}0/0/0 \\
  & Pure-1C PSV (Skill5f, $\alpha{=}0.05$) & 0.3891 & 206 (66.0\%) & 178 / 171 (54.8\%) & 205 / 198 (63.5\%) & 57 (87.7\%) & 97 & 186 (93.0\%) & 0/0/0 \\
  & 1C Raw-LDA (Skill5f, $\alpha{=}0.05$) & --- & 154 (49.4\%) & 126 / 124 (39.7\%) & 147 / 144 (46.2\%) & 59 (90.8\%) & 83 & 199 (99.5\%) & 0/0/0 \\
  & Pure-1C PSV (Split500, $\alpha{=}0.05$) & 0.4319 & 196 (62.8\%) & 167 / 163 (52.2\%) & 191 / 190 (60.9\%) & 57 (87.7\%) & 98 & 196 (98.0\%) & 0/0/0 \\
\midrule
\multicolumn{10}{@{}l}{\textbf{\color{Navy}(B) Qwen3-30B-A3B (Sparse MoE)}} \\
\midrule
\multirow{4}{*}{$K{=}52$}
  & \cellcolor{TealBg}\textbf{Pure-1C PSV (Q5f, $\alpha{=}0.05$)} & \cellcolor{TealBg}0.4264 & \cellcolor{TealBg}211 (67.6\%) & \cellcolor{TealBg}178 / 172 (55.1\%) & \cellcolor{TealBg}218 / 213 (68.3\%) & \cellcolor{TealBg}61 (93.8\%) & \cellcolor{TealBg}100 & \cellcolor{TealBg}199 (99.5\%) & \cellcolor{TealBg}0/0/0 \\
  & Pure-1C PSV (Q5f, $\alpha{=}0.10$) & 0.3156 & 238 (76.3\%) & 211 / 195 (62.5\%) & 243 / 224 (71.8\%) & 58 (89.2\%) & 99 & 199 (99.5\%) & 0/0/0 \\
  & Pure-5GMM PSV (Q5f, $\alpha{=}0.05$) & 0.3691 & 215 (68.9\%) & 182 / 177 (56.7\%) & 216 / 212 (67.9\%) & 60 (92.3\%) & 100 & 200 (100\%) & 0/0/0 \\
  & 1C Raw-LDA (Q5f, $\alpha{=}0.05$) & --- & 195 (62.5\%) & 174 / 172 (55.1\%) & 211 / 208 (66.7\%) & 60 (92.3\%) & 100 & 200 (100\%) & 0/0/0 \\
\addlinespace[1.5pt]
\multirow{5}{*}{$K{=}300$}
  & \cellcolor{TealBg}\textbf{Pure-1C PSV (Q5f, $\alpha{=}0.05$)} & \cellcolor{TealBg}0.4374 & \cellcolor{TealBg}206 (66.0\%) & \cellcolor{TealBg}159 / 156 (50.0\%) & \cellcolor{TealBg}200 / 196 (62.8\%) & \cellcolor{TealBg}59 (90.8\%) & \cellcolor{TealBg}100 & \cellcolor{TealBg}200 (100\%) & \cellcolor{TealBg}0/0/0 \\
  & Pure-1C PSV (Q5f, $\alpha{=}0.10$) & 0.3202 & 226 (72.4\%) & 193 / 184 (59.0\%) & 233 / 221 (70.8\%) & 55 (84.6\%) & 98 & 200 (100\%) & 0/0/0 \\
  & Pure-5GMM PSV (Q5f, $\alpha{=}0.05$) & 0.3496 & 210 (67.3\%) & 161 / 159 (51.0\%) & 200 / 193 (61.9\%) & 59 (90.8\%) & 99 & 200 (100\%) & 0/0/0 \\
  & 1C Linear $\Delta\ell/D$ (Q5f, $\alpha{=}0.05$) & 7.41 & 177 (56.7\%) & 127 / 126 (40.4\%) & 176 / 173 (55.4\%) & 59 (90.8\%) & 100 & 200 (100\%) & 0/0/0 \\
  & 1C Raw-LDA (Q5f, $\alpha{=}0.05$) & --- & 131 (42.0\%) & 93 / 91 (29.2\%) & 111 / 110 (35.3\%) & 60 (92.3\%) & 100 & 200 (100\%) & 0/0/0 \\
\addlinespace[1.5pt]
\multirow{9}{*}{$K{=}1{,}000$}
  & \nullslot{} V1 (5-GMM + EV) & --- & 221 (70.8\%) & 141 / 116 (37.2\%) & 188 / 147 (47.1\%) & 52 (80.0\%) & 98 & 47 (23.5\%) & 0/0/0 \\
  & 1C Raw-LDA (Q5f, $\alpha{=}0.05$) & --- & 176 (56.4\%) & 152 / 149 (47.8\%) & 185 / 180 (57.7\%) & 54 (83.1\%) & 77 & 182 (91.0\%) & 0/0/0 \\
  & 5-GMM Raw-LDA (Q5f, $\alpha{=}0.05$) & --- & 202 (64.7\%) & 174 / 167 (53.5\%) & 206 / 204 (65.4\%) & 57 (87.7\%) & 85 & 173 (86.5\%) & 0/0/0 \\
  & Pure-5GMM PSV (Q5f, $\alpha{=}0.05$) & 0.2704 & 224 (71.8\%) & 199 / 191 (61.2\%) & 226 / 216 (69.2\%) & 56 (86.2\%) & 95 & 168 (84.0\%) & 0/0/0 \\
  & \cellcolor{TealBg}\textbf{Pure-1C PSV (Q5f, $\alpha{=}0.05$)} & \cellcolor{TealBg}0.3374 & \cellcolor{TealBg}227 (72.8\%) & \cellcolor{TealBg}201 / 190 (60.9\%) & \cellcolor{TealBg}234 / 221 (70.8\%) & \cellcolor{TealBg}55 (84.6\%) & \cellcolor{TealBg}94 & \cellcolor{TealBg}169 (84.5\%) & \cellcolor{TealBg}0/0/0 \\
  & \cellcolor{TealBg}Pure-1C PSV (Q5f, $\alpha{=}0.10$) & \cellcolor{TealBg}0.2428 & \cellcolor{TealBg}244 (78.2\%) & \cellcolor{TealBg}227 / 201 (64.4\%) & \cellcolor{TealBg}251 / 219 (70.2\%) & \cellcolor{TealBg}52 (80.0\%) & \cellcolor{TealBg}90 & \cellcolor{TealBg}135 (67.5\%) & \cellcolor{TealBg}0/0/0 \\
  & Pure-1C PSV (Skill5f, $\alpha{=}0.05$) & 0.4033 & 211 (67.6\%) & 178 / 173 (55.4\%) & 216 / 209 (67.0\%) & 57 (87.7\%) & 95 & 186 (93.0\%) & 0/0/0 \\
  & 1C Raw-LDA (Skill5f, $\alpha{=}0.05$) & --- & 157 (50.3\%) & 122 / 119 (38.1\%) & 161 / 158 (50.6\%) & 59 (90.8\%) & 81 & 194 (97.0\%) & 0/0/0 \\
  & Pure-1C PSV (Split500, $\alpha{=}0.05$) & 0.4074 & 211 (67.6\%) & 177 / 173 (55.4\%) & 216 / 209 (67.0\%) & 57 (87.7\%) & 95 & 186 (93.0\%) & 0/0/0 \\
\bottomrule
\end{tabular}%
}
\vspace{2pt}
\parbox{\textwidth}{\scriptsize \textit{Note.} At $K{=}1{,}000$, $52$-skill clustered permutation tests ($10{,}000$ resamples) on Paired success compare Pure-1C against 1C Raw-LDA. Under \code{Q5f}, Pure-1C gains $+11.22\pp$ ($p{=}0.0004$) on G4 and $+8.65\pp$ ($p{=}0.0078$) on DS for Dense, and $+13.14\pp$ ($p{=}0.0005$) on G4 and $+13.14\pp$ ($p{=}0.0002$) on DS for MoE. Under strict \code{Skill5f}, gains reach $+15.06\pp$/$+17.31\pp$ on Dense ($p{\le}0.0002$) and $+17.31\pp$/$+16.35\pp$ on MoE ($p{=}0.0001$). Pure-1C vs.\ Pure-5GMM under \code{Q5f} shows no statistically significant difference ($+2.24\pp$ [$p{=}0.287$] G4 and $-1.28\pp$ [$p{=}0.509$] DS on Dense, and $-0.32\pp$ [$p{=}1.000$] G4 and $+1.60\pp$ [$p{=}0.580$] DS on MoE). On the shared mounted-hit intersection vs.\ 1C Raw-LDA, unmount abstention diffs are non-significant ($-1/157$ G4 and $-2/189$ DS on Dense, and $-4/149$ G4 and $-4/184$ DS on MoE, all $p{\ge}0.287$), confirming that Pure-1C's paired gain over 1C Raw-LDA comes primarily from recovering mounted hits while trading $-13.0$/$-6.5\pp$ on \textsc{HO-PB200}.}
\end{table}

\paragraph{Matched-Risk Geometric Verification Audit at $K{=}1{,}000$ ($\Delta\ell$, $\Delta\ell/D$, $d_2/d_1$, and $\gamma_{\mathrm{LDA}} = 2\Delta\ell/D^2$).}
Table~\ref{tab:app_geom_matched_risk} separates threshold-free matched-risk ranking from compile-time threshold transfer across all four matched single-centroid verification scores at $K{=}1{,}000$ (underlying Figure~\ref{fig:matched_fpr}b, while Figure~\ref{fig:matched_fpr}c shows frozen calibration transfer). Under a $10\%$ \emph{unseen} near-OOD FPR budget (\textsc{Unm65}$+$\textsc{HO-DevOps72}, $N{=}137$, discrete operating point $13/137{=}9.49\%$ empirical FPR), $\gamma_{\mathrm{LDA}}$ improves Mounted CCR over \code{1C Linear} ($\Delta\ell/D$), \code{1C NN-Ratio} ($d_2/d_1$), and \code{1C Raw-LDA} ($\Delta\ell$) by $+7.1$--$16.4\pp$ across both backbones and both query sets. Conversely, when sweeping thresholds post-hoc strictly against the same $52$ skills' unmounted-target queries at a $10\%$ unmounted FPR budget ($31/312{=}9.94\%$ empirical FPR), all four scores yield similar paired success ($61.9$--$66.4\%$ on G4 and $65.7$--$70.5\%$ on DS, with all clustered diffs vs.\ $\gamma_{\mathrm{LDA}}$ non-significant at $p{\ge}0.108$).

\begin{table}[ht!]
\centering
\caption{\textbf{Matched-risk geometric verification score audit at $K{=}1{,}000$ (identical single-centroid whitened nominator, Stage-1 far-OOD gate, and frozen $L_{\text{sem}}$ features).} Reports discrete threshold-swept operating points at the strictest threshold satisfying each FPR budget against (i)~paired unmounted targets (\textbf{vs.\ UnmTarget}, $N{=}312$, reporting Mounted CCR / Paired Success at $5\%, 10\%, 15\%$ FPR budgets, where the $10\%$ budget equals $31/312{=}9.94\%$ empirical FPR) and (ii)~unseen near-OOD (\textbf{vs.\ Unm65+DevOps72}, $N{=}137$, reporting Mounted CCR / Paired Success at $10\%$ and $15\%$ FPR budgets, where the $10\%$ budget equals $13/137{=}9.49\%$ empirical FPR).}
\label{tab:app_geom_matched_risk}
\scriptsize
\renewcommand{\arraystretch}{0.84}
\setlength{\tabcolsep}{2.2pt}
\resizebox{\textwidth}{!}{%
\begin{tabular}{@{}llrrrrrrrr@{}}
\toprule
\textbf{Backbone / Set} & \textbf{Score (Identical 1C Nom.)} & \multicolumn{4}{c}{\textbf{vs.\ Paired UnmTarget ($N{=}312$)}} & \multicolumn{4}{c}{\textbf{vs.\ Unseen Near-OOD ($N{=}137$)}} \\
\cmidrule(lr){3-6}\cmidrule(lr){7-10}
 & & \textbf{AU-OSCR} & \textbf{@5\% Pr} & \textbf{@10\% Pr (M)} & \textbf{@15\% Pr} & \textbf{AU-OSCR} & \textbf{@10\% M} & \textbf{@10\% Pr} & \textbf{@15\% M} \\
\midrule
\multirow{4}{*}{\shortstack[l]{\textbf{Dense 27B}\\G4 ($N{=}312$)}}
  & 1C Raw-LDA ($\Delta\ell$) & 81.15 & 53.85\% & 62.50\% (68.9\%) & \textbf{68.59\%} & 78.90 & 57.69\% & 54.81\% & 65.71\% \\
  & 1C Linear ($\Delta\ell/D$) & \textbf{81.28} & \textbf{58.33\%} & 64.74\% (69.6\%) & 66.35\% & 80.04 & 63.14\% & 59.62\% & 73.40\% \\
  & 1C NN-Ratio ($d_2/d_1$) & 80.97 & 53.21\% & \textbf{66.35\%} (71.8\%) & 65.38\% & \textbf{80.56} & 66.99\% & 62.50\% & 72.12\% \\
  & \cellcolor{TealBg}\textbf{Pure-1C ($\gamma_{\mathrm{LDA}} = 2\Delta\ell/D^2$)} & \cellcolor{TealBg}80.09 & \cellcolor{TealBg}49.36\% & \cellcolor{TealBg}62.50\% (67.6\%) & \cellcolor{TealBg}66.03\% & \cellcolor{TealBg}80.19 & \cellcolor{TealBg}\textbf{74.04\%} & \cellcolor{TealBg}\textbf{65.71\%} & \cellcolor{TealBg}\textbf{75.32\%} \\
\addlinespace[1.5pt]
\multirow{4}{*}{\shortstack[l]{\textbf{Dense 27B}\\DS ($N{=}312$)}}
  & 1C Raw-LDA ($\Delta\ell$) & 85.12 & 56.73\% & 68.91\% (75.0\%) & 68.27\% & 84.28 & 69.23\% & 65.06\% & 75.64\% \\
  & 1C Linear ($\Delta\ell/D$) & \textbf{85.85} & \textbf{63.14\%} & 67.95\% (71.8\%) & \textbf{72.12\%} & 85.47 & 72.76\% & \textbf{68.27\%} & 80.77\% \\
  & 1C NN-Ratio ($d_2/d_1$) & 85.35 & 59.62\% & 65.71\% (71.5\%) & 67.95\% & 85.60 & 73.08\% & 66.03\% & 78.85\% \\
  & \cellcolor{TealBg}\textbf{Pure-1C ($\gamma_{\mathrm{LDA}} = 2\Delta\ell/D^2$)} & \cellcolor{TealBg}84.75 & \cellcolor{TealBg}60.58\% & \cellcolor{TealBg}\textbf{69.23\%} (72.1\%) & \cellcolor{TealBg}69.55\% & \cellcolor{TealBg}\textbf{85.80} & \cellcolor{TealBg}\textbf{80.77\%} & \cellcolor{TealBg}67.63\% & \cellcolor{TealBg}\textbf{83.65\%} \\
\midrule
\multirow{4}{*}{\shortstack[l]{\textbf{MoE 30B}\\G4 ($N{=}312$)}}
  & 1C Raw-LDA ($\Delta\ell$) & \textbf{79.94} & 52.56\% & 63.14\% (68.3\%) & 64.74\% & 78.09 & 55.45\% & 52.56\% & 68.27\% \\
  & 1C Linear ($\Delta\ell/D$) & 79.90 & \textbf{55.13\%} & \textbf{63.78\%} (67.3\%) & \textbf{65.71\%} & 79.35 & 60.90\% & 58.33\% & 75.32\% \\
  & 1C NN-Ratio ($d_2/d_1$) & 79.80 & 52.88\% & 62.82\% (68.6\%) & 65.38\% & 79.62 & 61.54\% & 57.05\% & \textbf{77.24\%} \\
  & \cellcolor{TealBg}\textbf{Pure-1C ($\gamma_{\mathrm{LDA}} = 2\Delta\ell/D^2$)} & \cellcolor{TealBg}78.75 & \cellcolor{TealBg}50.00\% & \cellcolor{TealBg}61.86\% (65.7\%) & \cellcolor{TealBg}63.46\% & \cellcolor{TealBg}\textbf{80.11} & \cellcolor{TealBg}\textbf{70.19\%} & \cellcolor{TealBg}\textbf{63.46\%} & \cellcolor{TealBg}76.92\% \\
\addlinespace[1.5pt]
\multirow{4}{*}{\shortstack[l]{\textbf{MoE 30B}\\DS ($N{=}312$)}}
  & 1C Raw-LDA ($\Delta\ell$) & 84.89 & 57.05\% & 66.99\% (72.4\%) & 68.59\% & 84.22 & 67.31\% & 63.14\% & 78.21\% \\
  & 1C Linear ($\Delta\ell/D$) & \textbf{85.45} & \textbf{61.22\%} & 68.59\% (72.1\%) & \textbf{72.44\%} & 85.53 & 71.79\% & 68.27\% & 82.69\% \\
  & 1C NN-Ratio ($d_2/d_1$) & 85.06 & 57.05\% & 66.67\% (72.4\%) & 70.83\% & 85.63 & 71.79\% & 66.67\% & \textbf{83.65\%} \\
  & \cellcolor{TealBg}\textbf{Pure-1C ($\gamma_{\mathrm{LDA}} = 2\Delta\ell/D^2$)} & \cellcolor{TealBg}84.79 & \cellcolor{TealBg}58.97\% & \cellcolor{TealBg}\textbf{70.51\%} (73.1\%) & \cellcolor{TealBg}70.83\% & \cellcolor{TealBg}\textbf{86.59} & \cellcolor{TealBg}\textbf{79.81\%} & \cellcolor{TealBg}\textbf{71.15\%} & \cellcolor{TealBg}\textbf{83.65\%} \\
\bottomrule
\end{tabular}%
}
\vspace{2pt}
\parbox{\textwidth}{\scriptsize \textit{Note.} We run $52$-skill clustered permutation tests at the $10\%$ unmounted-target FPR budget ($31/312{=}9.94\%$ empirical FPR), comparing $\gamma_{\mathrm{LDA}}$ against \code{Raw}, \code{Linear}, and \code{NN-Ratio}. Differences are $0.00\pp$ ($p{=}1.00$), $-2.24\pp$ ($p{=}0.230$), and $-3.85\pp$ ($p{=}0.109$) on Dense G4, and $+0.32\pp$ ($p{=}1.00$), $+1.28\pp$ ($p{=}0.643$), and $+3.53\pp$ ($p{=}0.190$) on Dense DS. On MoE, differences are $-1.28\pp$ ($p{=}0.721$), $-1.92\pp$ ($p{=}0.348$), and $-0.96\pp$ ($p{=}0.816$) on G4, and $+3.53\pp$ ($p{=}0.239$), $+1.92\pp$ ($p{=}0.326$), and $+3.85\pp$ ($p{=}0.108$) on DS. Under the $10\%$ unseen near-OOD FPR budget (\textsc{Unm65}$+$\textsc{HO-DevOps72}, $13/137{=}9.49\%$), $\gamma_{\mathrm{LDA}}$ consistently delivers $+7.1$--$16.4\pp$ higher Mounted CCR across all four architecture--dataset pairs.}
\end{table}

\paragraph{Extended $5 \times 7$ Cross-Nominator $\times$ Verifier Matrix (Shared 5-GMM Verifier Ablation).}
Table~\ref{tab:app_5x7_matrix} tests $5$ Stage-1 nominators crossed with $7$ Stage-2 verifiers at $K{=}1{,}000$ ($\alpha{=}0.05$). As a scope note, in this earlier cross-nominator sweep all $5$ nominators share a common $5$-component GMM runner-up scorer and auxiliary ridge \code{GenFloor} inside Stage~2 (\code{V5\_PSV\_LDA}), so it demonstrates Stage-1 nominator interchangeability under a fixed Stage-2 verifier rather than standalone single-centroid execution (standalone single-centroid execution is verified directly in Table~\ref{tab:app_pure1c_full}). Across all $5$ nominators, including unwhitened cosine prototypes, an external $4\text{B}$ embedding retriever, and counterfactual ridge, pairing any nominator with projective verification (\code{V5\_PSV\_LDA}) improves paired mount--unmount success over every non-projective verifier (\code{S1-Only}, \code{Own-Margin}, \code{L2-LogReg}, \code{EV-NullLeaf}, and \code{GMM-Density}) and attains the highest or tied-highest score in $19/20$ cells (with \code{V6\_PSV\_Hybrid} $0.3\pp$ higher on MoE $4\text{B}$ DS).

\begin{table}[ht!]
\centering
\caption{\textbf{Extended $5 \times 7$ cross-nominator $\times$ verifier ablation at $K{=}1{,}000$ (shared 5-GMM Stage-2 verifier + \code{GenFloor}, $\alpha{=}0.05$).} Each cell reports \textsc{HO-Pos312 (G4)} / \textsc{HO-Pos-Blind312 (DS)} paired mount--unmount success (\%, $/312$). Best verifier per nominator in \textbf{bold}.}
\label{tab:app_5x7_matrix}
\scriptsize
\renewcommand{\arraystretch}{0.84}
\setlength{\tabcolsep}{2.4pt}
\resizebox{\textwidth}{!}{%
\begin{tabular}{@{}lrrrrrrr@{}}
\toprule
\textbf{Stage-1 Nominator} & \textbf{V0: S1-Only} & \textbf{V1: Own-Margin} & \textbf{V2: L2-LogReg} & \textbf{V3: EV-NullLeaf} & \textbf{V4: GMM-Dens.} & \textbf{V5: PSV-LDA} & \textbf{V6: PSV-Hybrid} \\
\midrule
\multicolumn{8}{@{}l}{\textbf{\color{Navy}(A) Qwen3.5-27B (Dense), G4 / DS Paired Success (\%)}} \\
\midrule
Prefix-GMM (5-comp) & 0.0 / 0.6 & 52.2 / 64.1 & 54.8 / 61.5 & 36.9 / 43.6 & 0.0 / 0.0 & \textbf{59.9 / 70.5} & 59.6 / 66.0 \\
Nearest-Proto (1C whit.) & 0.0 / 0.6 & 50.6 / 60.6 & 51.6 / 57.7 & 36.2 / 42.9 & 0.0 / 0.0 & \textbf{59.9 / 70.5} & 59.0 / 62.8 \\
Cosine-Proto (unwhit.) & 0.0 / 0.0 & 17.6 / 23.7 & 16.3 / 20.8 & 29.2 / 34.3 & 0.0 / 0.0 & \textbf{42.3 / 49.7} & 40.4 / 47.1 \\
4B Embedding Retriever & 4.2 / 2.6 & 43.6 / 46.2 & 0.3 / 1.0 & 35.6 / 39.1 & 0.0 / 0.0 & \textbf{53.5 / 61.5} & 50.6 / 56.4 \\
Counterfactual Ridge & 0.0 / 0.0 & 22.8 / 30.4 & 24.4 / 31.4 & 32.4 / 38.1 & 0.0 / 0.0 & \textbf{56.1 / 60.6} & 51.6 / 60.3 \\
\midrule
\multicolumn{8}{@{}l}{\textbf{\color{Navy}(B) Qwen3-30B-A3B (Sparse MoE), G4 / DS Paired Success (\%)}} \\
\midrule
Prefix-GMM (5-comp) & 0.6 / 0.0 & 53.5 / 65.4 & 52.9 / 61.5 & 37.2 / 47.1 & 0.0 / 0.0 & \textbf{61.2 / 69.2} & 56.7 / 67.6 \\
Nearest-Proto (1C whit.) & 0.6 / 0.0 & 47.8 / 57.7 & 49.0 / 56.7 & 37.8 / 45.2 & 0.0 / 0.0 & \textbf{61.2 / 69.6} & 56.7 / 63.5 \\
Cosine-Proto (unwhit.) & 0.0 / 0.0 & 25.3 / 32.7 & 23.1 / 33.0 & 33.7 / 43.6 & 0.0 / 0.0 & \textbf{51.6 / 61.5} & 48.7 / 59.9 \\
4B Embedding Retriever & 4.2 / 2.6 & 43.6 / 46.2 & 0.6 / 2.2 & 33.3 / 41.0 & 0.0 / 0.0 & \textbf{50.3} / 59.3 & \textbf{50.3 / 59.6} \\
Counterfactual Ridge & 0.3 / 0.3 & 28.8 / 35.9 & 30.8 / 39.7 & 33.3 / 39.7 & 0.0 / 0.0 & \textbf{56.1 / 62.2} & 51.3 / 60.3 \\
\bottomrule
\end{tabular}%
}
\end{table}

\clearpage
\section{Complete 300-Real-Skill 6-Stage Lifecycle Audit}
\label{app:lifecycle_300_full}

Table~\ref{tab:app_lifecycle_300} details all $6$ lifecycle stages on $300$ real trained GitHub cartridges for both operating points ($\alpha{=}0.05$ default and $\alpha{=}0.10$) across both backbones (\code{max\_new\_tokens=240}, target $32$ self-distilled compile entries per extra skill). Every one of the $300$ real cartridges ($52$ core $+$ $248$ additional GitHub skills) is trained at identical full architectural specification ($16$ posterior layers with $17{,}301{,}504$ params / $16.5029\,\text{MiB}$ physical \code{INT8} per skill on Dense, and $13{,}893{,}632$ params $= 8.50\,\text{MiB}$ Attn LoRA $+ 18.00\,\text{MiB}$ SwiGLU $= 26.5000\,\text{MiB}$ \code{bf16}-stored simulated Q8 per skill on MoE) and mounted simultaneously in GPU VRAM, yielding exact cumulative resident bank footprints of $858.2 / 2{,}475.4 / 4{,}950.9\,\text{MiB}$ (Dense) and $1{,}378.0 / 3{,}975.0 / 7{,}950.0\,\text{MiB}$ (MoE) at $K{=}52 / 150 / 300$ (with stage-to-stage measured \code{cuda.memory\_allocated} deltas of $+864.4 / +1{,}622.5 / +2{,}479.0\,\text{MiB}$ Dense and $+1{,}412.5 / +2{,}588.3 / +3{,}950.2\,\text{MiB}$ MoE across $0{\to}52{\to}150{\to}300$, and $+460.5 / +710.8\,\text{MiB}$ for the net $+27$-slot transition from Stage~5 $K{=}273$ to Stage~6 $K{=}300$). The exact catalog transitions across Stages~4--6 proceed in three steps. Stage~4B ($K{=}270$) removes $30$ skills ($10$ core $+$ $20$ extra) and refits $r_{4b}$. Stage~5 ($K{=}273$) appends $3$ conflicting policy slots ($v_1$) to the $270$ surviving skills, mounts all $273$ slots, fits router $r_5$ once, records pre-swap surviving decisions on all $708$ surviving queries, overwrites slots $[270, 271, 272]$ in place with $v_2$ without refitting $r_5$, and compares post-swap vs.\ pre-swap surviving decisions under fixed $r_5$ ($0/708$ drift). Stage~6 ($K{=}300$) drops the $3$ temporary policy slots, reinstalls the $30$ retired GitHub skills to restore the exact Stage~3 catalog, refits $r_6$, and verifies exact deterministic restoration ($808/808$ routing match and identical generation checkpoints vs.\ Stage~3). As noted in Section~\ref{sec:conflict}, this protocol differs in compile corpus size and generation budget from the $8$-prompt $K{=}300$ scaling sweep in Table~\ref{tab:scaling_1k}, so \textsc{Core-52} routing at $K{=}300$ is reported independently here ($46.15\%$/$45.51\%$ at $\alpha{=}0.05$ and $55.13\%$/$57.69\%$ at $\alpha{=}0.10$).

\begin{table}[ht!]
\centering
\caption{\textbf{Complete 6-stage lifecycle audit across 300 real executable GitHub cartridges (Pure-1C, $\alpha{=}0.05$ and $\alpha{=}0.10$, \code{max\_new\_tokens=240}).} \textbf{Bank MiB} reports exact cumulative resident parameter footprint ($K \times 16.5029\,\text{MiB}$ Dense physical \code{INT8} and $K \times 26.50\,\text{MiB}$ MoE \code{bf16}-stored Q8) with measured stage-to-stage \code{cuda.memory\_allocated} increment ($\Delta$) in parentheses. Base / Oracle-Cartridge / Oracle-Prompt references on Extra-248 ($1{,}895$ checkpoints) are $24.49\% / 44.64\% / 53.72\%$ on Dense and $24.80\% / 44.38\% / 49.87\%$ on MoE. Stage~5 policy evaluation runs on $18$ queries across $3$ swapped policy slots (separate from the $708$ surviving GitHub queries), and swap latencies are single-run measurements per configuration.}
\label{tab:app_lifecycle_300}
\scriptsize
\renewcommand{\arraystretch}{0.84}
\setlength{\tabcolsep}{2.0pt}
\resizebox{\textwidth}{!}{%
\begin{tabular}{@{}llrrrrrrrr@{}}
\toprule
\textbf{Config} & \textbf{Stage ($K$)} & \textbf{Refit / Op} & \textbf{Bank MiB ($\Delta$)} & \textbf{C52 / S5 Rt} & \textbf{Live Chk\%} & \textbf{Drift / Rem.\ Abs / S5} & \textbf{Unm65} & \textbf{Leaks (7B/P/H)} \\
\midrule
\multirow{7}{*}{\shortstack[l]{\textbf{Dense 27B}\\Phys.\ \code{INT8}\\$\alpha{=}0.05$}}
  & S1: Initial ($K{=}52$) & 13.9 s & 858.2 (+864.4) & 67.31\% & 46.97\% (C52) & --- & 93.8\% & 0 / 0 / 0 \\
  & S2: Expand ($K{=}150$) & 19.4 s & 2,475.4 (+1,622.5) & 63.46\% & 31.25\% (B1) / 46.18\% (C52) & 29/312 C52 drift & 95.4\% & 0 / 0 / 0 \\
  & S3: Expand ($K{=}300$) & 25.8 s & 4,950.9 (+2,479.0) & 46.15\% & 33.77\% (Ex) / 39.53\% (C52) & 35.79\% All-300 & 93.8\% & 0 / 0 / 0 \\
  & S4A: Mask-30 ($K{=}270$) & 0.02 ms & 4,950.9 (mask) & --- & --- & 11/708 drift; 98/100 abs (45P) & 93.8\% & 0 / 0 / 0 \\
  & S4B: TrueRefit ($K{=}270$) & 24.5 s & 4,455.8 & --- & 35.52\% (Surv) & 24/708 drift; 95/100 abs (43P) & 90.8\% & 0 / 0 / 0 \\
  & S5: 3-Slot Swap ($K{=}273$) & 75.41 ms & 4,505.3 & 8/18 rt & 6/18 (33.3\%) v2 & 0/708 drift; pre 6/18 v1; 1/18 (5.6\%) stale & --- & --- \\
  & S6: Reinstall ($K{=}300$) & 26.7 s & 4,950.9 (+460.5) & 46.15\% & 35.79\% (All300) & \textbf{808/808 exact restore vs.\ S3} & --- & --- \\
\midrule
\multirow{7}{*}{\shortstack[l]{\textbf{Dense 27B}\\Phys.\ \code{INT8}\\$\alpha{=}0.10$}}
  & S1: Initial ($K{=}52$) & 15.0 s & 858.2 (+864.4) & 73.08\% & 50.20\% (C52) & --- & 86.2\% & 0 / 0 / 0 \\
  & S2: Expand ($K{=}150$) & 18.8 s & 2,475.4 (+1,623.6) & 68.91\% & 32.29\% (B1) / 47.95\% (C52) & 30/312 C52 drift & 86.2\% & 0 / 0 / 0 \\
  & S3: Expand ($K{=}300$) & 25.8 s & 4,950.9 (+2,482.5) & 55.13\% & 35.25\% (Ex) / 43.15\% (C52) & 38.02\% All-300 & 90.8\% & 0 / 0 / 0 \\
  & S4A: Mask-30 ($K{=}270$) & 0.02 ms & 4,950.9 (mask) & --- & --- & 14/708 drift; 96/100 abs & 89.2\% & 0 / 0 / 0 \\
  & S4B: TrueRefit ($K{=}270$) & 24.0 s & 4,455.8 & --- & 38.04\% (Surv) & 21/708 drift; 89/100 abs & 89.2\% & 0 / 0 / 0 \\
  & S5: 3-Slot Swap ($K{=}273$) & 71.72 ms & 4,505.3 & 10/18 rt & 7/18 (38.9\%) v2 & 0/708 drift; pre 8/18 v1; 1/18 (5.6\%) stale & --- & --- \\
  & S6: Reinstall ($K{=}300$) & 25.6 s & 4,950.9 (+460.5) & 55.13\% & 38.02\% (All300) & \textbf{808/808 exact restore vs.\ S3} & --- & --- \\
\midrule
\multirow{7}{*}{\shortstack[l]{\textbf{Sparse MoE}\\Sim.\ Q8 \code{bf16}\\$\alpha{=}0.05$}}
  & S1: Initial ($K{=}52$) & 1.7 s & 1,378.0 (+1,412.5) & 67.63\% & 44.03\% (C52) & --- & 93.8\% & 0 / 0 / 0 \\
  & S2: Expand ($K{=}150$) & 2.4 s & 3,975.0 (+2,588.3) & 62.50\% & 33.98\% (B1) / 42.76\% (C52) & 34/312 C52 drift & 93.8\% & 2 / 1 / 0 \\
  & S3: Expand ($K{=}300$) & 5.3 s & 7,950.0 (+3,950.2) & 45.51\% & 32.72\% (Ex) / 36.79\% (C52) & 34.14\% All-300 & 93.8\% & 0 / 0 / 0 \\
  & S4A: Mask-30 ($K{=}270$) & 0.02 ms & 7,950.0 (mask) & --- & --- & 15/708 drift; 98/100 abs (47P) & 93.8\% & 0 / 0 / 0 \\
  & S4B: TrueRefit ($K{=}270$) & 4.3 s & 7,155.0 & --- & 33.77\% (Surv) & 28/708 drift; 94/100 abs (44P) & 93.8\% & 0 / 0 / 0 \\
  & S5: 3-Slot Swap ($K{=}273$) & 366.58 ms & 7,234.5 & 7/18 rt & 7/18 (38.9\%) v2 & 0/708 drift; pre 10/18 v1; 5/18 (27.8\%) stale & --- & --- \\
  & S6: Reinstall ($K{=}300$) & 3.8 s & 7,950.0 (+710.8) & 45.51\% & 34.14\% (All300) & \textbf{808/808 exact restore vs.\ S3} & --- & --- \\
\midrule
\multirow{7}{*}{\shortstack[l]{\textbf{Sparse MoE}\\Sim.\ Q8 \code{bf16}\\$\alpha{=}0.10$}}
  & S1: Initial ($K{=}52$) & 1.7 s & 1,378.0 (+1,412.5) & 76.28\% & 47.65\% (C52) & --- & 89.2\% & 0 / 0 / 0 \\
  & S2: Expand ($K{=}150$) & 2.4 s & 3,975.0 (+2,585.8) & 72.76\% & 35.16\% (B1) / 46.67\% (C52) & 30/312 C52 drift & 87.7\% & 2 / 1 / 0 \\
  & S3: Expand ($K{=}300$) & 3.8 s & 7,950.0 (+3,953.5) & 57.69\% & 34.78\% (Ex) / 40.90\% (C52) & 36.92\% All-300 & 89.2\% & 1 / 0 / 0 \\
  & S4A: Mask-30 ($K{=}270$) & 0.02 ms & 7,950.0 (mask) & --- & --- & 16/708 drift; 95/100 abs & 90.8\% & 1 / 0 / 0 \\
  & S4B: TrueRefit ($K{=}270$) & 3.5 s & 7,155.0 & --- & 36.92\% (Surv) & 25/708 drift; 89/100 abs & 87.7\% & 2 / 1 / 0 \\
  & S5: 3-Slot Swap ($K{=}273$) & 90.99 ms & 7,234.5 & 8/18 rt & 7/18 (38.9\%) v2 & 0/708 drift; pre 11/18 v1; 5/18 (27.8\%) stale & --- & --- \\
  & S6: Reinstall ($K{=}300$) & 4.5 s & 7,950.0 (+710.8) & 57.69\% & 36.92\% (All300) & \textbf{808/808 exact restore vs.\ S3} & --- & --- \\
\bottomrule
\end{tabular}%
}
\vspace{2pt}
\parbox{\textwidth}{\scriptsize \textit{Note (Thresholds, Denominators, and Stage~5 Breakdown).} Across S1/S2/S3, calibrated $\tau$ values are $0.4565/0.3974/0.5484$ (Dense $\alpha{=}0.05$), $0.3272/0.2829/0.4007$ (Dense $\alpha{=}0.10$), $0.4264/0.4495/0.6143$ (MoE $\alpha{=}0.05$), and $0.3156/0.3121/0.4556$ (MoE $\alpha{=}0.10$). Checkpoint denominators are \textsc{Core-52} ($312$Q / $1{,}022$ chk.), Batch-1 $98$ extra skills ($196$Q / $768$ chk.), Extra-248 ($496$Q / $1{,}895$ chk.), and All-300 ($808$Q / $2{,}917$ chk., micro-averaged). On Stage~5 ($18$ policy queries under fixed $r_5$, $0/708$ surviving drift), \code{pre} reports pre-swap $v_1$ clean passes under the same $r_5$. MoE already emits $10/18$ ($\alpha{=}0.05$) and $11/18$ ($\alpha{=}0.10$) $v_1$ clean passes on only $7/18$ and $8/18$ routed queries because unrouted queries fall back to Frozen Base defaults (for comparison, $5$-GMM MoE routes only $3/18$, achieving $3/18$ $v_2$ clean passes and a higher $6/18$ [$33.3\%$] stale $v_1$ rate).}
\end{table}

\paragraph{Controlled $K{=}300$ Sample-Weighting and Compile-Support Diagnostic.}
To isolate whether the gap in $K{=}300$ \textsc{Core-52} exact routing between Table~\ref{tab:scaling_1k} ($66.35\%$/$66.03\%$, $64$ core vs.\ $8$ extra prompts per skill) and Table~\ref{tab:lifecycle_300} ($46.15\%$/$45.51\%$, $64$ core vs.\ target $32$ self-distilled entries per extra skill) stems from sample-count reweighting or from broader compile-corpus dispersion, we re-fit Pure-1C ($\alpha{=}0.05$) on Table~\ref{tab:scaling_1k}'s cached $K{=}300$ features under six controlled regimes, all yielding $0/1{,}983$ $7$-Bench leaks and $87.7$--$96.9\%$ \textsc{Unm65}. (i)~The pooled reference (\code{c64\_e8\_pooled}, $62.7\%$ core share) gives $\tau{=}0.4114/0.4375$, \textsc{Core-52} Stage-1 $84.6\%$/$86.9\%$, and Exact $66.35\%$/$66.03\%$ ($207$/$206$). (ii)~Equal-per-skill calibration weighting only (\code{bal\_cal\_only}) gives $\tau{=}0.3880/0.4462$ and Exact $67.95\%$/$65.38\%$. (iii)~Equal-per-skill covariance weighting only (\code{bal\_cov\_only}) gives $\tau{=}0.4246/0.4650$ and Exact $62.50\%$/$61.22\%$. (iv)~Equal-per-skill weighting in \emph{both} $\Sigma_{\text{pool}}$ and calibration (\code{bal\_both}) gives $\tau{=}0.3896/0.4390$, Stage-1 $84.9\%$/$86.9\%$, and Exact $65.71\%$/$63.14\%$ ($-0.64$/$-2.89\pp$ vs.\ pooled). (v)~Subsampling \textsc{Core-52} itself to $16$ prompts ($29.5\%$ share) or $8$ prompts ($17.3\%$ share) drops Stage-1 sharply to $74.0\%$/$77.6\%$ ($16$ prompts) and $63.5\%$/$66.3\%$ ($8$ prompts), pulling Exact down to $40.71\%$/$42.63\%$ and $21.79\%$/$26.60\%$ despite nearly unchanged $\tau$ ($0.409$--$0.422$ Dense, $0.390$--$0.401$ MoE). Thus, on Table~\ref{tab:scaling_1k}'s $8$-prompt corpus, equalizing per-skill weights inside $\Sigma_{\text{pool}}$ and $\tau$ accounts for only $0.6$--$2.9\pp$. While both corpus source and size vary across the two protocols, this pattern points toward the wider intra-skill dispersion of $32$-entry self-distilled extra corpora raising $\tau$ ($0.548$/$0.614$) as a major factor in Table~\ref{tab:lifecycle_300}'s lower \textsc{Core-52} recall, alongside the sensitivity of per-skill centroid accuracy to compile-support density.

\FloatBarrier
\section{Multi-Step Agent Diagnostic on \textsc{SkillsBench}}
\label{app:skillsbench_diag}

To probe the boundary between single-turn procedural Q\&A and long-horizon multi-step tool-use trajectories, we ran an exploratory diagnostic on $22$ single-skill Docker-verified tasks from \textsc{SkillsBench}~\citep{li2026skillsbench} (out of $23$ official single-skill tasks, as one environment failed container preflight) using \textbf{Qwen3.5-27B} (Table~\ref{tab:app_skillsbench}). On end-to-end Docker execution ($14$--$16$ mean agent turns, ${\sim}100\text{k}$--$122\text{k}$ cumulative input tokens per task), \textbf{Frozen Base} passed $4/22$ ($18.2\%$), \textbf{Oracle Skill Prompting} (full manual injected into context) passed $6/22$ ($27.3\%$), and \textbf{Oracle Cartridge} (single-turn self-distilled posterior LoRA activated on every turn) passed $2/22$ ($9.1\%$, with paired permutation $p{=}0.674$ vs.\ Base and $p{=}0.121$ vs.\ Oracle Prompt). On turn-$0$ routing against the $K{=}300$ catalog, $4\text{B}$ FullDoc retrieved $17/22$ targets when mounted but abstained on only $10/22$ once removed ($7/22$ paired), whereas \nullslot{} V1 achieved $12/22$ mounted / $22/22$ unmounted ($12/22$ paired) and \nullslot{}-PSV achieved $9/22$ mounted / $22/22$ unmounted ($9/22$ paired, $0$ misroutes). These negative results indicate that our current single-turn Q\&A cartridge distillation did not show a transfer benefit to long-horizon multi-step agent execution in this diagnostic ($p{=}0.674$/$0.121$), and that long multi-paragraph task prompts degrade zero-shot routing recall under short-query compile distributions, motivating trajectory-level distillation and long-prompt router calibration in future work.

\begin{table}[ht!]
\centering
\caption{\textbf{Exploratory 22-task Docker-verified \textsc{SkillsBench} diagnostic on Qwen3.5-27B (seed 0).} The left panel reports end-to-end multi-step execution pass rate and token/turn budgets, and the right panel reports turn-$0$ open-world routing at $K{=}300$.}
\label{tab:app_skillsbench}
\scriptsize
\setlength{\tabcolsep}{3.5pt}
\begin{tabular}{@{}lrrr@{\hspace{14pt}}lrrr@{}}
\toprule
\textbf{Execution Mode} & \textbf{Pass (/22)} & \textbf{Mean In Tok} & \textbf{Turns} & \textbf{Turn-0 Router ($K{=}300$)} & \textbf{Mount} & \textbf{Unm.\ Abs} & \textbf{Paired} \\
\midrule
Frozen Base & 4 (18.2\%) & 100,196 & 15.6 & 4B FullDoc EV & 17/22 & 10/22 & 7/22 \\
Oracle Skill Prompting & 6 (27.3\%) & 121,863 & 15.1 & \nullslot{} V1 (5-GMM+EV) & 12/22 & 22/22 & 12/22 \\
Oracle Cartridge (16L LoRA) & 2 (9.1\%) & 98,102 & 14.1 & \nullslot{}-PSV ($\alpha{=}0.05$) & 9/22 & 22/22 & 9/22 \\
\bottomrule
\end{tabular}
\end{table}

\clearpage
\section{Complete External Open-World Routing Transfer Tables}
\label{app:external_full}

Table~\ref{tab:app_external_full} expands Table~\ref{tab:external_transfer} with all evaluated methods ($10$ rows per intent suite and $11$ per \textsc{SuperNI} split). The table covers unwhitened \code{Cosine-Proto}, single-centroid \code{Mahalanobis}, $5$-component \code{Prefix-GMM} (intent suites), discriminative \code{SemRidge}, matched single-centroid \code{1C Raw-LDA}, \code{1C NN-Ratio}, \code{1C Linear}, $5$-component \code{5-GMM Raw-LDA}, \code{Pure-1C PSV}, \code{5-GMM PSV}, and (on \textsc{SuperNI-15}) \textsc{Latent-LoRA}'s Layer-$0$ GMM adapted to hard top-$1$ open-world routing at both $\epsilon{=}0.01$ and $\epsilon{=}10^{-6}$. For each method, we report curve \textsc{AU-OSCR}, curve \textsc{CCR@5\% FPR}, frozen $\alpha{=}0.05$ known CCR, empirical Near-OOD abstention, shared Far-OOS abstention (\textsc{CLINC150}'s $1{,}000$ official OOS prompts reused on \textsc{BANKING77} and \textsc{SuperNI-15}), and all-class paired mount--unmount success.

\begin{table}[ht!]
\centering
\caption{\textbf{Complete external open-world routing transfer audit across \textsc{CLINC150}, \textsc{BANKING77}, and strictly deduplicated \textsc{SuperNI-15} ($0$ post-truncation overlaps).} Curve metrics (\textsc{AU-OSCR}, \textsc{CCR@5\% FPR}) are separated from frozen $\alpha{=}0.05$ empirical leave-one-out thresholds (\textbf{CCR}, \textbf{Near-Abs}, \textbf{Far-OOS}, and all-class \textbf{Paired}).}
\label{tab:app_external_full}
\scriptsize
\renewcommand{\arraystretch}{0.74}
\setlength{\tabcolsep}{2.0pt}
\resizebox{\textwidth}{!}{%
\begin{tabular}{@{}llrrrrrrrrrr@{}}
\toprule
\textbf{Suite} & \textbf{Method} & \multicolumn{5}{c}{\textbf{Qwen3.5-27B (Dense)}} & \multicolumn{5}{c}{\textbf{Qwen3-30B-A3B (MoE)}} \\
\cmidrule(lr){3-7}\cmidrule(lr){8-12}
 & & \textbf{AU} & \textbf{@5\%} & \textbf{CCR/NAbs} & \textbf{FarOOS} & \textbf{Pair} & \textbf{AU} & \textbf{@5\%} & \textbf{CCR/NAbs} & \textbf{FarOOS} & \textbf{Pair} \\
\midrule
\multirow{10}{*}{\shortstack[l]{\textbf{CLINC150}\\120v30 Near\\\& 150 Pair}}
  & Cosine-Proto & 81.59 & 51.58 & 57.4 / 93.2 & 99.4 & 49.22 & 73.90 & 36.75 & 39.0 / 93.6 & 98.9 & 34.29 \\
  & Mahalanobis (1C) & 84.53 & 53.78 & 28.6 / 99.2 & 99.9 & 21.31 & 76.33 & 37.56 & 21.8 / 98.9 & 99.9 & 15.78 \\
  & Prefix-GMM (5-comp) & 84.77 & 54.64 & 30.2 / 99.2 & 99.9 & 22.93 & 77.11 & 40.03 & 24.4 / 98.8 & 99.9 & 18.93 \\
  & SemRidge (1-stage) & 91.72 & 74.39 & 95.8 / 46.2 & 72.8 & \textbf{89.11} & 87.86 & 59.28 & 90.8 / 62.9 & 86.6 & \textbf{83.42} \\
  & 1C Raw-LDA ($\Delta\ell$) & 92.84 & 77.86 & 74.3 / 95.6 & 97.5 & 75.36 & 90.20 & 63.94 & 69.7 / 93.4 & 97.7 & 66.11 \\
  & 1C NN-Ratio ($d_2/d_1$) & 94.07 & 80.81 & 70.3 / 97.7 & 99.6 & 69.62 & 91.29 & 72.81 & 65.8 / 96.4 & 99.4 & 61.18 \\
  & 1C Linear ($\Delta\ell/D$) & 93.87 & 82.61 & 83.9 / 94.2 & 97.0 & 82.22 & 91.03 & 68.61 & 77.3 / 92.6 & 97.5 & 72.22 \\
  & 5-GMM Raw-LDA & 93.02 & 78.67 & 76.0 / 95.6 & 97.3 & 76.73 & 90.78 & 66.06 & 73.4 / 92.4 & 97.1 & 69.11 \\
  & 5-GMM PSV ($\gamma_{\mathrm{LDA}}$) & \textbf{94.28} & \textbf{85.64} & 86.3 / 94.8 & 97.0 & 83.33 & \textbf{91.58} & \textbf{73.69} & 79.2 / 92.6 & 97.0 & 72.47 \\
  & \cellcolor{TealBg}\textbf{Pure-1C PSV (Ours)} & \cellcolor{TealBg}94.16 & \cellcolor{TealBg}84.36 & \cellcolor{TealBg}86.1 / 94.2 & \cellcolor{TealBg}96.7 & \cellcolor{TealBg}83.04 & \cellcolor{TealBg}91.10 & \cellcolor{TealBg}71.08 & \cellcolor{TealBg}79.3 / 92.0 & \cellcolor{TealBg}96.9 & \cellcolor{TealBg}72.67 \\
\midrule
\multirow{10}{*}{\shortstack[l]{\textbf{BANKING77}\\60v17 Near\\\& 77 Pair}}
  & Cosine-Proto & 50.98 & 17.46 & 17.1 / 95.4 & 99.9 & 14.19 & 53.47 & 19.33 & 19.8 / 94.7 & 100.0 & 16.30 \\
  & Mahalanobis (1C) & 67.89 & 20.33 & 14.7 / 96.9 & 99.9 & 6.75 & 64.53 & 15.58 & 13.9 / 95.9 & 100.0 & 6.36 \\
  & Prefix-GMM (5-comp) & 67.87 & 20.71 & 15.3 / 96.8 & 99.9 & 8.12 & 65.04 & 16.50 & 15.3 / 95.6 & 100.0 & 8.21 \\
  & SemRidge (1-stage) & 77.21 & 39.38 & 82.2 / 54.7 & 90.8 & 73.73 & 74.10 & 31.21 & 74.0 / 64.7 & 94.5 & 65.16 \\
  & 1C Raw-LDA ($\Delta\ell$) & 80.63 & 36.96 & 31.0 / 98.1 & 99.6 & 57.34 & 81.02 & 41.67 & 33.8 / 98.1 & 99.5 & 51.95 \\
  & 1C NN-Ratio ($d_2/d_1$) & 82.92 & 44.21 & 42.5 / 95.4 & 99.8 & 57.40 & 82.21 & 47.04 & 42.4 / 96.3 & 99.9 & 52.60 \\
  & 1C Linear ($\Delta\ell/D$) & 84.69 & 45.62 & 54.0 / 91.8 & 99.6 & 71.82 & 83.62 & 50.25 & 55.4 / 92.9 & 99.4 & 62.69 \\
  & 5-GMM Raw-LDA & 81.34 & 37.46 & 35.1 / 96.3 & 99.6 & 62.53 & 81.93 & 46.75 & 45.9 / 96.2 & 99.4 & 58.90 \\
  & 5-GMM PSV ($\gamma_{\mathrm{LDA}}$) & 86.95 & 63.83 & 76.0 / 88.7 & 99.2 & 74.42 & 84.42 & \textbf{61.21} & 68.6 / 90.7 & 99.1 & 66.14 \\
  & \cellcolor{TealBg}\textbf{Pure-1C PSV (Ours)} & \cellcolor{TealBg}\textbf{87.32} & \cellcolor{TealBg}\textbf{64.17} & \cellcolor{TealBg}77.3 / 88.4 & \cellcolor{TealBg}99.3 & \cellcolor{TealBg}\textbf{74.94} & \cellcolor{TealBg}\textbf{84.85} & \cellcolor{TealBg}59.71 & \cellcolor{TealBg}69.4 / 90.2 & \cellcolor{TealBg}98.8 & \cellcolor{TealBg}\textbf{66.20} \\
\midrule
\multirow{11}{*}{\shortstack[l]{\textbf{SuperNI-15}\\(\code{input\_only})\\10v5 Near\\\& 15 Pair}}
  & Latent-LoRA L0 ($\epsilon{=}10^{-6}$) & 56.73 & 8.65 & 0.0 / 100.0 & 100.0 & 0.00 & 49.92 & 3.14 & 0.0 / 100.0 & 100.0 & 1.02 \\
  & Latent-LoRA L0 ($\epsilon{=}0.01$) & 65.34 & 25.51 & 21.5 / 98.7 & 100.0 & 18.75 & 58.11 & 19.57 & 20.1 / 93.6 & 100.0 & 16.93 \\
  & Cosine-Proto & 93.39 & 77.19 & 70.3 / 98.7 & 100.0 & 65.70 & 92.73 & 79.35 & 49.5 / 100.0 & 100.0 & 50.73 \\
  & Mahalanobis (1C) & 88.90 & 67.89 & 26.9 / 100.0 & 100.0 & 29.87 & 85.20 & 51.24 & 9.0 / 100.0 & 100.0 & 11.56 \\
  & SemRidge (1-stage) & 97.24 & 82.49 & 99.8 / 1.3 & 1.5 & \textbf{94.91} & \textbf{99.38} & \textbf{96.86} & 99.9 / 17.1 & 0.2 & \textbf{94.99} \\
  & 1C Raw-LDA ($\Delta\ell$) & 97.54 & 87.57 & 71.8 / 100.0 & 100.0 & 79.80 & 98.94 & 96.32 & 63.6 / 100.0 & 100.0 & 82.63 \\
  & 1C NN-Ratio ($d_2/d_1$) & 97.58 & \textbf{88.86} & 60.9 / 100.0 & 100.0 & 77.76 & 98.66 & 94.05 & 28.2 / 100.0 & 100.0 & 81.90 \\
  & 1C Linear ($\Delta\ell/D$) & \textbf{97.70} & 87.14 & 90.4 / 93.6 & 98.1 & 86.12 & 99.07 & 96.00 & 87.9 / 99.8 & 100.0 & 89.03 \\
  & 5-GMM Raw-LDA & 97.55 & 87.68 & 71.9 / 100.0 & 100.0 & 79.80 & 98.96 & 96.32 & 63.8 / 100.0 & 100.0 & 82.92 \\
  & 5-GMM PSV ($\gamma_{\mathrm{LDA}}$) & 95.81 & 76.54 & 94.3 / 86.0 & 90.3 & 82.70 & 98.75 & 93.51 & 95.1 / 94.2 & 97.2 & 89.24 \\
  & \cellcolor{TealBg}\textbf{Pure-1C PSV (Ours)} & \cellcolor{TealBg}95.81 & \cellcolor{TealBg}76.54 & \cellcolor{TealBg}94.3 / 85.6 & \cellcolor{TealBg}90.3 & \cellcolor{TealBg}82.78 & \cellcolor{TealBg}98.74 & \cellcolor{TealBg}93.95 & \cellcolor{TealBg}95.1 / 94.2 & \cellcolor{TealBg}97.0 & \cellcolor{TealBg}89.39 \\
\midrule
\multirow{11}{*}{\shortstack[l]{\textbf{SuperNI-15}\\(\code{inst\_input})\\10v5 Near\\\& 15 Pair}}
  & Latent-LoRA L0 ($\epsilon{=}10^{-6}$) & 92.48 & 65.95 & 25.5 / 100.0 & 100.0 & 22.02 & 88.59 & 56.11 & 22.4 / 100.0 & 100.0 & 21.58 \\
  & Latent-LoRA L0 ($\epsilon{=}0.01$) & 98.26 & 93.73 & 89.7 / 98.5 & 100.0 & 82.05 & 96.76 & 88.54 & 88.8 / 94.7 & 100.0 & 78.56 \\
  & Cosine-Proto & 99.58 & 97.95 & 97.1 / 100.0 & 100.0 & 92.73 & 97.64 & 92.22 & 87.0 / 100.0 & 100.0 & 85.76 \\
  & Mahalanobis (1C) & 99.98 & 99.89 & 99.9 / 100.0 & 100.0 & 79.22 & 99.28 & 97.84 & 78.2 / 100.0 & 100.0 & 79.14 \\
  & SemRidge (1-stage) & 100.0 & 100.0 & 100.0 / 0.0 & 0.0 & 94.69 & 100.0 & 100.0 & 100.0 / 0.0 & 0.0 & 95.28 \\
  & 1C Raw-LDA ($\Delta\ell$) & 98.51 & 81.84 & 60.4 / 100.0 & 100.0 & 47.89 & 100.0 & 100.0 & 87.8 / 100.0 & 100.0 & \textbf{99.93} \\
  & 1C NN-Ratio ($d_2/d_1$) & 100.0 & 100.0 & 99.8 / 100.0 & 100.0 & \textbf{95.86} & 100.0 & 100.0 & 91.8 / 100.0 & 100.0 & 99.56 \\
  & 1C Linear ($\Delta\ell/D$) & 100.0 & 100.0 & 77.1 / 100.0 & 100.0 & 88.08 & 100.0 & 100.0 & 98.9 / 100.0 & 99.8 & 98.91 \\
  & 5-GMM Raw-LDA & 98.50 & 81.84 & 60.4 / 100.0 & 100.0 & 47.89 & 100.0 & 100.0 & 87.7 / 100.0 & 100.0 & \textbf{99.93} \\
  & 5-GMM PSV ($\gamma_{\mathrm{LDA}}$) & 100.0 & 100.0 & 100.0 / 100.0 & 100.0 & 94.77 & 100.0 & 100.0 & 100.0 / 100.0 & 99.1 & 93.97 \\
  & \cellcolor{TealBg}\textbf{Pure-1C PSV (Ours)} & \cellcolor{TealBg}\textbf{100.0} & \cellcolor{TealBg}\textbf{100.0} & \cellcolor{TealBg}\textbf{100.0 / 100.0} & \cellcolor{TealBg}100.0 & \cellcolor{TealBg}94.62 & \cellcolor{TealBg}\textbf{100.0} & \cellcolor{TealBg}\textbf{100.0} & \cellcolor{TealBg}\textbf{100.0 / 100.0} & \cellcolor{TealBg}99.1 & \cellcolor{TealBg}94.11 \\
\bottomrule
\end{tabular}%
}
\end{table}

\end{document}